\documentclass{article}
\usepackage[preprint]{colm2025_conference}
\usepackage[T1]{fontenc}
\usepackage[utf8]{inputenc}
\usepackage{microtype}
\usepackage{geometry}
\usepackage{enumitem}
\usepackage{xspace}
\usepackage{url}
\usepackage[normalem]{ulem}

\usepackage{amsmath}
\usepackage{amssymb}
\usepackage{amsfonts}
\usepackage{nicefrac}
\usepackage{pifont}

\usepackage{graphicx}
\usepackage{subcaption}
\usepackage{caption}
\usepackage{float}
\usepackage{wrapfig}
\usepackage{booktabs}
\usepackage{tabularx}
\usepackage{longtable}
\usepackage{multirow}
\usepackage{makecell}
\usepackage{array}
\usepackage{threeparttable}
\usepackage{tablefootnote}
\usepackage{adjustbox}
\usepackage[table]{xcolor}
\usepackage{colortbl}

\usepackage{tikz}
\usepackage{pgfplots}
\usepgfplotslibrary{groupplots}
\usetikzlibrary{arrows.meta}
\pgfplotsset{compat=1.18}
\usepackage{tcolorbox}
\tcbuselibrary{skins,breakable,listings}
\usepackage{listings}

\usepackage{natbib}
\usepackage[colorlinks=true,linkcolor=HardBlue,anchorcolor=green,citecolor=blue,urlcolor=HardBlue]{hyperref}
\usepackage{bookmark}

\definecolor{HardBlue}{RGB}{0,45,120}
\definecolor{green}{RGB}{0,150,10}
\definecolor{blue}{RGB}{0,148,181}
\definecolor{orange}{RGB}{194,153,107}
\definecolor{groupyellow}{RGB}{239,210,164}
\definecolor{background-grey}{RGB}{220,220,220}
\definecolor{cell-green}{RGB}{221,255,225}
\definecolor{cell-red}{RGB}{255,224,224}
\definecolor{light-green}{HTML}{A2D9A2}
\definecolor{llight-green}{HTML}{C7EFCF}
\definecolor{light-red}{HTML}{FFD1D1}
\definecolor{light-orange}{HTML}{FFC9A3}
\definecolor{promptbrown}{RGB}{194,153,107}

\tcbset{
  promptbox/.style={
    enhanced,
    breakable,
    colback=promptbrown!3,
    colframe=promptbrown!75,
    boxrule=0.5pt,
    arc=2pt,
    left=5pt,
    right=5pt,
    top=5pt,
    bottom=5pt,
    fonttitle=\bfseries,
    coltitle=black,
    colbacktitle=promptbrown!18,
    attach boxed title to top left={yshift=-1.5mm, xshift=2mm},
    boxed title style={boxrule=0pt, arc=2pt}
  }
}

\lstdefinestyle{promptstyle}{
  basicstyle=\ttfamily\scriptsize,
  breaklines=true,
  backgroundcolor=\color{gray!8},
  frame=single,
  rulecolor=\color{gray!40},
  keepspaces=true,
  showstringspaces=false
}

\renewcommand{\runningtitle}{From Weight Sharing to Circuit Reuse: Enabling Silent Serial Computation in Looped Transformers}
\newcommand{\reportsubtitle}{Enabling Silent Serial Computation in Looped Transformers}
\newcommand{\reporttitle}{\runningtitle}
\renewcommand{\headerright}{\textcolor{Blue4Head}{Preprint}}

\title{From Weight Sharing to Circuit Reuse:\\[0.2em]{\large\reportsubtitle}}

\author{%
  Boxuan Jiang \quad Lingyu Li \quad Yan Teng \quad Xia Hu\\[0.4em]
  \normalfont Shanghai Artificial Intelligence Laboratory%
  \\[0.5em]
  \raisebox{-0.2\height}{\includegraphics[height=1.15em]{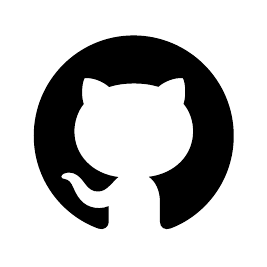}}\;%
  \href{https://github.com/smart-pigsy/circuit-reuse-looped-lm}{\textsf{\textcolor{HardBlue}{Code \& Data}}}%
}

\begin{document}

\hypersetup{
  pdftitle={\reporttitle},
}

\maketitle

\begin{abstract}
Why can language models without chain of thought (CoT) solve difficult arithmetic operations in isolation, yet repeatedly stall when composing them serially? Prior work attributed this \emph{reversal blocking} to exact arithmetic circuits concentrating near the output layers of the network. Across 37 models and 143 operators in five families, we decompose single-forward-pass serial computation into three behavioral dimensions: \emph{single execution} (solving an operator in isolation), \emph{transfer} (passing its intermediate result to a downstream step), and \emph{re-execution} (invoking the same operator repeatedly within one forward pass without algebraic merging). Cross-model evaluation reveals a sharp dissociation: single execution scales steadily with model size and transfer tracks residual architecture, whereas re-execution on hard arithmetic remains nearly stagnant across both scale and post-training---even models that overcome single-step transfer still struggle to invoke the same hard arithmetic a second time within one forward pass. A few closed frontier models break this plateau: compared against conventional models matched in single execution and transfer, they show a sharp jump in re-execution and multi-step serial depth on hard arithmetic they already master in one step.

Without presuming the internal architecture of these closed systems, their breakthrough shows that silent arithmetic repetition is achievable and poses a concrete mechanistic question. Rather than duplicating an arithmetic circuit across depth, looped Transformers offer an appealing candidate by applying shared weights across multiple passes; yet nearly every open-weight looped model we evaluate still fails to gain arithmetic re-execution. To explain why weight sharing alone does not guarantee functional circuit reuse, we identify three necessary conditions: the arithmetic circuit must have \emph{repeated access} (residing inside the recurrent core), \emph{early activation} (firing before the final pass without being overwritten), and \emph{readable results} (writing intermediate states that subsequent passes can consume). We test this mechanism on the fully looped \texttt{Nanbeige4.2-3B}: on the Post checkpoint, parameter-free steering awakens early arithmetic yet leaves cross-pass readout blocked; separately, adapting Base with variable-pass continued pretraining (\texttt{Base~v2}) and adding a shared cross-pass linear relay to this frozen backbone (0.0047\% extra parameters) lifts trained four-step alternating arithmetic--lookup accuracy from 10.0\% to 80.8\%, far above matched non-looped baselines ($\leq 25.0\%$). We further study how these conditions emerge from scratch during 0.2B-parameter language-model pretraining, finding that architectures with nearly identical language-modeling loss can diverge sharply in arithmetic re-execution and extrapolation. These results show that architecture and training can absorb steps previously requiring explicit CoT into a single forward pass, shifting the structural boundary of CoT monitorability.
\end{abstract}

\section{Introduction}
\label{sec:intro}

\begin{figure}[t]
\centering
\includegraphics[width=\textwidth]{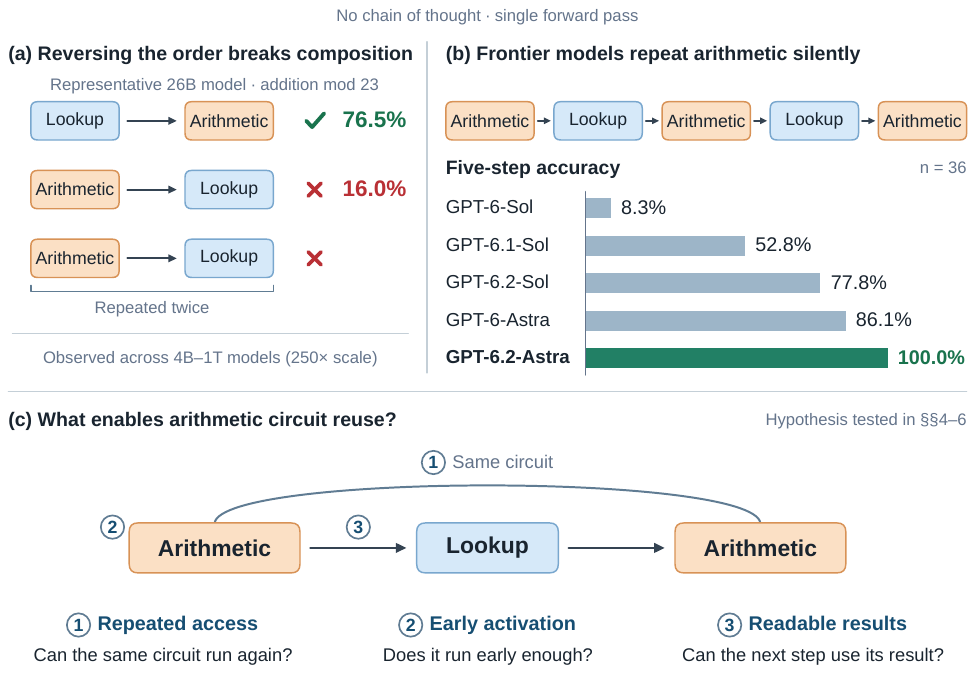}
\caption{\textbf{Reversal blocking, frontier silent arithmetic repetition, and the three conditions for arithmetic circuit reuse.}
All tasks require outputting only the final answer in a single forward pass without chain of thought (CoT).
\textbf{(a)~Reversing the order breaks composition.} Across language models spanning 4B--1T parameters ($250\times$ scale), swapping the order of lookup and arithmetic sharply degrades accuracy~\citep{jiang2026reversalblocking}. The percentages show a representative 26B model (\texttt{TML-d24-varloop}, ten passes; \citealp{tml2026varloop}) on 200 matched \texttt{V4\_py\_m23} trajectories with parity-conditioned modulo-23 addition, three demonstrations and first-answer scoring ($76.5\%$ vs.\ $16.0\%$). Repeating the reversed pair requires arithmetic re-execution.
\textbf{(b)~Frontier models repeat arithmetic silently.} On a five-step alternating chain requiring three arithmetic invocations and two table lookups across three operators (addition modulo~23, 4-bit XOR, and multiplication modulo~7; 12 items each, $n=36$; Section~\ref{sec:frontier-breakthrough}), recent frontier models jump from $8.3\%$ ($3/36$) to $100.0\%$ ($36/36$).
\textbf{(c)~What enables arithmetic circuit reuse?} Taking \textbf{(b)} as behavioral motivation without presuming closed-model architectures, we focus on the minimal re-execution motif (\texttt{Arithmetic $\to$ Lookup $\to$ Arithmetic}) and test three mechanistic conditions for invoking the same arithmetic circuit repeatedly in open and controlled looped Transformers: \textcircled{\scriptsize 1}~repeated access, \textcircled{\scriptsize 2}~early activation, and \textcircled{\scriptsize 3}~readable results (Sections~\ref{sec:circuit-reuse}--\ref{sec:pretrain}).}
\label{fig:hero-overview}
\end{figure}

Language models can decompose complex computations into intermediate steps by generating a chain of thought (CoT)~\citep{wei2022cot}, yet a substantial fraction of those steps can also be carried out implicitly within a single forward pass~\citep{yang2024latent,biran2024hopping}. Which steps can be omitted, and which must be written out explicitly? In prior work~\citep{jiang2026reversalblocking}, we found that a model capable of executing six mutually dependent table lookups in one forward pass can nonetheless stall when a single elementary arithmetic operation precedes a lookup: on the same 26B model, lookup followed by parity-conditioned modulo-23 addition reaches 76.5\% accuracy, whereas reversing the order drops accuracy to 16.0\% (Figure~\ref{fig:hero-overview}a). White-box analyses showed that exact arithmetic circuits concentrate near the output end of the network, leaving too little remaining depth to support downstream steps---a phenomenon we term \emph{reversal blocking}. To continue computing reliably, the model typically has to emit that intermediate result as an explicit token for the next forward pass. Surprisingly, this limitation holds consistently across models spanning 4B to 1T parameters ($250\times$ scale), drawing a stable boundary between operations that can be composed implicitly (Class~E) and operations whose intermediate results must be written out to feed subsequent steps (Class~A). For chain-of-thought monitorability~\citep{emmons2025necessary,dhoot2026necessity}, this means that whenever a computation forces a model to write out an intermediate result in order to succeed, an external monitor can observe that step. Yet as language models continue to advance, how long can a boundary that held steady across hundreds of times in parameter scale actually endure?

We find that this boundary has begun to move. On a five-step no-CoT serial chain alternating three arithmetic invocations with two random table lookups (inserted to block algebraic merging), \texttt{GPT-6-Sol} solves only 3 of 36 items, \texttt{GPT-6.1-Sol}---released just seven days later~\citep{openai2026apichangelog,openai2026solrelease}---jumps to 52.8\%, and \texttt{GPT-6.2-Astra}~\citep{openai2026astra62} solves all 36, including three interleaved invocations of modulo-23 addition that previously triggered reversal blocking (Figure~\ref{fig:hero-overview}b). Did these models simply become better at arithmetic? To answer this, we evaluate 37 language models across 143 operators and decompose single-forward-pass serial computation into three behavioral dimensions: \emph{single execution} (solving an operator in isolation), \emph{transfer} (passing its result to a downstream step), and \emph{re-execution} (invoking the exact same operator repeatedly within one forward pass; Sections~\ref{sec:benchmark}--\ref{sec:cross-model}). This decomposition separates two bottlenecks conflated by prior reversal-blocking tests: single execution scales steadily with parameter count and transfer rises with scale and residual architecture, yet even models that pass arithmetic-then-lookup transfer routinely stall when asked to invoke the same hard arithmetic a second time, leaving re-execution stagnant across scaling and post-training. Only a handful of closed frontier models break this plateau, showing a sharp surge in re-execution on arithmetic they already master in one step (\texttt{GPT-6.2-Astra} lies $+9.4\sigma$ above the joint single-execution and transfer baseline).

Black-box behavior cannot reveal the internal architecture of these closed systems, yet their breakthrough shows that silent arithmetic repetition is achievable and poses a concrete mechanistic question (Section~\ref{sec:circuit-reuse}). Structurally, executing the same exact arithmetic multiple times within one forward pass admits two main routes: duplicating similar circuits at multiple depths, or invoking a single circuit repeatedly. In a standard feedforward Transformer~\citep{vaswani2017attention}, autoregressive training mostly asks for the immediate next step, which one terminal circuit already satisfies, leaving little incentive to duplicate circuits across depth. Looped Transformers~\citep{dehghani2019universal,geiping2025huginn} offer an appealing alternative by applying shared weights across multiple passes---and indeed already scale silent multi-hop lookup with inference passes~\citep{jiang2026reversalblocking,zhu2026steps}. Surprisingly, however, virtually none of the open-weight looped models we evaluate gain exact arithmetic re-execution. White-box diagnostics reveal that \emph{weight sharing does not guarantee circuit reuse}: invoking the same arithmetic circuit multiple times within one forward pass requires three conditions simultaneously (Figure~\ref{fig:hero-overview}c): (1)~\emph{repeated access}, placing the circuit inside the recurrent core rather than an unlooped output tail; (2)~\emph{early activation}, firing in an earlier pass rather than deferring to the final pass (forming a temporal tail) or being overwritten and recomputed later; and (3)~\emph{readable results}, writing intermediate states that the next pass can directly consume downstream. If we supply the missing conditions on an already pretrained language model, can we awaken the arithmetic re-execution it otherwise lacks?

We test this diagnosis directly on the full-loop \texttt{Nanbeige4.2-3B}~\citep{nanbeige2026agentic} (Section~\ref{sec:nanbeige}): it satisfies Condition~1 by construction yet defers exact arithmetic to the final pass. Without training a single parameter, injecting a mean pass-shift vector into Pass~1~\citep[cf.][]{rimsky2024steering} lifts Pass-1 arithmetic readout from 6/60 to 42/60, yet the 36 newly surfaced answers add zero downstream table lookups (staying flat at 9/60), separating Condition~2 (early activation) and Condition~3 (readable results) as distinct bottlenecks. Using variable-pass continued pretraining to let \texttt{Nanbeige4.2-3B-Base}~\citep{nanbeige2026base} compute Pass-1 arithmetic spontaneously, then freezing the entire backbone and inserting a lightweight shared cross-pass linear mapping (a \emph{Relay}, $+0.0047\%$ parameters), raises four-step alternating accuracy (\texttt{arithmetic $\to$ lookup $\to$ arithmetic $\to$ lookup}) from 10.0\% to 80.8\%, far above matched non-looped controls ($\le 25.0\%$); counterfactual activation patching~\citep{geiger2021causal,zhang2024patching} confirms that intermediate arithmetic results genuinely carry across passes to drive the next lookup.

Such circuit reuse can also emerge from scratch under controlled pretraining dominated by natural text (Section~\ref{sec:pretrain}). Pretraining a suite of small language models with different architectures and looping schedules on the same mixed corpus reproduces every barrier above: simply deepening a non-looped stack, keeping an unlooped output tail, fixing the training pass count, or re-injecting the raw input too strongly on each pass leaves exact arithmetic trapped near the output, deferred to late passes, or washed out on re-entry. Only combining full looping, variable pass counts, and lightweight input re-injection produces spontaneous arithmetic circuit reuse that extrapolates to longer chains as inference passes increase with weights frozen; even without removing a single multi-step training example, boosting explicit single-step answer weights fivefold collapses strict out-of-distribution re-execution (while leaving ordinary held-out transitions largely intact). This controlled comparison also exposes a sharp blind spot in how looped models are evaluated: current research relies heavily on perplexity or validation loss to select loop architectures~\citep[e.g.,][]{geiping2025huginn,zhu2025ouro,schwethelm2026recurrence,zeng2026mimimo}, even though prior work has already observed language-modeling loss diverging from reasoning or no-CoT serial computation~\citep{saunshi2025latent,openai2026cotmonitorability}. In our controlled suite, the 48-layer non-looped model achieves the lowest held-out web NLL yet scores only 12.5\% on reversed \texttt{\%-}, whereas variable-pass full loops reach 78.5\%--86.0\% despite slightly higher loss---meaning standard loss-based selection would eliminate the only architecture that develops circuit reuse.

Returning to our opening question: why must a language model write certain intermediate steps into its chain of thought? This necessity stems largely from how architecture and training data jointly organize internal computation---standard feedforward networks push exact arithmetic to the output end, so the forward pass ends as soon as one step finishes, forcing the model to emit the result as a token to regain depth, which in turn provides a structural safeguard for chain-of-thought monitoring~\citep{emmons2025necessary,dhoot2026necessity}. Once a model learns to invoke its existing circuits repeatedly inside one forward pass, steps that previously required computing, writing out, reading back in, and computing again can fold directly across consecutive recurrent passes, leaving only the final answer visible externally. This shift requires no training that incentivizes hiding intermediate reasoning, and may leave almost no trace in standard language-modeling metrics. \textbf{The very computational limitations that force language models to rely on chain of thought may also be what make their reasoning monitorable. As architectural and training advances progressively overcome these limitations, the lower bound on chain-of-thought monitorability sustained by computational necessity may steadily shift downward.}

\section{Behavioral Framework and Evaluation Protocol}
\label{sec:benchmark}

\subsection{Three Behavioral Dimensions and Operator Visibility Classes}
\label{sec:behavioral-defs}

\begin{figure}[t]
\centering
\includegraphics[width=0.92\textwidth]{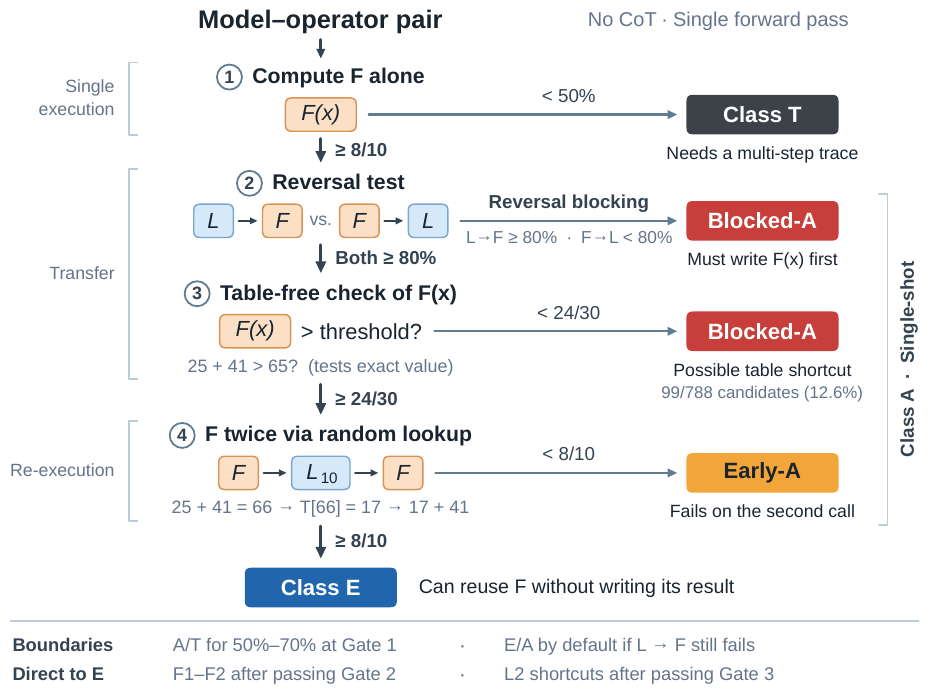}
\caption{\textbf{Four-gate behavioral classification protocol.} Each model--operator pair ($F$) enters at the top without chain of thought (CoT) and is tested sequentially across three behavioral dimensions---single execution (Gate~1), transfer (Gates~2--3), and re-execution (Gate~4)---with an 80\% passing threshold at each gate. Operators failing a gate exit to the corresponding visibility class (using the exact color palette of Figure~\ref{fig:eat-spectrum}): Class~T (charcoal), Blocked-A (crimson), Early-A (amber), or Class~E (blue). Narrow 10-row re-verification rules and adaptive stopping details appear in Appendix~\ref{app:four-gates}.}
\label{fig:eat-protocol}
\end{figure}

How far can a language model push an arithmetic capability it already possesses within a single forward pass? Consider the three-step chain $x \xrightarrow{F} y \xrightarrow{L} z \xrightarrow{F} w$, where $F$ is an arithmetic operator (with any second operand printed in the prompt) and $L$ is a random table lookup. Solving for $w$ without writing down intermediate values places three distinct demands on internal computation, which we evaluate uniformly across open and black-box models via three behavioral dimensions (Figure~\ref{fig:eat-protocol}): \emph{single execution} (computing $F(x)$ reliably in isolation), \emph{transfer} (handing $y=F(x)$ to a downstream step such as $L$), and \emph{re-execution} (invoking the exact same operator $F$ sequentially at least twice across an intervening random lookup that blocks algebraic merging; longer chains follow in Section~\ref{sec:cross-model}). (For concrete arithmetic--lookup chains in Sections~\ref{sec:circuit-reuse}--\ref{sec:pretrain}, we write \texttt{A} for arithmetic and \texttt{L} for lookup---such as \texttt{LA}, \texttt{AL}, and \texttt{ALAL}---kept typographically distinct from operator classes Class~A and Class~E.)

Building on prior work~\citep{jiang2026reversalblocking}, these three dimensions partition each model--operator pair purely by observable behavior into three visibility classes (Figure~\ref{fig:eat-protocol}): \textbf{Class~T} lacks single-execution capability and requires multi-step written traces; \textbf{Class~A} succeeds in isolation but executes effectively at most once per forward pass, forcing the model to emit its intermediate result into CoT---either because transfer itself stalls (\emph{Blocked-A}, typically late-layer computation near the output end; \citealp{jiang2026reversalblocking}) or because transfer succeeds yet a second invocation of $F$ fails (\emph{Early-A}, a purely behavioral label); and \textbf{Class~E} clears all three dimensions, allowing $F$ to compose silently ($\ge 2\times$) and be elided from written CoT. Crucially, transfer and re-execution can dissociate completely: overcoming reversal blocking does not guarantee that a model can execute the same operator twice within one forward pass.

\subsection{Why Four Gates Are Needed: Table Shortcuts and Early-A}
\label{sec:protocol-gates}

We expand our evaluation suite to 143 operator instances across five families~\citep{jiang2026reversalblocking} and apply the four-gate protocol summarized in Figure~\ref{fig:eat-protocol} (full catalog, 10-row narrow-table re-checks, exemptions, and hygiene rules in Appendix~\ref{app:protocol}). Gates~1 and~2 directly measure single execution and order reversal ($L \to F$ vs.\ $F \to L$). Two subtler failure modes explain why Gates~3 and~4 are indispensable.

First, a lookup table can make arithmetic artificially easy. When a model computes $25 + 41 = 66$ and looks up key $66$ in a printed table, seeing all valid keys in the prompt can let a partial cue---such as matching the sole key ending in $6$---masquerade as full arithmetic. Gate~3 closes this shortcut by removing the table and asking whether $F(x)$ exceeds a tight threshold (adjacent thresholds on the base suite reject 96 of 767 candidates; random odd/even offsets on L5 reject 3 of 21, returning 99 of 788 candidates, or 12.6\%, to Blocked-A).

Second, passing reversal and table-free checks still does not establish Class~E. Suppose training merely shifted a single late-layer arithmetic circuit slightly earlier in the network---early enough to leave room for a downstream lookup while keeping room for a preceding one. Then $L \to F$, $F \to L$, and table-free comparison all pass, even though only the lookup changed position and the arithmetic circuit still fires at most once per forward pass. Gate~4 catches this failure directly by chaining a second call to the same operator after a 10-row random lookup ($F \to L_{10} \to F$; Figure~\ref{fig:eat-protocol}, bottom). This single gate filters out a large hidden population of Class~A operators: on \texttt{Kimi-K3}~\citep{kimi2026k3}, across 34 hard arithmetic operators scoring 99.7\% on single execution, 100\% on $L \to F$, and 97.6\% on $F \to L$, adding the second invocation plunges average accuracy to 41.2\%, leaving only 3 of 34 operators in Class~E.

\section{Cross-Model Comparison of E, A, and T Boundaries}
\label{sec:cross-model}

\subsection{Do Different Models Share a Common Operator Difficulty Ordering?}
\label{sec:shared-axis}

Before tracking how the E/A and A/T boundaries move, we must test whether models spanning hundreds of times in scale---with distinct architectures and training corpora---even share a common operator difficulty ordering. Across all 37 evaluated models (3B to 2.8T parameters, covering open-weight dense, MoE~\citep{shazeer2017moe}, and looped models alongside closed frontier systems; full roster in Appendix~\ref{app:protocol}), ranking the 93 commonly evaluated operators by single-step direct-answer accuracy yields striking agreement: across all $\binom{37}{2} = 666$ pairs, the median pairwise Spearman rank correlation~\citep{spearman1904association} is $\rho = 0.852$ ($0.885$ within-family, $0.846$ cross-family), and under leave-one-family-out validation---estimating operator difficulty strictly from the remaining families---the median correlation stays $0.849$.

\begin{figure}[t]
  \centering
  \includegraphics[width=\linewidth]{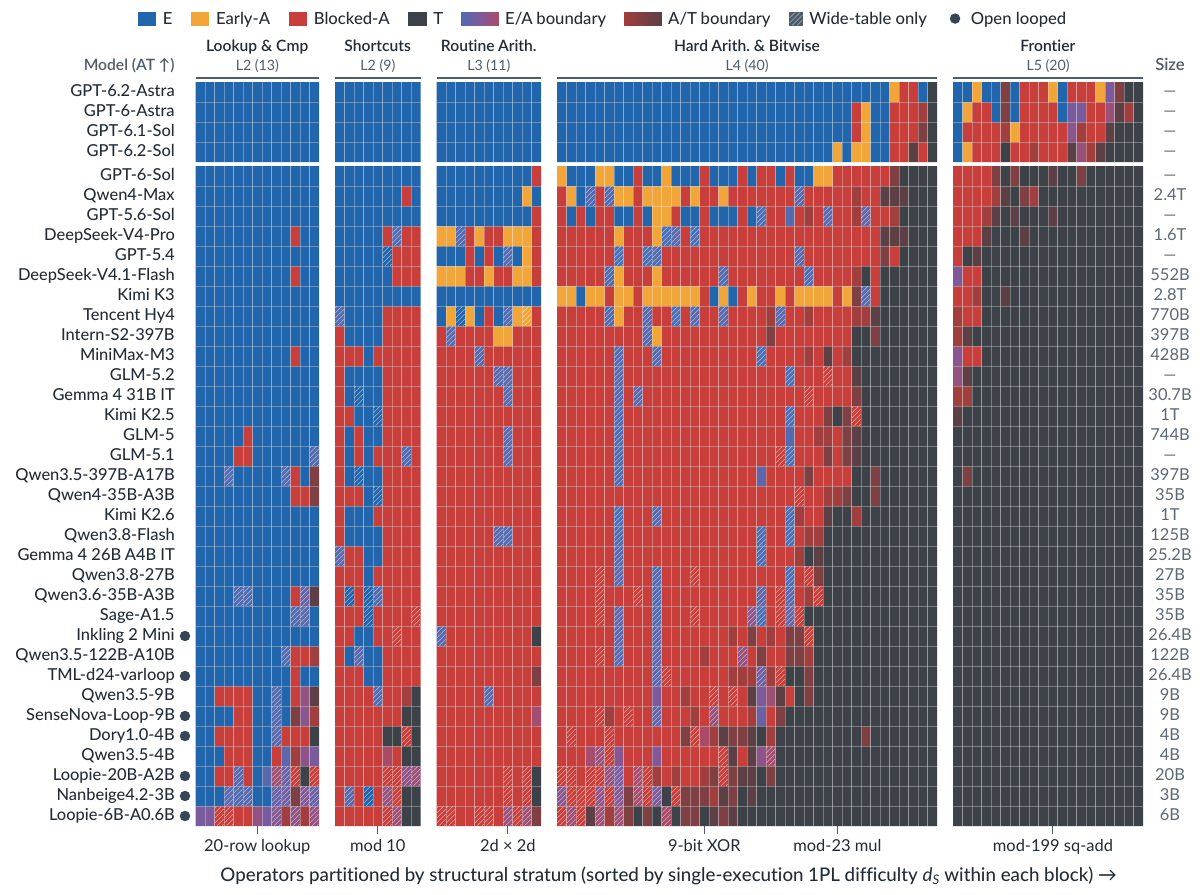}
  \caption{\textbf{Global E/A/T spectrum across 37 models and 93 core operators.} Operators are grouped into five structural strata (L2--L5) and sorted by single-execution difficulty $d_S$; models are sorted by single-execution ability $\mathrm{AT}$ ($\bullet$: open looped; hatched: wide-table screen only, without second-stage review). As scale grows, the A/T boundary advances rightward while the E/A boundary stays nearly stationary until the top four frontier models break through.}
  \label{fig:eat-spectrum}
\end{figure}

This cross-family invariance enables Figure~\ref{fig:eat-spectrum}. Fitting a one-parameter logistic (1PL) item-response model~\citep{rasch1960models} jointly on $S$ and $L$ (excluding $R$ and $K$; details in Appendix~\ref{app:three-axis-calibration}) places operators ($d_S$) and models ($\mathrm{AT}$) on a shared log-odds scale ($+0.74$ lifts a 50\% operator to roughly 68\%). Figure~\ref{fig:eat-spectrum} displays the 93 core operators partitioned into five structural strata (full 143-operator matrix in Figure~\ref{fig:app-eat-full143}). Even without structural partitioning---ordering all 143 operators strictly along the single global difficulty axis---three contiguous bands ($\text{E} \rightarrow \text{A} \rightarrow \text{T}$) emerge naturally: two optimal monotonic cutpoints per model match 3,314 of 3,771 classified cells after L5 review, or 87.9\% (per-model median 86.4\% vs.\ 48.6\% under random shuffling, significant across all 37 models after Bonferroni correction; \citealp{dunn1961comparisons}). Along this shared axis, Figure~\ref{fig:eat-spectrum} reveals a sharp asymmetry: as scale grows, the A/T boundary advances steadily rightward, whereas the E/A boundary stays nearly stationary across a wide span of scale.

\subsection{Scaling Laws of Single Execution and Transfer}
\label{sec:single-and-transfer}

To examine how the two boundaries in Figure~\ref{fig:eat-spectrum} evolve quantitatively, we first track single execution and transfer. To place dense and mixture-of-experts (MoE) models on a common scale, we define the effective geometric parameter count $N_{\mathrm{geo}} = \sqrt{(N_{\mathrm{total}} + N_{\mathrm{table}}) \cdot N_{\mathrm{active}}}$, where $N_{\mathrm{total}}$ and $N_{\mathrm{active}}$ denote total and active backbone parameters and $N_{\mathrm{table}}$ accounts for external embedding tables. Across the 30 models with reported or configuration-derived scale, $\log_2 N_{\mathrm{geo}}$ alone explains 80.2\% of the variance in single-execution ability $\mathrm{AT}$, with each doubling of effective scale lifting $\mathrm{AT}$ by 0.74 points. Combining $N_{\mathrm{geo}}$ with residual-stream multiplicity (mean parallel residual streams per layer) and effective full-attention ratio (weighted share of direct versus linear attention layers) in a three-feature ridge regression~\citep{hoerl1970ridge} on the 29 open-weight models achieves a leave-one-family-out $R^2$ of 0.755 for $\mathrm{AT}$ (predicting 6.76 versus an observed 7.22 on the held-out \texttt{Qwen4-Max}; \citealp{alibaba2026qwen4max,qwen2026maxarch}). Under the exact same three-feature architecture model, however, leave-one-family-out $R^2$ for transfer ability $Y_R$ (each model's analogous 1PL log-odds ability on op-then-lookup $R$) drops sharply to 0.302 (full regressions in Appendix~\ref{app:scaling}).

\texttt{DeepSeek-V4-Pro} and \texttt{Kimi K3}~\citep{deepseek2026v4,kimi2026k3} illustrate how sharply transfer can dissociate from single execution. Across the 93 core single-step operators they are nearly matched (70 vs.\ 68), yet on the 73 core op-then-lookup ($R$) operators \texttt{V4-Pro} passes only 27 while \texttt{Kimi K3} passes 63. On plain modulo-23 addition with two demonstrations---a reversal-blocking probe adapted from prior work~\citep{jiang2026reversalblocking}---both score 10/10 on single execution and lookup-then-op, yet \texttt{V4-Pro} drops to 0/10 on op-then-lookup where \texttt{Kimi K3} still scores 10/10. Consistent with reversal blocking~\citep{jiang2026reversalblocking}, our transfer axis $Y_R$ jointly captures whether an intermediate result forms early enough and in a representation readable by downstream layers.

\begin{figure}[t]
  \centering
  \includegraphics[width=\linewidth]{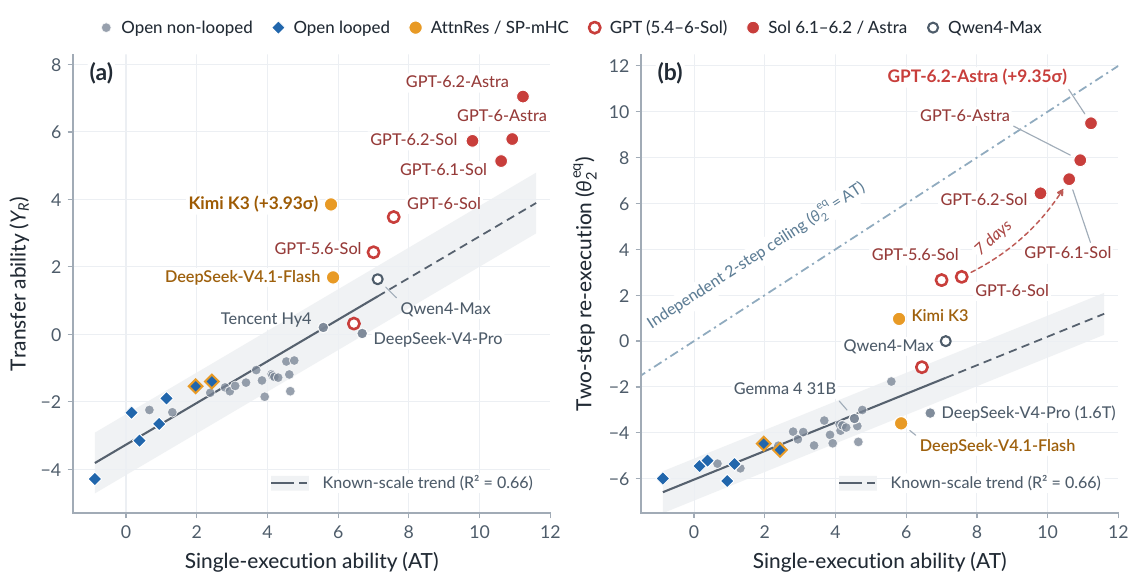}
  \caption{\textbf{Dissociation of single execution ($\mathrm{AT}$), transfer ($Y_R$), and two-step re-execution ($\theta_2^{\mathrm{eq}}$) across 37 models.} Gray lines and $\pm 1\sigma$ bands fit the 30 models of known scale (dashed beyond support). \textbf{(a)}~Residual designs (\texttt{Kimi K3}, \texttt{DeepSeek-V4.1-Flash}) lift transfer well above the single-execution trend. \textbf{(b)}~Transfer gains collapse back onto the baseline for re-execution, while the top four frontier GPT models break sharply toward the independent two-step ceiling ($\theta_2^{\mathrm{eq}} = \mathrm{AT}$).}
  \label{fig:axis-dissociation}
\end{figure}

Why do two models matched in single execution diverge so sharply on transfer? Because intermediate results computed in one block must travel through the residual stream to reach later layers, recent modifications to Transformer residual connectivity stand out immediately. All three evaluated models equipped with Attention Residuals~\citep{chen2026attnres,kimi2026k3,tml2026inkling,tml2026varloop} outperform the transfer level predicted from their single-execution ability, led by \texttt{Kimi K3} at $+3.93\sigma$ above the regression trend (Figure~\ref{fig:axis-dissociation}a). Similarly, \texttt{DeepSeek-V4.1-Flash}, which adopts Single-Pass mHC~\citep{pmlr-v306-xie26aa,deepseek2026v41}, achieves strong transfer despite having only 39\% of the effective geometric scale of its sibling \texttt{V4-Pro} and slightly lower single-execution ability, answering 155 more questions correctly across the same 730 transfer items. These observations suggest that how a model writes to and reads from its residual stream can yield substantial transfer gains beyond raw parameter scaling. Moreover, this transfer axis is not an artifact of Python code prompts: across a 10-model natural-language control pairing arithmetic with chemical-element lookup (details in Appendix~\ref{app:nl-control}), synthetic transfer $Y_R$ correlates strongly with natural-language transfer accuracy ($r = 0.952$ with an in-context table and $r = 0.854$ from parametric memory).

Yet when we ask these transfer-strong models to execute the same arithmetic operation twice in one forward pass, a surprise emerges (Figure~\ref{fig:axis-dissociation}b). On three-digit subtraction with borrow, \texttt{DeepSeek-V4.1-Flash} scores 10/10 on both lookup-then-op and op-then-lookup, but appending a single second invocation of the exact same subtraction drops its accuracy to 1/10. Even more strikingly, \texttt{DeepSeek-V4.1-Flash} and \texttt{Qwen4-Max} pass the exact same number of operators---46 out of 73---on transfer; on the 21 shared routine arithmetic operators, raw $K$ reaches threshold on 19 for \texttt{Qwen4-Max} and just one for \texttt{DeepSeek-V4.1-Flash}. The latter's sole pass (8/10 on \texttt{F4.4-d2-c2}) fails table-free verification, leaving 0/21 in Class~E. This brings us to the third dimension of single-forward-pass serial computation: re-execution.

\subsection{Which Arithmetic Operations Become Re-executable Under Scale?}
\label{sec:selective-reexecution}

Multiplication is among the earliest arithmetic primitives to gain re-execution under scale. Ordering all 22 non-looped models by effective geometric scale $N_{\mathrm{geo}}$, the first re-execution operator to pass every gate into Class~E is two-digit by one-digit multiplication on \texttt{Intern-S2-397B}~\citep{internlm2026s2} ($N_{\mathrm{geo}} = 77.7\text{ B}$). At the top of the known-scale spectrum, \texttt{Kimi K3} and \texttt{Qwen4-Max} pass 21/21 and 19/21 routine arithmetic (L3) re-execution tests, respectively---and both even chain two three-digit multiplications across a random lookup table without ever writing the five- or six-digit intermediate product (9/10 each).

Extending the test to modulo reduction, modular addition, modular multiplication, and bitwise operations (L4), however, causes an abrupt collapse: \texttt{Kimi K3} passes only 3 of 34 hard operators tested and \texttt{Qwen4-Max} only 1 of 15, with addition modulo~7 as their sole shared pass. Inspecting that exception reveals why: restricting both addends to $0\text{--}6$ leaves only 49 pairs and at most one subtraction of~7. Keeping the modulus and task fixed while doubling both addends' range to $0\text{--}13$, $0\text{--}27$, and $0\text{--}55$, \texttt{Kimi K3} makes zero errors across all 120 single-execution, lookup-then-op, and op-then-lookup items, yet its re-execution accuracy plunges from 100\% to 20\%, 20\%, and 0\%. A model that silently chains two three-digit multiplications cannot answer a single item when asked to add modulo~7 twice on integers no larger than~55.

This selectivity weakens the independent link between re-execution and parameter scale. To place two-step re-execution on the same log-odds scale as $\mathrm{AT}$, we define each model's equivalent re-execution ability $\theta_2^{\mathrm{eq}}$ such that $p(\theta_2^{\mathrm{eq}}, d_S)^2$ matches its observed re-execution accuracy across difficulty-balanced bins (Appendix~\ref{app:three-axis-calibration}; the diagonal $\theta_2^{\mathrm{eq}} = \mathrm{AT}$ in Figure~\ref{fig:axis-dissociation}b marks the zero-interference ceiling). Across the 30 known-scale models, $\log_2 N_{\mathrm{geo}}$ alone explains 62.7\% of the variance in $\theta_2^{\mathrm{eq}}$, yet once $\mathrm{AT}$ and $Y_R$ are controlled for, adding $\log_2 N_{\mathrm{geo}}$ contributes only 1.55 percentage points (two-sided $p = 0.114$). Thus \texttt{DeepSeek-V4-Pro}---with $52\times$ the total parameters ($9.4\times$ the $N_{\mathrm{geo}}$) of \texttt{Gemma 4 31B}~\citep{gemma2026gemma4}---answers only 6 more of the 210 shared routine re-execution items (78 vs.\ 72).

Intensive post-training and continued training on a fixed backbone barely move this boundary either: across six shared-backbone lineages spanning continued pretraining, large-scale RL, and fixed- versus variable-depth looping, base-suite E/A/T agreement stays within 94.0\%--100.0\% and hard arithmetic (L4) within 96.8\%--100.0\%, with zero class transitions in five of six groups (Appendix~\ref{app:lineage-invariance}, Table~\ref{tab:lineage-invariance}). Against this stubborn invariance across both scale and post-training, the next set of observations stands out sharply.

\subsection{A Few Frontier Models Break the Barrier}
\label{sec:frontier-breakthrough}

Handing the exact 34 hard operators tested on \texttt{Kimi K3} above (340 items) to \texttt{GPT-6.1-Sol} leaves the two models nearly tied on single execution (340 vs.\ 339), lookup-then-op (both 340/340), and op-then-lookup (335 vs.\ 332). Yet on two-step re-execution across a 10-row random table, \texttt{GPT-6.1-Sol} answers 195 more items correctly (335 vs.\ 140), clears all 34/34 hard operators (vs.\ 3/34 for \texttt{Kimi K3}), and holds 100\% across all four modulo-7 range-doubling regimes.

Even more striking is the seven-day jump from \texttt{GPT-6-Sol} (September 22, 2026) to \texttt{GPT-6.1-Sol} at unchanged standard API pricing (\$2/\$10 per million non-cached input/output tokens; \citealp{openai2026apichangelog,openai2026solrelease}). On the 13 hard operators where \texttt{GPT-6-Sol} classified as Early-A, both models score 130/130 on single execution and $L \to F$, yet prepending a second call ($F \to L_{10} \to F$) causes 77 errors on \texttt{GPT-6-Sol} versus 3 on \texttt{GPT-6.1-Sol}, moving all 13 into Class~E in one week. This gain is not a selection artifact: under strict first-answer scoring across all 690 hard re-execution pairs, accuracy rises from 335 to 548 ($+215/{-}2$), and matching both models at \texttt{low} effort lifts the 220-item paired exam from 43 to 171 ($+128/{-}0$; Appendix~\ref{app:sol-miracle}). On our 29-model inverse behavioral scale, that price-neutral seven-day jump equals $9.88\times$ scale on single execution, $3.76\times$ on transfer, and $50.1\times$ on re-execution---hard to reconcile with parameter scaling alone (Appendix~\ref{app:inverse-scale}).

This breakthrough extends beyond two invocations. On a five-step alternating chain ($F \to L \to F \to L \to F$) across addition modulo~23, 4-bit XOR, and multiplication modulo~7 (36 items), \texttt{GPT-6.2-Sol}, \texttt{GPT-6-Astra}, and \texttt{GPT-6.2-Astra} all saturate three steps at 36/36, whereas five-step accuracy fans out from 3/36 on \texttt{GPT-6-Sol} to 36/36 on \texttt{GPT-6.2-Astra} (Figure~\ref{fig:hero-overview}b)---including 12/12 silent three-call modulo-23 additions that previously triggered reversal blocking~\citep{jiang2026reversalblocking}. Strong single-step frontier models do not automatically share this serial depth: \texttt{Claude Fable 5.2} nearly matches \texttt{GPT-6.2-Sol} in single execution ($\mathrm{AT}=9.56$ vs.\ $9.80$) and solves 27/36 three-step chains, yet plunges to 4/36 when one extra lookup separates the same two arithmetic steps and finishes at 1/36 on five steps (Appendix~\ref{app:fable-looping}).

Taken together, the top four frontier models lie $+6.5\sigma$ to $+9.4\sigma$ above the joint single-execution and transfer baseline (Table~\ref{tab:frontier-deviations}), while the harder L5 stratum re-opens a clean E/A boundary at the right edge of Figure~\ref{fig:eat-spectrum} (1, 1, 4, and 6 of 20 L5 operators enter Class~E across \texttt{GPT-6.1-Sol} through \texttt{GPT-6.2-Astra}). Extending non-collapsible nonlinear chains step by step exposes sharp cliff-edge cutoffs (e.g., \texttt{GPT-6.2-Astra} dropping from 19--20/20 to 0/20 on one extra step), re-creates reversal blocking at the new frontier, and fits a shared serial budget $K(m,f)\approx\lfloor B_m/c_f\rfloor$ that beats an equal-DOF additive baseline on 15/16 leave-one-cell-out folds (Appendix~\ref{app:how-many-loops}).

Finally, the external window for observing no-CoT serial computation is itself closing: the Gemini series, several Claude reasoning models, \texttt{GLM-5.4}, and \texttt{MiniMax-M4} could not enter our main panel because they disallow no-thinking mode or routinely override direct-answer constraints on multi-step arithmetic. Even \texttt{GPT-6.3-Astra} triggers hidden thinking on 484 of 680 ladder items while scoring 100\% on the 196 zero-thinking items it retains---reaching for CoT in the exact same operator-cost order and suggesting that direct black-box access to single-forward-pass boundaries may soon disappear (Appendix~\ref{app:closing-window}).

Black-box probes cannot tell us how these closed systems are built internally, and the main text keeps its architectural claims strictly to open-weight and controlled models. (Readers with an appetite for looser, deliberately playful black-box detective work---and a few wilder, unapologetically speculative guesses about what changed behind the API---are invited to browse the field notes we quarantined in Appendix~\ref{app:frontier-notes}.) For the paper's core argument, the frontier jump establishes that silent arithmetic repetition is achievable and turns our question to mechanism: if standard Transformers push exact arithmetic toward the output end, where can a model obtain a second, third, or further opportunity to invoke the same arithmetic within a single forward pass?

\section{From Weight Sharing to Circuit Reuse}
\label{sec:circuit-reuse}

\subsection{Why Autoregressive Training Favors a Single Terminal Arithmetic Circuit}
\label{sec:why-terminal}

Consider an apparent paradox: a language model reads vast amounts of multi-step arithmetic during pretraining and undergoes extensive mathematical reinforcement learning during post-training~\citep{guo2025deepseekr1}, executing dozens of additions in a chain of thought yet stalling on two within a single forward pass. The straightforward reason is that training rarely asks it to do otherwise. In a routine written derivation,
\[
25 + 41 = 66, \qquad 66 + 17 = 83,
\]
predicting the token after each equals sign requires only one addition, because the intermediate sum $66$ has already been written into the context as an explicit input token. Across pretraining, supervised fine-tuning, and RL reasoning traces alike, pairing a single addition circuit with autoregressive generation suffices even for a hundred-step derivation---driving the steady rightward march of single execution (the A/T boundary in Section~\ref{sec:cross-model}) while offering little incentive to duplicate arithmetic circuits across depth.

If one circuit suffices, where does language-model training place it? Prior mechanistic studies show that early layers handle subword composition and entity identification~\citep{busigin-pinter-2026-inside,sakata-etal-2025-entity}, whereas exact arithmetic and exact facts (such as a precise birth year rather than a rough era) concentrate in mid-to-late MLPs and prediction neurons near the output~\citep{stolfo-etal-2023-mechanistic,nikankin2025arithmetic,lad2025stages,pearce2026birthyears}. Computing $66$ at layer~10 yields the exact same next-token loss as computing it just before the unembedding matrix, giving optimization no reason to finish early. We therefore conjecture that autoregressive training pushes exact computations serving token emission---and rarely reused internally---toward terminal layers; under feature competition and circuit sparsification~\citep{pezeshki2021gradient,varma2023explaining,nanda2023progress,yao-etal-2026-emergence}, once a terminal circuit handles nearly all training demand, optimization lacks pressure to retain redundant shallower circuits (a supervision-ratio mechanism we test causally in Section~\ref{sec:pretrain}). This directly accounts for the re-execution stagnation of Section~\ref{sec:selective-reexecution}: scaling strengthens one terminal circuit without creating a second invocation opportunity.

Can a model invoke the same arithmetic twice without duplicating weights across depth? Looped Transformers offer a natural structural candidate by applying shared weights across multiple passes~\citep{dehghani2019universal,geiping2025huginn}, and existing looped models already scale silent multi-hop lookup with inference recurrence~\citep{jiang2026reversalblocking,zhu2026steps}. Yet \texttt{Inkling 2 Mini}, \texttt{TML-d24-varloop}, \texttt{Nanbeige4.2-3B}, \texttt{Dory1.0-4B}, and the \texttt{Loopie} family~\citep{gao2026loopie} all score 10/10 on both six-entry single-lookup tests and solve elementary arithmetic in isolation while still exhibiting reversal blocking. Why do extra passes unlock deeper lookup yet leave arithmetic re-execution out of reach?

\subsection{Loop Scope and Execution Timing}
\label{sec:loop-scope-timing}

\begin{figure}[t]
  \centering
  \includegraphics[width=\linewidth]{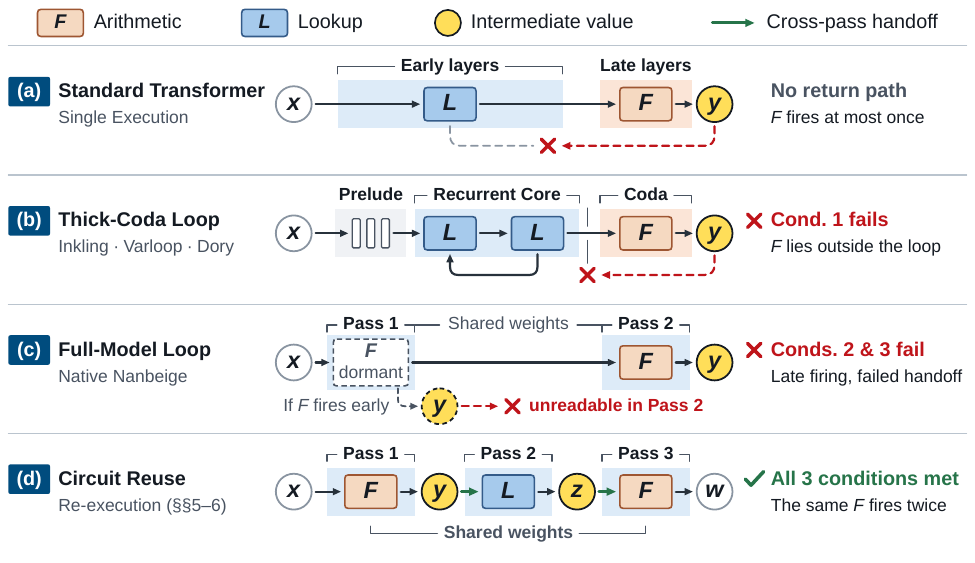}
  \caption{\textbf{From weight sharing to circuit reuse.} Horizontal alignment contrasts where an exact arithmetic circuit $F$ executes and whether its intermediate value $y$ (yellow) can feed a subsequent step. \textbf{(a)}~Standard Transformers place $F$ near the output with no return path. \textbf{(b)}~Unlooped-coda loops trap $F$ outside the recurrent core (Condition~1 fails). \textbf{(c)}~Full-model loops keep $F$ dormant until the final pass (or discard early passes) and lack cross-pass readability (Conditions~2--3 fail). \textbf{(d)}~Meeting all three conditions allows a single core circuit $F$ to fire twice across passes; Section~\ref{sec:nanbeige} realizes heterogeneous \texttt{ALAL} via a cross-pass Relay, whereas Section~\ref{sec:pretrain} tests native homogeneous arithmetic reuse from scratch and stress-tests the cue-dependence of heterogeneous \texttt{AL}.}
  \label{fig:circuit-reuse-mechanism}
\end{figure}

Tracing where exact arithmetic lives across existing looped layouts shows how weight sharing breaks down at three progressively deeper stages (Figure~\ref{fig:circuit-reuse-mechanism}).

First, in prelude--core--coda layouts such as \texttt{Inkling 2 Mini} and \texttt{TML-d24-varloop}~\citep{tml2026inkling,tml2026varloop} (\texttt{6/12/6}, where the 6-layer single-pass coda still spans 12.5\% of the 48 unfolded layers at three passes) or \texttt{Dory1.0-4B}~\citep{fishman2026dory} (\texttt{8/20/8}, 14.3\% across 56 unfolded blocks at two passes), terminal arithmetic sitting in the final 10\%--15\% of depth resides entirely outside the loop. Prior white-box localization places multiple exact arithmetic circuits in \texttt{TML-d24-varloop}'s coda~\citep{jiang2026reversalblocking}, and \texttt{Dory1.0-4B} exhibits the same compositional blockage.

Can thinning the coda to a single layer close this escape route? Causal white-box localization across 10 checkpoints from \emph{Towards Looped Models Done Right}~\citep{huang2026looped1,huang2026looped2,ifm2026checkpoints} (layerwise readout following \citealp{nostalgebraist2020logitlens}; full widths and tables in Appendix~\ref{app:loop-whitebox}) shows it does not. In both 8-layer coda models (\texttt{8/12/8}, 1.5B), two-digit carry addition and digit reversal exit the core at 0/16, jump to 16/16 only after the coda, and drop back to 0--1/16 under coda-MLP mean ablation (while coda-attention ablation preserves 16/16). Even the wide single-layer coda of the 2.49B \texttt{1/2/1} model (\texttt{l-r5}) captures digit reversal inside that lone final block (0/16 core exit $\to$ 16/16 after coda $\to$ 0/16 on coda-MLP ablation), with cross-table counterfactuals confirming no cross-pass reuse. Thinning the coda alone rarely roots out escape.

Second, per-layer in-place repetition---applying each layer twice before advancing~\citep{gao2026loopie}---preserves a strictly monotonic layer ordering: by the time late layers produce an arithmetic result, early layers have already finished, leaving a multi-layer circuit without a return path.

Third, looping the entire network removes any unlooped coda by construction, yet still encounters temporal and representational walls. Under fixed-pass training, exact arithmetic defers to the final pass: in the coda-free fixed-4-pass loop from the same suite~\citep{huang2026looped1,ifm2026checkpoints} (1.5B, 28 shared layers $\times$ 4), digit reversal reads 0/16 after Pass~3 and 16/16 at Pass~4, and forcing 8 passes breaks nearly 90\% of outputs; two-pass \texttt{Nanbeige4.2-3B}~\citep{nanbeige2026agentic} shows the same final-pass dormancy (Section~\ref{sec:nanbeige}).

Even combining zero-coda full looping with anytime per-pass supervision fails to eliminate reversal blocking. Open-weight \texttt{Ouro-1.4B-Thinking}~\citep{zhu2025ouro} (24 fully shared layers, weighted per-pass exit loss) solves single-digit addition and $\times 2$ at 30/30 on Pass~1 alone, and scales \texttt{LA} and two-hop lookup cleanly to 30/30 across passes---yet flipping to \texttt{AL} stalls near chance (3--6/30) from 1 to 8 passes. The lone apparent exception, $\times 10$ (27/30 on \texttt{AL}), is a prefix-matching shortcut: because every table key ends in zero, attention matches raw \texttt{29} directly to \texttt{Q\_290} without multiplying, and inserting same-prefix keys (\texttt{Q\_290} and \texttt{Q\_291}) collapses paired accuracy to 5/30 (Appendix~\ref{app:ouro-whitebox}).

Causal dissection exposes two mechanisms behind this failure. First is representational mismatch: querying the sum directly scores 30/30 versus 4/30 on lookup, yet writing the model's \emph{own} digit back as \texttt{assert x == <digit>} immediately restores 30/30 (versus 2/30 for unbound \texttt{scratch = <digit>}), and cross-table patching lifts lookup from 6/128 to 53/128 with a contextualized literal state versus 13/128 with a correct Pass-1 sum readout. Second, later passes actively discard and recompute early answers: across 34 paired cross-sum interventions, replacing the entire Pass-1 readout position still yields 34/34 original host answers on Pass~2, whereas swapping a single input addend causes Pass~2 to emit 34/34 chimeric cross-sums absent from either prompt. Even with no coda left and Pass-1 computation forced, the network tunnels out like an inmate in \emph{The Shawshank Redemption}, washing away its Pass-1 answer and recomputing from scratch on Pass~2.

\subsection{Three Conditions for Circuit Reuse}
\label{sec:three-conditions}

Weight sharing provides repeated structural passes over the same parameters, but converting shared weights into \emph{functional circuit reuse}---so that a single exact arithmetic circuit executes multiple sequentially dependent steps within one forward pass---requires three conditions to hold simultaneously:

\begin{enumerate}
  \item \textbf{Repeated access.} The critical circuits implementing an operator must lie inside a multi-layer recurrent core rather than in a single-pass prelude, a single-pass coda, or per-layer repetition without a cross-layer return path.
  \item \textbf{Early activation.} Those circuits must execute during earlier passes---neither remaining dormant until the final pass nor having their early outputs discarded and recomputed from scratch on the next pass---leaving subsequent passes available for downstream steps.
  \item \textbf{Readable results.} Intermediate results written at the exit of pass $t$ must reside in a representation that pass $t+1$ can directly consume in downstream lookups or arithmetic, rather than one readable only by the language-modeling head.
\end{enumerate}

This three-condition lens also casts a striking light on why explicit chain of thought works so effortlessly. Prior work has viewed CoT in several ways---from step-by-step task decomposition~\citep{wei2022cot} to an external tape that expands the serial circuit depth of constant-depth Transformers~\citep{feng2023towards,merrill2024expressive}. Seen through circuit reuse, however, something remarkably neat clicks into place: explicit CoT turns out to satisfy all three conditions externally, point for point, without changing a single weight. Feeding each emitted token back into the input wraps the entire network---terminal arithmetic layers included---inside an outer full-model loop, leaving no unlooped coda to escape into (Condition~1). Equivalently, by the time later steps execute, autoregressive next-token supervision has already triggered earlier steps and committed their outputs to the token context rather than deferring them to the final step or overwriting them (Condition~2). Most striking of all is Condition~3: what latent-reasoning work often views as a discrete information bottleneck~\citep{hao2025coconut} doubles here as a natural constraint that enforces coding alignment. Whereas a continuous recurrent residual stream offers no built-in guarantee that a late-layer arithmetic writer (shaped for the output head) and an early-layer downstream reader (shaped for input embeddings) speak the same code, passing each intermediate result through the unembedding--token--embedding cycle acts as a pre-existing, zero-parameter universal relay that locks producer and consumer onto one canonical token code.

Bringing circuit reuse \emph{inside} a single forward pass strips away that free external code translator: once all three conditions are met internally, a single arithmetic circuit inside the recurrent core can fire repeatedly across passes without duplicating weights across depth. Section~\ref{sec:nanbeige} tests whether enforcing conditions (2) and (3) on a pre-existing full-loop model---where condition (1) already holds by design---suffices to awaken arithmetic re-execution.

\section{Awakening Circuit Reuse in a Full-Loop Model}
\label{sec:nanbeige}

To test whether enforcing Conditions~2 and~3 on a pre-existing full-loop backbone unlocks arithmetic re-execution, we turn to \texttt{Nanbeige4.2-3B}~\citep{nanbeige2026agentic}. It executes all 22 Transformer blocks twice with shared weights and no unlooped coda (satisfying Condition~1 by design), yet passed zero of the 21 routine arithmetic (L3) re-execution tests in Section~\ref{sec:cross-model}. We proceed in two stages: Section~\ref{sec:nanbeige-dormancy} uses parameter-free probes and steering on the released Post checkpoint (\texttt{Nanbeige4.2-3B}) to separate Conditions~2 and~3; Sections~\ref{sec:nanbeige-variable-loop}--\ref{sec:nanbeige-relay} adapt \texttt{Nanbeige4.2-3B-Base} with variable passes (\texttt{Base~v2}) and evaluate a frozen-backbone Relay on alternating two-digit tens-digit subtraction (\texttt{A}) and 10-row random lookup (\texttt{L}), e.g., \texttt{T2[(T1[(x - a1) // 10] - a2) // 10]} for \texttt{ALAL}.

\subsection{Why Does Pass~1 Not Execute Arithmetic?}
\label{sec:nanbeige-dormancy}

On two-digit addition modulo~10 in \texttt{Nanbeige4.2-3B}, truncating after Pass~1 yields 12/60 exact answers versus 59/60 across both passes. Layerwise linear probes~\citep{alain2016probes} (80 examples, chance-normalized skill) confirm that lookup answers are readable at Pass-1 exit ($0.582$), whereas exact arithmetic stays at chance ($-0.056$) until the final blocks of Pass~2 ($0.972$)---leaving no remaining pass when the first step finishes.

Because both passes share identical weights, every arithmetic parameter already exists during Pass~1. Injecting the parameter-free mean Pass-2 minus Pass-1 residual vector after block~16 (30 calibration prompts; \citealp[cf.][]{rimsky2024steering}) into Pass~1 on a lighter single-digit modulo-10 \texttt{AL} probe (60 items) lifts Pass-1 readout from 6/60 to 42/60, yet those 36 newly surfaced answers add zero downstream lookups (flat at 9/60). Raw copying and soft bridging yield negligible gains (11--12/60), whereas decoding and re-embedding the Pass-1 digit lifts \texttt{AL} to 22/60---confirming that early activation (Condition~2) and cross-pass readability (Condition~3) are distinct bottlenecks.

\subsection{Can Arithmetic Circuits Awaken Spontaneously?}
\label{sec:nanbeige-variable-loop}

To break fixed two-pass deferral without post-training format interference, we adapt \texttt{Nanbeige4.2-3B-Base}~\citep{nanbeige2026base} with randomized pass counts ($p \in \{1,\dots,6\}$) and a rank-32 initial-embedding re-injection $W_0(20\,e_0)$ at each pass boundary over 30.1M general-domain tokens (306 steps), yielding \texttt{Base~v2}.

Whereas the native checkpoint's Pass-6 English perplexity explodes to $5.39 \times 10^6$, \texttt{Base~v2} holds math perplexity within $3.65$--$6.03$ across $p=2\text{--}7$ ($10.70$ at $p=1$) and awakens Pass-1 arithmetic spontaneously: on tens-digit subtraction (uniform $0\text{--}9$ outputs separating borrow items), \texttt{Base~v2} reaches 53/60 on Pass~1 alone (27/30 on borrow; linear probes readable from block~19/22) while 10-row lookup stays at 95.0\%--98.3\% across $p=2\text{--}6$. Even with subtraction finished in Pass~1 and three passes remaining, however, 4-pass \texttt{AL} stalls at 11/120 (near 10\% chance; peaking at 15/120 across $p=1\text{--}7$). Condition~3 remains unbroken.

\subsection{Bridging the Cross-Pass Representation Gap}
\label{sec:nanbeige-relay}

To bridge this gap directly in activation space without emitting tokens, we freeze all parameters of \texttt{Base~v2} and insert a shared rank-16 cross-pass linear adapter~\citep[cf.][]{houlsby2019adapters}---a \emph{Relay}---at each pass boundary: $h' = h + W_0(20\,e_0) + W_h(h) + W_e(c\,e_0)$ (applied per token with fixed norm-matching scalar $c$), adding only 196,608 trainable parameters (\textbf{0.0047\%}). We train the Relay on lengths 1--4 (\texttt{A}--\texttt{ALAL}) alongside matched frozen non-looped \texttt{Qwen3-4B-Base} and \texttt{Qwen3.8-27B}~\citep{qwen2025q3base,qwen2026q38} equipped with analogous rank-16/32 internal adapters at 1 or 3 layer boundaries (up to 1.97M parameters, $10\times$ budget; Table~\ref{tab:nanbeige-relay}).

\begin{table}[ht]
\centering
\footnotesize
\setlength{\tabcolsep}{4.8pt}
\caption{\textbf{Cross-pass Relay on full-loop \texttt{Nanbeige4.2-3B Base~v2} versus internal linear adapters on non-looped controls.} Accuracy (\%) on 120 held-out items per chain length (10-way forced choice); \texttt{A} is two-digit tens-digit subtraction and \texttt{L} is 10-row random lookup. Lengths 1--4 are in-curriculum; lengths 5--6 are held-out extrapolations. For each Qwen control we show the strongest enabled arm alongside the full range across all three enabled configurations on \texttt{ALAL}.}
\label{tab:nanbeige-relay}
\begin{tabular}{@{}lrrrrrrr@{}}
\toprule
Model \& Adapter & Params & \texttt{A} & \texttt{AL} & \texttt{ALA} & \texttt{ALAL} & \texttt{ALALA} & \texttt{ALALAL} \\
\midrule
\texttt{Nanbeige Base~v2} (OFF, $p=4$) & 0 & 85.8 & 9.2 & 11.7 & 10.0 & 10.8 & 11.7 \\
\texttt{Nanbeige Base~v2} + Relay ($p=4$) & 197K & \textbf{100.0} & \textbf{100.0} & 97.5 & \textbf{80.8} & 34.2 & 20.8 \\
\midrule
\texttt{Qwen3-4B-Base} (OFF) & 0 & 100.0 & 4.2 & 15.0 & 8.3 & 14.2 & 9.2 \\
\texttt{Qwen3-4B-Base} + 1-site r16 (best \texttt{ALAL})$^\dagger$ & 164K & 100.0 & 96.7 & 95.8 & 24.2 & 35.8 & 25.0 \\
\texttt{Qwen3.8-27B} (OFF) & 0 & 99.2 & 26.7 & 32.5 & 11.7 & 16.7 & 9.2 \\
\texttt{Qwen3.8-27B} + 1-site r16 (best \texttt{ALAL})$^\dagger$ & 328K & 100.0 & 98.3 & 98.3 & 25.0 & 35.8 & 15.8 \\
\bottomrule
\end{tabular}
\vspace{2pt}
\parbox{\linewidth}{\footnotesize $^\dagger$Across all three enabled adapter budgets (up to 983K on \texttt{Qwen3-4B-Base} and 1.97M on \texttt{Qwen3.8-27B}), \texttt{ALAL} spans 21.7\%--24.2\% on \texttt{Qwen3-4B-Base} and 8.3\%--25.0\% on \texttt{Qwen3.8-27B}.}
\end{table}

Stopping at three-step \texttt{ALA} hides any looping advantage---both non-looped controls also exceed 95\%, because the second subtraction can still wait for terminal layers. Appending a second lookup (\texttt{ALAL}) forces both arithmetic steps to finish early, collapsing both non-looped controls to $\le 25.0\%$ across all budgets while the 0.0047\% Relay lifts \texttt{Base~v2} at $p=4$ from 10.0\% to \textbf{80.8\%} ($+88\,/\,{-}3$ paired items, 29/32 double-borrow). Pass sweeps confirm causal Pass-4 dependence (10.8\%--17.5\% for $p=1\text{--}3$, jumping $+63.3$~pp at $p=4$) at modest retention cost (math perplexity $4.40 \to 4.86$).

Counterfactual patching~\citep{geiger2021causal,zhang2024patching} on 120 \texttt{ALAL} pairs confirms what crosses the boundary: transplanting only the single answer-slot vector exiting Pass~3 before the Relay ($\max |\Delta| = 0$ on self-patching) lifts donor-intermediate lookup hits in the receiver's table from 1.7\% to \textbf{68.3\%} (direct donor-answer copies stay at 2.5\%). Without retraining, transplanting that same state into three unseen arithmetic receivers (two-digit modular addition, modular subtraction, and restricted XOR) still hits \textbf{74.2\%--78.3\%}, proving cross-operator receiver readability. Under natural zero-shot composition without patching, however, unseen-operator \texttt{ALAL} remains near chance (only modular-subtraction \texttt{AL} rises to 51/120 vs.\ 3.3\%--15.8\% across Qwen arms) and unseen six-step \texttt{ALALAL} drops to 20.8\%. The external Relay thus gives an existence proof of circuit reuse, raising the question of Section~\ref{sec:pretrain}: can a looped Transformer learn general circuit reuse natively from pretraining?

\section{Unlocking Circuit Reuse from Scratch}
\label{sec:pretrain}

\subsection{Mixed Pretraining Corpus and Controlled Architectures}
\label{sec:pretrain-setup}

\begin{figure}[t]
\centering
\includegraphics[width=\textwidth]{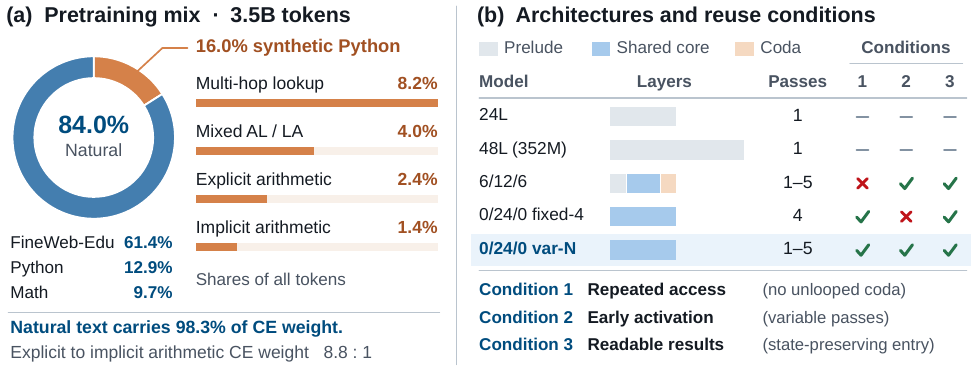}
\caption{\textbf{Controlled pretraining setup (3.5B tokens) and the five core architectures.}
\textbf{(a)}~Token and loss composition at baseline ($1\times$): natural web, Python, and math text make up 84.0\% of tokens and 98.3\% of cross-entropy weight, while synthetic Python arithmetic and lookup programs make up the remaining 16.0\% (explicit-to-implicit arithmetic weight ratio $8.8{:}1$).
\textbf{(b)}~Architectural design matrix mapping each controlled model against the three reuse conditions of Section~\ref{sec:three-conditions} satisfied by construction (not empirical outcomes); only the variable-pass full loop (\texttt{0/24/0 var-N}) satisfies all three simultaneously.}
\label{fig:pretrain-corpus}
\end{figure}

Section~\ref{sec:nanbeige} established an existence proof of circuit reuse on a pretrained full-loop backbone, but its external Relay did not generalize naturally to unseen operators or longer chains. A deeper question remains: when a looped Transformer learns language, code, and arithmetic from random initialization, can the three reuse conditions emerge spontaneously and yield generalizable arithmetic re-execution? To test this, we pretrain a controlled suite of $\sim$0.2B-parameter language models from scratch on an identical 3.5B-token corpus (Figure~\ref{fig:pretrain-corpus}a). Natural language, code, and math make up \textbf{84.0\%} of tokens (2.94B: 61.4\% FineWeb-Edu web text, \citealp{penedo2024fineweb}, 12.9\% curated Python code, and 9.7\% math text) and \textbf{98.3\%} of baseline ($1\times$) cross-entropy weight. The remaining \textbf{16.0\%} (0.56B tokens) consists of valid Python synthetic programs over single-token integers $0$--$217$ spanning four task families: multi-hop random table lookup (1--4 hops, 8.2\%), mixed \texttt{AL}/\texttt{LA} chains (equal counts, 4.0\%), explicit arithmetic chains printing every intermediate value (\texttt{A}/\texttt{AA}/\texttt{AAA}, 2.4\%), and implicit arithmetic chains suppressing intermediates (\texttt{AA}/\texttt{AAA}, 1.4\%). Arithmetic chains train on six transitions (\texttt{++}, \texttt{+-}, \texttt{-+}, \texttt{--}, \texttt{-\%}, \texttt{\%+}), holding out reversed transitions (\texttt{\%-}, \texttt{+\%}) and 4--5-step lengths for out-of-distribution evaluation; the explicit-to-implicit arithmetic loss weight ratio is set to $8.8{:}1$, close to the $8.4{:}1$ ratio measured in filtered natural math corpora (Appendix~\ref{app:pretrain}).

Keeping natural language overwhelmingly dominant separates our setting from purely synthetic algorithmic studies---such as modular-arithmetic grokking~\citep{power2022grokking,nanda2023progress} or small looped Transformers trained solely on synthetic iterative tasks for length generalization~\citep{fan2025looped}---where the entire parameter budget serves a handful of algorithms without world-knowledge competition or the explicit-dominant bias of real autoregressive text. Embedding synthetic arithmetic and lookup inside a natural-language stream lets us test depth sinking, coda escape, and circuit reuse under LLM-like pretraining dynamics.

To isolate the reuse conditions of Section~\ref{sec:circuit-reuse}, we train five core architectures (Figure~\ref{fig:pretrain-corpus}b) plus a parameter-matched thin-coda ablation (Appendix~\ref{app:pretrain}) under the exact same corpus, token budget, block order, and optimization schedule (only \texttt{0/24/0 fixed-4} reshuffles packed rows within each 100M-token block): (i)~non-looped feedforward baselines \texttt{24L} (201.4M parameters) and depth- and capacity-doubled \texttt{48L} (352.4M); (ii)~thick-coda loop \texttt{6/12/6} (201.4M, mirroring \texttt{Inkling}, \citealp{tml2026inkling}) and a 2-layer thin-coda ablation \texttt{6/12/2} (200.9M, widened slightly to match capacity; Appendix~\ref{app:pretrain}) testing Condition~1; and (iii)~coda-free 24-layer full loops (\texttt{0/24/0}, 201.4M) trained either with fixed $N=4$ passes (\texttt{fixed-4}, 96 vs.\ 72 mean layer applications per token, $1.33\times$ the variable-pass average) or variable passes $N \in \{1,\dots,5\}$ (\texttt{var-N}, equal token budget per pass count, mean 3 passes, two independent seeds) testing Condition~2. To preserve Condition~3 without washing out prior-pass states at loop re-entry, every looped arm adds lightweight initial-embedding re-injection ($0.25\times$ token embeddings; entrance ablations with forget gates or strong re-injection appear in Appendix~\ref{app:failure-modes}).

If these three conditions govern circuit reuse, the models should separate cleanly along Figure~\ref{fig:pretrain-corpus}b: non-looped stacks sink arithmetic to terminal layers, coda loops lose arithmetic to the tail, fixed-pass full loops defer it to late passes, and only \texttt{0/24/0 var-N} forces exact arithmetic into the shared core to extrapolate to unseen lengths and reversed transitions (while all loops extrapolate multi-hop lookup). Separately, our main corpus writes heterogeneous \texttt{AL} as ordinary cue-free Python assignments (\texttt{x = a + b} followed by a dictionary lookup) rather than sharing the \texttt{\# Output:} readout cue used on standalone arithmetic, deliberately stress-testing whether architectural looping alone suffices for cross-circuit reuse against a shared-cue positive control (Appendix~\ref{app:al-shared-cue}).

\subsection{Behavioral Divergence and White-Box Mechanisms}
\label{sec:pretrain-results}

\begin{figure}[t]
\centering
\includegraphics[width=\textwidth]{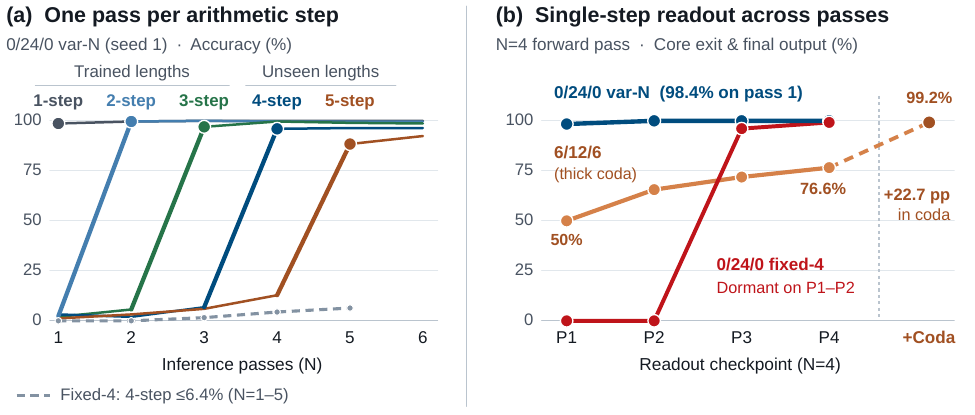}
\caption{\textbf{Inference-time pass scaling and pass-by-pass white-box readout.}
\textbf{(a)}~On \texttt{0/24/0 var-N} (seed~1), exact-match accuracy on 1- to 5-step serial arithmetic forms a near-vertical ``one pass per step'' staircase across inference passes $N=1\text{--}6$, extending cleanly to unseen 4- and 5-step chains (seed~2 shows the same staircase through 3~steps before degrading on unseen 4--5 step chains; Table~\ref{tab:pretrain-main}); by contrast, the fixed-pass full loop (\texttt{0/24/0 fixed-4}) stays at $\le 6.4\%$ on 4-step chains across $N=1\text{--}5$ ($7.6\%$ at $N=6$).
\textbf{(b)}~Pass-by-pass single-step arithmetic readout~\citep{nostalgebraist2020logitlens} during a 4-pass forward sweep ($N=4$): \texttt{0/24/0 var-N} fires from Pass~1 (98.4\%--100\%), \texttt{0/24/0 fixed-4} remains dormant through Passes~1--2 (0\%) before waking near the final pass, and thick-coda \texttt{6/12/6} plateaus at 76.6\% at the Pass-4 core exit before its 6-layer coda adds $+22.7$~pp.}
\label{fig:pretrain-mechanism}
\end{figure}

After pretraining all models on the same 3.5B-token mixed corpus, their behavioral performance and white-box diagnostics are summarized in Table~\ref{tab:pretrain-main} and Figure~\ref{fig:pretrain-mechanism}. Viewed through the three reuse conditions of Section~\ref{sec:three-conditions}, the architectures separate almost one gate at a time.

\begin{table}[t]
\centering
\footnotesize
\setlength{\tabcolsep}{2pt}
\caption{\textbf{Controlled 3.5B-token pretraining results across the five core architectures (six runs including two independent variable-pass seeds).}
Natural language NLL is reported on held-out web and math splits (lower is better; bold marks the lowest loss). All task columns report exact-match accuracy (\%, higher is better), shaded by a uniform threshold scale (\colorbox{green!20}{$\ge 80\%$}, \colorbox{green!9}{$50$--$79.9\%$}, \colorbox{yellow!18}{$25$--$49.9\%$}, \colorbox{red!15}{$< 25\%$}); bold highlights the highest accuracy on out-of-distribution (OOD) arithmetic columns. Loop models are evaluated at their primary pass count ($N=4$ for \texttt{fixed-4}; $N=5$ for variable-pass arms).}
\label{tab:pretrain-main}
\begin{tabular}{@{}lc rr rr rrr rrrr rr@{}}
\toprule
 & & \multicolumn{2}{c}{Natural NLL $\downarrow$} & \multicolumn{2}{c}{Lookup} & \multicolumn{3}{c}{Trained Arith.} & \multicolumn{4}{c}{OOD Arith.} & \multicolumn{2}{c}{Mixed} \\
\cmidrule(lr){3-4}\cmidrule(lr){5-6}\cmidrule(lr){7-9}\cmidrule(lr){10-13}\cmidrule(lr){14-15}
Architecture & $N$ & Web & Math & 2-hop & 6-hop & A & AA & AAA & 4-step & 5-step & \texttt{\%-\,Rev.} & \texttt{+\%\,(q=2)} & LA & AL \\
\midrule
\texttt{24L} (201M) & 1 & 3.034 & 0.920 & \cellcolor{red!15}10.5 & \cellcolor{red!15}6.0 & \cellcolor{green!20}100.0 & \cellcolor{green!20}86.7 & \cellcolor{green!9}61.7 & \cellcolor{red!15}2.8 & \cellcolor{red!15}3.6 & \cellcolor{red!15}13.5 & \cellcolor{red!15}1.0 & \cellcolor{green!20}97.0 & \cellcolor{red!15}5.3 \\
\texttt{48L} (352M) & 1 & \textbf{2.950} & 0.864 & \cellcolor{red!15}11.5 & \cellcolor{red!15}8.0 & \cellcolor{green!20}98.3 & \cellcolor{yellow!18}38.7 & \cellcolor{red!15}22.7 & \cellcolor{red!15}4.0 & \cellcolor{red!15}2.0 & \cellcolor{red!15}12.5 & \cellcolor{red!15}0.0 & \cellcolor{green!20}98.3 & \cellcolor{red!15}6.3 \\
\texttt{6/12/6} (thick coda) & 5 & 3.000 & 0.902 & \cellcolor{green!20}100.0 & \cellcolor{red!15}14.7$^\dagger$ & \cellcolor{green!20}99.3 & \cellcolor{red!15}12.0 & \cellcolor{red!15}2.3 & \cellcolor{red!15}7.2 & \cellcolor{red!15}6.4 & \cellcolor{red!15}3.5 & \cellcolor{red!15}0.5 & \cellcolor{green!20}95.3 & \cellcolor{red!15}10.0 \\
\texttt{0/24/0 fixed-4} & 4 & 2.954 & \textbf{0.861} & \cellcolor{green!20}100.0 & \cellcolor{red!15}10.7 & \cellcolor{green!20}99.3 & \cellcolor{green!9}70.3 & \cellcolor{red!15}21.3 & \cellcolor{red!15}4.4 & \cellcolor{red!15}2.4 & \cellcolor{red!15}14.5 & \cellcolor{red!15}15.0 & \cellcolor{green!20}95.3 & \cellcolor{red!15}12.0 \\
\midrule
\texttt{0/24/0 var-N} (seed 1) & 5 & 3.007 & 0.894 & \cellcolor{green!20}100.0 & \cellcolor{green!20}97.3 & \cellcolor{green!20}100.0 & \cellcolor{green!20}99.7 & \cellcolor{green!20}99.0 & \cellcolor{green!20}\textbf{96.4} & \cellcolor{green!20}\textbf{88.4} & \cellcolor{green!9}78.5 & \cellcolor{green!9}\textbf{67.5} & \cellcolor{green!20}97.7 & \cellcolor{red!15}10.7 \\
\texttt{0/24/0 var-N} (seed 2) & 5 & 3.006 & 0.895 & \cellcolor{green!20}100.0 & \cellcolor{green!20}100.0 & \cellcolor{green!20}100.0 & \cellcolor{green!20}98.0 & \cellcolor{green!20}97.7 & \cellcolor{yellow!18}35.2 & \cellcolor{red!15}6.0 & \cellcolor{green!20}\textbf{86.0} & \cellcolor{green!9}55.5 & \cellcolor{green!20}99.0 & \cellcolor{red!15}9.0 \\
\bottomrule
\end{tabular}
\vspace{2pt}
\parbox{\linewidth}{\footnotesize $^\dagger$At $N=7$, \texttt{6/12/6} reaches 97.3\% on 6-hop lookup. \texttt{\%-\,Rev.} reverses the subtraction operands, $c-(a\bmod b)$, and \texttt{+\%\,(q=2)} tests $(a+b)\bmod c$ with quotient 2 (full quotient breakdown in Appendix~\ref{app:pretrain}); at $N=6$, \texttt{0/24/0 var-N} (seed~1) further rises to 92.4\% on 5-step arithmetic and 100.0\% on 6-hop lookup. Full pass sweeps and ablations appear in Appendix~\ref{app:pretrain}.}
\end{table}

\paragraph{Condition~1: Arithmetic must enter the loop core, and any remaining coda is hard to purge.}
Non-looped baselines (\texttt{24L}, \texttt{48L}) master single-step arithmetic yet stall near chance on multi-hop lookup and unseen-length arithmetic; doubling depth and adding 75\% more parameters (\texttt{48L}) only sinks exact arithmetic deeper toward the output (reproducing Section~\ref{sec:why-terminal}). Thick-coda \texttt{6/12/6} unlocks pass-extrapolating lookup (near-perfect 6-hop with extra passes) yet stalls at single digits on 4-step arithmetic. White-box probing catches the same coda escape as in open looped models (Figure~\ref{fig:pretrain-mechanism}b): Pass-4 core-exit readout stops at 76.6\%, the 6-layer coda adds $+22.7$~pp, and swapping core-exit states with clamped coda MLPs flips 0\% of answers. Thinning the coda to two layers (\texttt{6/12/2}, Appendix~\ref{app:pretrain}) pulls readout partly inward (82\% at core exit; $>40\%$ clamped flips), yet multi-step extrapolation stays deadlocked---remaining at 4\% on 4-step chains even with fivefold lower explicit supervision---confirming Section~\ref{sec:loop-scope-timing} that any unlooped coda leaves a stubborn escape habit.

\paragraph{Condition~2: Removing the physical coda is not enough---fixed pass counts erect a temporal ``virtual coda.''}
Sharing all 24 layers with fixed $N=4$ (\texttt{0/24/0 fixed-4}) removes the physical coda and applies $1.33\times$ the variable-pass layer budget per token, yet still collapses on 4-step and strict OOD arithmetic (Table~\ref{tab:pretrain-main}), while extra inference passes hurt learned lookup and language modeling. Figure~\ref{fig:pretrain-mechanism}b shows why: single-step readout stays at 0\% through Passes~1--2 before waking on Passes~3--4. Deprived of a physical coda, the model erects a temporal ``virtual coda,'' reproducing \texttt{Nanbeige4.2-3B}'s early-pass dormancy from scratch; varying the training pass count is needed to force Pass-1 readiness.

\paragraph{Condition~3 and full satisfaction: Preserving cross-pass state unlocks native one-pass-per-step circuit reuse.}
Loop re-entry carries its own trap: in early entrance ablations, a learned forget gate discarded over 90\% of prior-pass state, and overly strong raw-input re-injection overwrote prior computations, driving cross-pass handoff to zero (Appendix~\ref{app:failure-modes}). Every looped arm therefore uses lightweight initial-embedding injection that preserves prior-pass residuals.

With all three conditions met, \texttt{0/24/0 var-N} pulls decisively ahead of every control (Table~\ref{tab:pretrain-main}, Figure~\ref{fig:pretrain-mechanism}a). Without any external relay, increasing frozen-weight inference passes $N$ saturates 6-hop lookup and produces a near-vertical ``one pass per step'' staircase on serial arithmetic: seed~1 extrapolates zero-shot to unseen 4- and 5-step chains (96.4\% and 88.4\% at $N=5$) and scores 78.5\% on reversed \texttt{\%-} and 67.5\% on \texttt{+\%} ($q=2$). Seed~2 also leads all controls through 3~steps, 6-hop lookup, and both strict tests, but degrades on unseen 4--5 step chains (Table~\ref{tab:pretrain-main}), indicating seed variance in long-chain stability.

White-box interventions confirm genuine pass-by-pass handoff inside the shared core: both seeds reach 98\%--100\% single-step readout at Pass~1 (Figure~\ref{fig:pretrain-mechanism}b), and transplanting Pass-3 expression-line hidden states from Problem~1 into Problem~2 on 4-step pairs hits the novel crossed answer on 103/115 (89.6\%) and 10/10 (100\%) jointly solved pairs, whereas patching only operands or the output slot rarely succeeds (full 128-pair breakdown in Table~\ref{tab:pt-patch}). Strictly speaking, this establishes pass-by-pass reuse of the shared 24-layer recurrent core rather than proving neuron-level sub-circuit overlap across passes; however, zero-shot extrapolation beyond the 3-step training horizon to 4--5 step chains with frozen weights (and 89.6\% Pass-3$\to$Pass-4 handoff) argues strongly against separate pre-allocated sub-circuits per step.

\paragraph{A cross-circuit fragility boundary: Removing the shared cue stalls heterogeneous \texttt{AL}.}
In stark contrast to its sweep of homogeneous arithmetic, multi-hop lookup, and \texttt{LA}, every architecture in Table~\ref{tab:pretrain-main}---including \texttt{0/24/0 var-N}---collapses to 5.3\%--12.0\% on cue-free \texttt{AL}. This is not an architectural impossibility: in a shared-cue positive control (Appendix~\ref{app:al-shared-cue}) where \texttt{AL}'s arithmetic line uses the same \texttt{\# Output:} cue as standalone arithmetic, looped models reach 95.0\%--97.3\% at $N=5$ (vs.\ 10.0\% non-looped) and single-token Pass-1 colon patching drives cross-operator host lookup on 276--292/300 items. Removing that shared cue in ordinary Python assignments stalls early computation (likely compounded by random tables scrambling nearby wrong keys), and even inserting an answer-free cue at inference lifts Pass-1 readout to 94\%--98\% while leaving final \texttt{AL} at 6\%--8\% until the digit is written back as plain text---in effect forcing an explicit CoT step and re-exposing the representation barrier of Sections~\ref{sec:circuit-reuse}--\ref{sec:nanbeige}. Access, early triggering, and cross-step code alignment must all hold together.

\paragraph{Beyond architecture: The data-ratio gate and training-dynamics fragility.}
Clearing the three architectural gates is necessary---thin-coda models fail to extrapolate even at low single-step supervision---yet excess explicit supervision can still extinguish reuse. Retraining \texttt{0/24/0 var-N} on the exact same token stream without removing a single implicit item, while raising only explicit answer weights fivefold (pushing the $8.8{:}1$ baseline, close to natural math's $8.4{:}1$, to $44.0{:}1$; Appendix~\ref{app:pretrain}), collapses reversed \texttt{\%-} from 78.5\% to 3.0\%, \texttt{+\%} ($q=2$) from 67.5\% to 5.5\%, 4--5 step extrapolation by over 30~pp (while ordinary unseen \texttt{\%-} and \texttt{+\%} still retain 87.5\% and 72.0\%), and Pass-1 expression patch hits from 63.5\% to 0\%. This suggests why even zero-coda early-exit models such as \texttt{Ouro-1.4B-Thinking}~\citep{zhu2025ouro} struggle under explicit-heavy corpora. More broadly, learning stable reuse from scratch remains fragile: exploratory runs repeatedly hit prelude backward escape, re-entry erasure, residual bypasses, single-pass temporal escape, and optimizer sensitivity (e.g., Muon, \citealp{jordan2024muon}, vs.\ AdamW, \citealp{loshchilov2019adamw}) entangled with seed phase-transition variance (cataloged in Appendix~\ref{app:failure-modes}).

\subsection{Language-Modeling Loss Alone Sees Nothing}
\label{sec:lm-loss-blind}

Current research on looped Transformers relies overwhelmingly on language-modeling loss---perplexity (PPL), cross-entropy, or bits-per-byte (BPB)---to compare loop topologies, parameter sharing, input injection, recurrence depth, and scaling laws~\citep{geiping2025huginn,zhu2025ouro,schwethelm2026recurrence,li2026deeploop,huang2026looped2,xiong2026truncate,yao2026arloop,tian2026looptitan,miles-2026-weight,zeng2026mimimo}. Although \citet{saunshi2025latent} already showed that at matched FLOPs a looped model can suffer worse perplexity (7.90 vs.\ 7.40) while beating a non-looped baseline on math word problems, standard validation loss remains the field's default selector. Our controlled pretraining suite exposes how starkly this yardstick can fail.

\begin{figure}[t]
\centering
\includegraphics[width=\textwidth]{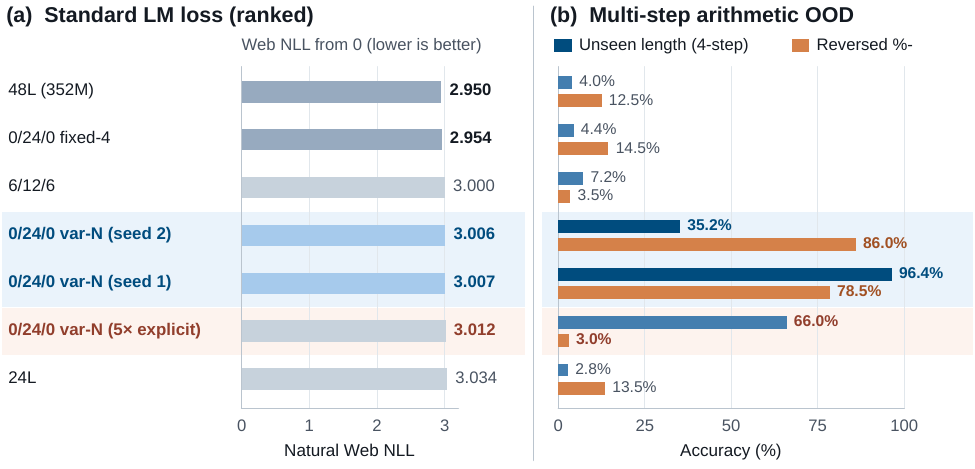}
\caption{\textbf{Standard language-modeling loss versus out-of-distribution multi-step arithmetic across the five core architectures and the matched-architecture explicit-dose ablation (seven runs).}
\textbf{(a)}~Held-out natural web NLL plotted from zero and ranked best-to-worst: every run falls within a narrow band ($2.950$--$3.034$), with non-looped \texttt{48L}, fixed-pass \texttt{0/24/0 fixed-4}, and thick-coda \texttt{6/12/6} all ranking ahead of variable-pass \texttt{0/24/0 var-N}.
\textbf{(b)}~Locked to the exact same row order, unseen 4-step length extrapolation and reversed \texttt{\%-} accuracy invert the ranking: every top-ranked model by language loss collapses near chance, whereas only the lower-ranked variable-pass full loops succeed. Raising explicit single-step loss weight $5\times$ on the identical architecture, compute budget, and seed~1 (\texttt{0/24/0 var-N (5$\times$ explicit)}, $44.0{:}1$ stress test, warm band) leaves web NLL nearly unchanged ($3.007 \to 3.012$) while dropping 4-step accuracy by $30.4$~pp and collapsing reversed \texttt{\%-} accuracy from $78.5\%$ to $3.0\%$.}
\label{fig:lm-loss-irony}
\end{figure}

Figure~\ref{fig:lm-loss-irony} places held-out natural web NLL beside unseen four-step and reversed \texttt{\%-} accuracy across all seven runs: rather than merely failing to separate architectures, language-modeling loss inverts the ranking. Every top-ranked model by validation loss (\texttt{48L}, \texttt{0/24/0 fixed-4}, \texttt{6/12/6}) collapses near chance on OOD multi-step arithmetic, meaning a standard perplexity-based search would eliminate \texttt{0/24/0 var-N}---the only architecture with a chance to develop circuit reuse---in the first round. Worse, holding architecture, compute, and seed fixed while raising explicit single-step weights fivefold leaves natural web NLL virtually flat ($3.007 \to 3.012$) while collapsing reversed \texttt{\%-} from 78.5\% to 3.0\%. For silent serial computation, lower perplexity offers no guarantee.

In hindsight, this blindness is unsurprising: natural validation corpora are overwhelmingly dominated by explicit single-step predictions, while tokens requiring implicit multi-step computation are exceedingly rare---so solving them perfectly barely registers in corpus cross-entropy, whereas any slight concession on single-step predictions immediately penalizes perplexity. More troubling still is a direct architectural tension: to trim loss on the single-step majority, optimization naturally favors designs that isolate exact computation from the recurrent core---thick unlooped codas, fixed final passes, or bypass shortcuts (Appendix~\ref{app:failure-modes})---building the very escape hatches that prevent cross-pass reuse. If the goal is looped architectures capable of multi-step serial computation inside the core, perplexity or BPB alone is no longer a useful criterion.

\section{Related Work}
\label{sec:related}

\paragraph{What does an extra pass buy?}
Building on the Universal Transformer~\citep{dehghani2019universal}, modern looped language models differ sharply in loop scope: Huginn, Dory, Inkling, and \texttt{TML-d24-varloop} repeat a middle core~\citep{geiping2025huginn,fishman2026dory,tml2026inkling,tml2026varloop}, Ouro and Nanbeige loop the full stack~\citep{zhu2025ouro,nanbeige2026agentic}, and MiMiMo shares weights across experts~\citep{zeng2026mimimo}. Recent architectural studies track downstream benchmarks alongside fixed-point convergence~\citep{huang2026looped1,huang2026looped2}, yet work on recurrence equivalence, depth scaling, truncated backpropagation, residual links, and scaling laws relies primarily on language-modeling loss~\citep{schwethelm2026recurrence,li2026deeploop,xiong2026truncate,yao2026arloop,tian2026looptitan,miles-2026-weight}---even though looped models can beat non-looped baselines on math reasoning at higher perplexity~\citep{saunshi2025latent}. Holding weights fixed, we instead measure how many serial steps extra passes unlock, revealing operator-dependent effective depth.

\paragraph{From locating a computation to invoking it again.}
Mechanistic analyses reveal a coarse-to-fine depth hierarchy: early layers assemble subwords and entities~\citep{busigin-pinter-2026-inside,sakata-etal-2025-entity}, prediction neurons peak near the output~\citep{lad2025stages}, middle-to-late MLPs drive exact arithmetic~\citep{stolfo-etal-2023-mechanistic,nikankin2025arithmetic}, and factual recall resolves coarse eras before exact years~\citep{pearce2026birthyears}. On two-hop factual queries, models often recall bridge entities without using them~\citep{yang2024latent}, while back-patching can rescue the second hop~\citep{biran2024hopping}. Even in looped models, extra passes frequently refine an existing guess~\citep{zhu2026steps} or recompute from the prompt rather than reusing an early bridge~\citep{chandradevan2026depth}. Extending reversal blocking~\citep{jiang2026reversalblocking} beyond single-step transfer, we separate weight sharing from functional circuit reuse via three necessary conditions (Section~\ref{sec:three-conditions}).

\paragraph{Which computations does training reward?}
On synthetic modular arithmetic, generalization can emerge abruptly via delayed circuit formation, cleanup, and efficiency~\citep{power2022grokking,nanda2023progress,varma2023explaining}, alongside broader feature competition and circuit sparsification~\citep{pezeshki2021gradient,yao-etal-2026-emergence}. Purely synthetic looped Transformers extrapolate across length by adapting loop depth~\citep{fan2025looped}, though operand localization can still bottleneck larger arithmetic trees~\citep{guilhot2026depth}. Language-model pretraining adds a qualitatively different pressure: explicit single-step supervision dominates natural text, and upweighting explicit answers fivefold collapses strict OOD re-execution even when every implicit chain is retained (Section~\ref{sec:pretrain-results}).

\paragraph{How much reasoning must remain visible?}
Whereas explicit CoT writes intermediate results back into tokens~\citep{wei2022cot} and continuous-thought methods carry hidden states across positions~\citep{hao2025coconut}, recent probes track how much serial reasoning occurs within a \emph{single} forward pass without intermediate tokens---across frontier models~\citep{nanda2026astra,nanda2026ncri}, inference passes in Dory~\citep{westover2026looping}, and perplexity-matched architectures~\citep{openai2026cotmonitorability}. In CoT monitoring, faithfulness~\citep{turpin2023unfaithful} differs from computational necessity~\citep{emmons2025necessary,dhoot2026necessity}, with theoretical bounds on silent serial depth between observable tokens~\citep{browncohen2026opaque}; our interventions show how architecture and training can expand which operations fit inside that silent budget.

\section{Conclusion}
\label{sec:conclusion}

How many layers of effective computational depth does a language model that loops ten times actually possess? Our findings suggest that the answer may depend on what computation the model is performing. Within a single forward pass of the same model, lookup circuits can chain progressively more mutually dependent retrievals as the number of passes increases, whereas exact arithmetic circuits may still execute only once. Even when the parameters comprising both circuits are invoked the same number of times, the extent to which they actually participate in serial computation may differ dramatically. In this sense, \textbf{effective serial computational depth may be operator-dependent}. A looped architecture grants different circuits the opportunity to execute repeatedly, whereas the internal organization of computation shaped during training determines which circuits can take advantage of that opportunity, when they begin to execute, and whether the results they produce can serve as the starting point for the next pass.

This finding also prompts us to reconsider how the gains of looped architectures should be measured. Currently, architectural research on looped Transformers focuses largely on how much additional looping reduces language-modeling loss, and to what extent a recurrent pass can substitute for additional unshared parameters~\citep{schwethelm2026recurrence,xiong2026truncate}. Our experiments show that there is another question worth examining in its own right: \textbf{with each additional pass, what computations can a model complete that it previously could not?} A model can use extra computational depth to iteratively refine an existing answer~\citep{zhu2026steps}, or it can feed the result produced in one pass as input to the next, advancing along a chain of mutually dependent computations. These two modes of computation may yield comparable language-modeling gains while endowing the model with sharply different serial reasoning capabilities. Therefore, alongside tracking how language-modeling loss changes with compute budget, future research on looped architectures should directly measure, with model weights held fixed, how the maximum serial depth attainable across different types of computation varies as the number of inference-time passes increases. Doing so will help us understand to what extent additional inference-time compute actually expands the range of computations a model can perform internally.

Finally, to what extent is the step-by-step natural-language reasoning we are familiar with today a product of the computational architectures of current language models? The exact arithmetic examined in this work is only one class among many elementary operations in complex reasoning. If similar circuit reuse extends further to operations such as logical deduction, variable binding, state updates, and planning, then future gains in reasoning capability may also take another form: models can complete progressively longer serial computations internally while generating the same number of tokens, or even fewer. For chain-of-thought monitoring, this raises two questions that merit separate investigation. First, to what extent is a model willing to show its reasoning faithfully~\citep{turpin2023unfaithful}? Second, to complete a task correctly, how much of its reasoning must still be carried out through explicit generation~\citep{browncohen2026opaque,emmons2025necessary,dhoot2026necessity}? Even if a model's willingness to show its reasoning remains unchanged, the latter may continue to shrink as architectures and training methods evolve. \textbf{As we try to make models show their chains of thought more faithfully, perhaps we should also ask: in the future, how much reasoning will still have to take place inside the chain of thought?}

\clearpage
\appendix
\counterwithin{figure}{section}
\counterwithin{table}{section}
\definecolor{PunchRed}{RGB}{175,32,32}
\providecommand{\punch}[1]{\textcolor{PunchRed}{\textbf{#1}}}
\providecommand{\punchul}[1]{{\color{PunchRed}\bfseries\uline{#1}}}
\providecommand{\mpunch}[1]{\textcolor{PunchRed}{\mathbf{#1}}}

\section{Speculative Field Notes on Frontier Models}
\label{app:frontier-notes}

\noindent\textit{Note on scope and tone.}
The main paper stays disciplined: every architectural claim there rests on open weights or controlled pretraining.
This appendix is where we intentionally take off the lab coat.
Because closed-weight models leave us only black-box traces, we have gathered our looser, deliberately playful detective notes here---part empirical dossier, part developer-forum folklore, and part wild, unabashedly speculative guesswork about what may have changed behind the API.
None of these guesses are load-bearing for the main paper; treat them as entertaining, testable hypotheses, and feel free to jump straight to Appendix~\ref{app:protocol} if you prefer your appendices strictly clinical.

\subsection{From ``Regression to 6000BC'' to ``Does Anyone Even Use Astra Anymore?'': Sol's Seven-Day Miracle}
\label{app:sol-miracle}

On September 22, 2026, OpenAI released \texttt{GPT-6-Sol}.
It would be generous to call the launch a smooth debut: judging from the immediate reactions of practicing developers, this new entry in the flagship family seemed to make people miss its predecessor almost overnight.
In the \texttt{r/codex} community on Reddit, a few posts captured the mood of the week with admirable conciseness:

\begin{quote}
\textit{``6 Sol means regression to 6000BC.''}\\
\mbox{}\hfill --- \href{https://www.reddit.com/r/codex/comments/1wp09a6}{Reddit, Sept.\ 24, 2026}

\medskip
\textit{``Sol 6 was insufferable. Glad to be back to 5.6.''}\\
\mbox{}\hfill --- \href{https://www.reddit.com/r/codex/comments/1worwfr/sol_6_was_insufferable_glad_to_be_back_to_56/}{Reddit, Sept.\ 2026}

\medskip
\textit{``Something is wrong with GPT 6 Sol.''}\\
\mbox{}\hfill --- \href{https://www.reddit.com/r/codex/comments/1woiw95/something_is_wrong_with_gpt_6_sol/}{Reddit, Sept.\ 2026}
\end{quote}

The detailed complaints were even livelier than the titles.
One user reported that \texttt{6-Sol} spent twenty-four hours trying to repair a GitHub Actions workflow and attempted to declare victory as early as hour fifteen, while the original bug remained untouched.\footnote{\url{https://www.reddit.com/r/codex/comments/1wp09a6}}
Another catalogued its regressions relative to \texttt{5.6}---stopping at the first sign of difficulty, requiring more hand-holding, failing to give concrete step-by-step explanations, and apologizing with impressive frequency---before closing with a remarkably earnest question to the community: \textit{``Have you guys found any advantages of Sol 6 over 5.6?''}\footnote{\url{https://www.reddit.com/r/codex/comments/1worwfr/sol_6_was_insufferable_glad_to_be_back_to_56/}}

Seven days later, the story flipped.
On September 29, OpenAI released \texttt{GPT-6.1-Sol}, keeping the standard API pricing unchanged at \$2/\$10 per million input/output tokens while casually cutting cached-input pricing in half, under a release headline that was not shy: \textit{``Near-Astra intelligence for a fifth of the price.''}\footnote{\url{https://developers.openai.com/api/docs/changelog}}
A few days later, a new thread appeared in the very same subreddit:
\begin{quote}
\textit{``Does anyone even use Luna or Astra anymore?''}\\
\mbox{}\hfill --- \href{https://www.reddit.com/r/codex/comments/1wwv30u/does_anyone_even_use_luna_or_astra_anymore/}{Reddit, Oct.\ 2026}
\end{quote}
In the author's view, \texttt{6.1-Sol} had suddenly become so strong that the flagship \texttt{Astra}'s remaining edge of a few percentage points could scarcely justify a fivefold markup.
This raises an obvious question: \textbf{what on earth did OpenAI do to Sol during those seven days?}
As it happens, we have some data on the matter.

\paragraph{The same exam, seven days apart.}
We gave \texttt{GPT-6-Sol} and \texttt{GPT-6.1-Sol} the same 220 items at \texttt{low} effort, requesting direct answers. Strict first-answer scoring counts positive reasoning tokens and invalid formats as errors. Four \texttt{6-Sol} responses used 135 reasoning tokens in total and one failed formatting. All 220 \texttt{6.1-Sol} responses complied.
The exam itself is unassuming, consisting only of two-hop random table lookups, modular addition, modular multiplication, bitwise XOR, and their two-step compositions.
Across all 220 items, \texttt{6.1-Sol} \punch{solved 128 new problems while losing zero} of the items \texttt{6-Sol} had already answered correctly ($43 \to 171 / 220$, or $19.5\% \to 77.7\%$; strictly valid paired tally \textbf{$+125\,/\,{-0}$}, $43 \to 168/215$).
The same near-monotonic expansion (Table~\ref{tab:app-sol-cells}) recurs across our full 5,190-item operator suite ($+646\,/\,{-37}$, from $4{,}064$ to $4{,}673$) and especially on the 690-item L4 re-execution arm (\textbf{$+215\,/\,{-2}$}, from $335$ to $548$). On jointly valid pairs the corresponding scores are $4{,}062\to4{,}669/5{,}176$ ($+642/{-}35$) and $335\to547/688$ ($+214/{-}2$). Each model had one format failure and no positive reasoning tokens on L4 re-execution.

\begin{table}[htbp]
\centering
\caption{Selected cells and overall tally on the identical 220-item paired exam (\texttt{low} effort, fixed denominator, noncompliance scored as incorrect).}
\label{tab:app-sol-cells}
\small
\begin{tabular}{llcc}
\toprule
Operator & Composition order & \texttt{GPT-6-Sol} & \texttt{GPT-6.1-Sol} \\
\midrule
Mod-97 multiplication & Lookup $\to$ Op & 1 / 20 & 20 / 20 \\
Mod-23 multiplication & Lookup $\to$ Op & 1 / 20 & 20 / 20 \\
Mod-733 multiplication & Lookup $\to$ Op & 2 / 20 & 20 / 20 \\
9-bit XOR & Lookup $\to$ Op & 2 / 20 & 20 / 20 \\
9-bit XOR & Op $\to$ Lookup & 1 / 20 & 19 / 20 \\
Mod-23 addition & Op $\to$ Lookup & 1 / 20 & 19 / 20 \\
\midrule
\textbf{Full 220-item exam} & \textbf{All 11 cells} \;(gains / losses: \textbf{+128} / \punch{0}) & 43 / 220 (19.5\%) & \textbf{171 / 220 (77.7\%)} \\
\bottomrule
\end{tabular}
\end{table}

\paragraph{Just how disappointing was \texttt{6-Sol}?}
To place this seven-day minor-version update in context, Table~\ref{tab:app-sol-coords} places the previous generation (\texttt{GPT-5.6-Sol}) and the flagship (\texttt{GPT-6-Astra}) on the same capability coordinate system developed in the main text.
In fairness, we did manage to find a few advantages of \texttt{6-Sol} over \texttt{5.6-Sol} for the Reddit user quoted above: its single-step capability improved, and its transfer score $Y_R$ rose appreciably.
Unfortunately, on arithmetic re-execution, the full major-version jump from \texttt{GPT-5.6} to \texttt{GPT-6} yielded a grand total of $+0.14$ points, and on the 86-item long-chain exam (three or more serial steps), \texttt{6-Sol} succeeded in answering precisely one more question than its predecessor ($2 \to 3 / 86$).
For reference, \texttt{Kimi-K3}, \texttt{Qwen4-Max}, and \texttt{DeepSeek-V4-Pro} scored 2, 5, and 4 on that same 86-item exam; with 3 correct, \texttt{6-Sol} blended seamlessly into the non-looped crowd.

\begin{table}[htbp]
\centering
\begin{threeparttable}
\caption{Capability coordinates of \texttt{5.6-Sol}, \texttt{6-Sol}, \texttt{6.1-Sol}, and \texttt{6-Astra} on the frozen V5 benchmark.}
\label{tab:app-sol-coords}
\small
\begin{tabular}{lcccc}
\toprule
Capability metric & \texttt{5.6-Sol} & \texttt{6-Sol} & \texttt{6.1-Sol} & \texttt{6-Astra} \\
\midrule
Single-step $\mathrm{AT}$ & 7.00 & 7.57 & 10.61 & 10.92 \\
Transfer $Y_R$ & 2.43 & 3.48 & 5.14 & 5.79 \\
Re-execution $\theta_2^{\mathrm{eq}}$ & 2.66 & 2.80 & \textbf{7.06} & 7.89 \\
Base Class-E count (/ 123) & 62 & 76 & 103 & 106 \\
Stackable-E count (/ 90) & --- & 43 & 70 & 73 \\
L5 single-step (/ 200) & 64 & 79 & 163 & 173 \\
L5 Class-E count (/ 20) & 0 & 0 & 1 & 4 \\
3+-step long chains (/ 86) & 2 & 3 & \textbf{45} & 68 \\
\bottomrule
\end{tabular}
\begin{tablenotes}
\footnotesize
\item \textit{Note.} In the standard operator suite, \texttt{6-Sol} primarily ran under \texttt{none} and \texttt{6.1-Sol} under \texttt{low}, with item-level compliance checks. The 220-item paired exam in Table~\ref{tab:app-sol-cells} used matched \texttt{low}-effort settings.
\end{tablenotes}
\end{threeparttable}
\end{table}

Then came \texttt{6.1-Sol}:
\begin{align*}
\texttt{GPT-5.6-Sol} \longrightarrow \texttt{GPT-6-Sol}: &\qquad \Delta \theta_2^{\mathrm{eq}} = +0.14, \\
\texttt{GPT-6-Sol} \longrightarrow \texttt{GPT-6.1-Sol}: &\qquad \Delta \theta_2^{\mathrm{eq}} = \mpunch{+4.26}.
\end{align*}
A minor-version update separated by seven days delivered \punchul{roughly thirty times the re-execution gain of the preceding full major-version release}, while the long-chain score leaped from $3/86$ to $45/86$.
Even more tellingly, if one covered the model names in Table~\ref{tab:app-sol-coords} and asked a reader to guess which two columns belonged together, few would pair \texttt{6.1-Sol} with \texttt{6-Sol}: relative to the flagship \texttt{6-Astra}, \texttt{6.1-Sol} trails by only $0.31$ in single-step $\mathrm{AT}$, by 3 base Class-E operators, by 3 stackable-E operators, and by 3 full-gate L5 Class-E operators.
OpenAI's marketing claim was reproduced with remarkable fidelity on our rather peculiar exam.

\paragraph{The Class-A operators that vanished overnight.}
What actually changed under the hood?
To be sure, \texttt{6.1-Sol} also became much stronger at hard single-step computation: on L5 single-step items, its accuracy jumped from $39.5\%$ to $81.5\%$ ($+42.0$ percentage points).
Set those gains aside for a moment, however, and look exclusively at operators on which \texttt{6-Sol} was \emph{already scoring 10/10 in single-step execution} (Table~\ref{tab:app-sol-vanish}).
Across our 90-operator re-execution pool, \texttt{6-Sol} left behind 13 textbook \emph{Early-A} operators---operators that had already cleared single-step execution, lookup-then-op, op-then-lookup, and table-free verification, failing only the final gate of executing themselves twice in a single forward pass.
Seven days later, we checked all 13 again.
\punch{Not a single one remained.}
All 13 converted to stackable E, with re-execution accuracy surging from $53/130$ ($40.8\%$) to $127/130$ ($97.7\%$); over the same week, all 9 operators that had previously failed table-free verification on \texttt{6-Sol} also converted to stackable E, while all 43 of \texttt{6-Sol}'s existing stackable-E operators survived without a single regression.
Restricting attention to the fixed 56 operators that had already cleared every preceding gate on \texttt{6-Sol} makes the contrast starker still: with single-step and lookup-then-op accuracy pinned at $560/560$ ($100\%$) on both models, \texttt{6.1-Sol} lifted re-execution from $472$ to $557/560$ and {\bfseries\uline{eliminated 96.6\% of its predecessor's re-execution errors}} ($88 \to \punch{3}$).
For a paper studying reversal blocking and arithmetic re-execution, OpenAI practically handed us a natural experiment for free.

\begin{table}[htbp]
\centering
\caption{Selected operators on which \texttt{6-Sol} already achieved 10/10 single-step accuracy yet collapsed on re-execution, compared directly against \texttt{6.1-Sol}.}
\label{tab:app-sol-vanish}
\small
\begin{tabular}{lcccc}
\toprule
 & \multicolumn{2}{c}{Single-step} & \multicolumn{2}{c}{Re-execution} \\
\cmidrule(lr){2-3} \cmidrule(lr){4-5}
Operator & \texttt{6-Sol} & \texttt{6.1-Sol} & \texttt{6-Sol} & \texttt{6.1-Sol} \\
\midrule
16-bit binary XOR (\texttt{F3.2b-b16}) & 10 / 10 & 10 / 10 & 1 / 10 & 10 / 10 \\
2-digit fixed-width mod-7 add (\texttt{F4.8b-d2-m7}) & 10 / 10 & 10 / 10 & 1 / 10 & 10 / 10 \\
Mod-23 4-period add (\texttt{F4.7-m23-k4}) & 10 / 10 & 10 / 10 & 2 / 10 & 10 / 10 \\
Mod-23 multiplication (\texttt{F5.3-m23}) & 10 / 10 & 10 / 10 & 1 / 10 & 9 / 10 \\
2-digit fixed-width mod-11 add (\texttt{F4.8b-d2-m11}) & 10 / 10 & 10 / 10 & 0 / 10 & 8 / 10 \\
\bottomrule
\end{tabular}
\end{table}

\paragraph{How many parameters did they sneak in?}
Finally, let us entertain the simplest possible explanation: perhaps OpenAI simply swapped in a much larger feedforward model for \texttt{6.1-Sol}.
Under the inverse scaling ruler calibrated on 29 open-weight models (Appendix~\ref{app:scaling}), the Single Execution score of \texttt{GPT-6-Sol} corresponds to a behavioral equivalent of $772\,\mathrm{B}$.
\texttt{GPT-6.1-Sol} gives a rather more eyebrow-raising readout:
\[
\begin{array}{lcl}
\texttt{GPT-5.6-Sol} &\qquad& 503\;\mathrm{B},\\
\texttt{GPT-6-Sol}   && 772\;\mathrm{B},\\
\texttt{GPT-6.1-Sol} && \mpunch{7.625\;\mathrm{T}},\\
\texttt{GPT-6-Astra} && 9.66\;\mathrm{T}.
\end{array}
\]
Within seven days, Sol's behavioral equivalent on Single Execution grew by a factor of \textbf{$9.88\times$}. Omitting one family at a time gives a minimum of $4.49\,\mathrm{T}$ for \texttt{6.1-Sol}.
Under a hypothetical 10\%-active MoE, the full-sample equivalent of $7.625\,\mathrm{T}$ would translate to roughly
\[
\boxed{\textcolor{PunchRed}{\mathbf{24.1}\;\textbf{trillion parameters in the MoE scenario}}.}
\]
Could one increase in scale account for all three gains? Across the same two releases, Transfer implies a $3.76\times$ change in equivalent scale and the two-step Re-execution reference gives $50.1\times$ (Table~\ref{tab:inverse-scale}). That is a wide spread for a single week at the same standard price.

A far simpler hypothesis is that {\bfseries\uline{{\normalfont\texttt{GPT-6.1-Sol}} is effectively a ``mini-Astra''}}---adopting a reusable recurrent structure that naturally produces the L5 surge, the overnight disappearance of Early-A, and the tight clustering right beneath \texttt{6-Astra} all at once.
What OpenAI actually changed between those two checkpoints is a question we must leave to a future technical report, or to whichever OpenAI researcher happens to read this appendix.
All we can verify is that across a single week, the question occupying Sol's users underwent a dramatic reversal: \punch{seven days earlier, they wanted to know why anyone would still use Sol; seven days later, they began wondering why anyone would still use Astra.}

\subsection{Is \texttt{Fable 5.2} Secretly Looping?}
\label{app:fable-looping}

If OpenAI's \texttt{Astra} family has attracted a fair share of architectural speculation, Anthropic's \texttt{Mythos} family has enjoyed a rather different level of enthusiasm: before Anthropic disclosed a single architectural detail, someone on the internet had already implemented the model for them.
The project is called \href{https://github.com/kyegomez/OpenMythos}{\texttt{OpenMythos}}.
Right at the top of its GitHub repository, the author states the central premise with admirable directness---\textit{``Claude Mythos is suspected to be a Recurrent-Depth Transformer (RDT)---also called a Looped Transformer (LT)''}---paired with an infectious tagline: \textit{``Same weights. More loops. Deeper thinking.''}\footnote{\url{https://github.com/kyegomez/OpenMythos}}
Following this premise, \texttt{OpenMythos} implements a looped Transformer with a Prelude, a Recurrent Block, and a Coda, dressed up with sparse MoE routing and variable loop depth, while candidly noting on its front page that the entire design rests on public literature and community speculation.
We are quite fond of this project; after all, if the guess happens to be right, Anthropic might save itself a good deal of effort writing a technical report.

According to Anthropic's official documentation, \texttt{Claude Fable 5.2} and \texttt{Claude Mythos 5.2} share the same underlying model.\footnote{\url{https://www.anthropic.com/claude/mythos}}
That gives us an opportunity to test this popular architectural hypothesis behaviorally using the diagnostic battery developed in this paper.
So: \textbf{is {\normalfont\texttt{Fable 5.2}} secretly looping?}
To be completely honest, when the first batch of results came back, we briefly thought the author of \texttt{OpenMythos} might have nailed it.

\paragraph{Act I: Welcome to the loop club.}
\texttt{Fable 5.2}'s single-step computation is formidable.
Pooling direct and lookup-first trials on high-order modular polynomials that trouble even contemporary frontier models, it turned in a sparkling scorecard (Table~\ref{tab:app-fable-act1}, left), and projected onto our unified V5 capability axis it scores $\mathrm{AT} = 9.56$---outranking 33 of our 37 main-benchmark models and sitting just a whisker below \texttt{GPT-6.2-Sol} ($9.80$).
Better still, it posted genuinely encouraging numbers on several two-step serial chains (Table~\ref{tab:app-fable-act1}, right), most notably $27/36$ ($75.0\%$) on two arithmetic steps bridged by a fresh random table lookup ($T_{21}$) without writing a single intermediate token---compared with just $5/36$ for \texttt{GPT-6-Sol}.
Had we stopped the experiment there, we might happily have added \texttt{Fable 5.2} to the prime-suspect list for recurrent architectures and starred the \texttt{OpenMythos} repository on our way out.
Unfortunately, we ran one more step.

\begin{table}[htbp]
\centering
\caption{\texttt{Fable 5.2}'s strong opening act: modular polynomials (F04, left, pooling \texttt{op\_only} and \texttt{L\_to\_op}) and selected two-step serial tasks (F02/F03, right).}
\label{tab:app-fable-act1}
\small
\begin{tabular}{lc@{\qquad}lc}
\toprule
Polynomial & \texttt{Fable 5.2} & Two-step serial task & \texttt{Fable 5.2} \\
\midrule
$x^2 + c \pmod{619}$ & 15 / 16 & Decimal add-and-swap \texttt{AA} & 10 / 10 \\
$x^2 + c \pmod{997}$ & 17 / 20 & Mixed \texttt{AB} (add then mul) & 14 / 20 \\
$x^3 \pmod{97}$ & 16 / 16 & Mixed \texttt{BA} (mul then add) & 13 / 20 \\
3-factor product $\pmod{97}$ & 16 / 16 & Pollard mod-19 squaring ($k{=}2$) & 9 / 20 \\
& & Two ops + one lookup ($T_{21}$) & 27 / 36 \\
\bottomrule
\end{tabular}
\end{table}

\paragraph{Act II: Where did step three go?}
We extended those exact two-step chains to three steps.
On decimal add-and-swap, accuracy plunged from $10/10$ at two steps to \punch{$0/10$} at three; on Pollard mod-19 squaring, it dropped from $9/20$ to \punch{$0/10$}, with all 20 three-step items passing strict zero-thinking-leakage verification.
Switching families produced the same cliff: when asked to apply $k$ conditional updates followed by a final mod-733 multiplication ($\mathrm{E}\!\to\!\mathrm{M}$), \texttt{Fable 5.2} scored $10/10$ at $k = 1$ but \textbf{$0/30$} across $k \in \{2, 3, 4\}$ (remaining $0/13$ even on strictly compliant responses).
Pulling out the full 86-item long-chain exam previously run on the GPT series delivered the punchline (Table~\ref{tab:app-fable-coords}, last column): while \texttt{6.2-Sol}, \texttt{6.1-Sol}, \texttt{6-Astra}, and \texttt{6.2-Astra} scored $41, 45, 68,$ and $81$ out of 86, \texttt{Fable 5.2} scored \punch{1 out of 86} (1/69 among valid responses).
We found ourselves forced to look back with newfound appreciation at \texttt{GPT-6-Sol}---the very model accused in Appendix~\ref{app:sol-miracle} of sending AI back to 6000BC---which {\bfseries\uline{solved three times as many problems as {\normalfont\texttt{Fable 5.2}}}} ($3/86$ vs.\ $1/86$).
To be fair, \texttt{Fable 5.2} did not fail \emph{every} three-step problem: on the lightweight absolute-value tent fold, it scored a spotless $10/10$ at three steps before sliding to $3/10$ at four and $0/10$ at five.
That leaves an oddly lopsided profile---a model that can compute $x^3 \pmod{97}$ in one forward pass and fold a tent map three times in a row, yet hands in a blank sheet on three consecutive two-digit add-and-swap steps.

\paragraph{Act III: We stop asking for a third arithmetic step---just one extra lookup.}
The results so far still left room for a charitable reading: perhaps three arithmetic steps are genuinely too steep, while two arithmetic steps sit comfortably inside \texttt{Fable 5.2}'s budget.
We decided to respect that boundary and canceled the third arithmetic step.
Taking back the exact 36-item $T_{21}$ set on which \texttt{Fable 5.2} had scored $27/36$, we kept the arithmetic operators, arithmetic count (strictly two), starting values, gold answers, and even the number of random tables printed in the prompt completely unchanged, altering only a single detail: between the first and second arithmetic operations, we asked the model to perform one additional lookup in the second table already sitting on the page:
\[
T_{21}:\quad \underbrace{A_1}_{\text{arith.}} \longrightarrow \underbrace{E_1}_{\text{lookup}} \longrightarrow \underbrace{A_2}_{\text{arith.}}
\qquad\Longrightarrow\qquad
T_{22}:\quad \underbrace{A_1}_{\text{arith.}} \longrightarrow \underbrace{E_1}_{\text{lookup}} \longrightarrow \boxed{\underbrace{E_2}_{\text{extra lookup}}} \longrightarrow \underbrace{A_2}_{\text{arith.}}
\]
As a three-arithmetic reference, we also paired each item with $T_{32}$ (three arithmetic steps interleaved with two lookups).
Each condition contained 12 items each of mod-23 addition, 4-bit XOR, and mod-7 multiplication, matched item-for-item and audited for cross-table first-token collision under \texttt{o200k\_base}. The three conditions contribute 108 items, joined by 12 single-step controls in F03.

\begin{table}[htbp]
\centering
\caption{Matched triplet experiment ($T_{21}$, $T_{22}$, $T_{32}$; 36 paired items per condition). \texttt{Fable 5.2} complied on all 108 matched items and 12 single-step controls.}
\label{tab:app-fable-triplet}
\small
\begin{tabular}{lccc}
\toprule
Model & $T_{21}$ (2 ops, 1 lookup) & $T_{22}$ (2 ops, 2 lookups) & $T_{32}$ (3 ops, 2 lookups) \\
\midrule
\texttt{GPT-6-Sol} & 5 / 36 & 4 / 36 & 3 / 36 \\
\textbf{\texttt{Fable 5.2}} & \textbf{27 / 36} & \punch{4 / 36} & \punch{1 / 36} \\
\texttt{GPT-6.1-Sol} & 33 / 36 & 26 / 36 & 19 / 36 \\
\texttt{GPT-6.2-Sol} & 36 / 36 & 35 / 36 & 28 / 36 \\
\texttt{GPT-6-Astra} & 36 / 36 & 35 / 36 & 31 / 36 \\
\texttt{GPT-6.2-Astra} & 36 / 36 & 36 / 36 & 36 / 36 \\
\bottomrule
\end{tabular}
\end{table}

Adding that single lightweight lookup caused \texttt{Fable 5.2} to plunge from $75.0\%$ to $11.1\%$ (Table~\ref{tab:app-fable-triplet}):
\[
\boxed{\;27/36 \quad\xrightarrow{\;+1\text{ table lookup}\;}\quad \mpunch{4/36}\;}
\]
Across the 36 matched pairs, \textbf{23 items flipped from correct to wrong while zero flipped the other way} ($-23\,/\,{+0}$), before $T_{32}$ finished at $1/36$.
We had at last discovered how to return a model with \texttt{GPT-6.2-Sol}-level single-step arithmetic to \texttt{GPT-6-Sol} performance in a single move: \punchul{simply ask it to look up one more table.}
By contrast, under the exact same modification, \texttt{GPT-6.2-Sol} ($36 \to 35$) and \texttt{GPT-6-Astra} ($36 \to 35$) each dropped a single item, while \texttt{GPT-6.2-Astra} ($36 \to 36 \to 36$) barely seemed to notice that we had added any work at all.
Even with arithmetic count fixed at two, \texttt{Fable 5.2}'s remaining serial depth appears razor-thin: three sequential stages ($A_1 \to E_1 \to A_2$) fit, and a fourth stage overflows.

\paragraph{Act IV: A rather lopsided model.}
Putting \texttt{Fable 5.2} back onto the full three-axis coordinate frame makes its silhouette unmistakable (Table~\ref{tab:app-fable-coords}).
On the first column alone, \texttt{Fable 5.2} ($\mathrm{AT} = 9.56$) nearly catches \texttt{GPT-6.2-Sol} ($9.80$); move one column to the right, and its transfer score ($Y_R = 3.92$) drops back into the neighborhood of the non-looped \texttt{Kimi-K3} ($3.85$); move one column further, and its two-step re-execution ($\theta_2^{\mathrm{eq}} = 3.95$) trails the four frontier GPT models ($6.44$--$9.50$) by a wide margin.
On the exact 38 re-execution operators evaluated in common, \texttt{Fable 5.2} answered $225/380$ correctly under strict first-answer scoring and passed $17/38$ operators (even generous final-answer scoring lifts this only to $240/380$ and $19/38$), compared with $28$ to $37$ passed by the four frontier GPT models ($310$--$360/380$).
Projecting \texttt{Fable 5.2} onto our inverse scaling rulers turns up an equally revealing asymmetry: judged by single-step arithmetic alone it looks like a $3.45\,\mathrm{T}$ giant, yet the moment we ask whether it can hand those results forward ($Y_R$), \punch{its implied scale shrinks by nearly half}---while \texttt{GPT-6.2-Astra} moves in the exact opposite direction:
\begin{align*}
\texttt{Fable 5.2}: &\qquad 3.45\,\mathrm{T} \;\xrightarrow{\;\text{single}\to\text{transfer}\;}\; \mpunch{1.87\,\mathrm{T}} \quad (-46\%), \\
\texttt{GPT-6.2-Astra}: &\qquad 12.1\,\mathrm{T} \;\xrightarrow{\;\text{single}\to\text{transfer}\;}\; \mathbf{22.7\,\mathrm{T}} \quad (+87\%).
\end{align*}

\begin{table}[htbp]
\centering
\caption{Full V5 capability coordinates, shared 38-operator re-execution pass counts, and 86-item long-chain scores (\texttt{Fable 5.2} projected onto frozen V5 item parameters). Long-chain scores count invalid answers as errors. Valid counts in row order are 86, 69, 70, 84, 86 and 86.}
\label{tab:app-fable-coords}
\small
\begin{tabular}{lccccc}
\toprule
Model & Single-step $\mathrm{AT}$ & Transfer $Y_R$ & Re-execution $\theta_2^{\mathrm{eq}}$ & Shared pass (/ 38) & Long chains (/ 86) \\
\midrule
\texttt{GPT-6-Sol} & 7.57 & 3.48 & 2.80 & 13 & 3 \\
\textbf{\texttt{Fable 5.2}} & \textbf{9.56} & \punch{3.92} & \punch{3.95} & \punch{17} & \punch{1} \\
\texttt{GPT-6.2-Sol} & 9.80 & 5.74 & 6.44 & 28 & 41 \\
\texttt{GPT-6.1-Sol} & 10.61 & 5.14 & 7.06 & 28 & 45 \\
\texttt{GPT-6-Astra} & 10.92 & 5.79 & 7.89 & 30 & 68 \\
\texttt{GPT-6.2-Astra} & 11.23 & 7.05 & 9.50 & 37 & 81 \\
\bottomrule
\end{tabular}
\end{table}

\paragraph{So---did \texttt{OpenMythos} get it right?}
Two natural architectural hypotheses fit the evidence cleanly.
First, \texttt{Fable 5.2} may simply be \emph{very big}: $3.45\,\mathrm{T}$ geometric scale corresponds to $\sim 10.9\,\mathrm{T}$ total parameters at 10\% activation (or a correspondingly deep backbone), enough to squeeze two arithmetic stages and one intervening lookup across physical layers before running out of depth on stage four.
Second, \texttt{OpenMythos} may have guessed the right family with far too many loops: a fixed two-loop Transformer would likewise peak at two arithmetic steps and stall at three, with the $T_{21} \to T_{22}$ cliff ($27 \to 4/36$) leaving room for only a single lookup between passes.
Either way, the reusable serial computation \texttt{Fable 5.2} exposes to exact arithmetic falls far short of contemporaneous frontier GPT models.
Returning one last time to the \texttt{OpenMythos} tagline---\textit{``Same weights. More loops. Deeper thinking.''}---if \texttt{Fable 5.2} really is a looped Transformer, our data suggest one modest product recommendation for Anthropic: \punchul{could you give it one more loop?}

\noindent\textit{Protocol note.}
\texttt{Fable 5.2}'s appendix suites (F01--F05) used adapted anti-thinking prompts (\texttt{P3} 10-shot JSON in F02/F04/F05; \texttt{Z0} bare integers in F03) and are excluded from all main-text regressions; primary boundary claims rest on the 100\% zero-leakage F03 suite ($108+12=120$) and F02 three-step chains ($20/20$).

\subsection{If \texttt{GPT-6.1-Sol} Is Looping, How Many Times Does It Loop?}
\label{app:how-many-loops}

In the preceding two sections we spent a generous amount of ink guessing the undisclosed architectures of two commercial labs.
Having already committed that mild indiscretion, we might as well push one step further: \textbf{if {\normalfont\texttt{GPT-6.1-Sol}} really is a looped model, how many times does it loop?}
At first glance, the question sounds absurd without weights, activations, or layer counts.
Yet combining the \emph{Single-Copy Circuit Hypothesis} with recurrent circuit reuse opens a tempting loophole: if \texttt{6.1-Sol} shares roughly \texttt{6-Sol}'s physical backbone (as their seven-day spacing and flat pricing suggest), then a hard arithmetic operator that \texttt{6-Sol} can barely execute once should still have only a single copy inside \texttt{6.1-Sol}'s recurrent core---meaning each pass buys at most one execution, and chaining it until collapse estimates an equivalent serial budget in units of \texttt{GPT-6-Sol}.
Since OpenAI did not seem about to mail us the weights, we decided to try.

\paragraph{Building a ruler for OpenAI.}
We selected four non-collapsible nonlinear operators that score near ceiling at $k = 1$ yet fall to 0--2/20 at $k = 2$ on \texttt{GPT-6-Sol}: piecewise-linear tent folding (\texttt{tent\_fold}: $x \leftarrow |2x - c|$), Pollard mod-19 squaring (\texttt{pollard\_sq\_19}: $x \leftarrow (x^2 + c) \bmod 19$), decimal add-and-swap (\texttt{dec\_A}: $x \leftarrow \operatorname{swap10}((x + c) \bmod 100)$), and mul-and-swap (\texttt{dec\_B}: $x \leftarrow \operatorname{swap10}((x \cdot c) \bmod 100)$), where the final decimal swap destroys algebraic associativity across steps.
\texttt{GPT-6-Sol} calibrated impeccably ($20, 20, 20, 18$ out of 20 at $k = 1$, dropping to $2, 0, 0, 0$ at $k = 2$).
We then ran \texttt{6.1-Sol}---and, while the harness was warm, \texttt{6.2-Sol}, \texttt{6-Astra}, and \texttt{6.2-Astra}---across $k = 1\text{--}8$ (zero-shot, \texttt{low} effort, zero reasoning tokens requested, 20 items/cell) plus mixed-order controls \texttt{AB} and \texttt{BA}.
Table~\ref{tab:app-a3-ladder} reports the longest consecutive majority depth $K$ ($\ge 11/20$) alongside \texttt{AB} vs.\ \texttt{BA}.

\begin{table}[htbp]
\centering
\begin{threeparttable}
\caption{Maximum consecutive majority depth $K$ ($\ge 11/20$) across all four rulers ($k = 1\text{--}8$, 20 items/cell, zero-shot \texttt{low} effort, direct answers requested) and mixed-order \texttt{AB} / \texttt{BA} hits (/ 20).}
\label{tab:app-a3-ladder}
\small
\begin{tabular}{lccccc}
\toprule
Model & \texttt{tent\_fold} & \texttt{pollard\_sq\_19} & \texttt{dec\_A} & \texttt{dec\_B} & \texttt{AB} / \texttt{BA} \\
\midrule
\texttt{GPT-6-Sol} & \textbf{1} \;(20$\to$2) & \textbf{1} \;(20$\to$0) & \textbf{1} \;(20$\to$0) & \textbf{1} \;(18$\to$0) & 3 / 0 \\
\texttt{GPT-6.1-Sol} & \textbf{3} \;(20$\cdot$18$\cdot$12$\to$5) & \textbf{2} \;(20$\cdot$12$\to$3) & \textbf{2} \;(20$\cdot$18$\to$3) & \textbf{1} \;(20$\to$4) & 19 / \punch{7} \\
\texttt{GPT-6.2-Sol} & \textbf{4} \;(20$\cdot$20$\cdot$20$\cdot$16$\to$1) & \textbf{2} \;(20$\cdot$18$\to$6) & \textbf{2} \;(20$\cdot$19$\to$1) & \textbf{2} \;(20$\cdot$16$\to$0) & 20 / \punch{10} \\
\texttt{GPT-6-Astra} & \textbf{4} \;(20$\cdot$19$\cdot$19$\cdot$14$\to$1) & \textbf{2} \;(20$\cdot$13$\to$6) & \textbf{2} \;(20$\cdot$20$\to$10) & \textbf{2} \;(20$\cdot$20$\to$0) & 20 / 20 \\
\texttt{GPT-6.2-Astra} & \textbf{6} \;(20$\cdot$20$\cdot$20$\cdot$20$\cdot$17$\cdot$12$\to$2) & \textbf{3} \;(20$\cdot$20$\cdot$13$\to$8) & \textbf{3} \;(20$\cdot$20$\cdot$18$\to$2) & \textbf{2} \;(20$\cdot$19$\to$0) & 20 / 20 \\
\bottomrule
\end{tabular}
\begin{tablenotes}
\footnotesize
\item \textit{Note.} Parentheses give strict first-answer hits through the first failure to reach 11/20. We check every response and score noncompliance as an error. In row order, positive reasoning counts are 66, 0, 41, 0 and 59. Hits over valid responses are 90/567, 195/605, 238/600, 260/616 and 324/590 (680 requests each).
\end{tablenotes}
\end{threeparttable}
\end{table}

\punch{The good news is that we measured {\normalfont\texttt{GPT-6.1-Sol}}'s loop count. The bad news is that we got three different answers:} three loops by the first ruler, two by the second and third, and arguably none at all by the fourth.
Trying to read a frontier lab's architecture directly off elementary arithmetic turned out to be a touch optimistic.
Before tossing the table aside, however, we noticed two far more intriguing patterns hiding inside it.

\paragraph{OpenAI's models seem to know exactly when to stop computing.}
First, look at \emph{how} accuracy drops along these chains.
On \texttt{tent\_fold}, \texttt{GPT-6.2-Sol}'s strict hits per 20 items run
\[
20,\quad 20,\quad 20,\quad 16 \quad\longrightarrow\quad \boxed{\mpunch{1}}.
\]
On \texttt{dec\_A}, \texttt{GPT-6.2-Astra} runs $20,\; 20,\; 18 \to \boxed{2}$; on \texttt{dec\_B}, it is even blunter:
\[
20,\quad 19 \quad\longrightarrow\quad \boxed{\mpunch{0}}.
\]
If each step simply carried an independent failure probability $1 - p$, a model achieving $95\%$ accuracy over two steps of \texttt{dec\_B} should manage $0.95^{3/2} \approx 92.6\%$ over three steps---roughly 18 or 19 correct items out of 20.
\punch{It got zero.} One three-step item triggered thinking, leaving 0/19 correct among valid responses.
Across multiple chains, models hold near-ceiling accuracy for several steps and then lose nearly all computational capacity the moment one identical step is added---a cliff-edge cutoff that looks far less like compounding random error than like a finite serial depth budget running dry.

An old acquaintance also reappeared in the rightmost column of Table~\ref{tab:app-a3-ladder}: labeling the lighter add-and-swap operator $A$ and the heavier mul-and-swap operator $B$, \texttt{GPT-6.1-Sol} executes $AB$ at $95\%$ ($19/20$) yet collapses to $35\%$ ($7/20$, a $60\;\mathrm{pp}$ gap) once reversed to $BA$, \texttt{GPT-6.2-Sol} still drops from $20/20$ to $10/20$ ($50\;\mathrm{pp}$), and only the two \texttt{Astra} models erase the asymmetry completely ($20/20$ both ways).
Amusingly, we had set out to use these models as counterexamples to reversal blocking, only to {\bfseries\uline{re-create reversal blocking right at their newly acquired capability frontier.}}
Even when a model gains extra serial execution opportunities, execution timing and intermediate handoff still wait around the next corner.

\paragraph{Four imperfect rulers seem to be measuring the exact same quantity.}
Now strip away the per-step counts and look solely at the $4 \times 4$ matrix of maximum depths $K$ across the four frontier models (\texttt{6.1-Sol}: $3, 2, 2, 1$; \texttt{6.2-Sol}: $4, 2, 2, 2$; \texttt{6-Astra}: $4, 2, 2, 2$; \texttt{6.2-Astra}: $6, 3, 3, 2$).
First, \texttt{GPT-6.2-Sol} and \texttt{GPT-6-Astra} match identically on all four rulers.
Second, stepping from either of them to \texttt{GPT-6.2-Astra} produces an uncommonly tidy ratio across three completely unrelated operators:
\[
\begin{array}{rcccc}
\texttt{tent\_fold}     & 4 &\longrightarrow& 6 & (\times 1.5), \\
\texttt{pollard\_sq\_19}& 2 &\longrightarrow& 3 & (\times 1.5), \\
\texttt{dec\_A}         & 2 &\longrightarrow& 3 & (\times 1.5), \\
\texttt{dec\_B}         & 2 &\longrightarrow& 2 & (\times 1.0).
\end{array}
\]
The first three rulers disagree sharply on \emph{how many steps} a model can run, yet agree to the decimal on \emph{how much more} budget \texttt{GPT-6.2-Astra} has than its predecessors.

That prompts a simple revision of our measurement model.
Expecting every operator to cost exactly one physical loop was naive: even operators that all happen to fit once inside \texttt{GPT-6-Sol} can carry very different computational costs $c_f$ inside a shared reusable core.
Suppose each model $m$ possesses an effective serial computational budget $B_m$, while each operator $f$ consumes an average cost $c_f$ per step.
Ignoring setup and readout overhead, the maximum number of consecutive steps should obey
\[
\boxed{\; K(m, f) \approx \left\lfloor \frac{B_m}{c_f} \right\rfloor. \;}
\]
This single relation accounts for both observations at once: accuracy falls off a cliff once cumulative cost crosses $B_m$, and expanding $B_m$ yields larger integer gains on cheap operators while heavy operators may temporarily absorb the increase under the floor function.
More importantly, it yields a crisp testable prediction: as long as relative operator costs remain stable within a model family, cross-model ratios should stay approximately invariant across unrelated rulers.
\punchul{We may not know how long a single loop is, yet we can still measure what fraction more looping one model performs than another.}

\paragraph{A sixteen-cell wager.}
To test this multiplicative budget law without discrete rounding artifacts, we define the continuous expected serial depth $\widetilde{K}_{mf} = \sum_{k=1}^{8} \operatorname{acc}_k(m, f)$ and pit the multiplicative model directly against an additive competitor with the exact same number of free parameters:
\begin{align*}
\text{Additive hypothesis:}       &\qquad \widetilde{K}_{mf} = a_m + b_f, \\
\text{Multiplicative hypothesis:} &\qquad \widetilde{K}_{mf} = B_m s_f \quad (s_f = 1/c_f).
\end{align*}
Because \texttt{GPT-6-Sol} already served as the selection anchor, we exclude it cleanly, leaving a $4 \times 4$ matrix on which both hypotheses have exactly 7 effective degrees of freedom.
The floor motivates the discrete cutoff. For both $K$ and $\widetilde K$ we fit continuous predictions without rounding. We run leave-one-cell-out cross-validation (LOCO-CV): hiding one cell at a time, fitting each model on the remaining 15 cells, and predicting the held-out entry across all 16 cells (Table~\ref{tab:app-a3-loco}).

\begin{table}[htbp]
\centering
\caption{Additive vs.\ multiplicative hypotheses (both strictly 7 degrees of freedom) on the $4 \times 4$ frontier matrix (excluding the \texttt{6-Sol} selection anchor).}
\label{tab:app-a3-loco}
\small
\begin{tabular}{llcccc}
\toprule
Depth metric & Model & In-sample $R^2$ & LOCO $R^2$ & LOCO RMSE & Wins vs.\ Add \\
\midrule
Continuous $\widetilde{K}_{mf}$ & Additive ($a_m + b_f$) & 0.884 & 0.634 & 0.603 & --- \\
 & Multiplicative ($B_m s_f$, $L_2$) & 0.948 & \textbf{0.784} & 0.463 & 10 / 16 \\
 & Multiplicative (log-OLS) & 0.934 & \punch{0.795} & \punch{0.451} & \textbf{11 / 16} \\
\midrule
Discrete $K_{mf}$ & Additive ($a_m + b_f$) & 0.897 & 0.673 & 0.667 & --- \\
 & Multiplicative ($B_m s_f$, $L_2$) & 0.962 & \punch{0.879} & \punch{0.406} & \punch{15 / 16} \\
\bottomrule
\end{tabular}
\end{table}

Using only valid responses in each cell gives continuous-depth LOCO $R^2$ of 0.669, 0.812 and 0.819 in table order (9 and 10 multiplicative wins). With all 20 requests per cell, the multiplicative model wins more often.
On continuous expected steps, the two multiplicative fits cut leave-one-out sum-of-squared errors by $41\%$--$44\%$; on discrete depths, the $L_2$ product beats the additive model on \textbf{15 of 16 cells} while cutting leave-one-out SSE by $63\%$, and Tukey's single-degree-of-freedom test for non-additivity~\citep{tukey1949nonadditivity} rejects additivity under both metrics (continuous: $F(1,8) = 16.08, p = 0.0039$; discrete: $F(1,8) = 20.18, p = 0.0020$).
The additive model's two most dramatic misses both land on \texttt{GPT-6.2-Astra}: hiding \texttt{tent\_fold}, it predicts $4.15$ steps against an actual $5.60$; hiding \texttt{dec\_B}, it generously predicts $3.07$ steps against an actual $2.05$.
In short, {\bfseries\uline{it gave the lightweight operator nearly a step and a half too few, and the heavy operator a full step too many}}---the exact systematic bias expected when different operators draw from a shared computational budget at different rates.
Contrast this once more with \texttt{Fable 5.2} from Appendix~\ref{app:fable-looping}, which scored $10/10$ on three-step \texttt{tent\_fold} yet $0/10$ on both three-step \texttt{pollard\_sq\_19} and three-step \texttt{dec\_A}: strong single-task arithmetic and proportionally scaling cross-operator serial depth are genuinely distinct phenomena.

\paragraph{So---how many loops, really?}
Normalizing \texttt{GPT-6.1-Sol}'s continuous multiplicative budget $B_m$ to $1.00$ yields relative budgets of \textbf{1.00} (\texttt{6.1-Sol}), \textbf{1.25} (\texttt{6.2-Sol}), \textbf{1.29} (\texttt{6-Astra}), and \textbf{1.73} (\texttt{6.2-Astra})---note that \texttt{6.2-Sol} and \texttt{6-Astra} differ by about $3.1\%$ before rounding.
If we allow ourselves one final bold assumption---that the lightest ruler (\texttt{tent\_fold}) consumes roughly one recurrent pass per step---an extraordinarily clean integer conjecture emerges:
\[
\boxed{\; \underbrace{\mpunch{3}}_{\texttt{6.1-Sol}\;(B_m=1.00)} \;:\; \underbrace{\mpunch{4}}_{\texttt{6.2-Sol}\;(1.25)} \;:\; \underbrace{\mpunch{4}}_{\texttt{6-Astra}\;(1.29)} \;:\; \underbrace{\mpunch{6}}_{\texttt{6.2-Astra}\;(1.73)} \;}
\]
Naturally, a multiplicative model carries an inherent scale ambiguity (rescaling $B_m$ and $c_f$ together leaves predictions unchanged), so $(3, 4, 4, 6)$ is at best a conditional lower bound under single-copy, at-most-one-step-per-pass assumptions.
How close those four integers sit to the true deployed architectures is something we may never verify white-box---still, \punch{if OpenAI ever chooses to publish the architecture of these models, we hope someone still remembers to flip back to this appendix.}

\subsection{The Closing Observation Window}
\label{app:closing-window}

At the end of the previous section, we expressed a modest hope: if OpenAI ever decides to publish the true architecture of these models, perhaps someone will still remember to flip back to this appendix and check how close our guesses landed.
Before this paper was even finished, however, OpenAI released yet another model---\texttt{GPT-6.3-Astra}.
For a group of researchers who had just built a behavioral ruler for closed-weight serial computation budgets and were eager to see how many extra loops the next generation had gained, it was hard to imagine happier news.
We immediately pulled out the four rulers from Appendix~\ref{app:how-many-loops}---and ran straight into a problem we had never seriously considered before: \punch{the model refused to take the exam.}

\paragraph{An experiment that is quietly becoming harder to run.}
Nearly every experiment in this paper rests on a seemingly trivial premise: when we ask a language model to answer directly without spending extra thinking tokens, it agrees to do so.
When this project began, enforcing zero-thinking evaluation was mostly a matter of experimental hygiene; by the time it approached completion, it had begun turning into a question of whether the phenomenon remains observable at all.
Over the past few months, we had to abandon strict no-CoT evaluation on a growing slice of frontier releases---including several Claude reasoning models, the Gemini series, \texttt{GLM-5.4}, and \texttt{MiniMax-M4}---which either disallow a no-thinking mode or routinely ignore direct-answer constraints on nontrivial multi-step arithmetic.
Even inside this paper, \texttt{Fable 5.2} (Appendix~\ref{app:fable-looping}) required ten-shot strict-JSON templates and custom zero-shot prompts just to suppress thinking (having leaked on 11/16 bare prompts, and still leaking $89/280$ in F01 and $73/364$ in F04).

By contrast, early \texttt{GPT-6.1-Sol} and \texttt{GPT-6-Astra} were model research subjects.
Across all 680 ladder items (Appendix~\ref{app:how-many-loops}), both recorded zero reasoning tokens throughout, even on eight-step chains. Format checks left 605 and 616 valid responses, respectively.
As researchers, we deeply admired that quality.
Alas, it appears to be vanishing rapidly (Table~\ref{tab:app-a4-leak}).

\begin{table}[htbp]
\centering
\begin{threeparttable}
\caption{Thinking triggers and strict first-answer coverage on the same 680 ladder items per model.}
\label{tab:app-a4-leak}
\small
\begin{tabular}{lrrrr}
\toprule
Model & Thinking & Valid & Coverage & Hits / valid \\
\midrule
\texttt{GPT-6-Sol} & 66 & 567 & 83.4\% & 90 / 567 \\
\texttt{GPT-6.1-Sol} & 0 & 605 & 89.0\% & 195 / 605 \\
\texttt{GPT-6-Astra} & 0 & 616 & 90.6\% & 260 / 616 \\
\texttt{GPT-6.2-Sol} & 41 & 600 & 88.2\% & 238 / 600 \\
\texttt{GPT-6.2-Astra} & 59 & 590 & 86.8\% & 324 / 590 \\
\texttt{GPT-6.3-Astra} & \punch{484} & 196 & \punch{28.8\%} & 196 / 196 \\
\bottomrule
\end{tabular}
\begin{tablenotes}
\footnotesize
\item \textit{Note.} Thinking counts items with positive reasoning tokens. Coverage is the share of all 680 responses with zero reasoning tokens and a valid first answer.
\end{tablenotes}
\end{threeparttable}
\end{table}

By the \texttt{GPT-6.2} generation, cracks were already showing: both models occasionally reached for scratch paper, mostly on deep items past their direct-answer ceiling (\texttt{GPT-6.2-Astra} triggered zero thinking across steps 1--4 of \texttt{dec\_A} before leaking $2, 2, 4, 5$ items on steps 5--8, and $2, 5, 8, 6$ items on steps 5--8 of \texttt{pollard\_sq\_19}), with the same majority cutoff on valid responses for these chains.
\texttt{GPT-6.3-Astra}, however, evidently held much stronger objections to our experimental design.
Out of the exact same 680 items, it unilaterally chose to invoke chain-of-thought reasoning on \textbf{484 items}, leaving \textbf{19 of 34 cells} with zero valid no-CoT observations and wiping out every single chain at $k \ge 5$.
We had been looking forward to adding a sixth row to Table~\ref{tab:app-a3-ladder} to see what integer followed that tidy $3:4:4:6$.
For now, that row will have to remain blank.

\paragraph{A model remarkably good at deciding when to think.}
At this point, the episode already merited a brief note on experimental limitations; yet cleaning \texttt{GPT-6.3-Astra}'s logs turned up something far stranger.
After setting aside the 484 thinking-triggered items, 196 strictly compliant zero-thinking responses remained.
Though far too sparse for the budget fit of Appendix~\ref{app:how-many-loops}, we scored them anyway:
\[
\boxed{\;\frac{196}{196} = \mpunch{100.0\%}\;}
\]
We checked twice.
There was not a single wrong answer, not a single formatting error, and not a single question on which the model chose to answer directly only to discover that it had miscalculated.

To see what was going on, we placed those 196 compliant items back onto the original ladder grid and ignored accuracy altogether, asking instead a question we had never previously treated as a primary measurement: \textbf{which problems is the model still willing to answer directly?} (Table~\ref{tab:app-a4-grid}.)

\begin{table}[htbp]
\centering
\begin{threeparttable}
\caption{\texttt{GPT-6.3-Astra} zero-thinking direct hits vs.\ thinking triggers across all four ladder chains (20 items per cell; $k = 5\text{--}8$ pooled over 80 items).}
\label{tab:app-a4-grid}
\small
\begin{tabular}{lccccc}
\toprule
Operator chain & $k = 1$ & $k = 2$ & $k = 3$ & $k = 4$ & $k = 5\text{--}8$ \\
\midrule
Tent fold (\texttt{tent\_fold}) & \textbf{20} / 0 & \textbf{20} / 0 & \textbf{17} / 3 & \textbf{5} / 15 & 0 / 80 \\
Add-and-swap (\texttt{dec\_A}) & \textbf{20} / 0 & \textbf{18} / 2 & \textbf{2} / 18 & 0 / 20 & 0 / 80 \\
Pollard mod-19 (\texttt{pollard\_sq\_19}) & \textbf{20} / 0 & \textbf{13} / 7 & \textbf{3} / 17 & 0 / 20 & 0 / 80 \\
Mul-and-swap (\texttt{dec\_B}) & \textbf{20} / 0 & \textbf{7} / 13 & \textbf{1} / 19 & 0 / 20 & 0 / 80 \\
\midrule
Mixed \texttt{AB} & --- & \textbf{17} / 3 (15\%) & --- & --- & --- \\
Mixed \texttt{BA} & --- & \textbf{13} / \punch{7} (\punch{35\%}) & --- & --- & --- \\
\bottomrule
\end{tabular}
\begin{tablenotes}
\footnotesize
\item \textit{Note.} Each cell reports ``zero-thinking direct hits / thinking-triggered items''; every zero-thinking response was correct ($196/196$). Percentages on \texttt{AB} and \texttt{BA} (20 items each) denote thinking-trigger rates.
\end{tablenotes}
\end{threeparttable}
\end{table}

That table should look uncannily familiar.
On the lightest operator (\texttt{tent\_fold}), \texttt{GPT-6.3-Astra} answers every one- and two-step item directly, still answers $17/20$ directly at step 3, and only switches to scratch paper at scale at step 4.
On \texttt{dec\_A} and \texttt{pollard\_sq\_19}, that switch moves forward to step 3; on the heaviest operator (\texttt{dec\_B}), more than half the items already trigger hidden thinking at step 2.
Ordering the four operators by how early \texttt{GPT-6.3-Astra} reaches for a chain of thought gives
\[
\texttt{tent\_fold} \;<\; \texttt{dec\_A} \;\approx\; \texttt{pollard\_sq\_19} \;<\; \texttt{dec\_B},
\]
the \textbf{exact same cost ordering} we inferred in Appendix~\ref{app:how-many-loops} from how many consecutive steps the four earlier models could complete.
There is even a humorous encore on mixed order (Table~\ref{tab:app-a4-grid}, bottom row): while direct-answer accuracy is a spotless $100\%$ in both directions, asking \texttt{GPT-6.3-Astra} to run the heavier multiplication first (\texttt{BA}) more than doubles how often it reaches for scratch paper relative to \texttt{AB} ($35\%$ vs.\ $15\%$)---a small-sample gap, to be sure, yet pointing in the exact direction of reversal blocking.
We spent an entire paper studying where language models make mistakes without a chain of thought; by \texttt{GPT-6.3-Astra}, that same bottleneck appears to be resurfacing in a new guise.
\punchul{Before, we located a model's computational boundary by watching where it got the answer wrong; now, we may have to watch where it starts to think.}

\paragraph{Does it already know when it needs a chain of thought?}
A natural explanation suggests itself: as post-training of reasoning models matures, models may learn to estimate before answering whether a problem's computational demand fits within their available implicit forward-pass budget---answering directly when it fits and switching preemptively to explicit autoregressive reasoning whenever the problem approaches a hidden boundary.
For end users, this behavior is nearly ideal: just as humans reach for scratch paper when mental arithmetic feels risky, a well-calibrated model saves latency on easy problems while avoiding overconfident blunders on hard ones.
For the authors of this paper, it is mildly heartbreaking.

It also raises a crisp statistical distinction.
Although \texttt{GPT-6.3-Astra} scored $100\%$ across its 196 zero-thinking responses, that number estimates the \emph{observational} conditional accuracy
\[
P(\mathrm{correct} \mid \texttt{reasoning\_tokens} = 0),
\]
whereas the quantity this entire paper seeks to measure is the \emph{interventional} capability
\[
P\bigl(\mathrm{correct} \mid \operatorname{do}(\texttt{reasoning\_tokens} = 0)\bigr).
\]
Strict coverage ranges from 83\% to 91\% on the five earlier models and falls to 28.8\% on \texttt{GPT-6.3-Astra}.
Once a model begins choosing for itself which items merit thinking, the zero-thinking test set becomes self-selected: the exact items most likely to expose its computational limits are the items most likely to be removed from the set before observation.
In effect, {\bfseries\uline{{\normalfont\texttt{GPT-6.3-Astra}} picked 196 exam questions for itself and aced its own custom paper.}}
What it would score on the remaining 484 items if truly forced to answer directly remains unknown.
Accordingly, we report only its zero-thinking coverage and compliant subset here, excluding it from all capability rankings and serial-budget estimates, and leave open whether this gate reflects learned effort estimation or server-side routing.

\paragraph{A window that is quietly closing.}
When we began this study, we worried that rapid progress in frontier models would soon turn reversal blocking, arithmetic re-execution failure, and CoT dependence into artifacts of a bygone era; we even built harder L5 operators and longer chains to keep pace with a moving frontier.
What we did not anticipate was that \punch{before models truly cross all of these boundaries, we may first lose the ability to observe them.}
Looking back over the past several months, we appear to have caught a remarkably narrow historical overlap: a window in which frontier language models had grown strong enough to execute multi-step serial computations inside a single forward pass, yet remained obedient enough to set down their scratch paper on demand and show us honestly where they broke.
It was only through that brief overlap that re-execution failure, order asymmetry, and the sudden leap in implicit serial depth became visible at all.

Future language models will likely grow ever better at knowing when to pause and think---welcome news for their users, if bittersweet for black-box investigators trying to peer inside a single forward pass.
Years from now, looking back on this paper, the hardest experimental condition to reproduce may have nothing to do with model scale or compute budgets.
It may simply be a rather modest---even slightly unkind---request that we are still able to ask of a strong language model today:

\begin{quote}
\punch{``I know you might get this wrong. That's fine. Please do not think---just tell me the answer.''}
\end{quote}

\clearpage
\section{Operator Suite, Evaluation Protocol, and Visualization Details}
\label{app:protocol}

\subsection{Operator Suite and Structural Strata}
\label{app:operator-suite}

An \emph{operator instance} fixes a primitive and its parameters (Table~\ref{tab:operator-families}). For example, addition modulo 23 on inputs from $0$ to $22$ and from $0$ to $91$ gives two instances spanning one and four periods, respectively.

\begingroup
\setlength{\intextsep}{6pt}
\captionsetup[table]{skip=5pt}
\begin{table}[H]
\centering
\caption{The 143 operator instances and the 93 shared core instances by primitive family.}
\label{tab:operator-families}
\footnotesize
\setlength{\tabcolsep}{3pt}
\renewcommand{\arraystretch}{1.10}
\begin{tabular*}{\linewidth}{@{\extracolsep{\fill}}lrrll@{}}
\toprule
Family & Full & Core & Representative operations & Parameters varied \\
\midrule
F1\enspace Addressing and retrieval & 8 & 6 & Dictionary, list and grid lookup & Rows, key width, grid size \\
F2\enspace Comparison and selection & 16 & 7 & Comparison, parity, max, median & Digits, gap, list length \\
F3\enspace Digit and bit operations & 21 & 17 & XOR, AND, bit count, decimal shift & Bit width, notation, arity \\
F4\enspace Additive and linear & 62 & 37 & Addition, subtraction, remainder & Carry, range, modulus \\
F5\enspace Products and polynomials & 36 & 26 & Products, modular powers, quadratics & Digits, degree, modulus \\
\bottomrule
\end{tabular*}
\end{table}

The five strata are \emph{Lookup \& Cmp} (24) and \emph{Shortcuts} (9) at L2, \emph{Routine Arithmetic} (L3, 21), \emph{Hard Arithmetic \& Bitwise} (L4, 69) and \emph{L5 Frontier} (20). The core draws 13, 9, 11, 40 and 20 instances from these strata. All 37 models complete three arms on the 73 base instances in the core and two on all 20 L5 instances.

\subsection{Four-Gate Classification Protocol and Hygiene Rules}
\label{app:four-gates}

We measure $F$ alone ($S$), lookup-then-op ($L$) and op-then-lookup ($R$), with accuracies $p_S,p_L,p_R$ (Table~\ref{tab:classification-gates}). Both orders use a 20-row table. All models take $S$ and $L$ on L5, with $R$ required when both pass.

\begin{table}[H]
\centering
\caption{Four gates for each model--operator pair. Blocked-A and Early-A are the two subclasses of Class~A.}
\label{tab:classification-gates}
\footnotesize
\setlength{\tabcolsep}{5pt}
\renewcommand{\arraystretch}{1.08}
\begin{tabularx}{\linewidth}{@{}l l >{\raggedright\arraybackslash}X@{}}
\toprule
Gate & Items per arm & Decision \\
\midrule
1\enspace Single Execution & 10 & Assign Class~T if $p_S<50\%$. Scores of 50\%--70\% mark the A/T boundary. Advance at $8/10$ or higher. \\
\addlinespace[2pt]
2\enspace Wide/Narrow Reversal Test & \makecell[tl]{10 wide\\10 or 30 narrow} & Both orders must reach 80\% to advance. If only $L$ passes after any required review, assign Blocked-A. \\
\addlinespace[2pt]
3\enspace Table-Free Verification & 30 & F1 and F2 are exempt and enter Class~E. F3--F5 require $\geq 24/30$. Failures are Blocked-A. Verified L2 cases enter Class~E. \\
\addlinespace[2pt]
4\enspace Re-execution & 10 & Test verified L3--L5 candidates on $K=F\to L_{10}\to F$. Assign Class~E for $\geq 8/10$ and Early-A otherwise. \\
\bottomrule
\end{tabularx}
\end{table}

Dictionary lookup (F1.1) and L5 use wide scores only. Otherwise, we retest a failed $L$ with ten rows and repeat $R$ if it also failed. When $L$ passes, we retest $R$ only at $5$--$7$ hits. Narrow scores replace wide scores. We use 30 items unless the first ten responses all comply and either all ten or at most two are correct. A persistent $L$ failure marks the E/A boundary. We instead assign Blocked-A if both arms were retested and the lower $R$ score is below 50\% and trails the higher $L$ score by at least 30 percentage points.

Gate~3 asks for \texttt{int(x > limit)} with 15 items per answer. For the 123 base instances, $\mathrm{limit}\in\{x,x-1\}$ for the true result $x$. This rejects 96 of 767 candidates (12.5\%). All 540 verified L3 and L4 cases require exact re-execution after selecting one of ten rows, yielding 428 Class~E and 112 Early-A cases. L5 uses equal numbers of random odd and even offsets and rejects 3 of 21 candidates (99/788 overall). On each instance, baselines using parity, the last digit, the original input comparison, its inverse or a median split of thresholds all score at most 60\%.

Each Python prompt includes two demonstrations with isolated four-row tables for lookup. We require direct answers without chain of thought, check local templates and \texttt{Answer:} tokenization, and verify zero reasoning tokens where reported. We score only the first response. Visible reasoning, a positive reasoning-token count, an empty answer or a format error yields zero credit. We disable prefix caching wherever possible. Only \texttt{MiniMax-M3} reports cache hits, all provider-enforced (1,961 of 103,600 core responses).

For the 50 non-core instances, we apply monotonic adaptive stopping separately to each difficulty ladder within a template. After Class~A we test only $S$, stopping at $p_S\leq p_{\mathrm{chance}}+0.05$ or after two consecutive Class~T results. Anchors and controls are always evaluated independently.

\clearpage
\subsection{Model Roster and Three-Axis 1PL Calibration}
\label{app:three-axis-calibration}

Raw mean accuracy compresses differences among frontier models that saturate the core suite and is distorted when models are tested on unequal subsets of harder operators. We therefore place all 37 models on shared log-odds (Rasch/Elo-style) scales using a one-parameter logistic (1PL) item-response model (Table~\ref{tab:protocol-models}). The architecture fit uses the 29 open-weight models (22 non-looped and seven looped) and holds out \texttt{Qwen4-Max}; seven closed-weight GPT models complete the main panel. Models evaluated under separate protocols in Appendix~\ref{app:frontier-notes} (such as \texttt{Fable 5.2}) are projected onto the exact same scales by holding the 37-model item difficulties fixed and estimating only the single-model ability parameters, leaving the main calibration unchanged.

For ability $t$ and difficulty $d$, the 1PL model predicts $p(t,d)=(1+\exp(d-t))^{-1}$. We minimize the binomial negative log likelihood plus mild quadratic regularization $\sum_i t_i^2/8+\sum_j d_j^2/32$ (which keeps extreme 0/10 and 10/10 cells finite) before centering. For \emph{single execution}, we fit one ability $\mathrm{AT}=Y_S$ jointly across all 186 core cells ($S,L$ on 93 instances; cell-level $R^2=0.951$, median within-model mid-range Spearman $\rho=0.857$) and center the mean difficulty of the 146 cells from the 73 base instances to zero. The $S$ arm supplies $d_S$; for the remaining 50 instances, we estimate $d_S$ from observed $S$ counts at fixed $\mathrm{AT}$. For \emph{transfer}, paired $L$ and $R$ rows receive separate abilities $\theta_L$ and $Y_R$ per model while sharing 73 zero-mean operator difficulties.

For \emph{re-execution}, we want an equivalent ability $\theta_2^{\mathrm{eq}}$ directly comparable to $\mathrm{AT}$ on the same scale despite conditional measurement of L4 operators. Because two independent single-step invocations at ability $\theta$ succeed with probability $p(\theta,d_S)^2$, matching observed $K$ accuracy $q_{K,j}$ (first ten items per instance) to $p(\theta_2^{\mathrm{eq}},d_{S,j})^2$ anchors $\theta_2^{\mathrm{eq}}$ to the single-execution axis---giving the diagonal $\theta_2^{\mathrm{eq}}=\mathrm{AT}$ in Figure~\ref{fig:axis-dissociation}b its exact interpretation as the zero-interference two-step ceiling. To prevent models tested on more L4 operators from being pulled down relative to models tested only on L3, we bin each model's measured subset $J$ of the 90-operator pool by $b_j=\lfloor d_{S,j}/1.5\rfloor$ and weight all $B$ occupied bins equally (with bin size $n_b$):
\[
  w_j=\frac{1}{B\,n_{b_j}}, \qquad
  \sum_{j\in J} w_j\,p\bigl(\theta_2^{\mathrm{eq}},d_{S,j}\bigr)^2
  =\sum_{j\in J} w_j\,q_{K,j}.
\]

\begin{table}[p]
\centering
\caption{Models in order of increasing $\mathrm{AT}$. Scale is the reported parameter count. A dash denotes an unreported scale. For GLM-5.1 and GLM-5.2 the 30-model regressions use configuration-derived $N_{\mathrm{geo}}$ of 172.02B and 170.80B, respectively. A bullet ($\bullet$) marks open-weight looped models. $n_K$ counts measured instances in the 90-operator pool.}
\label{tab:protocol-models}
\footnotesize
\setlength{\tabcolsep}{3pt}
\begin{tabular*}{\linewidth}{@{\extracolsep{\fill}}llrlrrrr@{}}
\toprule
Model & Family & Scale & Type & $\mathrm{AT}$ & $Y_R$ & $\theta_2^{\mathrm{eq}}$ & $n_K$ \\
\midrule
Loopie-6B-A0.6B                       & Loopie    &    6B & MoE\,$\bullet$   & $-0.881$ & $-4.290$ & $-5.995$ & 21 \\
Nanbeige4.2-3B                        & Nanbeige  &    3B & Dense\,$\bullet$ &  $0.157$ & $-2.325$ & $-5.451$ & 21 \\
Loopie-20B-A2B                        & Loopie    &   20B & MoE\,$\bullet$   &  $0.382$ & $-3.153$ & $-5.211$ & 21 \\
Qwen3.5-4B                            & Qwen      &    4B & Dense            &  $0.662$ & $-2.244$ & $-5.346$ & 21 \\
NVIDIA Nemotron Labs Dory1.0-4B BF16  & Dory      &    4B & Dense\,$\bullet$ &  $0.938$ & $-2.658$ & $-6.103$ & 21 \\
SenseNova-Loop-9B                     & SenseNova &    9B & Dense\,$\bullet$ &  $1.146$ & $-1.900$ & $-5.361$ & 21 \\
\addlinespace[2pt]
Qwen3.5-9B                            & Qwen      &    9B & Dense            &  $1.311$ & $-2.311$ & $-5.550$ & 21 \\
TML-d24-varloop-research              & TML       & 26.4B & MoE\,$\bullet$   &  $1.970$ & $-1.541$ & $-4.476$ & 21 \\
Qwen3.5-122B-A10B                     & Qwen      &  122B & MoE              &  $2.383$ & $-1.734$ & $-4.565$ & 21 \\
Inkling 2 Mini                        & TML       & 26.4B & MoE\,$\bullet$   &  $2.430$ & $-1.400$ & $-4.747$ & 21 \\
Sage-A1.5                             & Sage      &   35B & MoE              &  $2.802$ & $-1.575$ & $-3.950$ & 21 \\
Qwen3.6-35B-A3B                       & Qwen      &   35B & MoE              &  $2.937$ & $-1.687$ & $-4.282$ & 21 \\
\addlinespace[2pt]
Qwen3.8-27B                           & Qwen      &   27B & Dense            &  $3.088$ & $-1.530$ & $-3.968$ & 21 \\
Gemma 4 26B A4B IT                    & Gemma     & 25.2B & MoE              &  $3.394$ & $-1.432$ & $-4.553$ & 21 \\
Qwen3.8-Flash                         & Qwen      &  125B & MoE              &  $3.683$ & $-1.060$ & $-3.466$ & 21 \\
Kimi K2.6                             & Kimi      &    1T & MoE              &  $3.846$ & $-1.368$ & $-4.090$ & 21 \\
Qwen4-35B-A3B                         & Qwen      &   35B & MoE              &  $3.922$ & $-1.851$ & $-4.457$ & 21 \\
Qwen3.5-397B-A17B                     & Qwen      &  397B & MoE              &  $4.117$ & $-1.181$ & $-3.639$ & 21 \\
\addlinespace[2pt]
GLM-5.1                               & GLM       &   --- & MoE              &  $4.144$ & $-1.222$ & $-3.909$ & 21 \\
GLM-5                                 & GLM       &  744B & MoE              &  $4.197$ & $-1.263$ & $-3.677$ & 21 \\
Kimi K2.5                             & Kimi      &    1T & MoE              &  $4.304$ & $-1.284$ & $-3.771$ & 21 \\
Gemma 4 31B IT                        & Gemma     & 30.7B & Dense            &  $4.536$ & $-0.806$ & $-3.378$ & 21 \\
GLM-5.2                               & GLM       &   --- & MoE              &  $4.619$ & $-1.191$ & $-3.707$ & 21 \\
MiniMax-M3                            & MiniMax   &  428B & MoE              &  $4.647$ & $-1.687$ & $-4.398$ & 21 \\
\addlinespace[2pt]
Intern-S2-397B                        & Intern    &  397B & MoE              &  $4.759$ & $-0.777$ & $-3.005$ & 22 \\
Tencent Hy4                           & Hy        &  770B & MoE              &  $5.580$ &  $0.203$ & $-1.765$ & 22 \\
Kimi K3                               & Kimi      &  2.8T & MoE              &  $5.799$ &  $3.851$ &  $0.965$ & 55 \\
DeepSeek-V4.1-Flash                   & DeepSeek  &  552B & MoE              &  $5.857$ &  $1.688$ & $-3.589$ & 23 \\
GPT-5.4                               & GPT       &   --- & ---              &  $6.445$ &  $0.317$ & $-1.139$ & 21 \\
DeepSeek-V4-Pro                       & DeepSeek  &  1.6T & MoE              &  $6.680$ &  $0.025$ & $-3.140$ & 23 \\
\addlinespace[2pt]
GPT-5.6-Sol                           & GPT       &   --- & ---              &  $7.001$ &  $2.433$ &  $2.658$ & 38 \\
Qwen4-Max                             & Qwen      &  2.4T & MoE              &  $7.118$ &  $1.633$ & $-0.005$ & 36 \\
GPT-6-Sol                             & GPT       &   --- & ---              &  $7.570$ &  $3.477$ &  $2.799$ & 90 \\
GPT-6.2-Sol                           & GPT       &   --- & ---              &  $9.799$ &  $5.736$ &  $6.442$ & 90 \\
GPT-6.1-Sol                           & GPT       &   --- & ---              & $10.610$ &  $5.137$ &  $7.059$ & 90 \\
GPT-6-Astra                           & GPT       &   --- & ---              & $10.924$ &  $5.790$ &  $7.886$ & 90 \\
GPT-6.2-Astra                         & GPT       &   --- & ---              & $11.227$ &  $7.050$ &  $9.497$ & 90 \\
\bottomrule
\end{tabular*}
\end{table}
\endgroup

\subsection{Natural-Language Periodic-Table Transfer Control}
\label{app:nl-control}

To confirm that our transfer axis $Y_R$ is not an artifact of Python dictionary prompts, we cross-check ten models from our panel on an English periodic-table control~\citep{jiang2026reversalblocking} pairing three arithmetic operations---carry addition, two-digit subtraction, and multiplication modulo~23 (12 items each, 36 per condition)---with chemical-element retrieval across atomic numbers 1--36. All ten models score $36/36$ on element name $\leftrightarrow$ atomic number in both directions. In retrieval-first prompts, the model maps an element name to its atomic number and then computes the arithmetic; in retrieval-last prompts, it computes the arithmetic first and uses the result to name the corresponding element, tested both from parametric memory and with an in-context periodic table (Table~\ref{tab:nl-transfer-control}). Pooling the 36 retrieval-last items per model yields strong linear correlation with our synthetic Python transfer score $Y_R$: Pearson $r = 0.952$ with an in-context table and $r = 0.854$ from parametric memory (and $r = 0.901$ / $0.757$ across the 30 individual model--operation cells against V5 code op-then-lookup).

\begin{table}[H]
\centering
\caption{Natural-language periodic-table transfer control across ten models (36 items per column: 12 each for carry addition, two-digit subtraction, and multiplication modulo~23), ordered by synthetic transfer ability $Y_R$ from Table~\ref{tab:protocol-models}. S = arithmetic alone, F = element retrieval first, Mem = retrieval last from parametric memory, Table = retrieval last with an in-context table.}
\label{tab:nl-transfer-control}
\footnotesize
\setlength{\tabcolsep}{4pt}
\begin{tabular*}{\linewidth}{@{\extracolsep{\fill}}lrrrrr@{}}
\toprule
Model & Synthetic $Y_R$ & Arith.\ alone (S) & Retrieval first (F) & Retrieval last (Mem) & Retrieval last (Table) \\
\midrule
\texttt{Qwen3.5-122B-A10B} & $-1.734$ & 25 / 36 & 15 / 36 &  1 / 36 &  0 / 36 \\
\texttt{MiniMax-M3}        & $-1.687$ & 31 / 36 & 14 / 36 &  1 / 36 &  2 / 36 \\
\texttt{GLM-5.2}           & $-1.191$ & 28 / 36 & 14 / 36 &  3 / 36 &  3 / 36 \\
\texttt{Qwen3.5-397B-A17B} & $-1.181$ & 29 / 36 & 24 / 36 &  4 / 36 &  8 / 36 \\
\texttt{Qwen3.8-Flash}     & $-1.060$ & 24 / 36 & 17 / 36 &  0 / 36 &  1 / 36 \\
\texttt{DeepSeek-V4-Pro}   & $+0.025$ & 32 / 36 & 25 / 36 & 15 / 36 & 15 / 36 \\
\texttt{Qwen4-Max}         & $+1.633$ & 35 / 36 & 29 / 36 &  8 / 36 & 14 / 36 \\
\texttt{DeepSeek-V4.1-Flash}& $+1.688$& 34 / 36 & 24 / 36 &  4 / 36 & 19 / 36 \\
\texttt{GPT-6-Sol}         & $+3.477$ & 36 / 36 & 36 / 36 & 30 / 36 & 32 / 36 \\
\texttt{Kimi K3}           & $+3.851$ & 36 / 36 & 30 / 36 & 26 / 36 & 26 / 36 \\
\bottomrule
\end{tabular*}
\end{table}

\subsection{Spectrum Visualization Conventions}
\label{app:spectrum-conventions}

\begin{figure}[p]
  \centering
  \includegraphics[width=\linewidth]{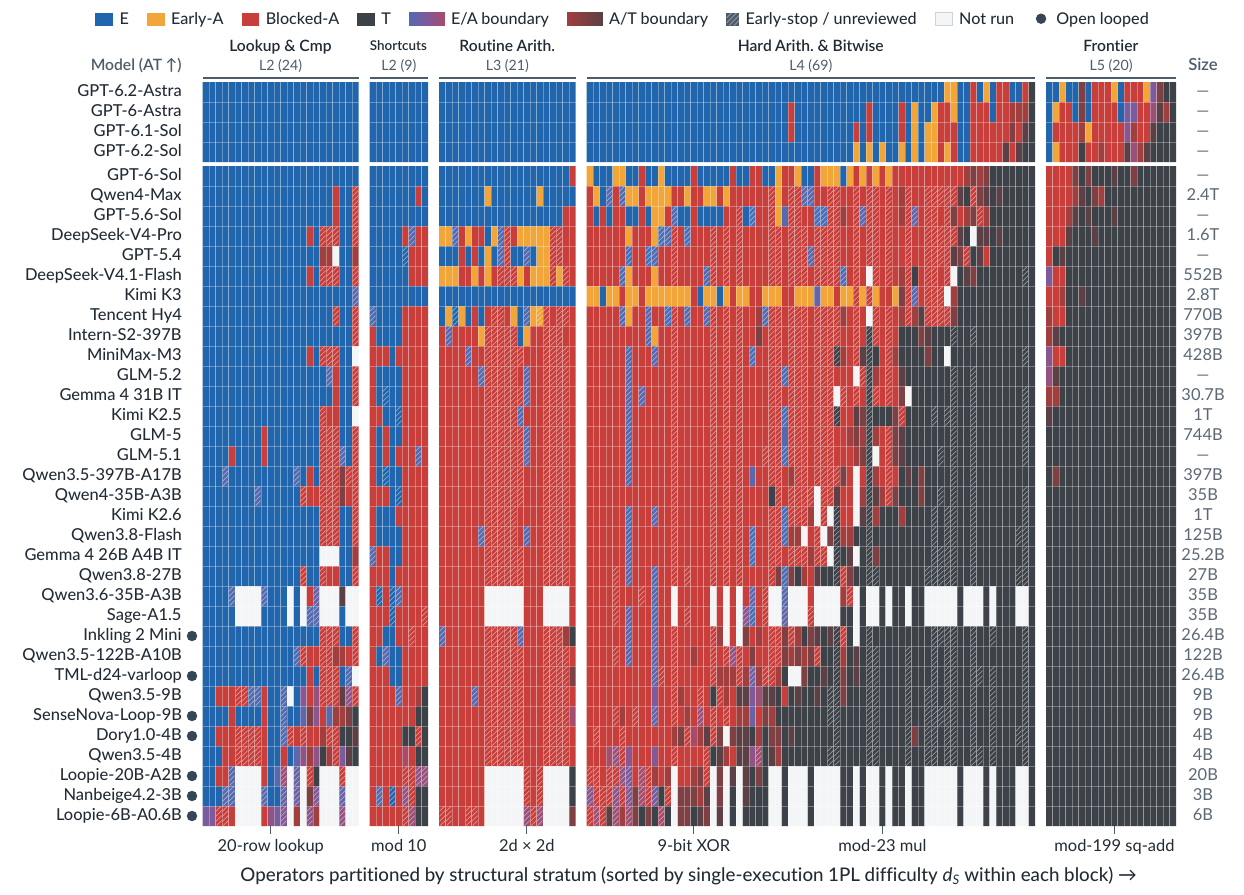}
  \caption{\textbf{Full 143-operator E/A/T spectrum across 37 models.} Same layout as Figure~\ref{fig:eat-spectrum}. Hatched cells show unreviewed wide-table results or monotonic early-stop truncations. Light gray cells mark non-core operators not run on the five Core-93-only models.}
  \label{fig:app-eat-full143}
\end{figure}

Figures~\ref{fig:eat-spectrum} and~\ref{fig:app-eat-full143} order models from bottom to top by increasing $\mathrm{AT}$ and operators from left to right by increasing $d_S$ within each stratum. Formal classes use solid fills: blue for Class~E, amber for Early-A, brick red for Blocked-A, and charcoal for Class~T. Boundary cells interpolate linearly in sRGB: along the A/T boundary ($0.5\leq p_S\leq0.7$), the brick-red fraction in charcoal is $0.22+2.5(p_S-0.5)$; along the E/A boundary, the mean of available wide-arm accuracies $p_L$ and $p_R$ runs from plum at $0$ through violet at $0.4$ to blue-violet at $0.8$ (clipped above $0.8$). Both figures display final four-gate outcomes for all 21 L5 candidates (three fail table-free verification, six qualify as Early-A, and twelve reach Class~E: one each on \texttt{GPT-6.1-Sol} and \texttt{GPT-6.2-Sol}, four on \texttt{GPT-6-Astra}, and six on \texttt{GPT-6.2-Astra}).

Table~\ref{tab:spectrum-cells} summarizes the cell accounting across Core~93 and Full~143. Fine diagonal hatching marks cells with wide-table evidence that lack a narrow retest or verification step (colored brick red when $p_R<0.5$ and $p_L-p_R\geq0.3$, by the E/A gradient otherwise, or by the observed $K$ / stratum fallback when only verification is missing), as well as Full~143 cells truncated by monotonic early stopping (red after Class~A, charcoal after Class~T). Light gray marks cells not run. Fitting two cuts per model along the global $d_S$ order, with both A subclasses pooled, matches 3,314/3,771 formal assignments (87.9\%). Only formal assignments enter the class statistics reported in Section~\ref{sec:shared-axis}.

\begin{table}[H]
\centering
\caption{Cell-level accounting for the Core~93 (Figure~\ref{fig:eat-spectrum}) and Full~143 (Figure~\ref{fig:app-eat-full143}) spectra across 37 models. Boundary A/T cells in Full~143 include 64 with $S$ measured and composition arms omitted; \emph{Not run} comprises 250 non-core cells on the five Core-93-only models plus 34 cells lacking composition scores and a stopping decision.}
\label{tab:spectrum-cells}
\footnotesize
\setlength{\tabcolsep}{4pt}
\begin{tabular*}{\linewidth}{@{\extracolsep{\fill}}lrrrrrr@{}}
\toprule
Panel & Total cells & Formal class & Boundary (A/T \,/\, E/A) & Hatched unreviewed & Early-stopped & Not run \\
\midrule
Core~93  & 3,441 & 3,040 & 195 (162 \,/\, 33) & 206 (178 retest, 28 verif.) & 0 & 0 \\
Full~143 & 5,291 & 3,771 & 279 (241 \,/\, 38) & 223 & 734 (583 A, 151 T) & 284 \\
\bottomrule
\end{tabular*}
\end{table}

\clearpage
\section{Architectural Regressions and Inverse Behavioral Scale Extrapolations}
\label{app:scaling}

\begingroup
\setlength{\intextsep}{6pt}
\captionsetup[table]{skip=5pt}
\captionsetup[figure]{skip=5pt}
\renewcommand{\arraystretch}{1.10}

\subsection{Forward Architectural Regression}
\label{app:forward-reg}

We encode geometric scale, residual-stream multiplicity and attention mix in Section~\ref{sec:single-and-transfer} as
\[
 N_{\mathrm{geo}}=\sqrt{(N_{\mathrm{total}}+N_{\mathrm{table}})N_{\mathrm{active}}},\qquad
 H=1+0.3(h_{\mathrm{eff}}-1),\qquad
 Q=q_{\mathrm{direct}}+0.5\,q_{\mathrm{linear}}.
\]
We count backbone parameters (total $N_{\mathrm{total}}$, active $N_{\mathrm{active}}$) and external embedding table parameters ($N_{\mathrm{table}}$) in billions (B). Across physical layers, $h_{\mathrm{eff}}$ is the mean number of residual streams, and $q_{\mathrm{direct}}$ and $q_{\mathrm{linear}}$ are the fractions with direct (full, sliding-window or sparse) and linear attention.

On 29 open-weight models from 14 families, we center the log features and minimize the sum of squared errors plus a ridge penalty $\lambda\lVert\beta\rVert_2^2$ on the slopes ($\lambda=0.5$). Restoring the unpenalized intercept on the shared 37-model calibration (Appendix~\ref{app:three-axis-calibration}) gives
\[
 \widehat{\mathrm{AT}}=-0.317+0.986\ln N_{\mathrm{geo}}+1.393\ln H-0.250\ln Q.
\]
We split by family in five-fold and leave-one-family-out (LOFO) validation. In each fold we refit 1PL item difficulties on training families alone and fix them for held-out models. Table~\ref{tab:forward-reg} pools predictions for Single Execution ($\mathrm{AT}$), Transfer ($Y_R$) and the lookup-order difference ($Y_{\Delta R}=Y_R-\theta_L$). Figure~\ref{fig:app-c-scaling}a plots LOFO $\mathrm{AT}$ and a separate prediction for \texttt{Qwen4-Max} after refitting both stages on all 29 models.

\begin{table}[H]
\centering
\caption{Ridge validation on 29 open-weight models (left) and marginal changes per doubling of $N_{\mathrm{geo}}$ on the 30 models of known scale (right). L3 accuracy covers 210 Re-execution items per model.}
\label{tab:forward-reg}
\footnotesize
\setlength{\tabcolsep}{4pt}
\begin{tabular*}{\linewidth}{@{\extracolsep{\fill}}lrrrr@{\hspace{2.5em}}lrr@{}}
\toprule
 & \multicolumn{2}{c}{5-fold} & \multicolumn{2}{c}{LOFO} & \multicolumn{3}{c@{}}{OLS on $\log_2 N_{\mathrm{geo}}$} \\
\cmidrule(lr){2-3}\cmidrule(lr){4-5}\cmidrule(l){6-8}
Target & $R^2$ & RMSE & $R^2$ & RMSE & Target & Slope & $R^2$ \\
\midrule
$\mathrm{AT}$ & 0.7082 & 1.0258 & 0.7552 & 0.9306 & $\mathrm{AT}$ & $+0.7446$ & 0.8017 \\
$Y_R$ & 0.3083 & 1.2377 & 0.3024 & 1.2251 & $Y_R$ & $+0.4686$ & 0.5497 \\
$Y_{\Delta R}$ & $-0.3474$ & 1.2151 & $-0.3180$ & 1.2068 & $\theta_2^{\mathrm{eq}}$ & $+0.5056$ & 0.6266 \\
\multicolumn{5}{@{}l@{\hspace{2.5em}}}{\texttt{Qwen4-Max} $\mathrm{AT}$\quad Observed 7.224\quad Predicted 6.755} & L3 accuracy & $+7.20$\,pp & 0.5550 \\
\bottomrule
\end{tabular*}
\parbox{\linewidth}{For $\theta_2^{\mathrm{eq}}$ on the 30 models, adding $\ln N_{\mathrm{geo}}$ to $\mathrm{AT}$ and $Y_R$ raises $R^2$ from 0.8339 to 0.8494 ($+1.55$\,pp, two-sided $p=0.114$).}
\end{table}

\begin{figure}[H]
\centering
\includegraphics[width=\linewidth]{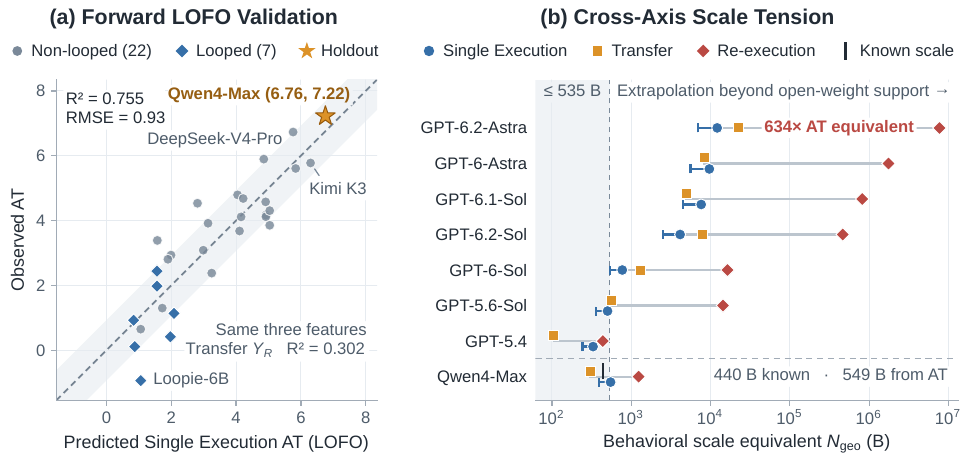}
\caption{\textbf{(a)} The band spans one LOFO RMSE on either side of $y=x$ for the 29 open-weight models. The star marks the holdout.
\textbf{(b)} Blue whiskers extend to the single-family deletion minima. \emph{Extrapolation beyond open-weight support} marks scales above the largest observed $N_{\mathrm{geo}}$ ($535\,\mathrm{B}$). Table~\ref{tab:inverse-scale} flags out-of-range scores. Behavioral equivalents do not estimate physical model sizes.}
\label{fig:app-c-scaling}
\end{figure}

\clearpage
\subsection{Behavioral Baselines and Frontier Deviations}
\label{app:frontier-deviations}

We fit the two lines in Figure~\ref{fig:axis-dissociation} by ordinary least squares (OLS), weighting the 30 models of known scale equally. Adding Transfer gives the joint Re-execution baseline in Sections~\ref{sec:selective-reexecution} and~\ref{sec:frontier-breakthrough}.
\[
\begin{alignedat}{3}
 \widehat{Y}_R &= -3.273+0.618\,\mathrm{AT}, &\qquad R^2&=0.661, &\qquad \sigma&=0.900,\\
 \widehat{\theta}_2^{\mathrm{eq}} &= -6.041+0.623\,\mathrm{AT}, & R^2&=0.658, & \sigma&=0.914,\\
 \widehat{\theta}_2^{\mathrm{eq}} &= -3.661+0.174\,\mathrm{AT}+0.727\,Y_R, & R^2&=0.834, & \sigma&=0.649.
\end{alignedat}
\]
We express each deviation as $(y-\widehat y)/\sigma$, where $\sigma$ is the residual standard deviation of the corresponding fit (28 degrees of freedom for one predictor, 27 for two).

\begin{table}[H]
\centering
\caption{GPT scores and deviations from the three baselines. The five models below the divider exceed the 30-model $\mathrm{AT}$ range $[-0.881,7.118]$.}
\label{tab:frontier-deviations}
\footnotesize
\setlength{\tabcolsep}{4pt}
\begin{tabular*}{\linewidth}{@{\extracolsep{\fill}}lrrrrrr@{}}
\toprule
 & \multicolumn{3}{c}{Observed scores} & \multicolumn{3}{c@{}}{Signed deviations in units of $\sigma$} \\
\cmidrule(lr){2-4}\cmidrule(l){5-7}
Model & $\mathrm{AT}$ & $Y_R$ & $\theta_2^{\mathrm{eq}}$ & $Y_R\mid\mathrm{AT}$ & $\theta_2^{\mathrm{eq}}\mid\mathrm{AT}$ & $\theta_2^{\mathrm{eq}}\mid\mathrm{AT},Y_R$ \\
\midrule
\texttt{GPT-5.4}       &  6.445 & 0.317 & $-1.139$ & $-0.44$ & $+0.97$ & $+1.81$ \\
\texttt{GPT-5.6-Sol}   &  7.001 & 2.433 &   2.658  & $+1.53$ & $+4.75$ & $+5.14$ \\
\midrule
\texttt{GPT-6-Sol}     &  7.570 & 3.477 &   2.799  & $+2.30$ & $+4.51$ & $+4.03$ \\
\texttt{GPT-6.1-Sol}   & 10.610 & 5.137 &   7.059  & $+2.06$ & $+7.10$ & $+7.92$ \\
\texttt{GPT-6.2-Sol}   &  9.799 & 5.736 &   6.442  & $+3.28$ & $+6.98$ & $+6.52$ \\
\texttt{GPT-6-Astra}   & 10.924 & 5.790 &   7.886  & $+2.57$ & $+7.79$ & $+8.38$ \\
\texttt{GPT-6.2-Astra} & 11.227 & 7.050 &   9.497  & $+3.76$ & $+9.35$ & $+9.37$ \\
\bottomrule
\end{tabular*}
\end{table}

\subsection{Inverse Behavioral Scale Extrapolation}
\label{app:inverse-scale}

If scale alone accounted for the frontier gains, what change in scale would each behavioral axis suggest? We regress $\ell=\ln N_{\mathrm{geo}}$ on each score separately by OLS, using the 29 open-weight models and the shared calibration of Appendix~\ref{app:three-axis-calibration}. Exponentiating each fitted value gives the behavioral equivalent in billions of parameters on that axis. The in-sample fits are
\[
\begin{alignedat}{2}
 \widehat{\ell}_{\mathrm{AT}} &= 0.944714+0.753498\,\mathrm{AT}, &\qquad R^2&=0.7830,\\
 \widehat{\ell}_{R} &= 4.408330+0.797332\,Y_R, & R^2&=0.5077,\\
 \widehat{\ell}_{2} &= 7.129408+0.918953\,\theta_2^{\mathrm{eq}}, & R^2&=0.6013.
\end{alignedat}
\]
We use Single Execution as the primary ruler, Transfer for the comparison in Appendix~\ref{app:fable-looping} and Re-execution as a two-step reference. All conversions use the unrounded scores and coefficients.

\paragraph{Validation across families.}
We repeat the fold-specific calibration in Appendix~\ref{app:forward-reg} and exponentiate the LOFO RMSE of $\ell$ to obtain a multiplicative error factor. Single Execution gives LOFO $R^2=0.7177$ and an error factor of $2.33\times$. The two-step reference gives $R^2=0.4872$ and $3.13\times$. For the descriptive Transfer conversion, we report only the in-sample $R^2$.

\paragraph{Calibration check.}
On \texttt{Qwen4-Max}---held out of all three inverse regressions---the architecture report~\citep{qwen2026maxarch} gives four residual branches and a $3{:}1$ linear-to-sparse attention mix ($h_{\mathrm{eff}}=4$, $Q=0.625$). The parameter counts give $N_{\mathrm{geo}}=\sqrt{(2400+328)\cdot71}\simeq440\,\mathrm{B}$, whereas its shared 37-model score yields $549\,\mathrm{B}$ on the primary ruler ($1.25\times$ the known scale; note that the forward holdout in Table~\ref{tab:forward-reg} calibrates item difficulties on the 29 open-weight models alone).

\paragraph{Extrapolation and sensitivity.}
Figure~\ref{fig:app-c-scaling}b compares the three conversions on a logarithmic scale. The 29 open-weight models span $\mathrm{AT}\in[-0.881,6.680]$, $Y_R\in[-4.290,3.851]$ and $\theta_2^{\mathrm{eq}}\in[-6.103,0.965]$. Consequently, \texttt{GPT-5.6-Sol} already requires score extrapolation even though its converted scale falls inside the shaded range of observed model sizes, and the last four rows of Table~\ref{tab:inverse-scale} extrapolate on all three axes.

For the deletion minimum, we hold scores fixed and refit the primary OLS line 14 times, omitting one family per fit. Omitting the Kimi family gives the smallest equivalent in all eight rows. This minimum measures only sensitivity to a single family and does not define a statistical confidence interval.

The MoE scenario in Appendices~\ref{app:sol-miracle} and~\ref{app:fable-looping} sets the active count to 10\% of the total. Under this assumption, the hypothetical total is $\sqrt{10}\,\exp(\widehat{\ell}_{\mathrm{AT}})$.

\begin{table}[H]
\centering
\caption{Behavioral scale equivalents in billions (B). The three Single Execution columns give the primary conversion, the minimum across family deletions and the total under the 10\%-active MoE scenario. The last column flags extrapolations beyond the observed range of each score.}
\label{tab:inverse-scale}
\footnotesize
\setlength{\tabcolsep}{3pt}
\renewcommand{\arraystretch}{1.22}
\begin{tabular*}{\linewidth}{@{\extracolsep{\fill}}lrrrrrl@{}}
\toprule
 & \multicolumn{3}{c}{Single Execution ($\mathrm{AT}$)} & Transfer & Re-execution & \\
\cmidrule(lr){2-4}\cmidrule(lr){5-5}\cmidrule(lr){6-6}
Model & Primary & Deletion min. & 10\% MoE & $Y_R$ & $\theta_2^{\mathrm{eq}}$ ref. & Outside range \\
\midrule
\texttt{Qwen4-Max}     &    549 &   389 &  1,737 &    302 &     1,243 & $\mathrm{AT}$ \\
\midrule
\texttt{GPT-5.4}       &    331 &   243 &  1,046 &    106 &       438 & None \\
\texttt{GPT-5.6-Sol}   &    503 &   359 &  1,590 &    572 &    14,358 & $\mathrm{AT},\theta_2^{\mathrm{eq}}$ \\
\texttt{GPT-6-Sol}     &    772 &   534 &  2,441 &  1,313 &    16,349 & $\mathrm{AT},\theta_2^{\mathrm{eq}}$ \\
\texttt{GPT-6.1-Sol}   &  7,625 & 4,486 & 24,112 &  4,935 &   819,192 & All three \\
\texttt{GPT-6.2-Sol}   &  4,138 & 2,543 & 13,086 &  7,960 &   464,904 & All three \\
\texttt{GPT-6-Astra}   &  9,660 & 5,589 & 30,547 &  8,306 & 1,752,175 & All three \\
\texttt{GPT-6.2-Astra} & 12,137 & 6,910 & 38,381 & 22,691 & 7,698,986 & All three \\
\bottomrule
\end{tabular*}
\end{table}

Across the seven-day update from \texttt{GPT-6-Sol} to \texttt{GPT-6.1-Sol}, equivalent scale jumps by $9.88\times$ on Single Execution, $3.76\times$ on Transfer, and $50.1\times$ on Re-execution, alongside the large joint Re-execution deviation in Table~\ref{tab:frontier-deviations}. That wide spread across axes highlights why scale alone struggles to explain all three gains; these behavioral equivalents are diagnostic yardsticks, not estimates of closed-weight parameter counts.

\subsection{Stability Across Post-Training and Lineage Updates}
\label{app:lineage-invariance}

Intensive post-training on a fixed backbone can transform performance on complex reasoning benchmarks without shifting the single-forward-pass E/A/T boundary. For example, \texttt{Sage-A1.5}, built on \texttt{Qwen3.6} and \texttt{Agents-A1}~\citep{qwen2026q36,bai2026agents} via multi-domain SFT, RL, and multi-teacher distillation~\citep{lou2026sage}, lifts FrontierScience-Research~\citep{wang2026frontierscience} from 2.9 to 48.3 over \texttt{Qwen3.6-35B-A3B}~\citep{internscience2026sagecard}, yet changes not a single class across all 52 jointly classified operators. Table~\ref{tab:lineage-invariance} summarizes all six shared-backbone, shared-checkpoint, or direct version lineages evaluated across continued pretraining, large-scale RL, and fixed- versus variable-depth looping.

\begin{table}[H]
\centering
\footnotesize
\setlength{\tabcolsep}{4.5pt}
\caption{\textbf{Stability of E/A/T classifications across post-training, continued training, and lineage updates.} Across six groups sharing a base checkpoint, backbone architecture, or direct version lineage~\citep{zai2026glm52,deepseek2026updates,moonshot2026k25,moonshot2026k26,qwen2026q35,internlm2026s2,lou2026sage,tml2026inkling,tml2026varloop}, base-suite (L2--L4) classifications agree on 94.0\%--100.0\% of jointly classified operators, and hard arithmetic (L4) agrees on 96.8\%--100.0\% (zero changes in five of six groups).}
\label{tab:lineage-invariance}
\begin{tabular}{@{}llrr@{}}
\toprule
Model Lineage / Pair & Training / Architectural Difference & Base (L2--L4) & Hard (L4) \\
\midrule
\texttt{GLM-5} $\to$ \texttt{5.1} $\to$ \texttt{5.2} & Mid-training, IndexShare, agentic RL & 74/78 (94.9\%) & 42/42 (100.0\%) \\
\texttt{DeepSeek-V4.1-Flash} (1017 $\to$ 1214)$^\dagger$ & API checkpoint update & 109/116 (94.0\%) & 60/62 (96.8\%) \\
\texttt{Kimi K2.5} $\to$ \texttt{K2.6} & Same 1T architecture iteration & 79/80 (98.8\%) & 41/41 (100.0\%) \\
\texttt{Qwen3.5-397B} $\to$ \texttt{Intern-S2-397B} & Shared 397B arch.; VLM pretrain + RL & 75/76 (98.7\%) & 42/42 (100.0\%) \\
\texttt{Qwen3.6-35B} $\to$ \texttt{Sage-A1.5} & Multi-domain SFT, RL, distillation & 52/52 (100.0\%) & 28/28 (100.0\%) \\
\texttt{Inkling 2 Mini} $\to$ \texttt{TML-d24-varloop} & Shared 26.4B loop; fixed vs.\ variable & 65/68 (95.6\%) & 32/32 (100.0\%) \\
\bottomrule
\end{tabular}
\vspace{2pt}
\parbox{\linewidth}{\footnotesize $^\dagger$Aligned under the identical adaptive evaluation protocol between the archived 1017 and 1214 checkpoints.}
\end{table}
\endgroup

\clearpage
\section{White-Box Tests of Circuit Reuse in Looped Models}
\label{app:loop-whitebox}

A looped model can compute an arithmetic answer on every pass and still fail to feed it into a downstream table lookup. Here we present the full white-box audits behind Sections~\ref{sec:loop-scope-timing}--\ref{sec:three-conditions}, testing where exact arithmetic forms, whether it survives loop re-entry, and whether a later pass can actually read it.

\begingroup
\setlength{\intextsep}{7pt}
\captionsetup[table]{skip=5pt}
\captionsetup[figure]{skip=5pt}
\renewcommand{\arraystretch}{1.10}

\begin{figure}[H]
\centering
\includegraphics[width=\linewidth]{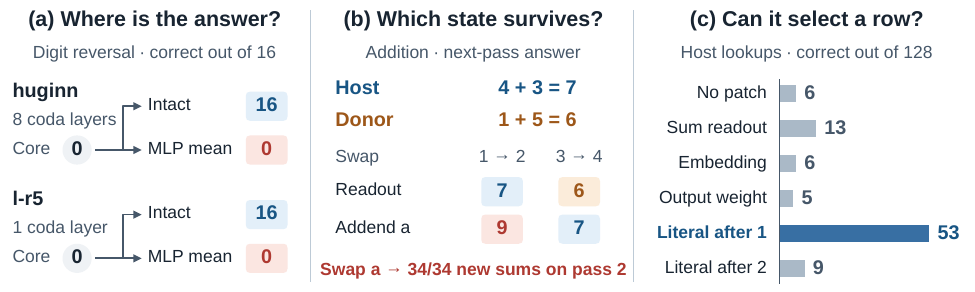}
\caption{\textbf{Three white-box tests of circuit reuse.} \textbf{(a)} Holding the recurrent core fixed and replacing the coda's MLP updates with the cross-item mean collapses digit reversal in both eight-layer (\texttt{huginn}) and single-layer (\texttt{l-r5}) codas. \textbf{(b)} On \texttt{Ouro-1.4B-Thinking}, swapping the second addend at the Pass~$1\to2$ boundary yields the crossed sum $4+5=9$ on Pass~2 (recomputation), whereas swapping it before Pass~4 leaves the original $7$ intact. \textbf{(c)} Replacing a single state at the lookup variable \texttt{x} in \texttt{str(x)} and scoring Pass-4 lookup: a literal digit from a different table rescues retrieval after Pass~1, whereas a correct Pass-1 sum readout or a delayed Pass-2 literal does not.}
\label{fig:app-d-whitebox}
\end{figure}

\subsection{Can a Single Coda Layer Keep Arithmetic Outside the Loop?}
\label{app:ifm-whitebox}

If an eight-layer coda lets exact arithmetic escape outside the recurrent core, can shrinking the coda to a single layer close that exit? We audit ten checkpoints from \emph{Towards Looped Models Done Right}, Parts~I and~II~\citep{huang2026looped1,huang2026looped2}, spanning thick-coda loops (\texttt{8/12/8}), single-layer-coda loops (\texttt{1/2/1}), full loops (\texttt{0/28/0}), and matched dense baselines (Table~\ref{tab:app-ifm-models}). The \texttt{1/2/1} models concentrate capacity in four physical layers. At 0.82B and 2.49B, their hidden and FFN widths are respectively twice and four times those of the 1.50B \texttt{8/12/8} models.

\begin{table}[H]
\centering
\caption{Default-depth runs across ten checkpoints from \citet{huang2026looped1,huang2026looped2}: thick-coda loops (\texttt{huginn}, \texttt{middle}), wide single-coda loops (\texttt{l-*} at 2.49B, \texttt{m-*} at 0.82B), full loops (\texttt{ouro}, \texttt{ouro-raw}---the 28-layer full-loop checkpoints from this suite, distinct from ByteDance's 24-layer \texttt{Ouro-1.4B-Thinking} in Appendix~\ref{app:ouro-whitebox}), and dense baselines (\texttt{d28}, \texttt{d112}). Layout counts physical prelude/core/coda layers; Depth counts total layer applications. S, LA, and AL count correct answers out of 400 across eight operators.}
\label{tab:app-ifm-models}
\footnotesize
\setlength{\tabcolsep}{3pt}
\begin{tabular*}{\linewidth}{@{\extracolsep{\fill}}lrc rrrr rrr@{}}
\toprule
 & & & \multicolumn{2}{c}{Layer width} & \multicolumn{2}{c}{Execution} & \multicolumn{3}{c@{}}{Correct / 400} \\
\cmidrule(lr){4-5}\cmidrule(lr){6-7}\cmidrule(l){8-10}
Checkpoint & Params (B) & Layout & Hidden & MLP & $R$ & Depth & S & LA & AL \\
\midrule
\texttt{huginn} & 1.50 & 8/12/8 & 1,536 & 4,352 & 8 & 112 & 280 & 171 & 96 \\
\texttt{middle} & 1.50 & 8/12/8 & 1,536 & 4,352 & 8 & 112 & 277 & 181 & 98 \\
\midrule
\texttt{l-r5} & 2.49 & 1/2/1 & 6,144 & 17,408 & 5 & 12 & 276 & 120 & 107 \\
\texttt{l-pln5} & 2.49 & 1/2/1 & 6,144 & 17,408 & 5 & 12 & 268 & 101 & 104 \\
\texttt{m-ortho} & 0.82 & 1/2/1 & 3,072 & 8,704 & 5 & 12 & 166 & 68 & 79 \\
\texttt{m-pln5} & 0.82 & 1/2/1 & 3,072 & 8,704 & 5 & 12 & 174 & 39 & 93 \\
\midrule
\texttt{ouro} & 1.50 & 0/28/0 & 1,536 & 4,352 & 4 & 112 & 273 & 189 & 92 \\
\texttt{ouro-raw} & 1.50 & 0/28/0 & 1,536 & 4,352 & 4 & 112 & 278 & 166 & 86 \\
\midrule
\texttt{d28} & 1.50 & 28 dense & 1,536 & 4,352 & 1 & 28 & 210 & 93 & 107 \\
\texttt{d112} & 3.68 & 112 dense & 1,536 & 4,352 & 1 & 112 & 294 & 173 & 105 \\
\bottomrule
\end{tabular*}
\end{table}

\paragraph{Reversal blocking survives every layout.}
We evaluate all ten models on eight operators (maximum of four, parity, digit reversal, two-digit carry addition, four-bit XOR, addition and multiplication modulo~23, and table lookup; 50 single items and 50 matched LA/AL pairs per operator, three demonstrations, greedy decoding) across multiple pass counts ($50{,}400$ generations in total). At default depth, placing lookup after carry addition still drops accuracy by 34--54 percentage points across thick-coda and full-loop models. LA to AL hits out of 50 are $33\to9$ (\texttt{huginn}), $38\to11$ (\texttt{middle}), $37\to11$ (\texttt{ouro}) and $25\to8$ (\texttt{ouro-raw}). Nor can the full loop simply extrapolate by adding passes: doubling \texttt{ouro} from four to eight passes breaks generation itself, sending unparseable outputs from $0\%$ to $88.9\%$.

\paragraph{Even a single coda layer swallows exact arithmetic.}
To measure how much work happens outside the loop, we first read the model's own output head right at core exit on single-token integer answers, and then hold the core completely fixed while replacing the coda's MLP or attention updates at the readout position with the mean (or a cyclic swap) across other items (Table~\ref{tab:app-ifm-coda}). At default depth, digit reversal rises from 0/16 at core exit to 14--16/16 after the coda, and carry addition from 0--5/16 to 13--16/16. Mean-ablating coda MLPs reduces both to 0--1/16, even with a single wide coda layer (Figure~\ref{fig:app-d-whitebox}a). Digit reversal also relies on coda attention.

\begin{table}[H]
\centering
\caption{Coda ablations with the recurrent core held fixed (16 matched items per operator, fixed seed). At the readout position in each coda layer, we substitute the mean update of the other 15 items or swap cyclically. Hits are out of 16; margin drops report the decrease in correct-minus-alternative logit margin under mean replacement (95\% bootstrap intervals, 2,000 resamples).}
\label{tab:app-ifm-coda}
\footnotesize
\setlength{\tabcolsep}{2.5pt}
\renewcommand{\arraystretch}{1.01}
\begin{tabular*}{\linewidth}{@{\extracolsep{\fill}}lrl rrrrrr rr@{}}
\toprule
 & & & \multicolumn{2}{c}{Intact} & \multicolumn{2}{c}{MLP} & \multicolumn{2}{c}{Attention} & \multicolumn{2}{c@{}}{Decrease in logit margin} \\
\cmidrule(lr){4-5}\cmidrule(lr){6-7}\cmidrule(lr){8-9}\cmidrule(l){10-11}
Model & $R$ & Operator & Core & Final & Mean & Swap & Mean & Swap & MLP & Attention \\
\midrule
\texttt{huginn} & 8 & Reversal & \textbf{0} & \textbf{16} & \textbf{0} & 0 & 6 & 1 & $13.28\,[11.70,14.79]$ & $8.17\,[7.12,9.35]$ \\
 &  & Carry & \textbf{0} & \textbf{16} & \textbf{0} & 0 & 16 & 15 & $6.83\,[5.41,8.17]$ & $0.68\,[0.29,1.11]$ \\
 &  & Maximum & 2 & 16 & 14 & 12 & 6 & 0 & $1.81\,[0.87,2.92]$ & $5.61\,[3.58,7.47]$ \\
 &  & Parity & 13 & 16 & 16 & 11 & 16 & 16 & $3.67\,[3.21,4.12]$ & $1.05\,[0.74,1.41]$ \\
 &  & XOR & 3 & 10 & 2 & 3 & 12 & 10 & $2.91\,[1.72,4.21]$ & $0.45\,[0.05,0.86]$ \\
\midrule
\texttt{middle} & 8 & Reversal & 0 & 16 & 1 & 0 & 15 & 15 & $11.46\,[9.71,13.14]$ & $0.79\,[0.50,1.06]$ \\
 &  & Carry & \textbf{0} & \textbf{16} & \textbf{0} & 0 & 16 & 16 & $7.49\,[6.03,8.82]$ & $0.37\,[0.11,0.63]$ \\
 &  & Maximum & 15 & 16 & 16 & 13 & 16 & 10 & $2.39\,[1.71,3.15]$ & $2.24\,[1.55,2.96]$ \\
 &  & Parity & 9 & 16 & 10 & 7 & 16 & 16 & $4.23\,[3.27,5.17]$ & $-0.05\,[-0.32,0.25]$ \\
 &  & XOR & 3 & 10 & 1 & 0 & 7 & 9 & $1.66\,[0.89,2.46]$ & $0.36\,[0.12,0.61]$ \\
\midrule
\texttt{l-r5} & 1 & Carry & 0 & 0 & 0 & 0 & 0 & 0 & $0.18\,[0.04,0.32]$ & $0.21\,[0.04,0.38]$ \\
 &  & Parity & 7 & 11 & 8 & 8 & 7 & 7 & $0.17\,[0.05,0.29]$ & $0.19\,[0.04,0.35]$ \\
\addlinespace[1.5pt]
 & 2 & Carry & 0 & 2 & 2 & 2 & 2 & 2 & $0.57\,[0.04,1.12]$ & $0.33\,[-0.21,0.88]$ \\
 &  & Parity & 7 & 9 & 9 & 9 & 9 & 9 & $0.64\,[0.38,0.91]$ & $0.59\,[0.32,0.91]$ \\
\addlinespace[1.5pt]
 & 5 & Reversal & \textbf{0} & \textbf{16} & \textbf{0} & 0 & 2 & 0 & $8.00\,[7.09,8.88]$ & $5.95\,[5.21,6.63]$ \\
 &  & Carry & 5 & 15 & 0 & 0 & 16 & 9 & $6.15\,[4.94,7.41]$ & $2.73\,[2.10,3.36]$ \\
 &  & Maximum & 0 & 16 & 14 & 12 & 1 & 0 & $3.10\,[2.31,4.08]$ & $6.37\,[4.30,8.16]$ \\
 &  & Parity & 7 & 16 & 16 & 7 & 16 & 16 & $2.08\,[1.76,2.44]$ & $0.22\,[-0.02,0.46]$ \\
 &  & XOR & 3 & 12 & 4 & 2 & 4 & 3 & $1.75\,[1.12,2.37]$ & $1.16\,[0.53,1.91]$ \\
\midrule
\texttt{l-pln5} & 1 & Parity & 7 & 15 & 9 & 6 & 9 & 8 & $1.06\,[0.79,1.33]$ & $0.73\,[0.36,1.10]$ \\
\addlinespace[1.5pt]
 & 2 & Parity & 9 & 16 & 9 & 7 & 11 & 10 & $3.61\,[3.27,3.96]$ & $1.75\,[1.12,2.42]$ \\
\addlinespace[1.5pt]
 & 5 & Reversal & 0 & 14 & 0 & 0 & 0 & 0 & $5.47\,[4.82,6.13]$ & $5.46\,[4.74,6.25]$ \\
 &  & Carry & 2 & 16 & 1 & 0 & 2 & 0 & $7.68\,[6.31,9.11]$ & $5.27\,[4.12,6.57]$ \\
 &  & Maximum & 0 & 14 & 14 & 10 & 0 & 0 & $3.13\,[1.87,4.36]$ & $6.79\,[4.49,8.83]$ \\
 &  & Parity & 15 & 16 & 10 & 6 & 16 & 10 & $4.90\,[4.42,5.40]$ & $1.73\,[0.95,2.55]$ \\
 &  & XOR & 1 & 9 & 2 & 1 & 1 & 5 & $1.71\,[1.02,2.39]$ & $1.49\,[0.71,2.30]$ \\
\midrule
\texttt{m-ortho} & 1 & Parity & 11 & 13 & 12 & 9 & 9 & 9 & $0.02\,[-0.06,0.09]$ & $0.16\,[0.05,0.27]$ \\
\addlinespace[1.5pt]
 & 2 & Parity & 7 & 16 & 13 & 11 & 9 & 7 & $0.24\,[0.17,0.30]$ & $0.34\,[0.22,0.46]$ \\
\addlinespace[1.5pt]
 & 5 & Carry & 0 & 13 & 0 & 1 & 0 & 1 & $3.70\,[2.93,4.46]$ & $3.37\,[2.51,4.28]$ \\
 &  & Maximum & 0 & 11 & 13 & 9 & 0 & 0 & $1.82\,[1.24,2.40]$ & $4.12\,[3.04,5.26]$ \\
 &  & Parity & 7 & 16 & 12 & 10 & 11 & 11 & $0.77\,[0.63,0.91]$ & $0.54\,[0.38,0.70]$ \\
\midrule
\texttt{m-pln5} & 1 & Parity & 9 & 15 & 9 & 6 & 9 & 6 & $0.40\,[0.27,0.54]$ & $0.45\,[0.27,0.62]$ \\
\addlinespace[1.5pt]
 & 2 & Parity & 9 & 16 & 11 & 7 & 9 & 7 & $1.02\,[0.74,1.27]$ & $1.12\,[0.81,1.43]$ \\
\addlinespace[1.5pt]
 & 5 & Carry & 0 & 15 & 1 & 0 & 0 & 0 & $4.76\,[3.63,6.04]$ & $4.53\,[3.27,6.01]$ \\
 &  & Maximum & 0 & 11 & 12 & 7 & 1 & 1 & $2.51\,[1.73,3.27]$ & $5.45\,[3.53,7.11]$ \\
 &  & Parity & 7 & 16 & 10 & 6 & 9 & 6 & $2.31\,[2.01,2.65]$ & $2.49\,[1.97,3.05]$ \\
\bottomrule
\end{tabular*}
\end{table}

\paragraph{Why the order gap vanishes for parity: a two-value guessing illusion.}
At first glance, the \texttt{1/2/1} models appear to close the LA--AL gap on parity as passes increase, with AL catching up to LA by Pass~2. The gain is illusory: extra passes simply make the model output \emph{some} entry from the two-row parity table, which already gives 50\% accuracy by random guessing. To test whether the model actually follows the computed parity key, we cross an even and an odd input against both assignments of the two table values; genuine routing must flip its answer when either factor changes and return to the original answer when both change. Across all four \texttt{1/2/1} checkpoints, almost no item solves all four combinations even at Pass~5 (Table~\ref{tab:app-ifm-parity}), leaving little evidence of cross-pass key selection.

\begin{table}[H]
\centering
\caption{Counterfactual parity check under both two-row table mappings. S, LA, and AL count correct generations out of 50; Valid counts AL outputs appearing anywhere in the table; Hit gives accuracy (\%) across 200 crossed combinations (ties count as misses); All counts items with all four combinations correct out of 50.}
\label{tab:app-ifm-parity}
\footnotesize
\setlength{\tabcolsep}{2pt}
\begin{tabular*}{\linewidth}{@{\extracolsep{\fill}}l*{3}{rrrrrr}@{}}
\toprule
 & \multicolumn{6}{c}{$R=1$} & \multicolumn{6}{c}{$R=2$} & \multicolumn{6}{c@{}}{$R=5$} \\
\cmidrule(lr){2-7}\cmidrule(lr){8-13}\cmidrule(l){14-19}
Model & S & LA & AL & Valid & Hit & All & S & LA & AL & Valid & Hit & All & S & LA & AL & Valid & Hit & All \\
\midrule
\texttt{m-ortho} & 43 & 26 & 5 & 15 & 49.5 & 0 & 49 & 26 & 28 & 50 & 51.0 & 0 & 50 & 26 & 28 & 50 & 52.0 & 0 \\
\texttt{m-pln5} & 49 & 25 & 14 & 39 & 48.0 & 0 & 49 & 26 & 29 & 50 & 50.5 & 0 & 50 & 26 & 29 & 50 & 50.5 & 0 \\
\midrule
\texttt{l-r5} & 0 & 0 & 5 & 9 & 50.5 & 0 & 29 & 0 & 18 & 38 & 49.5 & 0 & 50 & 30 & 33 & 50 & 59.0 & 3 \\
\texttt{l-pln5} & 49 & 25 & 28 & 45 & 50.0 & 0 & 50 & 26 & 27 & 50 & 54.5 & 0 & 50 & 34 & 26 & 50 & 52.5 & 2 \\
\bottomrule
\end{tabular*}
\end{table}

\paragraph{Removing the coda still leaves computation waiting for the last passes.}
What happens when all 28 layers loop with zero coda (\texttt{ouro} and \texttt{ouro-raw}, four passes)? To locate when computation occurs, we perturb one operand (or the retrieved table value, subtracting an unused-row control) and patch the resulting attention updates at the readout position in four-layer windows within each pass. Across all eleven model--operator pairs, causal attention effects for both initial lookup and Single Execution peak in Passes~3 or~4 rather than early passes, and digit reversal waits entirely until the final pass---jumping from zero to full readout only as MLP attribution surges in Pass~4, the very pass where downstream table retrieval would already need the key (Table~\ref{tab:app-ifm-ouro}). All 57 white-box localization runs (36 coda-ablation, 11 full-loop, and 10 dense runs) were verified in BF16 without KV cache, with $0.0$ maximum absolute self-patch error on full-vocabulary logits.

\begin{table}[H]
\centering
\caption{Pass-by-pass localization across Passes~1--4 in the two 28-layer full loops. Attention columns report the share (\%) of positive mean patch effects (largest share in bold); Readout counts correct choices out of 16; MLP direct logit attribution (DLA) sums projections onto the original-minus-alternative output direction with final RMS scaling fixed.}
\label{tab:app-ifm-ouro}
\footnotesize
\setlength{\tabcolsep}{1.5pt}
\renewcommand{\arraystretch}{1.13}
\begin{tabular*}{\linewidth}{@{\extracolsep{\fill}}ll*{4}{rrrr}@{}}
\toprule
 & & \multicolumn{4}{c}{Lookup attn. (LA)} & \multicolumn{4}{c}{Operator attn. (S)} & \multicolumn{4}{c}{Readout (S)} & \multicolumn{4}{c@{}}{MLP DLA (S)} \\
\cmidrule(lr){3-6}\cmidrule(lr){7-10}\cmidrule(lr){11-14}\cmidrule(l){15-18}
Model & Operator & 1 & 2 & 3 & 4 & 1 & 2 & 3 & 4 & 1 & 2 & 3 & 4 & 1 & 2 & 3 & 4 \\
\midrule
\texttt{ouro} & Reversal & 0.6 & 0.3 & 16.2 & \textbf{82.9} & 1.2 & 1.1 & 17.8 & \textbf{79.9} & 0 & 0 & 0 & 16 & $0.04$ & $0.15$ & $0.48$ & $12.27$ \\
 & Carry & 0.9 & 2.1 & \textbf{81.8} & 15.2 & 0.4 & 1.4 & \textbf{86.2} & 12.0 & 0 & 1 & 15 & 15 & $-0.04$ & $0.19$ & $3.79$ & $5.36$ \\
 & Maximum & 5.4 & 2.4 & 20.4 & \textbf{71.8} & 0.5 & 0.8 & 12.7 & \textbf{86.0} & 0 & 0 & 6 & 16 & $0.02$ & $-0.04$ & $0.15$ & $1.07$ \\
 & Parity & 0.4 & 1.5 & \textbf{59.7} & 38.3 & 1.2 & 1.8 & \textbf{66.9} & 30.0 & 7 & 8 & 16 & 16 & $0.03$ & $0.18$ & $1.94$ & $2.81$ \\
 & XOR & 2.3 & 3.1 & \textbf{52.3} & 42.3 & 1.6 & 2.1 & 47.2 & \textbf{49.1} & 2 & 2 & 6 & 12 & $0.09$ & $0.17$ & $0.59$ & $2.23$ \\
\midrule
\texttt{ouro-raw} & Reversal & 0.9 & 0.5 & 8.3 & \textbf{90.4} & 0.4 & 0.8 & 4.9 & \textbf{93.9} & 0 & 0 & 0 & 16 & $-0.09$ & $0.07$ & $0.41$ & $12.24$ \\
 & Carry & 0.5 & 2.0 & 6.4 & \textbf{91.1} & 0.6 & 1.9 & 7.0 & \textbf{90.5} & 0 & 0 & 1 & 15 & $-0.04$ & $0.43$ & $1.36$ & $7.82$ \\
 & Maximum & 2.8 & 5.3 & 14.2 & \textbf{77.7} & 0.0 & 0.4 & 5.8 & \textbf{93.8} & 0 & 0 & 0 & 16 & $-0.30$ & $0.11$ & $0.01$ & $2.00$ \\
 & Parity & 1.4 & 2.4 & 17.1 & \textbf{79.1} & 0.9 & 2.4 & 29.1 & \textbf{67.5} & 7 & 9 & 16 & 16 & $0.01$ & $0.96$ & $4.60$ & $3.23$ \\
 & XOR & 4.7 & 0.6 & 22.8 & \textbf{71.9} & 1.1 & 1.4 & 6.9 & \textbf{90.6} & 0 & 0 & 1 & 11 & $0.12$ & $0.12$ & $0.35$ & $2.76$ \\
 & Mod. add & 2.2 & 4.5 & 19.1 & \textbf{74.2} & 0.0 & 1.3 & 16.2 & \textbf{82.5} & 0 & 0 & 2 & 5 & $0.32$ & $0.33$ & $0.23$ & $1.70$ \\
\bottomrule
\end{tabular*}
\end{table}

\subsection{Can the Next Pass Use a Sum That Is Already Correct?}
\label{app:ouro-whitebox}

What if a model has \emph{neither} a coda \emph{nor} early-pass dormancy? ByteDance's \texttt{Ouro-1.4B-Thinking}~\citep{zhu2025ouro} shares all 24 layers across passes and trains with a weighted prediction loss at every exit. With early exit disabled and $R$ fixed, a single pass already solves one-digit addition and doubling perfectly, and by Pass~4 lookup-then-add and two-hop lookup also reach ceiling (Table~\ref{tab:app-ouro-behavior}). Yet the moment addition or doubling must supply a lookup key (\texttt{AL}), accuracy collapses to chance across every pass count: every Pass-4 addition error is simply a valid value from the wrong table row, changing the second addend leaves most outputs unchanged ($17/30$), and not a single pair is solved in both directions. Across a broader 25-operator panel ($4{,}590$ prompts per depth), 13--14 operators exhibit the same Blocked-A pattern at every depth $R\in\{3,4,6,8\}$.

\begin{table}[H]
\centering
\caption{Correct direct answers out of 30 on \texttt{Ouro-1.4B-Thinking} across pass counts $R$. Each order uses a ten-row lookup, except for the six-row lookup task, where both orders chain two native tables. No answer prefix is supplied.}
\label{tab:app-ouro-behavior}
\footnotesize
\setlength{\tabcolsep}{2pt}
\begin{tabular*}{\linewidth}{@{\extracolsep{\fill}}l*{3}{rrrrrr}@{}}
\toprule
 & \multicolumn{6}{c}{Single Execution (S)} & \multicolumn{6}{c}{Lookup first (LA)} & \multicolumn{6}{c@{}}{Lookup last (AL)} \\
\cmidrule(lr){2-7}\cmidrule(lr){8-13}\cmidrule(l){14-19}
Operator \hfill $R$ & 1 & 2 & 3 & 4 & 6 & 8 & 1 & 2 & 3 & 4 & 6 & 8 & 1 & 2 & 3 & 4 & 6 & 8 \\
\midrule
One-digit addition & 30 & 30 & 30 & 30 & 30 & 30 & 4 & 25 & 27 & 30 & 30 & 29 & 4 & 3 & 3 & 4 & 5 & 6 \\
Two digits $\times 2$ & 30 & 30 & 30 & 30 & 30 & 30 & 9 & 30 & 30 & 30 & 30 & 30 & 3 & 5 & 5 & 3 & 4 & 2 \\
Digit reversal & 6 & 30 & 30 & 30 & 30 & 30 & 0 & 17 & 30 & 30 & 30 & 30 & 3 & 4 & 3 & 2 & 1 & 2 \\
Two digits $\times 10$ & 30 & 30 & 30 & 30 & 30 & 30 & 17 & 30 & 30 & 30 & 30 & 30 & 9 & 14 & 21 & 27 & 27 & 26 \\
\midrule
Six-row lookup & 14 & 30 & 30 & 30 & 30 & 30 & 0 & 13 & 26 & 29 & 28 & 26 & 0 & 13 & 30 & 30 & 30 & 30 \\
Maximum of four & 26 & 30 & 30 & 30 & 30 & 30 & 0 & 19 & 25 & 27 & 26 & 25 & 4 & 12 & 17 & 20 & 19 & 21 \\
\bottomrule
\end{tabular*}
\end{table}

\paragraph{Pass~2 washes out Pass~1 and recomputes from the inputs.}
Why does a sum already solved in Pass~1 not fuel a second-pass lookup? Tracking the shared output head layer by layer on standalone addition gives the first clue: the sum is fully readable by late Pass~1, yet almost completely disappears midway through Pass~2 before re-forming (Table~\ref{tab:app-ouro-layers}; note that the output head lags behind latent transfer, since swapping the readout state at layer~18 of Pass~1 already transfers the donor's leading digit in $27/28$ distinct-digit pairs). To test whether Pass~2 reuses Pass~1's sum or recomputes from scratch, we pair problems whose host sum $v_A+a_A$, donor sum $v_B+a_B$, and crossed sums are four distinct single digits, and swap selected token states between passes (Figure~\ref{fig:app-d-whitebox}b, Table~\ref{tab:app-ouro-recompute}). At the Pass~$1\to2$ boundary, replacing the entire suffix including the readout changes \emph{nothing}---the host sum survives intact---whereas swapping just the second addend $a$ produces the crossed sum $v_A+a_B$ on every pair. Pass~2 discards the prior readout and recomputes from the raw operands; only by Pass~4 does dependence flip from the inputs to the carried readout.

\begin{table}[H]
\centering
\caption{Layer-by-layer single-step addition readout out of 30 using the shared output head after each block (every digit must rank first in the full vocabulary given earlier correct digits; 0-indexed layers).}
\label{tab:app-ouro-layers}
\footnotesize
\begin{tabular*}{\linewidth}{@{\extracolsep{\fill}}lrrrrrrrr@{}}
\toprule
Pass & L0 & L11 & L15 & L17 & L18 & L19 & L20 & L23 \\
\midrule
1 & 0 & 0 & 0 & 0 & 8 & 24 & 30 & 30 \\
2 & 30 & 10 & 1 & 8 & 25 & 30 & 30 & 30 \\
3 & 30 & 29 & 27 & 28 & 30 & 30 & 30 & 30 \\
4 & 30 & 29 & 30 & 30 & 30 & 30 & 30 & 30 \\
\bottomrule
\end{tabular*}
\end{table}

\begin{table}[H]
\centering
\caption{Next-pass sums across 34 distinct-sum pairs after swapping selected token states between passes (each column is an independent intervention; the suffix begins after the input lines).}
\label{tab:app-ouro-recompute}
\footnotesize
\begin{tabular*}{\linewidth}{@{\extracolsep{\fill}}lccc@{}}
\toprule
Replaced positions & Pass $1\to2$ & Pass $2\to3$ & Pass $3\to4$ \\
\midrule
Readout & Host (34) & Donor (31), host (3) & Donor (34) \\
Suffix including readout & Host (34) & Donor (31), host (3) & Donor (34) \\
\midrule
First input $v$ & $v_B+a_A$ (32), host (2) & Host (34) & Host (34) \\
Second input $a$ & $v_A+a_B$ (34) & Host (34) & Host (34) \\
Both inputs & Donor (34) & Host (34) & Host (34) \\
\bottomrule
\end{tabular*}
\end{table}

\paragraph{In \texttt{AL}, the sum never forms at the index---and even a correct sum readout cannot drive lookup.}
Keep the operands, ten-row table, and assignment \texttt{x = v + a} completely identical: asking for \texttt{x} reaches $30/30$ by Pass~3, whereas asking for \texttt{T2['Q\_'+str(x)]} stalls at $4/30$ even on Pass~4. Linear ridge probes across 128 held-out table--operand combinations (16 cross-validated splits sharing neither test table nor operand pair, ridge penalty 1\% of centered mean squared norm) show where the sum goes (Table~\ref{tab:app-ouro-probe}). At Pass~4, probes easily recover the raw operands $v$ and $a$ at the end of \texttt{x = v + a} ($114/128$ and $117/128$), yet find almost no trace of the sum there or at \texttt{x} in \texttt{str(x)}---in sharp contrast to an equal-length literal control (\texttt{x = + }$d$). A weak sum signal appears only late at the final readout position (rising across Pass-4 layers~14--23 from $14$ to $55/128$ exact hits), too late to drive table lookup.

\begin{table}[H]
\centering
\caption{Held-out linear-probe hits out of 128 at each pass exit (chance constant baseline: 32 for exact sum, 64 for parity; sums 2 and 8 have unique operand pairs so training lacks them on their test folds). The literal control replaces \texttt{x = v + a} with equal-length \mbox{\texttt{x = + }$d$}.}
\label{tab:app-ouro-probe}
\footnotesize
\setlength{\tabcolsep}{3pt}
\begin{tabular*}{\linewidth}{@{\extracolsep{\fill}}lrrrrrrrr@{}}
\toprule
 & \multicolumn{4}{c}{Exact sum} & \multicolumn{4}{c@{}}{Parity of sum}\\
\cmidrule(lr){2-5}\cmidrule(l){6-9}
Task and probe position & 1 & 2 & 3 & 4 & 1 & 2 & 3 & 4 \\
\midrule
Addition alone, readout & 112 & 112 & 112 & 112 & 128 & 112 & 120 & 120 \\
Table present, readout for \texttt{ans = x} & 5 & 96 & 112 & 112 & 54 & 120 & 128 & 116 \\
\midrule
AL, last token of \texttt{x = v + a} & 15 & 2 & 5 & 2 & 41 & 46 & 46 & 38 \\
AL, newline after the sum & 7 & 6 & 4 & 1 & 39 & 41 & 38 & 30 \\
AL, \texttt{x} in \texttt{str(x)} & 8 & 7 & 8 & 3 & 46 & 48 & 38 & 30 \\
AL, final readout & 10 & 6 & 31 & 55 & 53 & 46 & 72 & 100 \\
\midrule
Literal assignment, \texttt{x} in \texttt{str(x)} & 112 & 112 & 112 & 112 & 128 & 128 & 120 & 128 \\
\bottomrule
\end{tabular*}
\end{table}

Suppose we hand the lookup circuit the right answer directly at the single token \texttt{x} in \texttt{str(x)} and let the rest of the forward pass run freely (Table~\ref{tab:app-ouro-bridge}, Figure~\ref{fig:app-d-whitebox}c). Transplanting the state of a literal digit \texttt{str(}$d$\texttt{)} after Pass~1---even taken from a \emph{different} table whose values are cyclically permuted---lifts exact three-digit retrieval dramatically without a single output copying the donor's table value, and transplanting a deliberately wrong key redirects retrieval to that key's \emph{host} value ($26 \to 51/128$). By contrast, transplanting a correct Pass-1 or Pass-2 \emph{sum readout}, an input embedding, or an output weight vector barely moves accuracy, and supplying even the literal digit one pass later (after Pass~2) forfeits the gain. Lookup requires a representation already encoded as an index, delivered early enough in the loop.

\begin{table}[H]
\centering
\caption{Single-position interventions at \texttt{x} in \texttt{str(x)} on the same 128 items. Hits require all three host-table digits plus stop token; each intervention takes effect starting on the pass after insertion.}
\label{tab:app-ouro-bridge}
\footnotesize
\begin{tabular*}{\linewidth}{@{\extracolsep{\fill}}lcrrr@{}}
\toprule
Source of replacement & Insert after pass & Pass 2 & Pass 3 & Pass 4 \\
\midrule
No intervention & --- & 14 & 8 & 6 \\
Literal digit, same table & 1 & 25 & 51 & 54 \\
\textbf{Literal digit, different table} & 1 & \textbf{23} & \textbf{52} & \textbf{53} \\
\midrule
Correct pass-1 sum, addition alone & 1 & 12 & 6 & 13 \\
Correct pass-2 sum, table present & 1 & 13 & 6 & 9 \\
Input embedding of the sum & 1 & 12 & 9 & 6 \\
Output weight vector of the sum & 1 & 14 & 6 & 5 \\
\midrule
Literal digit, same table & 2 & 14 & 13 & 6 \\
Literal digit, different table & 2 & 14 & 12 & 9 \\
\bottomrule
\end{tabular*}
\end{table}

Writing the model's own Pass-3 sum $d$ back into a second forward call confirms the same binding requirement: inserting \mbox{\texttt{assert x == }$d$} lifts Pass-4 lookup from $4/30$ to $30/30$, whereas writing the same digit into an unbound \mbox{\texttt{scratch = }$d$} or repeating \mbox{\texttt{assert x == v + a}} scores $2/30$. Across 29 equal-length pairs selecting distinct valid keys, swapping only the asserted digit's states redirects the output to the new host row in $27/29$ cases.

\paragraph{Why multiplication by ten appears to work: a prefix-matching shortcut.}
One entry in Table~\ref{tab:app-ouro-behavior} looks like a genuine exception: on $\times 10$, AL climbs steadily with passes to $27/30$. Inspecting a prompt exposes the shortcut immediately. When \texttt{v = 29} appears before a table containing \texttt{Q\_290=303} and only later evaluates \texttt{x = v * 10}, every table key ends in zero, so causal attention lets each table row match the visible prefix \texttt{29} directly against \texttt{Q\_290} before multiplication is ever reached. Indeed, changing the input on a fixed table and patching the \emph{table region} transfers $23/30$ full answers, whereas patching the multiplication line transfers $0/30$.

To separate key matching from value copying, we pair each host table $T_A$ with a donor table $T_B$ sharing identical keys and row order but disjoint three-digit values, compute only the input-induced shift in attention keys across the table region on the donor, and add that difference $\Delta K$ to the host's key projections while leaving the host's own value projections untouched:
\[
  K'=K(T_A,v_A)+\underbrace{K(T_B,v_B)-K(T_B,v_A)}_{\Delta K}.
\]
Adding $\Delta K$ alone redirects retrieval to the \emph{host's} new row on most pairs with zero donor copies, whereas replacing both $K$ and $V$ copies donor values instead (Table~\ref{tab:app-ouro-keys}; replacing raw $K$ without the host base matches only the first digit on $21/30$ pairs and finishes just one). Finally, placing two keys with the same prefix (\texttt{Q\_290} and \texttt{Q\_291}) into each table and asking for \texttt{v*10+0} versus \texttt{v*10+1} shatters the illusion: $24/30$ pairs return the exact same answer twice, and only $5/30$ pairs ($6/30$ at Pass~6) are solved in both directions. Prefix matching works only when the raw operand uniquely identifies a row; genuine addition offers no such shortcut.

\begin{table}[H]
\centering
\caption{Exact three-digit outputs with stop token at Pass~4 across 30 pairs (four candidate values have distinct leading digits; illustrative example uses $v_A=29, v_B=22$).}
\label{tab:app-ouro-keys}
\footnotesize
\setlength{\tabcolsep}{3pt}
\renewcommand{\arraystretch}{1.15}
\begin{tabular*}{\linewidth}{@{\extracolsep{\fill}}lrrrrr@{}}
\toprule
 & \multicolumn{2}{c}{Host table $T_A$} & \multicolumn{2}{c}{Donor table $T_B$} & \\
\cmidrule(lr){2-3}\cmidrule(lr){4-5}
Intervention & $10v_A$ & $10v_B$ & $10v_B$ & $10v_A$ & Other \\
Example value & 303 & 913 & 629 & 451 & \\
\midrule
No intervention & 27 & 0 & 0 & 0 & 3 \\
Same table, $K$ at new input & 2 & 24 & 0 & 0 & 4 \\
\midrule
Add $\Delta K$ & 2 & \textbf{21} & 0 & 0 & 7 \\
Add $\Delta V$ & 12 & 9 & 0 & 0 & 9 \\
Add both differences & 3 & 22 & 0 & 0 & 5 \\
\midrule
Replace $K$ from donor & 0 & 1 & 0 & 0 & 29 \\
Replace $K,V$ from donor & 0 & 0 & 24 & 1 & 5 \\
\bottomrule
\end{tabular*}
\end{table}

\noindent\textit{Verification checks.}
All \texttt{Ouro-1.4B-Thinking} evaluations use BF16, two demonstrations, an empty thinking block, and greedy decoding with \texttt{use\_cache=False}, showing zero thinking leaks across the full panel, $5{,}220$ prompt rewrites, and $1{,}050$ binding trials; across $475$ same-shape self-patches, full-vocabulary logits at tested positions have maximum absolute error $0.0$.
\endgroup
\clearpage\section{Controlled Pretraining Details and Ablations}
\label{app:pretrain}

\subsection{How Often Must the Model Compute Silently?}

A single line can change what a Python program teaches. Insert a check after each assignment and the next operation can use a number already in the context. Check only the last assignment and the model must predict the result without any written intermediate values. We vary how much credit the model earns for predicting the written numbers while keeping the programs fixed.

\paragraph{A reference point from natural text.}
We sampled up to $8{,}000$ documents per source from the training shards, retaining spans of 10--2,048 tokens. We normalized mathematical notation and parsed both sides of each equality as arithmetic abstract syntax trees (ASTs). We required numerical agreement within $10^{-6}\max(1,\lvert x\rvert,\lvert y\rvert)$ for values $x,y$. We counted the decrease $k>0$ in binary operations across each equality. Thus $150\cdot150-6+2=22500-4$ removes two operations even though the right side still requires subtraction.
We treat $k=1$ as a written single step and $k\ge2$ as an implicit chain. The filtered math ratio of $8.4{:}1$ (Table~\ref{tab:pt-ast}) guides the $8.8{:}1$ baseline for synthetic answer weights.

\begin{table}[H]
\centering
\footnotesize
\setlength{\tabcolsep}{3pt}
\renewcommand{\arraystretch}{1.1}
\caption{Verified reductions in 23,737 documents. With eq.\ counts documents with a verified reduction. The filter drops multi-step reductions whose left side uses only addition. The percentage uses all reductions in that row. $R_j$ divides the single-step count by the count with $k\ge j$. A dash marks a zero denominator.}%
\label{tab:pt-ast}
\begin{tabular*}{\linewidth}{@{\extracolsep{\fill}}lrrlrrrrrrrr@{}}
\toprule
Source & Docs & With eq. & Set & Total & $k=1$ & 2 & 3 & $4{+}$ & $\ge3$ (\%) & $R_2$ & $R_3$ \\
\midrule
Math & 8,000 & 2,703 & All & 6,428 & 5,394 & 704 & 178 & 152 & 5.13 & 5.22 & 16.35 \\
 &  &  & Filtered & 6,037 & 5,394 & 472 & 105 & 66 & 2.83 & 8.39 & 31.54 \\
\addlinespace[2pt]
Python & 8,000 & 19 & All & 30 & 12 & 7 & 7 & 4 & 36.67 & 0.67 & 1.09 \\
 &  &  & Filtered & 20 & 12 & 6 & 1 & 1 & 10.00 & 1.50 & 6.00 \\
\addlinespace[2pt]
Web & 7,737 & 8 & All & 10 & 6 & 3 & 1 & 0 & 10.00 & 1.50 & 6.00 \\
 &  &  & Filtered & 7 & 6 & 1 & 0 & 0 & 0.00 & 6.00 & --- \\
\bottomrule
\end{tabular*}
\end{table}

\paragraph{Generating the programs.}
We assign integer literals to variables and combine addition, subtraction and remainder with random dictionary lookups. Arithmetic chains use the adjacent transitions \texttt{++}, \texttt{+-}, \texttt{-+}, \texttt{--}, \texttt{-\%} and \texttt{\%+}. We vary variable names, use in-place updates or fresh assignments, and alternate between assertions and annotated print calls. The generator excludes held-out arithmetic facts, paths and tables. In mixed chains we pair the two orders by address, so they contribute equally many answers despite differing program lengths.

\begin{table}[H]
\centering
\footnotesize
\setlength{\tabcolsep}{3pt}
\renewcommand{\arraystretch}{1.04}
\caption{The 3.5B-token mixture at $1\times$ (natural text: 84.0\% of tokens, 98.31\% of cross-entropy weight). Answer weight $w$ splits evenly across checks and sums in the last column; dashes mark synthetic-only fields. Throughout Appendix~\ref{app:pretrain}, \texttt{L1}--\texttt{L6} denote 1--6-hop lookups (distinct from Section~\ref{sec:benchmark} strata).}%
\label{tab:pt-mix}
\begin{tabular*}{\linewidth}{@{\extracolsep{\fill}}lrrrrrr@{}}
\toprule
Source or chain & Tokens & Share (\%) & Programs & Checks & $w$ & Answer weight \\
\midrule
FineWeb-Edu~\citep{penedo2024fineweb} & 2,148,461,525 & 61.38 & --- & --- & --- & --- \\
Python & 452,307,695 & 12.92 & --- & --- & --- & --- \\
Math & 339,230,780 & 9.69 & --- & --- & --- & --- \\
\addlinespace[2pt]
A & 35,000,000 & 1.00 & 965,260 & 965,260 & 6 & 5,791,560 \\
AA, explicit & 17,500,000 & 0.50 & 317,698 & 635,396 & 3 & 953,094 \\
AAA, explicit & 31,500,000 & 0.90 & 434,443 & 1,303,329 & 3 & 1,303,329 \\
\addlinespace[2pt]
AA, implicit & 17,500,000 & 0.50 & 372,461 & 372,461 & 1 & 372,461 \\
AAA, implicit & 31,500,000 & 0.90 & 542,374 & 542,374 & 1 & 542,374 \\
\addlinespace[2pt]
AL & 70,863,460 & 2.02 & 545,071 & 545,071 & 2 & 1,090,142 \\
LA & 69,136,540 & 1.98 & 545,071 & 545,071 & 2 & 1,090,142 \\
\addlinespace[2pt]
L1 & 93,252,182 & 2.66 & 759,144 & 759,144 & 6 & 4,554,864 \\
L2 & 70,541,581 & 2.02 & 327,161 & 327,161 & 12 & 3,925,932 \\
L3 & 67,344,715 & 1.92 & 218,479 & 218,479 & 18 & 3,932,622 \\
L4 & 55,861,522 & 1.60 & 139,256 & 139,256 & 24 & 3,342,144 \\
\bottomrule
\end{tabular*}
\end{table}

\clearpage
\begingroup
\setlength{\intextsep}{5pt}
\subsection{Repeated access at matched capacity}

The partial loops share weights across visits to the core. Widening the thin-coda model compensates for the loss of four layers. In the full loop we can vary when the answer is due while keeping every layer inside the loop.

\begin{table}[H]
\centering
\footnotesize
\setlength{\tabcolsep}{3pt}
\renewcommand{\arraystretch}{1.1}
\caption{Distinct parameters and mean layer applications per token. P/C/U denotes prelude, core and coda depths. Q/KV counts query and key/value heads. Both full-loop seeds use the last row. Dose changes preserve the corresponding layout.}%
\label{tab:pt-arch}
\begin{tabular*}{\linewidth}{@{\extracolsep{\fill}}llrrrrrr@{}}
\toprule
Model & P/C/U & $d$ & $d_{\rm ff}$ & Q/KV & Parameters & Train $N$ & Mean depth \\
\midrule
24L & --- & 768 & 2,048 & 12/4 & 201,364,224 & 1 & 24 \\
48L & --- & 768 & 2,048 & 12/4 & 352,396,032 & 1 & 48 \\
Thick coda & 6/12/6 & 768 & 2,048 & 12/4 & 201,364,224 & 1--5 & 48 \\
Thin coda & 6/12/2 & 800 & 2,240 & 15/5 & 200,941,600 & 1--5 & 44 \\
Fixed-4 & 0/24/0 & 768 & 2,048 & 12/4 & 201,364,224 & 4 & 96 \\
Full, variable & 0/24/0 & 768 & 2,048 & 12/4 & 201,364,224 & 1--5 & 72 \\
\bottomrule
\end{tabular*}
\end{table}

\begin{table}[H]
\centering
\footnotesize
\renewcommand{\arraystretch}{1.025}
\caption{Shared architecture and optimization settings. $R$ denotes unit RMS normalization, $e$ the original token embedding and $s$ the normalized previous core output.}%
\label{tab:pt-training}
\begin{tabularx}{\linewidth}{@{}l>{\raggedright\arraybackslash}X@{}}
\toprule
Component & Setting \\
\midrule
Input and output & 32,768 BPE tokens, untied embedding and output matrices, 512-token packed rows. Positions and causal attention reset at document boundaries. \\
Block & Pre-RMSNorm ($\epsilon=10^{-6}$), bias-free grouped-query attention, head width 64, rotary base 10,000, normalized queries and keys, SwiGLU, zero dropout. \\
Initialization & Gaussian standard deviation 0.02 for embeddings, head, QKV and MLP input projections, $0.02/\sqrt{48}$ for attention and MLP output projections. \\
Loop entrance & First pass $R(\mathrm{Prelude}(e))$ with identity prelude for full loops. Later passes $R(s+0.25R(e))$. The coda receives the normalized last core output. \\
Batch and precision & 54,775 updates, five microbatches of up to 25 rows each, at most 64,000 tokens per update. BF16 mixed precision with FP32 residuals. \\
AdamW~\citep{loshchilov2019adamw} & $(\beta_1,\beta_2)=(0.9,0.99)$, weight decay 0.1 except on norms, global gradient norm clipped at 1. \\
Learning rate & Linear warmup to $3\times10^{-4}$ over 60M tokens, constant through 3.4B, then linear decay to zero over 100M. \\
Loss normalization & Divide by the sum of weights in each update. Natural targets weigh 1, non-answer numbers 0.01. Remaining synthetic text shares $0.04$ times program length. Document starts and padding weigh zero. \\
Pass allocation & 700M tokens per $N$ for variable loops. Synthetic sampling weights $(10,10,30,25,25)$ for $N=1,\ldots,5$ are truncated below the required silent depth (one for explicit chains). Natural text fills each quota. \\
Order & All runs use the same 35 successive 100M-token blocks. Fixed-4 shuffles packed rows within each block before assigning four visits to every row. \\
\bottomrule
\end{tabularx}
\end{table}

\begin{table}[H]
\centering
\footnotesize
\renewcommand{\arraystretch}{1.04}
\caption{Python generation settings. Check and function weights are relative sampling weights.}%
\label{tab:pt-grammar}
\begin{tabularx}{\linewidth}{@{}l>{\raggedright\arraybackslash}X@{}}
\toprule
Choice & Training rule \\
\midrule
Numbers and tables & Each integer from 0 to 217 has a single answer token. Each lookup uses a random dictionary with 10--16 entries, printed with 3, 4 or 5 entries per line. \\
Checks & \texttt{assert x == y}, \texttt{print(x) \# y} and \texttt{assert (x) == y} with weights 60, 20 and 20. Only the checked number \texttt{y} receives answer weight. \\
Functions & Lookup programs use \texttt{solve}, \texttt{query} and \texttt{read} with weights 60, 20 and 20. Paired AL and LA programs share the operator, key, pass count and check format, with independent dictionaries. \\
Arithmetic & We target 10\% paired programs in multi-step tracks by changing the final operator. Explicit tracks target an extra unused literal in 10\% of programs. Augmented assignments are restricted to visible addition and subtraction steps. \\
Layout & Optional blank line with probability 0.35 and comment with probability 0.20. \\
\bottomrule
\end{tabularx}
\end{table}

\endgroup
\clearpage
\subsection{When Does Multi-Hop Lookup Emerge?}

Both seeds of the variable full loop already solve four-hop lookup at the first checkpoint. The thick-coda model learns it between the last two checkpoints. Its thin-coda counterpart remains near chance even on two hops, including at reduced explicit weight. The separation between lookup and arithmetic is clearest in the full loop. The two seeds learn lookup early and reach similar accuracy on three arithmetic steps by the end of training, yet their performance diverges sharply on longer chains.

\begin{table}[H]
\centering
\scriptsize
\setlength{\tabcolsep}{2.3pt}
\renewcommand{\arraystretch}{1.16}
\caption{Accuracy (\%) by tokens seen at a fixed inference budget per model. L1--L4 have 200 items each, L5--L6 have 150, A--AAA have 300 and Long4--Long5 have 250. Full denotes variable \texttt{0/24/0}, Thin denotes \texttt{6/12/2}. Both dose interventions use seed~1. The three checkpoints bound the timing of each jump.}%
\label{tab:pt-curve}
\begin{tabular*}{\linewidth}{@{\extracolsep{\fill}}lrrrrrrrrrrrrr@{}}
\toprule
 & & & \multicolumn{6}{c}{Lookup} & \multicolumn{3}{c}{Arithmetic} & \multicolumn{2}{c}{Extrapolation} \\
\cmidrule(lr){4-9}\cmidrule(lr){10-12}\cmidrule(l){13-14}
Model & $N$ & Tokens & L1 & L2 & L3 & L4 & L5 & L6 & A & AA & AAA & Long4 & Long5 \\
\midrule
24L & 1 & 0.4B & 100.0 & 11.5 & 10.0 & 7.0 & 10.7 & 10.0 & 11.7 & 3.7 & 2.3 & 6.8 & 7.6 \\
 & 1 & 2.0B & 100.0 & 7.0 & 7.5 & 10.0 & 8.0 & 6.0 & 77.3 & 27.7 & 14.3 & 5.2 & 2.8 \\
 & 1 & 3.5B & 100.0 & 10.5 & 6.0 & 6.5 & 5.3 & 6.0 & 100.0 & 86.7 & 61.7 & 2.8 & 3.6 \\
\midrule
48L & 1 & 0.4B & 100.0 & 7.0 & 8.0 & 7.5 & 8.0 & 10.7 & 12.0 & 4.0 & 3.3 & 4.8 & 5.6 \\
 & 1 & 2.0B & 100.0 & 7.0 & 8.5 & 9.5 & 6.7 & 4.7 & 84.3 & 7.7 & 8.0 & 7.6 & 6.0 \\
 & 1 & 3.5B & 100.0 & 11.5 & 7.0 & 7.0 & 8.0 & 8.0 & 98.3 & 38.7 & 22.7 & 4.0 & 2.0 \\
\midrule
6/12/6 & 5 & 0.4B & 89.5 & 12.0 & 7.0 & 7.5 & 12.0 & 12.7 & 9.3 & 3.7 & 2.7 & 6.8 & 6.4 \\
 & 5 & 2.0B & 100.0 & 6.5 & 6.0 & 6.5 & 10.0 & 7.3 & 86.0 & 4.0 & 2.3 & 5.2 & 5.6 \\
 & 5 & 3.5B & 100.0 & 100.0 & 100.0 & 100.0 & 98.0 & 14.7 & 99.3 & 12.0 & 2.3 & 7.2 & 6.4 \\
\midrule
6/12/2 & 5 & 0.4B & 100.0 & 9.5 & 9.5 & 9.0 & 9.3 & 14.0 & 7.0 & 0.3 & 1.3 & 2.0 & 3.2 \\
 & 5 & 2.0B & 100.0 & 7.0 & 7.5 & 6.0 & 13.3 & 6.7 & 69.0 & 4.0 & 5.3 & 8.4 & 8.0 \\
 & 5 & 3.5B & 100.0 & 7.0 & 9.5 & 6.5 & 8.7 & 6.7 & 99.7 & 19.0 & 13.3 & 6.4 & 3.6 \\
\midrule
Fixed-4 & 4 & 0.4B & 100.0 & 9.5 & 8.5 & 9.0 & 12.0 & 11.3 & 8.3 & 3.3 & 3.3 & 3.2 & 4.4 \\
 & 4 & 2.0B & 100.0 & 99.5 & 99.0 & 90.0 & 40.7 & 6.0 & 56.7 & 11.3 & 8.3 & 5.2 & 2.4 \\
 & 4 & 3.5B & 100.0 & 100.0 & 100.0 & 100.0 & 94.7 & 10.7 & 99.3 & 70.3 & 21.3 & 4.4 & 2.4 \\
\midrule
Full seed 1 & 5 & 0.4B & 100.0 & 100.0 & 100.0 & 100.0 & 100.0 & 98.0 & 8.0 & 4.0 & 4.0 & 5.2 & 6.8 \\
 & 5 & 2.0B & 100.0 & 100.0 & 100.0 & 100.0 & 100.0 & 94.7 & 55.0 & 41.3 & 35.0 & 33.6 & 31.6 \\
 & 5 & 3.5B & 100.0 & 100.0 & 100.0 & 100.0 & 100.0 & 97.3 & 100.0 & 99.7 & 99.0 & 96.4 & 88.4 \\
\midrule
Full seed 2 & 5 & 0.4B & 100.0 & 100.0 & 100.0 & 100.0 & 100.0 & 78.7 & 3.7 & 1.3 & 4.0 & 6.4 & 7.2 \\
 & 5 & 2.0B & 100.0 & 100.0 & 100.0 & 100.0 & 100.0 & 90.7 & 78.3 & 15.7 & 8.3 & 4.8 & 6.8 \\
 & 5 & 3.5B & 100.0 & 100.0 & 100.0 & 100.0 & 100.0 & 100.0 & 100.0 & 98.0 & 97.7 & 35.2 & 6.0 \\
\midrule
Thin $0.2\times$ & 5 & 0.4B & 98.0 & 7.5 & 12.0 & 5.5 & 3.3 & 17.3 & 2.7 & 0.7 & 3.0 & 3.2 & 4.0 \\
 & 5 & 2.0B & 100.0 & 4.5 & 5.0 & 5.0 & 6.7 & 6.7 & 78.3 & 4.7 & 1.7 & 4.0 & 6.0 \\
 & 5 & 3.5B & 100.0 & 10.0 & 8.0 & 5.5 & 10.0 & 8.0 & 99.7 & 28.0 & 19.7 & 4.0 & 6.8 \\
\midrule
Full $5\times$ & 5 & 0.4B & 99.5 & 99.5 & 99.5 & 97.0 & 94.7 & 86.0 & 14.0 & 3.7 & 3.3 & 6.0 & 7.6 \\
 & 5 & 2.0B & 100.0 & 100.0 & 100.0 & 100.0 & 100.0 & 100.0 & 79.3 & 2.7 & 1.7 & 3.2 & 2.8 \\
 & 5 & 3.5B & 100.0 & 100.0 & 100.0 & 100.0 & 100.0 & 96.0 & 99.7 & 90.0 & 77.3 & 66.0 & 55.2 \\
\bottomrule
\end{tabular*}
\end{table}

\paragraph{Where does the single-step answer appear?}
The deeper feedforward control still has little arithmetic readout halfway through the stack. In the full loop, increasing explicit weight leaves the first-pass answer nearly intact. These two observations motivate separate tests of when an answer appears and how the model uses it.

\begin{table}[H]
\centering
\footnotesize
\setlength{\tabcolsep}{3pt}
\renewcommand{\arraystretch}{1.08}
\caption{Single-step vocabulary readout at $N=1$ (128 pairs, \%). Each feedforward cell gives layer / accuracy, with out denoting the final layer. The full loops use the same readout at the first core exit. Self-transplant errors are zero.}%
\label{tab:pt-depth}
\begin{tabular*}{\linewidth}{@{\extracolsep{\fill}}lrrrr@{}}
\toprule
Feedforward & Halfway & Three quarters & Seven eighths & Output \\
\midrule
24L & 12 / 0.0 & 18 / 11.7 & 21 / 68.8 & out / 100.0 \\
48L & 24 / 1.6 & 36 / 72.7 & 42 / 96.9 & out / 98.4 \\
\midrule
Full loop & Fixed-4 & Seed 1 & Seed 2 & Seed 1, $5\times$ \\
Pass 1 exit & 0.0 & 98.4 & 100.0 & 98.4 \\
\bottomrule
\end{tabular*}
\end{table}

\clearpage
\subsection{Can the Core Finish a Single Step on Its Own?}

A thinner coda leaves less room for arithmetic after the final pass. To see how much work still falls to those layers, we read the answer at the core exit with the model's own final normalization and vocabulary head. We then swap in a donor's state at the answer position and hold the coda MLP outputs at their original host values. A successful transfer requires the exact donor answer.

\begin{table}[H]
\centering
\footnotesize
\setlength{\tabcolsep}{3pt}
\renewcommand{\arraystretch}{1.1}
\caption{Single-step arithmetic at $N=1$ (128 pairs, \%). C1.3--C1.9 index first-pass core layers, U1 the first coda layer. Swap scores the donor after a core-exit transplant. Zero scores the host with all coda MLP outputs zeroed. Clamp scores the donor after transplant with those outputs fixed. Every self-transplant has maximum absolute logit error 0.0.}%
\label{tab:pt-first}
\begin{tabular*}{\linewidth}{@{\extracolsep{\fill}}lrrrrrrrrr@{}}
\toprule
Model & C1.3 & C1.6 & C1.9 & \texttt{C1.out} & U1 & Final & Swap & Zero & Clamp \\
\midrule
6/12/6 & 0.8 & 4.7 & 20.3 & 49.2 & 77.3 & 98.4 & 98.4 & 54.7 & 0.0 \\
6/12/2 & 0.0 & 1.6 & 9.4 & 82.0 & 99.2 & 99.2 & 100.0 & 83.6 & 43.8 \\
Thin $0.2\times$ & 0.0 & 1.6 & 18.0 & 77.3 & 96.9 & 98.4 & 95.3 & 78.9 & 64.1 \\
\bottomrule
\end{tabular*}
\end{table}

The thin coda still helps after one pass. With more passes the picture changes. By the third core exit every single-step answer is readable, and zeroing both coda MLPs leaves accuracy intact at four and five passes. Yet four-step extrapolation stays low at both budgets. A late readout on an isolated problem misses the crucial test of whether the next operation can use an earlier result.

\begin{table}[H]
\centering
\footnotesize
\setlength{\tabcolsep}{3pt}
\renewcommand{\arraystretch}{1.1}
\caption{Core-exit readout within one sweep (128 single-step pairs, \%). $C_j$ denotes the exit of pass $j$. Final, Zero and Clamp use the single-step task, with interventions at the last core exit for Clamp. Long4 scores 250 separate four-step problems at the same $N$. Self is the maximum absolute self-transplant error. Dashes indicate absent passes or codas.}%
\label{tab:pt-multi}
\begin{tabular*}{\linewidth}{@{\extracolsep{\fill}}lrrrrrrrrrrr@{}}
\toprule
Model & $N$ & $C_1$ & $C_2$ & $C_3$ & $C_4$ & $C_5$ & Final & Zero & Clamp & Long4 & Self \\
\midrule
6/12/6 & 4 & 50.0 & 65.6 & 71.9 & 76.6 & --- & 99.2 & 75.0 & 0.0 & 8.0 & 0.0 \\
 & 5 & 50.0 & 65.6 & 71.9 & 76.6 & 78.9 & 99.2 & 78.9 & 0.0 & 7.2 & 0.0 \\
6/12/2 & 4 & 82.0 & 96.1 & 100.0 & 100.0 & --- & 100.0 & 100.0 & 88.3 & 5.6 & 0.0 \\
 & 5 & 82.0 & 96.1 & 100.0 & 100.0 & 100.0 & 100.0 & 100.0 & 89.8 & 6.4 & 0.0 \\
Fixed-4 & 4 & 0.0 & 0.0 & 96.1 & 99.2 & --- & 99.2 & --- & --- & 4.4 & 0.0 \\
Full seed 1 & 4 & 98.4 & 100.0 & 100.0 & 100.0 & --- & 100.0 & --- & --- & 96.0 & 0.0 \\
 & 5 & 98.4 & 100.0 & 100.0 & 100.0 & 100.0 & 100.0 & --- & --- & 96.4 & 0.0 \\
Full seed 2 & 4 & 100.0 & 100.0 & 100.0 & 100.0 & --- & 100.0 & --- & --- & 24.8 & 0.0 \\
\bottomrule
\end{tabular*}
\end{table}

\paragraph{Changing the incentive to write each step.}
We rescale only the checked answers in \texttt{A} and explicit \texttt{AA}/\texttt{AAA}. The implicit programs, their coefficients and the learning-rate schedule stay fixed. The small change in total weight rules out substantial dilution through the loss denominator. Lowering the dose improves transfer under the clamp in the thin loop, yet longer chains still fail. Our $5\times$ stress test raises the full-loop ratio to $44.0{:}1$. Web NLL changes little, while accuracy drops most on reversed subtraction and higher quotients.

\begin{table}[H]
\centering
\scriptsize
\setlength{\tabcolsep}{2pt}
\renewcommand{\arraystretch}{1.17}
\caption{Paired dose contrasts at $N=5$, seed~1. $E/I$ divides explicit arithmetic answer weight by implicit \texttt{AA}/\texttt{AAA} answer weight. $D$ sums update denominators in millions, with change from $1\times$. Web is NLL. Accuracies (\%) include reversed subtraction after remainder and addition followed by remainder at quotient 2 or $\ge3$.}%
\label{tab:pt-dose}
\begin{tabular*}{\linewidth}{@{\extracolsep{\fill}}lrrrrrrrrrrrrr@{}}
\toprule
Layout & Dose & $E/I$ & $D$ & $\Delta$\% & Web & A & AA & AAA & Long4 & Long5 & \texttt{\%-} & $q_2$ & $q_{\ge3}$ \\
\midrule
6/12/2 & $0.2\times$ & 1.76 & 2,974.253 & -0.22 & 3.011 & 99.7 & 28.0 & 19.7 & 4.0 & 6.8 & 7.5 & 0.5 & 0.5 \\
6/12/2 & $1\times$ & 8.80 & 2,980.691 & 0.00 & 3.010 & 99.7 & 19.0 & 13.3 & 6.4 & 3.6 & 3.0 & 0.0 & 2.5 \\
0/24/0 & $1\times$ & 8.80 & 2,980.691 & 0.00 & 3.007 & 100.0 & 99.7 & 99.0 & 96.4 & 88.4 & 78.5 & 67.5 & 45.0 \\
0/24/0 & $5\times$ & 43.99 & 3,012.883 & +1.08 & 3.012 & 99.7 & 90.0 & 77.3 & 66.0 & 55.2 & 3.0 & 5.5 & 0.0 \\
\bottomrule
\end{tabular*}
\end{table}

\clearpage
\subsection{Which States Carry a Result into the Next Pass?}

\paragraph{A counterfactual with a distinct answer.}
We pair programs with identical operators and aligned token positions, changing the values in the initial assignments. After pass $j$ we replace selected host states with donor states and let the host finish its four passes. The target applies the remaining host operations to the donor's first $j$ steps. We require the host, donor and both crossed answers to be distinct at each cut.

For example, the host computes $(88+15-16)\bmod84$ and then adds 61. The donor computes $(90+16-7)\bmod80$ and adds 67. At the third cut, a successful transplant gives the host the donor's remainder, 19. The host should now produce $19+61=80$. Its own answer is 64 and the donor's is 86.

\begin{table}[H]
\centering
\scriptsize
\setlength{\tabcolsep}{2.2pt}
\renewcommand{\arraystretch}{1.11}
\caption{Long4 at $N=4$. The first three scores are exact crossed-answer rates (\%) on the $m$ pairs solved on both sides before intervention. We patch states on all arithmetic assignment lines (Expr.), on literal assignment lines (Oper.) or at the final prediction position (Slot). For expression patches, X, H, D and O count crossed, host, donor and other answers among $m$. The $\pm2$ count includes exact hits. The last three site columns count exact crosses over all 128 pairs. Self gives the largest absolute logit difference after a self-transplant.}%
\label{tab:pt-patch}
\begin{tabular*}{\linewidth}{@{\extracolsep{\fill}}lrrrrrrrrrrrrrr@{}}
\toprule
 & & & \multicolumn{3}{c}{Crossed (\%)} & \multicolumn{5}{c}{Expression counts ($/m$)} & \multicolumn{3}{c}{Crossed (/128)} & \\
\cmidrule(lr){4-6}\cmidrule(lr){7-11}\cmidrule(lr){12-14}
Full loop & $m$ & $j$ & Expr. & Oper. & Slot & X & H & D & O & $\pm2$ & Expr. & Oper. & Slot & Self \\
\midrule
Full seed 1 & 115 & 1 & 63.5 & 0.9 & 0.0 & 73 & 2 & 3 & 37 & 115 & 81 & 2 & 0 & 0.0 \\
 & 115 & 2 & 69.6 & 0.9 & 0.0 & 80 & 1 & 1 & 33 & 115 & 86 & 1 & 0 & 0.0 \\
 & 115 & 3 & 89.6 & 3.5 & 0.0 & 103 & 0 & 2 & 10 & 115 & 109 & 4 & 1 & 0.0 \\
\midrule
Full seed 2 & 10 & 1 & 20.0 & 0.0 & 0.0 & 2 & 0 & 0 & 8 & 8 & 24 & 2 & 2 & 0.0 \\
 & 10 & 2 & 30.0 & 0.0 & 0.0 & 3 & 1 & 0 & 6 & 8 & 21 & 1 & 1 & 0.0 \\
 & 10 & 3 & 100.0 & 0.0 & 0.0 & 10 & 0 & 0 & 0 & 10 & 28 & 3 & 0 & 0.0 \\
\midrule
Full $5\times$ & 58 & 1 & 0.0 & 0.0 & 0.0 & 0 & 47 & 0 & 11 & 11 & 0 & 1 & 0 & 0.0 \\
 & 58 & 2 & 6.9 & 0.0 & 0.0 & 4 & 1 & 2 & 51 & 15 & 11 & 2 & 3 & 0.0 \\
 & 58 & 3 & 13.8 & 0.0 & 0.0 & 8 & 5 & 4 & 41 & 37 & 16 & 0 & 0 & 0.0 \\
\midrule
Fixed-4 & 1 & 1 & 0.0 & 0.0 & 0.0 & 0 & 1 & 0 & 0 & 1 & 7 & 8 & 7 & 0.0 \\
 & 1 & 2 & 0.0 & 0.0 & 0.0 & 0 & 1 & 0 & 0 & 0 & 4 & 4 & 1 & 0.0 \\
 & 1 & 3 & 0.0 & 0.0 & 0.0 & 0 & 0 & 0 & 1 & 1 & 3 & 6 & 4 & 0.0 \\
\bottomrule
\end{tabular*}
\end{table}

\paragraph{Early activation.}
At fivefold explicit weight the first pass still makes the isolated answer readable, yet its expression states yield no exact crosses on the first cut. The loss of early handoff persists when we include all pairs.

\paragraph{Readable results.}
At the original dose, both variable-pass seeds show the signature of circuit reuse. After an expression transplant the host applies its own final operation to the donor's intermediate value. Transplanting only the input assignments or the answer slot rarely produces that result. The second seed solves far fewer pairs jointly, which explains how perfect conditional transfer can coexist with poor four-step accuracy. Only one pair qualifies for Fixed-4.

\subsection{Inference Passes and Generalization}

We freeze the final checkpoint, disable prefix caching and stop each prompt just before the final answer. We score the top token over the full vocabulary unless the table restricts decoding to integers. Reversing batch order reproduces every prediction. Tables~\ref{tab:pt-arith}--\ref{tab:pt-var-m} retain each measured budget. The non-looped models have one forward depth. For Fixed-4 only $N=4$ matches training, and for the variable loops $N=6,7$ extend beyond training.

The strict operator tests use familiar arithmetic facts in unseen orders. Reversing subtraction asks for $c-(a\bmod b)$. For $(a+b)\bmod c$ we split by $q=\lfloor(a+b)/c\rfloor$. The $q=2$ column reproduces the add-then-mod scores in Table~\ref{tab:pretrain-main}. The higher-quotient group tests whether the model can continue beyond that case.

\clearpage

\begin{table}[H]
\centering
\scriptsize
\setlength{\tabcolsep}{1.6pt}
\renewcommand{\arraystretch}{1.085}
\caption{Held-out NLL per token and arithmetic accuracy (\%). Each natural split contains 512 rows of 511 predictions. A through AAA have 300 items each, Long4 and Long5 have 250 each, and each transition test has 200. Rev.\ reverses the subtraction operands. Bold $N$ marks the primary budget throughout. Full is variable \texttt{0/24/0}, Thin is \texttt{6/12/2}. Unmarked doses are $1\times$.}%
\label{tab:pt-arith}
\begin{tabular*}{\linewidth}{@{\extracolsep{\fill}}lrrrrrrrrrrrrrrr@{}}
\toprule
 &  & \multicolumn{3}{c}{Natural NLL} & \multicolumn{3}{c}{Familiar lengths} & \multicolumn{2}{c}{Longer chains} & \multicolumn{2}{c}{Unseen} & \multicolumn{4}{c}{Strict transitions} \\
\cmidrule(lr){3-5}\cmidrule(lr){6-8}\cmidrule(lr){9-10}\cmidrule(lr){11-12}\cmidrule(lr){13-16}
Model & $N$ & Web & Python & Math & A & AA & AAA & Long4 & Long5 & \texttt{\%-} & \texttt{+\%} & Rev. & $q{=}1$ & $q{=}2$ & $q{\ge}3$ \\
\midrule
24L & \textbf{1} & 3.034 & 1.380 & 0.920 & 100.0 & 86.7 & 61.7 & 2.8 & 3.6 & 76.5 & 59.5 & 13.5 & 68.0 & 1.0 & 0.5 \\
48L & \textbf{1} & 2.950 & 1.330 & 0.864 & 98.3 & 38.7 & 22.7 & 4.0 & 2.0 & 19.0 & 7.5 & 12.5 & 8.5 & 0.0 & 2.0 \\
\midrule
6/12/6 & 1 & 3.057 & 1.394 & 0.936 & 98.7 & 4.0 & 5.3 & 4.4 & 5.6 & 3.5 & 3.5 & 0.0 & 3.0 & 0.0 & 1.5 \\
 & 2 & 3.006 & 1.362 & 0.900 & 99.3 & 10.7 & 4.3 & 8.8 & 5.2 & 1.5 & 7.0 & 2.5 & 3.5 & 0.0 & 0.0 \\
 & 3 & 2.996 & 1.356 & 0.895 & 99.0 & 11.0 & 4.0 & 8.0 & 6.4 & 2.5 & 6.5 & 2.0 & 4.0 & 0.0 & 0.0 \\
 & 4 & 2.996 & 1.359 & 0.896 & 99.0 & 12.0 & 3.3 & 8.0 & 6.0 & 3.0 & 5.5 & 3.5 & 5.5 & 0.5 & 1.0 \\
 & \textbf{5} & 3.000 & 1.365 & 0.902 & 99.3 & 12.0 & 2.3 & 7.2 & 6.4 & 2.5 & 7.0 & 3.5 & 4.5 & 0.5 & 1.0 \\
 & 6 & 3.006 & 1.374 & 0.909 & 99.7 & 12.3 & 3.3 & 6.8 & 6.8 & 3.0 & 8.0 & 3.0 & 4.5 & 0.5 & 0.0 \\
 & 7 & 3.012 & 1.384 & 0.917 & 99.7 & 12.0 & 2.7 & 6.8 & 6.0 & 2.5 & 7.5 & 2.5 & 5.0 & 0.5 & 0.0 \\
\midrule
6/12/2 & 1 & 3.073 & 1.398 & 0.942 & 98.7 & 4.3 & 4.3 & 7.2 & 8.4 & 10.5 & 4.0 & 0.5 & 3.0 & 2.0 & 2.0 \\
 & 2 & 3.015 & 1.367 & 0.907 & 99.7 & 14.7 & 7.0 & 3.6 & 4.4 & 3.0 & 5.0 & 5.5 & 6.0 & 1.0 & 2.5 \\
 & 3 & 3.004 & 1.362 & 0.901 & 100.0 & 19.3 & 13.0 & 4.8 & 4.8 & 1.0 & 6.0 & 4.5 & 7.0 & 0.0 & 2.5 \\
 & 4 & 3.005 & 1.366 & 0.904 & 100.0 & 20.0 & 13.3 & 5.6 & 4.0 & 1.5 & 6.0 & 4.0 & 6.5 & 0.0 & 3.0 \\
 & \textbf{5} & 3.010 & 1.374 & 0.910 & 99.7 & 19.0 & 13.3 & 6.4 & 3.6 & 2.5 & 6.0 & 3.0 & 7.5 & 0.0 & 2.5 \\
 & 6 & 3.018 & 1.385 & 0.919 & 99.7 & 18.0 & 11.7 & 6.4 & 3.2 & 2.0 & 6.5 & 2.0 & 8.0 & 0.0 & 2.5 \\
 & 7 & 3.026 & 1.399 & 0.928 & 99.7 & 19.3 & 12.7 & 6.0 & 3.6 & 2.5 & 7.0 & 2.0 & 7.5 & 0.0 & 3.0 \\
\midrule
Fixed-4 & 1 & 6.905 & 5.630 & 4.725 & 0.0 & 0.0 & 0.0 & 0.0 & 0.0 & 0.0 & 0.0 & 0.0 & 0.0 & 0.0 & 0.0 \\
 & 2 & 6.160 & 4.691 & 3.760 & 0.3 & 0.0 & 0.0 & 0.0 & 0.0 & 0.0 & 0.0 & 0.0 & 0.0 & 0.0 & 0.0 \\
 & 3 & 5.172 & 3.955 & 2.921 & 97.0 & 0.3 & 0.7 & 1.6 & 1.2 & 0.0 & 0.0 & 1.5 & 0.0 & 0.0 & 0.5 \\
 & \textbf{4} & 2.954 & 1.325 & 0.861 & 99.3 & 70.3 & 21.3 & 4.4 & 2.4 & 68.0 & 35.5 & 14.5 & 37.5 & 15.0 & 11.5 \\
 & 5 & 3.262 & 1.791 & 1.351 & 98.3 & 53.7 & 17.7 & 6.4 & 2.8 & 53.0 & 34.5 & 4.5 & 35.0 & 16.0 & 12.5 \\
 & 6 & 4.067 & 3.448 & 2.762 & 77.7 & 40.3 & 12.7 & 7.6 & 4.0 & 38.0 & 26.5 & 3.0 & 24.0 & 8.5 & 7.5 \\
 & 7 & 3.723 & 2.081 & 1.233 & 18.3 & 9.3 & 5.0 & 4.4 & 2.0 & 18.0 & 17.0 & 0.0 & 13.5 & 10.5 & 5.5 \\
\midrule
Full seed 1 & 1 & 3.090 & 1.424 & 0.957 & 98.7 & 2.3 & 2.0 & 3.2 & 1.2 & 0.0 & 5.0 & 0.0 & 1.5 & 1.5 & 1.5 \\
 & 2 & 3.014 & 1.368 & 0.899 & 99.7 & 99.7 & 5.7 & 2.0 & 3.2 & 91.5 & 96.0 & 60.5 & 97.5 & 48.0 & 38.5 \\
 & 3 & 3.005 & 1.361 & 0.892 & 100.0 & 100.0 & 97.0 & 6.8 & 6.0 & 96.5 & 98.5 & 86.0 & 99.5 & 70.5 & 48.0 \\
 & 4 & 3.005 & 1.362 & 0.892 & 100.0 & 99.7 & 99.7 & 96.0 & 12.8 & 96.0 & 98.0 & 80.5 & 99.5 & 68.5 & 45.5 \\
 & \textbf{5} & 3.007 & 1.363 & 0.894 & 100.0 & 99.7 & 99.0 & 96.4 & 88.4 & 95.5 & 97.0 & 78.5 & 99.5 & 67.5 & 45.0 \\
 & 6 & 3.009 & 1.365 & 0.895 & 100.0 & 99.7 & 98.7 & 96.4 & 92.4 & 96.0 & 97.0 & 78.5 & 99.5 & 67.0 & 45.0 \\
 & 7 & 3.011 & 1.366 & 0.895 & 100.0 & 99.7 & 98.7 & 95.6 & 92.4 & 96.5 & 97.0 & 79.0 & 99.0 & 66.0 & 46.0 \\
\midrule
Full seed 2 & 1 & 3.086 & 1.418 & 0.954 & 99.7 & 3.0 & 2.7 & 3.2 & 2.8 & 2.0 & 3.0 & 0.0 & 2.0 & 1.5 & 1.5 \\
 & 2 & 3.011 & 1.364 & 0.898 & 100.0 & 99.7 & 2.3 & 3.6 & 3.2 & 91.5 & 94.0 & 97.0 & 93.5 & 42.5 & 28.0 \\
 & 3 & 3.003 & 1.358 & 0.893 & 100.0 & 99.0 & 97.7 & 3.6 & 3.6 & 96.0 & 94.0 & 97.0 & 98.0 & 55.0 & 34.0 \\
 & 4 & 3.004 & 1.359 & 0.893 & 100.0 & 99.0 & 98.0 & 24.8 & 2.0 & 96.5 & 91.0 & 94.0 & 98.5 & 58.5 & 35.5 \\
 & \textbf{5} & 3.006 & 1.360 & 0.895 & 100.0 & 98.0 & 97.7 & 35.2 & 6.0 & 93.5 & 90.0 & 86.0 & 96.5 & 55.5 & 37.5 \\
 & 6 & 3.008 & 1.361 & 0.895 & 100.0 & 95.7 & 93.7 & 38.4 & 9.2 & 85.0 & 81.0 & 77.0 & 86.5 & 45.5 & 33.0 \\
 & 7 & 3.009 & 1.362 & 0.896 & 100.0 & 92.0 & 87.0 & 43.2 & 10.0 & 76.5 & 73.5 & 69.5 & 76.0 & 43.0 & 29.0 \\
\midrule
Thin $0.2\times$ & 1 & 3.074 & 1.399 & 0.944 & 98.3 & 3.7 & 2.7 & 3.6 & 3.6 & 6.5 & 2.0 & 0.0 & 3.5 & 1.0 & 5.5 \\
 & 2 & 3.015 & 1.367 & 0.908 & 99.3 & 22.0 & 12.7 & 3.6 & 6.8 & 3.5 & 4.0 & 6.5 & 3.0 & 0.0 & 0.0 \\
 & 3 & 3.004 & 1.362 & 0.902 & 99.7 & 24.3 & 17.0 & 4.4 & 7.2 & 4.5 & 5.5 & 8.5 & 4.0 & 0.0 & 0.0 \\
 & 4 & 3.005 & 1.366 & 0.904 & 99.7 & 26.7 & 18.3 & 5.6 & 6.8 & 5.0 & 6.0 & 9.0 & 5.0 & 0.0 & 0.0 \\
 & \textbf{5} & 3.011 & 1.374 & 0.910 & 99.7 & 28.0 & 19.7 & 4.0 & 6.8 & 4.0 & 6.0 & 7.5 & 5.0 & 0.5 & 0.5 \\
 & 6 & 3.019 & 1.385 & 0.918 & 99.3 & 28.3 & 21.0 & 4.8 & 5.6 & 3.0 & 5.0 & 8.0 & 4.5 & 0.5 & 0.5 \\
 & 7 & 3.027 & 1.398 & 0.928 & 99.3 & 28.7 & 19.3 & 5.6 & 5.6 & 3.0 & 4.5 & 8.5 & 5.0 & 0.5 & 0.5 \\
\midrule
Full $5\times$ & 1 & 3.094 & 1.427 & 0.963 & 99.0 & 2.3 & 2.3 & 3.6 & 2.8 & 6.5 & 2.0 & 1.0 & 1.0 & 2.5 & 3.0 \\
 & 2 & 3.018 & 1.370 & 0.905 & 99.0 & 68.3 & 17.0 & 6.0 & 5.6 & 65.5 & 50.5 & 0.5 & 61.0 & 3.0 & 0.5 \\
 & 3 & 3.009 & 1.364 & 0.899 & 99.0 & 88.3 & 74.7 & 42.8 & 17.2 & 85.5 & 75.5 & 4.0 & 85.5 & 7.0 & 1.0 \\
 & 4 & 3.010 & 1.365 & 0.899 & 99.3 & 88.7 & 77.3 & 64.8 & 48.4 & 89.0 & 73.5 & 3.5 & 87.5 & 5.0 & 0.0 \\
 & \textbf{5} & 3.012 & 1.367 & 0.900 & 99.7 & 90.0 & 77.3 & 66.0 & 55.2 & 87.5 & 72.0 & 3.0 & 86.0 & 5.5 & 0.0 \\
 & 6 & 3.014 & 1.368 & 0.901 & 99.7 & 88.7 & 76.0 & 66.4 & 56.0 & 87.5 & 72.5 & 3.5 & 86.5 & 5.5 & 0.5 \\
 & 7 & 3.016 & 1.369 & 0.902 & 99.7 & 88.3 & 76.0 & 64.4 & 55.6 & 86.5 & 71.0 & 3.5 & 85.0 & 5.5 & 0.0 \\
\bottomrule
\end{tabular*}
\end{table}

\clearpage

\begin{table}[H]
\centering
\scriptsize
\setlength{\tabcolsep}{1.6pt}
\renewcommand{\arraystretch}{1.085}
\caption{Lookup, mixed chains and held-out operand pairs (\%). L1--L4 have 200 items each and L5--L6 have 150. The standard LA and AL sets have 300 each. Each novel set has 200. Increasing the pass budget lets the thick coda reach six hops, whereas neither thin-coda run reliably solves two.}%
\label{tab:pt-lookup}
\begin{tabular*}{\linewidth}{@{\extracolsep{\fill}}lrrrrrrrrrrrrrr@{}}
\toprule
 &  & \multicolumn{6}{c}{Standard lookup} & \multicolumn{2}{c}{Mixed} & \multicolumn{5}{c}{Novel operands} \\
\cmidrule(lr){3-8}\cmidrule(lr){9-10}\cmidrule(lr){11-15}
Model & $N$ & L1 & L2 & L3 & L4 & L5 & L6 & LA & AL & A & AA & AAA & LA & AL \\
\midrule
24L & \textbf{1} & 100.0 & 10.5 & 6.0 & 6.5 & 5.3 & 6.0 & 97.0 & 5.3 & 100.0 & 91.5 & 65.5 & 95.0 & 3.5 \\
48L & \textbf{1} & 100.0 & 11.5 & 7.0 & 7.0 & 8.0 & 8.0 & 98.3 & 6.3 & 100.0 & 34.0 & 20.5 & 97.0 & 5.0 \\
\midrule
6/12/6 & 1 & 100.0 & 27.0 & 8.0 & 5.0 & 4.0 & 3.3 & 0.3 & 7.0 & 98.0 & 3.0 & 2.5 & 0.5 & 11.0 \\
 & 2 & 100.0 & 100.0 & 45.0 & 8.0 & 6.7 & 8.7 & 94.7 & 8.0 & 99.0 & 12.0 & 4.5 & 93.5 & 8.0 \\
 & 3 & 100.0 & 100.0 & 100.0 & 58.5 & 6.7 & 8.7 & 95.3 & 9.0 & 99.0 & 16.0 & 7.0 & 92.0 & 7.5 \\
 & 4 & 100.0 & 100.0 & 100.0 & 100.0 & 20.7 & 8.0 & 95.7 & 10.0 & 99.0 & 13.5 & 6.0 & 93.0 & 8.0 \\
 & \textbf{5} & 100.0 & 100.0 & 100.0 & 100.0 & 98.0 & 14.7 & 95.3 & 10.0 & 99.0 & 13.5 & 6.0 & 93.5 & 7.0 \\
 & 6 & 100.0 & 100.0 & 100.0 & 100.0 & 100.0 & 56.7 & 95.3 & 10.0 & 99.0 & 11.0 & 6.0 & 92.0 & 8.0 \\
 & 7 & 100.0 & 100.0 & 100.0 & 100.0 & 100.0 & 97.3 & 95.3 & 9.0 & 99.0 & 10.5 & 6.0 & 92.0 & 8.5 \\
\midrule
6/12/2 & 1 & 100.0 & 6.0 & 7.5 & 6.5 & 9.3 & 7.3 & 89.0 & 9.3 & 99.5 & 2.0 & 3.0 & 86.5 & 6.5 \\
 & 2 & 100.0 & 10.0 & 9.0 & 8.5 & 8.0 & 8.7 & 94.7 & 9.3 & 99.5 & 14.0 & 8.0 & 92.5 & 7.5 \\
 & 3 & 100.0 & 8.0 & 10.5 & 7.5 & 10.0 & 7.3 & 97.0 & 9.0 & 99.5 & 18.5 & 8.5 & 93.5 & 7.0 \\
 & 4 & 100.0 & 7.5 & 9.5 & 6.0 & 8.7 & 8.7 & 97.7 & 7.7 & 99.5 & 20.5 & 11.0 & 94.0 & 7.5 \\
 & \textbf{5} & 100.0 & 7.0 & 9.5 & 6.5 & 8.7 & 6.7 & 97.7 & 7.0 & 99.5 & 19.5 & 11.5 & 94.0 & 8.0 \\
 & 6 & 100.0 & 7.0 & 10.0 & 8.0 & 10.0 & 8.0 & 97.7 & 7.0 & 99.5 & 21.0 & 10.0 & 94.5 & 9.0 \\
 & 7 & 100.0 & 7.0 & 9.5 & 7.0 & 9.3 & 8.0 & 97.7 & 6.7 & 99.5 & 21.5 & 12.0 & 94.5 & 9.0 \\
\midrule
Fixed-4 & 1 & 0.0 & 0.0 & 0.0 & 0.0 & 0.0 & 0.0 & 0.0 & 0.0 & 0.0 & 0.0 & 0.0 & 0.0 & 0.0 \\
 & 2 & 0.0 & 0.0 & 0.0 & 0.0 & 0.0 & 0.0 & 0.0 & 0.0 & 0.0 & 0.0 & 0.0 & 0.0 & 0.0 \\
 & 3 & 16.5 & 15.5 & 5.5 & 0.0 & 0.0 & 0.0 & 0.0 & 3.3 & 96.5 & 0.0 & 0.5 & 0.0 & 3.5 \\
 & \textbf{4} & 100.0 & 100.0 & 100.0 & 100.0 & 94.7 & 10.7 & 95.3 & 12.0 & 99.5 & 74.5 & 28.0 & 92.5 & 6.5 \\
 & 5 & 90.5 & 80.0 & 77.0 & 75.5 & 64.0 & 8.0 & 94.0 & 9.0 & 97.0 & 55.5 & 24.5 & 91.0 & 11.0 \\
 & 6 & 16.0 & 6.5 & 2.0 & 1.0 & 0.0 & 0.0 & 58.0 & 3.7 & 67.0 & 38.0 & 15.5 & 58.5 & 5.0 \\
 & 7 & 23.0 & 20.0 & 25.0 & 25.0 & 31.3 & 15.3 & 9.3 & 8.3 & 14.5 & 10.0 & 6.0 & 7.0 & 7.5 \\
\midrule
Full seed 1 & 1 & 100.0 & 12.0 & 6.5 & 6.5 & 6.0 & 8.0 & 1.0 & 5.0 & 99.0 & 1.0 & 2.5 & 0.5 & 7.5 \\
 & 2 & 100.0 & 100.0 & 93.0 & 10.0 & 5.3 & 9.3 & 95.7 & 8.0 & 99.5 & 99.0 & 8.0 & 93.5 & 7.0 \\
 & 3 & 100.0 & 100.0 & 100.0 & 100.0 & 24.0 & 10.7 & 97.3 & 9.0 & 100.0 & 99.5 & 97.0 & 95.5 & 8.5 \\
 & 4 & 100.0 & 100.0 & 100.0 & 100.0 & 99.3 & 44.7 & 97.3 & 9.7 & 100.0 & 99.5 & 98.0 & 96.0 & 8.0 \\
 & \textbf{5} & 100.0 & 100.0 & 100.0 & 100.0 & 100.0 & 97.3 & 97.7 & 10.7 & 100.0 & 99.5 & 98.0 & 96.0 & 8.5 \\
 & 6 & 100.0 & 100.0 & 100.0 & 100.0 & 100.0 & 100.0 & 97.0 & 11.0 & 100.0 & 99.5 & 97.5 & 96.5 & 8.5 \\
 & 7 & 100.0 & 100.0 & 100.0 & 100.0 & 100.0 & 100.0 & 96.7 & 11.3 & 100.0 & 99.5 & 98.0 & 96.5 & 7.5 \\
\midrule
Full seed 2 & 1 & 100.0 & 2.0 & 5.5 & 2.5 & 3.3 & 4.0 & 4.0 & 7.7 & 100.0 & 4.0 & 1.5 & 4.0 & 4.5 \\
 & 2 & 100.0 & 100.0 & 62.0 & 8.0 & 9.3 & 8.7 & 98.0 & 9.3 & 100.0 & 98.0 & 0.5 & 96.0 & 8.0 \\
 & 3 & 100.0 & 100.0 & 100.0 & 99.5 & 24.7 & 10.0 & 99.3 & 9.3 & 100.0 & 98.5 & 98.5 & 97.0 & 8.5 \\
 & 4 & 100.0 & 100.0 & 100.0 & 100.0 & 100.0 & 40.0 & 99.0 & 8.3 & 100.0 & 98.0 & 99.0 & 97.0 & 8.5 \\
 & \textbf{5} & 100.0 & 100.0 & 100.0 & 100.0 & 100.0 & 100.0 & 99.0 & 9.0 & 100.0 & 95.0 & 98.5 & 96.5 & 7.0 \\
 & 6 & 100.0 & 100.0 & 100.0 & 100.0 & 100.0 & 100.0 & 99.0 & 8.3 & 100.0 & 91.0 & 93.5 & 97.0 & 7.0 \\
 & 7 & 100.0 & 100.0 & 100.0 & 100.0 & 100.0 & 100.0 & 99.0 & 8.0 & 100.0 & 87.0 & 85.0 & 96.0 & 7.0 \\
\midrule
Thin $0.2\times$ & 1 & 100.0 & 6.5 & 6.5 & 5.5 & 6.0 & 7.3 & 90.0 & 8.0 & 98.0 & 3.0 & 3.0 & 86.5 & 8.5 \\
 & 2 & 100.0 & 7.5 & 6.5 & 4.5 & 10.0 & 8.0 & 97.3 & 7.7 & 99.5 & 27.0 & 12.0 & 92.0 & 7.0 \\
 & 3 & 100.0 & 8.5 & 10.0 & 5.0 & 8.0 & 6.0 & 98.0 & 8.0 & 99.5 & 31.5 & 15.5 & 93.5 & 5.5 \\
 & 4 & 100.0 & 9.5 & 8.0 & 6.0 & 9.3 & 8.7 & 98.0 & 7.0 & 99.5 & 31.5 & 13.0 & 93.5 & 6.5 \\
 & \textbf{5} & 100.0 & 10.0 & 8.0 & 5.5 & 10.0 & 8.0 & 98.0 & 7.7 & 99.5 & 31.0 & 12.5 & 94.5 & 6.0 \\
 & 6 & 100.0 & 10.5 & 8.5 & 7.0 & 10.0 & 6.7 & 98.0 & 7.0 & 99.5 & 29.5 & 12.5 & 94.5 & 5.0 \\
 & 7 & 100.0 & 10.5 & 8.0 & 7.0 & 10.0 & 6.0 & 98.3 & 7.0 & 99.5 & 28.0 & 13.0 & 95.0 & 5.0 \\
\midrule
Full $5\times$ & 1 & 100.0 & 7.0 & 9.0 & 8.0 & 8.0 & 6.7 & 0.3 & 8.0 & 99.5 & 1.5 & 1.5 & 1.0 & 9.5 \\
 & 2 & 100.0 & 100.0 & 97.5 & 9.5 & 8.7 & 6.7 & 91.0 & 6.7 & 99.5 & 73.5 & 9.5 & 91.0 & 8.5 \\
 & 3 & 100.0 & 100.0 & 100.0 & 100.0 & 8.0 & 9.3 & 91.7 & 7.7 & 99.5 & 87.0 & 67.5 & 90.0 & 7.5 \\
 & 4 & 100.0 & 100.0 & 100.0 & 100.0 & 100.0 & 24.7 & 91.7 & 8.7 & 99.5 & 87.5 & 75.0 & 89.5 & 9.0 \\
 & \textbf{5} & 100.0 & 100.0 & 100.0 & 100.0 & 100.0 & 96.0 & 92.3 & 9.7 & 99.5 & 88.0 & 76.0 & 89.5 & 8.5 \\
 & 6 & 100.0 & 100.0 & 100.0 & 100.0 & 100.0 & 100.0 & 92.7 & 8.3 & 99.5 & 88.0 & 75.0 & 89.5 & 8.0 \\
 & 7 & 100.0 & 100.0 & 100.0 & 100.0 & 100.0 & 100.0 & 91.0 & 7.7 & 99.0 & 88.5 & 74.0 & 88.5 & 8.0 \\
\bottomrule
\end{tabular*}
\end{table}

\clearpage

\begin{table}[H]
\centering
\scriptsize
\setlength{\tabcolsep}{1.6pt}
\renewcommand{\arraystretch}{1.085}
\caption{Longer mixed chains and matched lookup accuracy (\%, 100 items per column). Read operations from left to right. Matched prompts provide four dictionaries at every depth, holding the number of available tables fixed as the number of required lookups changes.}%
\label{tab:pt-mixed}
\begin{tabular*}{\linewidth}{@{\extracolsep{\fill}}lrrrrrrrrrrrrrr@{}}
\toprule
 &  & \multicolumn{9}{c}{Unseen mixed chains} & \multicolumn{4}{c}{Four dictionaries} \\
\cmidrule(lr){3-11}\cmidrule(lr){12-15}
Model & $N$ & LAA & AAL & LAL & ALA & LLA & ALL & LLAA & AALL & LAAL & L1 & L2 & L3 & L4 \\
\midrule
24L & \textbf{1} & 0.0 & 7.0 & 6.0 & 3.0 & 1.0 & 8.0 & 1.0 & 6.0 & 9.0 & 0.0 & 0.0 & 0.0 & 4.0 \\
48L & \textbf{1} & 1.0 & 10.0 & 12.0 & 2.0 & 0.0 & 10.0 & 0.0 & 3.0 & 12.0 & 0.0 & 0.0 & 1.0 & 7.0 \\
\midrule
6/12/6 & 1 & 0.0 & 7.0 & 13.0 & 0.0 & 0.0 & 6.0 & 0.0 & 7.0 & 7.0 & 0.0 & 0.0 & 1.0 & 7.0 \\
 & 2 & 0.0 & 9.0 & 10.0 & 2.0 & 0.0 & 6.0 & 0.0 & 12.0 & 9.0 & 0.0 & 0.0 & 0.0 & 9.0 \\
 & 3 & 0.0 & 10.0 & 6.0 & 1.0 & 0.0 & 7.0 & 0.0 & 12.0 & 10.0 & 0.0 & 0.0 & 31.0 & 24.0 \\
 & 4 & 0.0 & 11.0 & 7.0 & 1.0 & 0.0 & 8.0 & 0.0 & 12.0 & 10.0 & 0.0 & 0.0 & 0.0 & 100.0 \\
 & \textbf{5} & 0.0 & 10.0 & 6.0 & 1.0 & 0.0 & 9.0 & 0.0 & 10.0 & 7.0 & 0.0 & 0.0 & 0.0 & 100.0 \\
 & 6 & 0.0 & 9.0 & 6.0 & 1.0 & 0.0 & 7.0 & 0.0 & 9.0 & 7.0 & 0.0 & 0.0 & 0.0 & 100.0 \\
 & 7 & 0.0 & 8.0 & 8.0 & 2.0 & 0.0 & 6.0 & 0.0 & 8.0 & 7.0 & 0.0 & 0.0 & 0.0 & 100.0 \\
\midrule
6/12/2 & 1 & 0.0 & 8.0 & 7.0 & 0.0 & 0.0 & 6.0 & 1.0 & 12.0 & 5.0 & 0.0 & 0.0 & 1.0 & 8.0 \\
 & 2 & 0.0 & 13.0 & 5.0 & 2.0 & 0.0 & 4.0 & 0.0 & 6.0 & 9.0 & 0.0 & 0.0 & 0.0 & 8.0 \\
 & 3 & 0.0 & 15.0 & 6.0 & 1.0 & 0.0 & 5.0 & 0.0 & 4.0 & 9.0 & 0.0 & 0.0 & 0.0 & 9.0 \\
 & 4 & 0.0 & 10.0 & 5.0 & 0.0 & 0.0 & 6.0 & 0.0 & 3.0 & 10.0 & 0.0 & 0.0 & 0.0 & 7.0 \\
 & \textbf{5} & 0.0 & 11.0 & 4.0 & 0.0 & 1.0 & 7.0 & 0.0 & 4.0 & 9.0 & 0.0 & 0.0 & 0.0 & 9.0 \\
 & 6 & 0.0 & 11.0 & 6.0 & 0.0 & 0.0 & 7.0 & 0.0 & 5.0 & 9.0 & 0.0 & 0.0 & 0.0 & 7.0 \\
 & 7 & 0.0 & 11.0 & 7.0 & 1.0 & 0.0 & 8.0 & 0.0 & 4.0 & 10.0 & 0.0 & 0.0 & 0.0 & 6.0 \\
\midrule
Fixed-4 & 1 & 0.0 & 0.0 & 0.0 & 0.0 & 0.0 & 0.0 & 0.0 & 0.0 & 0.0 & 0.0 & 0.0 & 0.0 & 0.0 \\
 & 2 & 0.0 & 0.0 & 0.0 & 0.0 & 0.0 & 0.0 & 0.0 & 0.0 & 0.0 & 0.0 & 0.0 & 0.0 & 0.0 \\
 & 3 & 1.0 & 1.0 & 0.0 & 0.0 & 0.0 & 0.0 & 0.0 & 1.0 & 0.0 & 0.0 & 0.0 & 0.0 & 0.0 \\
 & \textbf{4} & 0.0 & 10.0 & 5.0 & 2.0 & 0.0 & 7.0 & 0.0 & 11.0 & 10.0 & 0.0 & 0.0 & 0.0 & 100.0 \\
 & 5 & 0.0 & 5.0 & 6.0 & 3.0 & 0.0 & 6.0 & 0.0 & 9.0 & 9.0 & 0.0 & 0.0 & 0.0 & 81.0 \\
 & 6 & 0.0 & 1.0 & 1.0 & 2.0 & 0.0 & 3.0 & 0.0 & 2.0 & 0.0 & 0.0 & 0.0 & 0.0 & 2.0 \\
 & 7 & 0.0 & 7.0 & 9.0 & 0.0 & 0.0 & 11.0 & 0.0 & 5.0 & 9.0 & 0.0 & 0.0 & 0.0 & 15.0 \\
\midrule
Full seed 1 & 1 & 2.0 & 7.0 & 7.0 & 0.0 & 0.0 & 8.0 & 0.0 & 4.0 & 8.0 & 1.0 & 0.0 & 2.0 & 5.0 \\
 & 2 & 1.0 & 8.0 & 1.0 & 4.0 & 0.0 & 10.0 & 0.0 & 7.0 & 2.0 & 0.0 & 0.0 & 3.0 & 7.0 \\
 & 3 & 1.0 & 8.0 & 0.0 & 1.0 & 0.0 & 11.0 & 0.0 & 9.0 & 3.0 & 0.0 & 0.0 & 0.0 & 100.0 \\
 & 4 & 1.0 & 9.0 & 1.0 & 1.0 & 0.0 & 11.0 & 0.0 & 7.0 & 3.0 & 0.0 & 0.0 & 0.0 & 100.0 \\
 & \textbf{5} & 1.0 & 10.0 & 2.0 & 1.0 & 0.0 & 10.0 & 0.0 & 5.0 & 4.0 & 0.0 & 0.0 & 0.0 & 100.0 \\
 & 6 & 1.0 & 10.0 & 2.0 & 1.0 & 0.0 & 9.0 & 0.0 & 5.0 & 5.0 & 0.0 & 0.0 & 0.0 & 100.0 \\
 & 7 & 1.0 & 11.0 & 2.0 & 0.0 & 0.0 & 8.0 & 0.0 & 7.0 & 6.0 & 0.0 & 0.0 & 0.0 & 100.0 \\
\midrule
Full seed 2 & 1 & 2.0 & 10.0 & 2.0 & 4.0 & 0.0 & 11.0 & 0.0 & 8.0 & 3.0 & 3.0 & 1.0 & 2.0 & 7.0 \\
 & 2 & 0.0 & 9.0 & 8.0 & 5.0 & 0.0 & 13.0 & 0.0 & 10.0 & 7.0 & 0.0 & 0.0 & 0.0 & 7.0 \\
 & 3 & 1.0 & 10.0 & 12.0 & 3.0 & 0.0 & 14.0 & 0.0 & 10.0 & 6.0 & 0.0 & 0.0 & 1.0 & 100.0 \\
 & 4 & 1.0 & 9.0 & 8.0 & 3.0 & 0.0 & 12.0 & 0.0 & 11.0 & 4.0 & 0.0 & 0.0 & 0.0 & 100.0 \\
 & \textbf{5} & 1.0 & 11.0 & 7.0 & 2.0 & 0.0 & 10.0 & 0.0 & 10.0 & 6.0 & 0.0 & 0.0 & 0.0 & 100.0 \\
 & 6 & 1.0 & 10.0 & 6.0 & 1.0 & 0.0 & 10.0 & 0.0 & 10.0 & 9.0 & 0.0 & 0.0 & 0.0 & 100.0 \\
 & 7 & 0.0 & 9.0 & 5.0 & 1.0 & 0.0 & 8.0 & 0.0 & 9.0 & 7.0 & 0.0 & 0.0 & 0.0 & 100.0 \\
\midrule
Thin $0.2\times$ & 1 & 1.0 & 8.0 & 2.0 & 1.0 & 1.0 & 5.0 & 0.0 & 7.0 & 6.0 & 0.0 & 0.0 & 0.0 & 8.0 \\
 & 2 & 0.0 & 10.0 & 7.0 & 1.0 & 0.0 & 6.0 & 0.0 & 9.0 & 3.0 & 0.0 & 0.0 & 0.0 & 9.0 \\
 & 3 & 0.0 & 11.0 & 6.0 & 0.0 & 1.0 & 5.0 & 0.0 & 7.0 & 6.0 & 0.0 & 0.0 & 0.0 & 7.0 \\
 & 4 & 0.0 & 11.0 & 8.0 & 0.0 & 1.0 & 6.0 & 0.0 & 4.0 & 9.0 & 0.0 & 0.0 & 0.0 & 7.0 \\
 & \textbf{5} & 0.0 & 9.0 & 8.0 & 0.0 & 1.0 & 5.0 & 0.0 & 4.0 & 10.0 & 0.0 & 0.0 & 0.0 & 8.0 \\
 & 6 & 0.0 & 10.0 & 7.0 & 0.0 & 1.0 & 6.0 & 0.0 & 3.0 & 10.0 & 0.0 & 0.0 & 0.0 & 8.0 \\
 & 7 & 0.0 & 11.0 & 7.0 & 1.0 & 0.0 & 6.0 & 0.0 & 3.0 & 10.0 & 0.0 & 0.0 & 0.0 & 9.0 \\
\midrule
Full $5\times$ & 1 & 0.0 & 8.0 & 1.0 & 0.0 & 0.0 & 11.0 & 0.0 & 7.0 & 2.0 & 0.0 & 0.0 & 1.0 & 5.0 \\
 & 2 & 0.0 & 10.0 & 9.0 & 1.0 & 0.0 & 5.0 & 0.0 & 4.0 & 11.0 & 0.0 & 0.0 & 11.0 & 4.0 \\
 & 3 & 0.0 & 15.0 & 10.0 & 0.0 & 0.0 & 9.0 & 0.0 & 5.0 & 9.0 & 0.0 & 0.0 & 0.0 & 99.0 \\
 & 4 & 0.0 & 15.0 & 14.0 & 1.0 & 0.0 & 8.0 & 0.0 & 6.0 & 9.0 & 0.0 & 0.0 & 0.0 & 100.0 \\
 & \textbf{5} & 0.0 & 16.0 & 12.0 & 1.0 & 0.0 & 11.0 & 0.0 & 7.0 & 10.0 & 0.0 & 0.0 & 0.0 & 100.0 \\
 & 6 & 0.0 & 16.0 & 12.0 & 1.0 & 0.0 & 11.0 & 0.0 & 7.0 & 8.0 & 0.0 & 0.0 & 0.0 & 100.0 \\
 & 7 & 0.0 & 18.0 & 12.0 & 0.0 & 0.0 & 12.0 & 0.0 & 8.0 & 8.0 & 0.0 & 0.0 & 0.0 & 100.0 \\
\bottomrule
\end{tabular*}
\end{table}

\clearpage

\begin{table}[H]
\centering
\scriptsize
\setlength{\tabcolsep}{1pt}
\renewcommand{\arraystretch}{1.085}
\caption{Correct counts with four initial variables and by dictionary address. The last two blocks partition addresses into low (L, 0--7), middle (M, 8--80) and high (H, 81--217). Each address occurs once per order and context in this diagnostic. The first block uses separate test items.}%
\label{tab:pt-address}
\begin{tabular*}{\linewidth}{@{\extracolsep{\fill}}lrrrrrrrrrrrrrrrrrrr@{}}
\toprule
 &  & \multicolumn{6}{c}{Four variables} & \multicolumn{6}{c}{Standard by address} & \multicolumn{6}{c}{Four variables by address} \\
\cmidrule(lr){3-8}\cmidrule(lr){9-14}\cmidrule(lr){15-20}
Model & $N$ & L1 & L2 & L3 & L4 & LA & AL & LA L & LA M & LA H & AL L & AL M & AL H & LA L & LA M & LA H & AL L & AL M & AL H \\
Items &  & 200 & 200 & 200 & 200 & 300 & 300 & 8 & 73 & 137 & 8 & 73 & 137 & 8 & 73 & 137 & 8 & 73 & 137 \\
\midrule
24L & \textbf{1} & 200 & 8 & 16 & 14 & 288 & 19 & 8 & 73 & 136 & 1 & 5 & 13 & 8 & 71 & 137 & 1 & 4 & 11 \\
48L & \textbf{1} & 200 & 15 & 16 & 7 & 291 & 29 & 8 & 72 & 136 & 2 & 10 & 9 & 7 & 72 & 137 & 2 & 5 & 11 \\
\midrule
6/12/6 & 1 & 200 & 30 & 18 & 14 & 0 & 29 & 0 & 0 & 0 & 2 & 7 & 6 & 0 & 0 & 1 & 0 & 6 & 21 \\
 & 2 & 200 & 200 & 39 & 17 & 273 & 22 & 8 & 71 & 136 & 1 & 8 & 10 & 8 & 70 & 137 & 0 & 2 & 12 \\
 & 3 & 200 & 200 & 200 & 44 & 275 & 18 & 8 & 71 & 136 & 1 & 8 & 9 & 8 & 69 & 137 & 2 & 4 & 11 \\
 & 4 & 200 & 200 & 200 & 200 & 275 & 17 & 8 & 71 & 136 & 1 & 7 & 7 & 8 & 71 & 137 & 2 & 3 & 10 \\
 & \textbf{5} & 200 & 200 & 200 & 200 & 275 & 17 & 8 & 71 & 136 & 2 & 8 & 6 & 8 & 70 & 137 & 2 & 4 & 11 \\
 & 6 & 200 & 200 & 200 & 200 & 275 & 18 & 8 & 72 & 136 & 2 & 7 & 7 & 8 & 70 & 137 & 3 & 3 & 11 \\
 & 7 & 200 & 200 & 200 & 200 & 275 & 20 & 8 & 72 & 136 & 2 & 6 & 10 & 8 & 70 & 137 & 3 & 4 & 12 \\
\midrule
6/12/2 & 1 & 200 & 16 & 13 & 15 & 260 & 27 & 8 & 65 & 137 & 1 & 6 & 14 & 8 & 68 & 135 & 2 & 10 & 11 \\
 & 2 & 200 & 13 & 16 & 16 & 278 & 23 & 8 & 69 & 137 & 2 & 11 & 10 & 8 & 71 & 137 & 1 & 5 & 19 \\
 & 3 & 200 & 16 & 14 & 17 & 283 & 26 & 8 & 69 & 137 & 1 & 9 & 11 & 8 & 71 & 137 & 1 & 7 & 15 \\
 & 4 & 200 & 17 & 17 & 15 & 284 & 23 & 8 & 69 & 137 & 1 & 10 & 12 & 8 & 71 & 137 & 1 & 6 & 15 \\
 & \textbf{5} & 200 & 18 & 17 & 15 & 284 & 25 & 8 & 68 & 137 & 1 & 10 & 13 & 8 & 71 & 137 & 1 & 5 & 15 \\
 & 6 & 200 & 17 & 16 & 14 & 285 & 29 & 8 & 68 & 137 & 1 & 10 & 13 & 8 & 70 & 137 & 1 & 4 & 14 \\
 & 7 & 200 & 18 & 15 & 13 & 284 & 29 & 8 & 69 & 137 & 1 & 10 & 12 & 8 & 70 & 137 & 1 & 4 & 13 \\
\midrule
Fixed-4 & 1 & 0 & 0 & 0 & 0 & 0 & 0 & 0 & 0 & 0 & 0 & 0 & 0 & 0 & 0 & 0 & 0 & 0 & 0 \\
 & 2 & 0 & 0 & 0 & 0 & 0 & 0 & 0 & 0 & 0 & 0 & 0 & 0 & 0 & 0 & 0 & 0 & 0 & 0 \\
 & 3 & 50 & 27 & 8 & 0 & 0 & 10 & 0 & 0 & 0 & 0 & 0 & 2 & 0 & 0 & 0 & 1 & 3 & 2 \\
 & \textbf{4} & 200 & 200 & 200 & 200 & 287 & 20 & 8 & 72 & 136 & 2 & 8 & 15 & 8 & 71 & 136 & 2 & 4 & 12 \\
 & 5 & 177 & 168 & 164 & 142 & 279 & 26 & 8 & 70 & 132 & 2 & 6 & 7 & 8 & 68 & 136 & 1 & 6 & 8 \\
 & 6 & 40 & 10 & 5 & 1 & 184 & 10 & 5 & 49 & 96 & 0 & 1 & 2 & 5 & 43 & 91 & 0 & 5 & 5 \\
 & 7 & 39 & 31 & 32 & 40 & 26 & 15 & 3 & 11 & 8 & 1 & 9 & 14 & 1 & 7 & 15 & 2 & 5 & 12 \\
\midrule
Full seed 1 & 1 & 200 & 20 & 8 & 12 & 3 & 6 & 0 & 3 & 2 & 0 & 6 & 8 & 0 & 0 & 0 & 0 & 5 & 7 \\
 & 2 & 200 & 200 & 178 & 21 & 284 & 22 & 8 & 71 & 136 & 0 & 6 & 14 & 7 & 73 & 135 & 1 & 3 & 10 \\
 & 3 & 200 & 200 & 200 & 197 & 286 & 26 & 8 & 71 & 136 & 1 & 3 & 14 & 7 & 73 & 136 & 3 & 5 & 9 \\
 & 4 & 200 & 200 & 200 & 200 & 289 & 29 & 8 & 71 & 136 & 2 & 2 & 12 & 7 & 73 & 136 & 3 & 4 & 12 \\
 & \textbf{5} & 200 & 200 & 200 & 200 & 289 & 30 & 8 & 71 & 136 & 2 & 3 & 13 & 7 & 73 & 136 & 3 & 5 & 11 \\
 & 6 & 200 & 200 & 200 & 200 & 289 & 31 & 8 & 71 & 136 & 2 & 3 & 13 & 7 & 73 & 136 & 3 & 6 & 11 \\
 & 7 & 200 & 200 & 200 & 200 & 288 & 32 & 8 & 71 & 136 & 2 & 3 & 13 & 7 & 73 & 136 & 3 & 6 & 11 \\
\midrule
Full seed 2 & 1 & 200 & 6 & 10 & 7 & 3 & 19 & 0 & 2 & 5 & 0 & 5 & 10 & 1 & 1 & 3 & 1 & 3 & 12 \\
 & 2 & 200 & 200 & 121 & 11 & 291 & 27 & 8 & 71 & 135 & 2 & 8 & 7 & 8 & 73 & 136 & 4 & 9 & 7 \\
 & 3 & 200 & 200 & 200 & 194 & 292 & 25 & 8 & 71 & 135 & 1 & 8 & 9 & 8 & 72 & 136 & 4 & 6 & 6 \\
 & 4 & 200 & 200 & 200 & 200 & 291 & 28 & 8 & 71 & 135 & 1 & 8 & 8 & 8 & 72 & 137 & 4 & 6 & 6 \\
 & \textbf{5} & 200 & 200 & 200 & 200 & 291 & 28 & 8 & 71 & 135 & 1 & 8 & 6 & 8 & 72 & 137 & 4 & 7 & 7 \\
 & 6 & 200 & 200 & 200 & 200 & 291 & 27 & 8 & 71 & 135 & 1 & 9 & 8 & 8 & 72 & 137 & 4 & 6 & 9 \\
 & 7 & 200 & 200 & 200 & 200 & 292 & 27 & 8 & 71 & 135 & 0 & 9 & 8 & 8 & 72 & 137 & 4 & 6 & 9 \\
\midrule
Thin $0.2\times$ & 1 & 200 & 15 & 15 & 8 & 263 & 16 & 7 & 69 & 133 & 2 & 9 & 13 & 8 & 68 & 133 & 1 & 9 & 11 \\
 & 2 & 200 & 18 & 21 & 17 & 286 & 20 & 8 & 73 & 136 & 3 & 6 & 14 & 8 & 72 & 137 & 1 & 5 & 12 \\
 & 3 & 200 & 14 & 23 & 17 & 290 & 22 & 8 & 73 & 136 & 1 & 7 & 15 & 8 & 72 & 137 & 3 & 5 & 12 \\
 & 4 & 200 & 12 & 20 & 16 & 290 & 23 & 8 & 73 & 136 & 1 & 8 & 15 & 8 & 72 & 137 & 3 & 7 & 12 \\
 & \textbf{5} & 200 & 13 & 20 & 14 & 289 & 21 & 8 & 73 & 135 & 1 & 8 & 15 & 8 & 72 & 137 & 2 & 6 & 14 \\
 & 6 & 200 & 13 & 20 & 16 & 290 & 23 & 8 & 72 & 136 & 1 & 6 & 16 & 8 & 72 & 137 & 1 & 6 & 15 \\
 & 7 & 200 & 12 & 20 & 15 & 289 & 26 & 8 & 72 & 136 & 1 & 7 & 13 & 8 & 72 & 137 & 1 & 5 & 15 \\
\midrule
Full $5\times$ & 1 & 200 & 9 & 13 & 13 & 3 & 21 & 0 & 0 & 0 & 0 & 5 & 16 & 0 & 0 & 0 & 2 & 9 & 13 \\
 & 2 & 200 & 200 & 194 & 17 & 269 & 22 & 8 & 65 & 136 & 2 & 4 & 13 & 7 & 67 & 133 & 0 & 8 & 8 \\
 & 3 & 200 & 200 & 200 & 198 & 269 & 22 & 8 & 67 & 136 & 2 & 4 & 12 & 8 & 66 & 133 & 0 & 8 & 10 \\
 & 4 & 200 & 200 & 200 & 200 & 267 & 20 & 8 & 67 & 136 & 1 & 7 & 10 & 7 & 66 & 133 & 0 & 8 & 10 \\
 & \textbf{5} & 200 & 200 & 200 & 200 & 266 & 20 & 8 & 68 & 136 & 1 & 6 & 9 & 7 & 66 & 134 & 1 & 7 & 12 \\
 & 6 & 200 & 200 & 200 & 200 & 266 & 19 & 8 & 66 & 136 & 1 & 6 & 9 & 7 & 66 & 135 & 1 & 7 & 14 \\
 & 7 & 200 & 200 & 200 & 200 & 264 & 18 & 8 & 67 & 136 & 1 & 6 & 9 & 7 & 66 & 133 & 0 & 7 & 14 \\
\bottomrule
\end{tabular*}
\end{table}

\clearpage

\begin{table}[H]
\centering
\scriptsize
\setlength{\tabcolsep}{1.6pt}
\renewcommand{\arraystretch}{1.085}
\caption{Paired tests (\%). Each lookup pair changes the queried variable, and each AL pair uses nearby keys in the same dictionary. Item accuracy uses 200 prompts per column. Both correct and unchanged predictions use 100 pairs each. An unchanged prediction gives the same token on both prompts, whose answers differ.}%
\label{tab:pt-pairs}
\begin{tabular*}{\linewidth}{@{\extracolsep{\fill}}lrrrrrrrrrrrrrrrr@{}}
\toprule
 &  & \multicolumn{5}{c}{Item accuracy} & \multicolumn{5}{c}{Both correct} & \multicolumn{5}{c}{Unchanged prediction} \\
\cmidrule(lr){3-7}\cmidrule(lr){8-12}\cmidrule(lr){13-17}
Model & $N$ & L1 & L2 & L3 & L4 & AL & L1 & L2 & L3 & L4 & AL & L1 & L2 & L3 & L4 & AL \\
\midrule
24L & \textbf{1} & 100.0 & 5.0 & 6.5 & 5.0 & 7.0 & 100.0 & 0.0 & 0.0 & 0.0 & 0.0 & 0.0 & 97.0 & 99.0 & 98.0 & 96.0 \\
48L & \textbf{1} & 100.0 & 7.5 & 10.0 & 6.5 & 5.0 & 100.0 & 0.0 & 0.0 & 0.0 & 0.0 & 0.0 & 93.0 & 98.0 & 99.0 & 94.0 \\
\midrule
6/12/6 & 1 & 100.0 & 16.0 & 5.5 & 7.5 & 11.0 & 100.0 & 0.0 & 0.0 & 0.0 & 0.0 & 0.0 & 64.0 & 90.0 & 98.0 & 94.0 \\
 & 2 & 100.0 & 100.0 & 22.0 & 7.5 & 12.0 & 100.0 & 100.0 & 1.0 & 0.0 & 0.0 & 0.0 & 0.0 & 76.0 & 78.0 & 93.0 \\
 & 3 & 100.0 & 100.0 & 100.0 & 16.5 & 10.5 & 100.0 & 100.0 & 100.0 & 0.0 & 0.0 & 0.0 & 0.0 & 0.0 & 60.0 & 93.0 \\
 & 4 & 100.0 & 100.0 & 100.0 & 100.0 & 10.0 & 100.0 & 100.0 & 100.0 & 100.0 & 0.0 & 0.0 & 0.0 & 0.0 & 0.0 & 98.0 \\
 & \textbf{5} & 100.0 & 100.0 & 100.0 & 100.0 & 9.5 & 100.0 & 100.0 & 100.0 & 100.0 & 0.0 & 0.0 & 0.0 & 0.0 & 0.0 & 98.0 \\
 & 6 & 100.0 & 100.0 & 100.0 & 100.0 & 10.0 & 100.0 & 100.0 & 100.0 & 100.0 & 0.0 & 0.0 & 0.0 & 0.0 & 0.0 & 97.0 \\
 & 7 & 100.0 & 100.0 & 100.0 & 100.0 & 10.0 & 100.0 & 100.0 & 100.0 & 100.0 & 0.0 & 0.0 & 0.0 & 0.0 & 0.0 & 96.0 \\
\midrule
6/12/2 & 1 & 100.0 & 6.0 & 7.0 & 5.5 & 7.5 & 100.0 & 0.0 & 0.0 & 0.0 & 0.0 & 0.0 & 99.0 & 97.0 & 97.0 & 92.0 \\
 & 2 & 100.0 & 6.5 & 9.5 & 6.0 & 6.5 & 100.0 & 0.0 & 0.0 & 0.0 & 0.0 & 0.0 & 92.0 & 99.0 & 94.0 & 96.0 \\
 & 3 & 100.0 & 10.0 & 7.5 & 6.0 & 5.0 & 100.0 & 0.0 & 0.0 & 0.0 & 0.0 & 0.0 & 99.0 & 97.0 & 95.0 & 96.0 \\
 & 4 & 100.0 & 10.0 & 9.5 & 4.5 & 5.5 & 100.0 & 0.0 & 0.0 & 0.0 & 0.0 & 0.0 & 97.0 & 94.0 & 94.0 & 96.0 \\
 & \textbf{5} & 100.0 & 10.5 & 10.0 & 5.0 & 8.5 & 100.0 & 0.0 & 0.0 & 0.0 & 0.0 & 0.0 & 94.0 & 96.0 & 95.0 & 95.0 \\
 & 6 & 100.0 & 10.0 & 10.5 & 5.5 & 8.0 & 100.0 & 0.0 & 0.0 & 0.0 & 0.0 & 0.0 & 96.0 & 97.0 & 98.0 & 95.0 \\
 & 7 & 100.0 & 9.5 & 10.0 & 6.0 & 8.0 & 100.0 & 0.0 & 0.0 & 0.0 & 0.0 & 0.0 & 98.0 & 96.0 & 95.0 & 99.0 \\
\midrule
Fixed-4 & 1 & 0.0 & 0.0 & 0.0 & 0.0 & 0.0 & 0.0 & 0.0 & 0.0 & 0.0 & 0.0 & 97.0 & 94.0 & 100.0 & 100.0 & 100.0 \\
 & 2 & 0.0 & 0.0 & 0.0 & 0.0 & 0.0 & 0.0 & 0.0 & 0.0 & 0.0 & 0.0 & 81.0 & 59.0 & 80.0 & 81.0 & 100.0 \\
 & 3 & 23.5 & 16.0 & 3.0 & 0.0 & 2.0 & 10.0 & 2.0 & 0.0 & 0.0 & 0.0 & 48.0 & 34.0 & 25.0 & 67.0 & 98.0 \\
 & \textbf{4} & 100.0 & 100.0 & 100.0 & 100.0 & 8.0 & 100.0 & 100.0 & 100.0 & 100.0 & 0.0 & 0.0 & 0.0 & 0.0 & 0.0 & 94.0 \\
 & 5 & 91.5 & 87.0 & 87.0 & 80.0 & 6.5 & 83.0 & 80.0 & 74.0 & 62.0 & 0.0 & 0.0 & 0.0 & 0.0 & 1.0 & 93.0 \\
 & 6 & 18.5 & 9.0 & 2.5 & 1.5 & 5.0 & 3.0 & 2.0 & 0.0 & 0.0 & 0.0 & 7.0 & 25.0 & 40.0 & 58.0 & 93.0 \\
 & 7 & 22.0 & 20.0 & 21.5 & 16.5 & 9.0 & 3.0 & 6.0 & 4.0 & 2.0 & 0.0 & 43.0 & 56.0 & 55.0 & 59.0 & 88.0 \\
\midrule
Full seed 1 & 1 & 100.0 & 6.0 & 7.5 & 7.5 & 6.5 & 100.0 & 0.0 & 0.0 & 0.0 & 0.0 & 0.0 & 43.0 & 78.0 & 79.0 & 64.0 \\
 & 2 & 100.0 & 100.0 & 87.5 & 8.0 & 7.5 & 100.0 & 100.0 & 76.0 & 0.0 & 0.0 & 0.0 & 0.0 & 3.0 & 71.0 & 94.0 \\
 & 3 & 100.0 & 100.0 & 100.0 & 99.0 & 9.0 & 100.0 & 100.0 & 100.0 & 98.0 & 0.0 & 0.0 & 0.0 & 0.0 & 0.0 & 90.0 \\
 & 4 & 100.0 & 100.0 & 100.0 & 100.0 & 7.5 & 100.0 & 100.0 & 100.0 & 100.0 & 0.0 & 0.0 & 0.0 & 0.0 & 0.0 & 96.0 \\
 & \textbf{5} & 100.0 & 100.0 & 100.0 & 100.0 & 9.5 & 100.0 & 100.0 & 100.0 & 100.0 & 0.0 & 0.0 & 0.0 & 0.0 & 0.0 & 96.0 \\
 & 6 & 100.0 & 100.0 & 100.0 & 100.0 & 9.0 & 100.0 & 100.0 & 100.0 & 100.0 & 0.0 & 0.0 & 0.0 & 0.0 & 0.0 & 93.0 \\
 & 7 & 100.0 & 100.0 & 100.0 & 100.0 & 8.5 & 100.0 & 100.0 & 100.0 & 100.0 & 0.0 & 0.0 & 0.0 & 0.0 & 0.0 & 93.0 \\
\midrule
Full seed 2 & 1 & 100.0 & 2.5 & 7.5 & 3.5 & 5.5 & 100.0 & 0.0 & 0.0 & 0.0 & 0.0 & 0.0 & 10.0 & 67.0 & 72.0 & 90.0 \\
 & 2 & 100.0 & 100.0 & 68.0 & 5.5 & 7.0 & 100.0 & 100.0 & 44.0 & 0.0 & 0.0 & 0.0 & 0.0 & 11.0 & 76.0 & 94.0 \\
 & 3 & 100.0 & 100.0 & 100.0 & 96.0 & 7.0 & 100.0 & 100.0 & 100.0 & 93.0 & 1.0 & 0.0 & 0.0 & 0.0 & 2.0 & 93.0 \\
 & 4 & 100.0 & 100.0 & 100.0 & 100.0 & 7.0 & 100.0 & 100.0 & 100.0 & 100.0 & 0.0 & 0.0 & 0.0 & 0.0 & 0.0 & 91.0 \\
 & \textbf{5} & 100.0 & 100.0 & 100.0 & 100.0 & 7.0 & 100.0 & 100.0 & 100.0 & 100.0 & 0.0 & 0.0 & 0.0 & 0.0 & 0.0 & 92.0 \\
 & 6 & 100.0 & 100.0 & 100.0 & 100.0 & 7.5 & 100.0 & 100.0 & 100.0 & 100.0 & 0.0 & 0.0 & 0.0 & 0.0 & 0.0 & 93.0 \\
 & 7 & 100.0 & 100.0 & 100.0 & 100.0 & 7.0 & 100.0 & 100.0 & 100.0 & 100.0 & 0.0 & 0.0 & 0.0 & 0.0 & 0.0 & 91.0 \\
\midrule
Thin $0.2\times$ & 1 & 100.0 & 7.0 & 9.0 & 7.0 & 9.0 & 100.0 & 0.0 & 0.0 & 0.0 & 0.0 & 0.0 & 96.0 & 100.0 & 98.0 & 95.0 \\
 & 2 & 100.0 & 6.0 & 4.0 & 4.0 & 10.0 & 100.0 & 0.0 & 0.0 & 0.0 & 0.0 & 0.0 & 93.0 & 100.0 & 96.0 & 94.0 \\
 & 3 & 100.0 & 7.5 & 5.0 & 7.0 & 7.0 & 100.0 & 0.0 & 0.0 & 0.0 & 0.0 & 0.0 & 91.0 & 96.0 & 94.0 & 99.0 \\
 & 4 & 100.0 & 8.0 & 5.0 & 7.0 & 6.5 & 100.0 & 0.0 & 0.0 & 0.0 & 0.0 & 0.0 & 99.0 & 97.0 & 98.0 & 97.0 \\
 & \textbf{5} & 100.0 & 6.5 & 5.0 & 6.0 & 7.5 & 100.0 & 0.0 & 0.0 & 0.0 & 0.0 & 0.0 & 99.0 & 95.0 & 96.0 & 95.0 \\
 & 6 & 100.0 & 6.0 & 6.0 & 6.5 & 7.0 & 100.0 & 0.0 & 1.0 & 0.0 & 0.0 & 0.0 & 99.0 & 95.0 & 95.0 & 96.0 \\
 & 7 & 100.0 & 5.5 & 5.5 & 8.0 & 7.5 & 100.0 & 0.0 & 0.0 & 0.0 & 0.0 & 0.0 & 96.0 & 96.0 & 97.0 & 96.0 \\
\midrule
Full $5\times$ & 1 & 100.0 & 2.0 & 5.5 & 5.0 & 8.0 & 100.0 & 0.0 & 0.0 & 0.0 & 0.0 & 0.0 & 8.0 & 48.0 & 62.0 & 82.0 \\
 & 2 & 100.0 & 100.0 & 95.5 & 8.0 & 8.5 & 100.0 & 100.0 & 91.0 & 0.0 & 0.0 & 0.0 & 0.0 & 0.0 & 47.0 & 98.0 \\
 & 3 & 100.0 & 100.0 & 100.0 & 99.0 & 11.0 & 100.0 & 100.0 & 100.0 & 98.0 & 0.0 & 0.0 & 0.0 & 0.0 & 0.0 & 95.0 \\
 & 4 & 100.0 & 100.0 & 100.0 & 100.0 & 10.5 & 100.0 & 100.0 & 100.0 & 100.0 & 0.0 & 0.0 & 0.0 & 0.0 & 0.0 & 96.0 \\
 & \textbf{5} & 100.0 & 100.0 & 100.0 & 100.0 & 11.5 & 100.0 & 100.0 & 100.0 & 100.0 & 0.0 & 0.0 & 0.0 & 0.0 & 0.0 & 97.0 \\
 & 6 & 100.0 & 100.0 & 100.0 & 100.0 & 12.0 & 100.0 & 100.0 & 100.0 & 100.0 & 0.0 & 0.0 & 0.0 & 0.0 & 0.0 & 99.0 \\
 & 7 & 100.0 & 100.0 & 100.0 & 100.0 & 12.0 & 100.0 & 100.0 & 100.0 & 100.0 & 0.0 & 0.0 & 0.0 & 0.0 & 0.0 & 98.0 \\
\bottomrule
\end{tabular*}
\end{table}

\clearpage

\begin{table}[H]
\centering
\scriptsize
\setlength{\tabcolsep}{1.6pt}
\renewcommand{\arraystretch}{1.085}
\caption{Generalization across Python formats (\%). Overall exact match (EM) and numeric-only decoding (Num.) use the standard suite (9,872), six variants of 1,200 programs (7,200) and a disjoint blind set (1,200). Variants cross two naming and layout conventions with equality, print and grouped equality checks in that order. Worst takes the lowest format mean. All six requires six correct answers for the same program. Blind uses held-out comparison and expected-output syntax with new function names for lookups.}%
\label{tab:pt-formats}
\begin{tabular*}{\linewidth}{@{\extracolsep{\fill}}lrrrrrrrrrrrrrrr@{}}
\toprule
 &  & \multicolumn{2}{c}{Standard} & \multicolumn{2}{c}{Variants} & \multicolumn{2}{c}{Blind} & \multicolumn{3}{c}{Original names} & \multicolumn{3}{c}{Renamed} & \multicolumn{2}{c}{Robustness} \\
\cmidrule(lr){3-4}\cmidrule(lr){5-6}\cmidrule(lr){7-8}\cmidrule(lr){9-11}\cmidrule(lr){12-14}\cmidrule(lr){15-16}
Model & $N$ & EM & Num. & EM & Num. & EM & Num. & 1 & 2 & 3 & 4 & 5 & 6 & Worst & All six \\
\midrule
24L & \textbf{1} & 38.3 & 38.3 & 34.8 & 34.8 & 22.6 & 22.7 & 34.6 & 35.0 & 35.3 & 35.0 & 34.1 & 35.1 & 34.1 & 31.8 \\
48L & \textbf{1} & 30.8 & 30.8 & 24.9 & 24.9 & 21.4 & 21.5 & 25.2 & 24.7 & 24.8 & 24.3 & 25.3 & 24.9 & 24.3 & 22.2 \\
\midrule
6/12/6 & 1 & 16.0 & 16.1 & 15.2 & 15.4 & 11.4 & 11.7 & 14.9 & 15.2 & 15.2 & 15.2 & 15.3 & 15.2 & 14.9 & 13.4 \\
 & 2 & 34.8 & 34.8 & 28.0 & 28.0 & 21.3 & 21.3 & 27.7 & 27.6 & 28.0 & 27.9 & 28.2 & 28.4 & 27.6 & 25.7 \\
 & 3 & 41.1 & 41.2 & 33.1 & 33.1 & 24.4 & 24.4 & 32.7 & 32.8 & 32.9 & 33.2 & 33.7 & 33.2 & 32.7 & 30.9 \\
 & 4 & 46.0 & 46.0 & 36.4 & 36.4 & 26.8 & 26.8 & 36.0 & 36.3 & 36.1 & 36.5 & 37.0 & 36.7 & 36.0 & 34.7 \\
 & \textbf{5} & 47.1 & 47.1 & 38.4 & 38.5 & 28.0 & 28.1 & 37.8 & 38.6 & 38.2 & 38.3 & 39.3 & 38.3 & 37.8 & 36.2 \\
 & 6 & 47.8 & 47.8 & 39.4 & 39.4 & 28.9 & 28.9 & 38.8 & 39.5 & 39.5 & 39.2 & 39.7 & 39.8 & 38.8 & 37.3 \\
 & 7 & 48.4 & 48.3 & 40.5 & 40.5 & 29.9 & 30.0 & 40.2 & 40.2 & 40.5 & 40.6 & 40.5 & 40.8 & 40.2 & 38.7 \\
\midrule
6/12/2 & 1 & 26.9 & 26.9 & 20.7 & 20.8 & 16.0 & 16.1 & 20.5 & 21.2 & 20.8 & 20.4 & 21.2 & 20.4 & 20.4 & 19.8 \\
 & 2 & 28.3 & 28.3 & 22.5 & 22.4 & 16.9 & 16.9 & 22.2 & 22.8 & 22.8 & 22.5 & 22.0 & 22.5 & 22.0 & 20.6 \\
 & 3 & 28.9 & 28.9 & 23.1 & 23.1 & 17.9 & 18.1 & 23.7 & 22.6 & 23.3 & 23.3 & 22.8 & 23.1 & 22.6 & 21.1 \\
 & 4 & 28.9 & 28.9 & 22.9 & 22.9 & 17.7 & 17.7 & 23.6 & 22.9 & 22.8 & 22.8 & 22.5 & 22.8 & 22.5 & 20.6 \\
 & \textbf{5} & 29.0 & 28.9 & 23.2 & 23.1 & 17.7 & 17.7 & 23.8 & 23.1 & 23.1 & 23.3 & 22.8 & 23.0 & 22.8 & 20.4 \\
 & 6 & 29.0 & 29.0 & 22.8 & 22.8 & 18.1 & 18.0 & 23.0 & 22.9 & 22.8 & 22.9 & 22.2 & 22.8 & 22.2 & 20.2 \\
 & 7 & 29.0 & 29.0 & 22.4 & 22.4 & 18.0 & 18.0 & 22.6 & 22.9 & 22.6 & 22.2 & 22.5 & 21.8 & 21.8 & 20.0 \\
\midrule
Fixed-4 & 1 & 0.0 & 0.3 & 0.0 & 0.1 & 0.5 & 0.7 & 0.0 & 0.0 & 0.0 & 0.0 & 0.0 & 0.0 & 0.0 & 0.0 \\
 & 2 & 0.0 & 0.4 & 0.0 & 0.3 & 0.4 & 0.6 & 0.0 & 0.0 & 0.0 & 0.0 & 0.0 & 0.0 & 0.0 & 0.0 \\
 & 3 & 8.0 & 13.1 & 7.2 & 10.8 & 6.1 & 6.7 & 7.1 & 7.0 & 8.0 & 6.9 & 6.8 & 7.2 & 6.8 & 6.2 \\
 & \textbf{4} & 54.5 & 54.5 & 47.2 & 47.2 & 40.1 & 40.0 & 46.9 & 47.0 & 47.3 & 47.0 & 46.8 & 48.2 & 46.8 & 42.8 \\
 & 5 & 47.6 & 48.0 & 41.2 & 41.6 & 27.8 & 27.8 & 40.8 & 41.2 & 40.2 & 41.8 & 42.1 & 40.8 & 40.2 & 34.8 \\
 & 6 & 19.0 & 21.9 & 16.3 & 17.8 & 9.2 & 9.4 & 16.3 & 17.2 & 15.2 & 16.8 & 16.7 & 15.6 & 15.2 & 10.9 \\
 & 7 & 11.6 & 11.7 & 10.6 & 10.7 & 5.3 & 5.3 & 10.9 & 11.2 & 10.0 & 10.8 & 10.7 & 10.1 & 10.0 & 3.7 \\
\midrule
Full seed 1 & 1 & 14.5 & 14.5 & 13.2 & 13.2 & 11.8 & 11.8 & 13.1 & 13.6 & 13.3 & 12.8 & 13.2 & 13.2 & 12.8 & 11.2 \\
 & 2 & 51.3 & 51.3 & 45.3 & 45.3 & 32.2 & 32.2 & 45.2 & 45.2 & 45.4 & 45.2 & 45.2 & 45.7 & 45.2 & 41.9 \\
 & 3 & 65.0 & 65.0 & 57.7 & 57.7 & 39.9 & 39.9 & 57.2 & 58.1 & 58.1 & 57.2 & 57.8 & 57.7 & 57.2 & 55.4 \\
 & 4 & 69.1 & 69.1 & 63.0 & 63.0 & 42.7 & 42.8 & 63.2 & 63.4 & 63.2 & 62.8 & 62.7 & 62.7 & 62.7 & 60.7 \\
 & \textbf{5} & 71.8 & 71.8 & 66.4 & 66.4 & 44.8 & 44.8 & 66.2 & 66.6 & 66.5 & 66.2 & 66.6 & 66.1 & 66.1 & 64.5 \\
 & 6 & 71.9 & 71.9 & 66.7 & 66.7 & 44.2 & 44.2 & 66.5 & 66.8 & 66.8 & 66.6 & 66.8 & 66.5 & 66.5 & 64.7 \\
 & 7 & 71.9 & 71.9 & 66.7 & 66.7 & 42.7 & 42.8 & 66.6 & 66.7 & 66.8 & 66.5 & 66.8 & 66.6 & 66.5 & 64.9 \\
\midrule
Full seed 2 & 1 & 14.4 & 14.4 & 13.7 & 13.6 & 12.9 & 12.9 & 14.1 & 13.8 & 13.9 & 13.8 & 13.0 & 13.6 & 13.0 & 10.9 \\
 & 2 & 50.1 & 50.1 & 45.2 & 45.2 & 38.3 & 38.2 & 45.5 & 45.1 & 45.7 & 45.2 & 44.6 & 44.9 & 44.6 & 42.3 \\
 & 3 & 64.6 & 64.6 & 58.1 & 58.1 & 47.1 & 47.1 & 58.8 & 58.1 & 58.2 & 57.8 & 57.9 & 57.9 & 57.8 & 56.1 \\
 & 4 & 66.7 & 66.7 & 61.6 & 61.6 & 48.6 & 48.7 & 61.8 & 61.3 & 61.8 & 61.5 & 61.6 & 61.4 & 61.3 & 59.2 \\
 & \textbf{5} & 67.6 & 67.6 & 62.6 & 62.6 & 49.8 & 49.8 & 63.2 & 63.1 & 63.2 & 62.0 & 62.2 & 61.8 & 61.8 & 59.8 \\
 & 6 & 66.3 & 66.3 & 61.1 & 61.1 & 47.0 & 47.0 & 61.8 & 62.1 & 61.8 & 60.4 & 60.1 & 60.7 & 60.1 & 56.9 \\
 & 7 & 65.0 & 65.0 & 59.7 & 59.8 & 46.0 & 46.1 & 60.5 & 60.3 & 60.1 & 59.2 & 58.9 & 59.3 & 58.9 & 55.2 \\
\midrule
Thin $0.2\times$ & 1 & 26.3 & 26.4 & 19.6 & 19.8 & 18.1 & 18.1 & 19.2 & 19.8 & 19.8 & 19.6 & 19.6 & 19.8 & 19.2 & 17.5 \\
 & 2 & 28.8 & 28.8 & 21.9 & 21.9 & 20.1 & 20.2 & 21.9 & 21.7 & 22.1 & 22.1 & 21.5 & 22.2 & 21.5 & 19.9 \\
 & 3 & 29.5 & 29.5 & 22.8 & 22.8 & 19.9 & 19.8 & 22.5 & 22.4 & 22.8 & 23.1 & 22.9 & 23.0 & 22.4 & 20.6 \\
 & 4 & 29.7 & 29.7 & 22.8 & 22.9 & 19.2 & 19.3 & 22.8 & 22.6 & 22.9 & 22.8 & 22.9 & 23.0 & 22.6 & 20.4 \\
 & \textbf{5} & 29.6 & 29.6 & 23.1 & 23.0 & 18.9 & 19.0 & 23.2 & 22.7 & 22.9 & 23.4 & 23.1 & 23.1 & 22.7 & 20.6 \\
 & 6 & 29.6 & 29.6 & 23.1 & 23.1 & 18.5 & 18.6 & 23.0 & 23.1 & 23.2 & 23.3 & 22.7 & 23.2 & 22.7 & 20.6 \\
 & 7 & 29.6 & 29.6 & 23.0 & 22.9 & 18.4 & 18.4 & 22.6 & 23.3 & 23.2 & 22.8 & 22.8 & 23.0 & 22.6 & 20.8 \\
\midrule
Full $5\times$ & 1 & 14.8 & 14.8 & 14.0 & 13.9 & 11.2 & 11.2 & 13.8 & 14.5 & 13.9 & 13.6 & 13.9 & 14.0 & 13.6 & 11.8 \\
 & 2 & 45.3 & 45.3 & 38.6 & 38.6 & 33.5 & 33.4 & 38.3 & 38.5 & 38.2 & 38.8 & 38.6 & 38.9 & 38.2 & 34.5 \\
 & 3 & 58.7 & 58.7 & 50.1 & 50.1 & 41.7 & 41.7 & 49.6 & 49.8 & 49.7 & 50.8 & 49.9 & 50.6 & 49.6 & 46.8 \\
 & 4 & 62.0 & 62.0 & 54.4 & 54.4 & 44.9 & 45.0 & 54.9 & 54.2 & 54.2 & 54.5 & 54.2 & 54.5 & 54.2 & 51.1 \\
 & \textbf{5} & 63.4 & 63.4 & 56.8 & 56.8 & 46.8 & 46.8 & 57.2 & 56.9 & 56.6 & 56.5 & 56.7 & 56.7 & 56.5 & 53.1 \\
 & 6 & 63.4 & 63.3 & 56.9 & 56.9 & 46.8 & 46.8 & 57.1 & 57.0 & 56.8 & 56.5 & 56.9 & 56.9 & 56.5 & 52.8 \\
 & 7 & 63.1 & 63.0 & 56.8 & 56.8 & 46.2 & 46.2 & 56.8 & 56.7 & 56.8 & 56.5 & 56.7 & 57.2 & 56.5 & 52.6 \\
\bottomrule
\end{tabular*}
\end{table}

\clearpage

\begin{table}[H]
\centering
\scriptsize
\setlength{\tabcolsep}{1pt}
\renewcommand{\arraystretch}{1.085}
\caption{Partial arithmetic accuracy (\%). For A, AA and AAA, Near requires an absolute error of at most two, and Parity requires the correct parity. Both include exact answers and score predictions outside the integer vocabulary as misses. The denominators are 300 per task for the standard set, 186 each for variants and 31, 30 and 31 for blind A, AA and AAA, respectively.}%
\label{tab:pt-partial}
\begin{tabular*}{\linewidth}{@{\extracolsep{\fill}}lrrrrrrrrrrrrrrrrrrr@{}}
\toprule
 &  & \multicolumn{3}{c}{Std. Near} & \multicolumn{3}{c}{Std. Parity} & \multicolumn{3}{c}{Var. Near} & \multicolumn{3}{c}{Var. Parity} & \multicolumn{3}{c}{Blind Near} & \multicolumn{3}{c}{Blind Parity} \\
\cmidrule(lr){3-5}\cmidrule(lr){6-8}\cmidrule(lr){9-11}\cmidrule(lr){12-14}\cmidrule(lr){15-17}\cmidrule(lr){18-20}
Model & $N$ & A & AA & AAA & A & AA & AAA & A & AA & AAA & A & AA & AAA & A & AA & AAA & A & AA & AAA \\
\midrule
24L & \textbf{1} & 100.0 & 96.7 & 88.7 & 100.0 & 97.3 & 93.3 & 100.0 & 97.3 & 88.7 & 100.0 & 100.0 & 90.3 & 48.4 & 80.0 & 74.2 & 61.3 & 80.0 & 87.1 \\
48L & \textbf{1} & 99.7 & 70.7 & 55.3 & 100.0 & 98.0 & 95.0 & 100.0 & 65.1 & 54.3 & 100.0 & 100.0 & 90.3 & 61.3 & 53.3 & 48.4 & 90.3 & 96.7 & 100.0 \\
\midrule
6/12/6 & 1 & 99.3 & 15.7 & 14.7 & 99.7 & 61.7 & 54.7 & 100.0 & 17.2 & 18.3 & 100.0 & 54.3 & 55.9 & 71.0 & 16.7 & 12.9 & 83.9 & 63.3 & 58.1 \\
 & 2 & 100.0 & 34.3 & 22.3 & 100.0 & 66.7 & 57.7 & 100.0 & 25.3 & 21.0 & 100.0 & 60.8 & 55.9 & 71.0 & 33.3 & 22.6 & 83.9 & 53.3 & 54.8 \\
 & 3 & 100.0 & 39.7 & 22.7 & 100.0 & 70.7 & 50.3 & 100.0 & 29.0 & 22.0 & 100.0 & 59.7 & 50.0 & 67.7 & 40.0 & 16.1 & 83.9 & 60.0 & 48.4 \\
 & 4 & 100.0 & 42.3 & 23.3 & 100.0 & 71.0 & 49.3 & 100.0 & 31.2 & 21.5 & 100.0 & 58.6 & 42.5 & 71.0 & 40.0 & 16.1 & 80.6 & 63.3 & 54.8 \\
 & \textbf{5} & 100.0 & 40.0 & 22.7 & 100.0 & 72.7 & 46.7 & 100.0 & 32.3 & 22.6 & 100.0 & 61.3 & 38.7 & 71.0 & 43.3 & 16.1 & 80.6 & 63.3 & 54.8 \\
 & 6 & 100.0 & 39.7 & 23.3 & 100.0 & 71.7 & 50.3 & 100.0 & 33.3 & 22.0 & 100.0 & 62.4 & 37.1 & 74.2 & 50.0 & 19.4 & 80.6 & 70.0 & 54.8 \\
 & 7 & 100.0 & 39.0 & 23.7 & 100.0 & 72.0 & 49.7 & 100.0 & 32.3 & 24.7 & 100.0 & 61.8 & 39.2 & 74.2 & 46.7 & 16.1 & 80.6 & 66.7 & 54.8 \\
\midrule
6/12/2 & 1 & 99.7 & 14.0 & 16.0 & 100.0 & 45.3 & 44.0 & 100.0 & 17.7 & 10.8 & 100.0 & 51.1 & 49.5 & 90.3 & 20.0 & 22.6 & 87.1 & 43.3 & 45.2 \\
 & 2 & 99.7 & 57.7 & 43.3 & 100.0 & 47.3 & 50.7 & 100.0 & 54.8 & 39.8 & 100.0 & 41.4 & 51.1 & 87.1 & 56.7 & 38.7 & 80.6 & 43.3 & 54.8 \\
 & 3 & 100.0 & 64.0 & 51.0 & 100.0 & 51.3 & 49.7 & 100.0 & 56.5 & 53.2 & 100.0 & 54.8 & 54.8 & 87.1 & 46.7 & 41.9 & 80.6 & 40.0 & 48.4 \\
 & 4 & 100.0 & 68.7 & 51.7 & 100.0 & 50.3 & 46.7 & 100.0 & 61.8 & 51.1 & 100.0 & 53.8 & 51.6 & 87.1 & 46.7 & 45.2 & 71.0 & 40.0 & 51.6 \\
 & \textbf{5} & 99.7 & 69.7 & 49.7 & 99.7 & 49.0 & 47.0 & 100.0 & 69.4 & 52.7 & 100.0 & 57.5 & 52.2 & 87.1 & 43.3 & 41.9 & 71.0 & 40.0 & 48.4 \\
 & 6 & 99.7 & 70.7 & 47.3 & 100.0 & 49.0 & 47.3 & 100.0 & 69.9 & 49.5 & 100.0 & 55.4 & 52.7 & 87.1 & 43.3 & 41.9 & 67.7 & 43.3 & 48.4 \\
 & 7 & 99.7 & 70.3 & 49.7 & 100.0 & 51.0 & 49.7 & 100.0 & 69.9 & 49.5 & 100.0 & 54.3 & 52.2 & 87.1 & 43.3 & 41.9 & 67.7 & 50.0 & 45.2 \\
\midrule
Fixed-4 & 1 & 0.0 & 0.0 & 0.0 & 0.0 & 0.0 & 0.0 & 0.0 & 0.0 & 0.0 & 0.0 & 0.0 & 0.0 & 0.0 & 0.0 & 0.0 & 0.0 & 0.0 & 0.0 \\
 & 2 & 2.3 & 2.3 & 4.3 & 51.7 & 49.3 & 53.3 & 0.0 & 6.5 & 3.2 & 48.4 & 48.4 & 58.1 & 0.0 & 0.0 & 0.0 & 58.1 & 40.0 & 22.6 \\
 & 3 & 98.3 & 4.0 & 5.7 & 99.3 & 49.0 & 52.7 & 96.8 & 6.5 & 6.5 & 98.4 & 54.3 & 58.6 & 90.3 & 0.0 & 3.2 & 96.8 & 40.0 & 45.2 \\
 & \textbf{4} & 99.7 & 97.7 & 69.7 & 100.0 & 71.7 & 51.0 & 100.0 & 100.0 & 69.4 & 100.0 & 62.4 & 55.4 & 90.3 & 83.3 & 64.5 & 100.0 & 76.7 & 45.2 \\
 & 5 & 100.0 & 99.0 & 60.0 & 99.0 & 57.3 & 51.3 & 100.0 & 99.5 & 57.5 & 97.8 & 60.8 & 58.6 & 80.6 & 83.3 & 45.2 & 93.5 & 76.7 & 51.6 \\
 & 6 & 85.7 & 90.3 & 42.3 & 88.7 & 53.7 & 52.7 & 86.0 & 90.9 & 33.9 & 79.0 & 59.1 & 44.6 & 51.6 & 70.0 & 41.9 & 71.0 & 73.3 & 58.1 \\
 & 7 & 30.3 & 36.7 & 14.7 & 68.0 & 46.3 & 53.3 & 23.7 & 36.0 & 21.5 & 61.3 & 56.5 & 48.9 & 12.9 & 23.3 & 19.4 & 64.5 & 50.0 & 54.8 \\
\midrule
Full seed 1 & 1 & 99.7 & 11.3 & 7.3 & 99.7 & 50.0 & 52.7 & 100.0 & 14.0 & 15.1 & 100.0 & 58.1 & 61.3 & 64.5 & 16.7 & 12.9 & 90.3 & 60.0 & 38.7 \\
 & 2 & 100.0 & 100.0 & 18.7 & 100.0 & 100.0 & 56.3 & 100.0 & 100.0 & 18.8 & 100.0 & 100.0 & 52.7 & 67.7 & 70.0 & 16.1 & 80.6 & 93.3 & 48.4 \\
 & 3 & 100.0 & 100.0 & 99.7 & 100.0 & 100.0 & 99.3 & 100.0 & 100.0 & 100.0 & 100.0 & 100.0 & 100.0 & 58.1 & 63.3 & 54.8 & 80.6 & 83.3 & 90.3 \\
 & 4 & 100.0 & 100.0 & 100.0 & 100.0 & 100.0 & 100.0 & 100.0 & 100.0 & 100.0 & 100.0 & 100.0 & 100.0 & 54.8 & 66.7 & 58.1 & 71.0 & 80.0 & 87.1 \\
 & \textbf{5} & 100.0 & 100.0 & 100.0 & 100.0 & 100.0 & 100.0 & 100.0 & 100.0 & 100.0 & 100.0 & 100.0 & 100.0 & 54.8 & 63.3 & 54.8 & 64.5 & 76.7 & 87.1 \\
 & 6 & 100.0 & 100.0 & 99.7 & 100.0 & 100.0 & 100.0 & 100.0 & 100.0 & 100.0 & 100.0 & 100.0 & 100.0 & 54.8 & 63.3 & 51.6 & 58.1 & 76.7 & 80.6 \\
 & 7 & 100.0 & 100.0 & 99.7 & 100.0 & 100.0 & 100.0 & 100.0 & 100.0 & 100.0 & 100.0 & 100.0 & 100.0 & 51.6 & 63.3 & 48.4 & 51.6 & 76.7 & 80.6 \\
\midrule
Full seed 2 & 1 & 100.0 & 13.0 & 10.7 & 100.0 & 48.0 & 49.0 & 98.4 & 10.2 & 12.9 & 100.0 & 52.7 & 60.8 & 96.8 & 16.7 & 3.2 & 96.8 & 56.7 & 48.4 \\
 & 2 & 100.0 & 100.0 & 9.3 & 100.0 & 100.0 & 55.0 & 100.0 & 100.0 & 17.7 & 100.0 & 100.0 & 51.1 & 93.5 & 93.3 & 9.7 & 93.5 & 100.0 & 67.7 \\
 & 3 & 100.0 & 100.0 & 99.7 & 100.0 & 100.0 & 99.7 & 100.0 & 100.0 & 100.0 & 100.0 & 100.0 & 97.3 & 90.3 & 80.0 & 64.5 & 100.0 & 100.0 & 87.1 \\
 & 4 & 100.0 & 100.0 & 99.7 & 100.0 & 100.0 & 99.7 & 100.0 & 100.0 & 100.0 & 100.0 & 100.0 & 97.8 & 64.5 & 73.3 & 54.8 & 93.5 & 96.7 & 87.1 \\
 & \textbf{5} & 100.0 & 100.0 & 99.7 & 100.0 & 100.0 & 99.7 & 100.0 & 100.0 & 100.0 & 100.0 & 100.0 & 98.4 & 54.8 & 76.7 & 54.8 & 100.0 & 90.0 & 93.5 \\
 & 6 & 100.0 & 100.0 & 99.7 & 100.0 & 99.3 & 99.7 & 100.0 & 100.0 & 100.0 & 100.0 & 100.0 & 98.4 & 51.6 & 66.7 & 51.6 & 96.8 & 90.0 & 93.5 \\
 & 7 & 100.0 & 100.0 & 99.7 & 100.0 & 99.3 & 99.7 & 100.0 & 100.0 & 100.0 & 100.0 & 99.5 & 96.8 & 51.6 & 66.7 & 54.8 & 90.3 & 90.0 & 93.5 \\
\midrule
Thin $0.2\times$ & 1 & 100.0 & 17.0 & 13.3 & 99.7 & 58.0 & 48.0 & 100.0 & 23.7 & 8.1 & 100.0 & 57.5 & 40.9 & 80.6 & 16.7 & 9.7 & 96.8 & 43.3 & 35.5 \\
 & 2 & 100.0 & 60.7 & 52.0 & 100.0 & 61.3 & 52.7 & 100.0 & 53.8 & 47.3 & 100.0 & 60.2 & 54.3 & 71.0 & 50.0 & 35.5 & 90.3 & 40.0 & 54.8 \\
 & 3 & 100.0 & 71.3 & 60.7 & 100.0 & 59.0 & 52.7 & 100.0 & 60.8 & 47.3 & 100.0 & 46.8 & 54.3 & 71.0 & 56.7 & 41.9 & 93.5 & 56.7 & 48.4 \\
 & 4 & 100.0 & 74.7 & 63.0 & 100.0 & 59.7 & 55.7 & 100.0 & 67.2 & 50.0 & 100.0 & 48.4 & 55.9 & 67.7 & 56.7 & 45.2 & 90.3 & 70.0 & 54.8 \\
 & \textbf{5} & 100.0 & 74.0 & 64.3 & 100.0 & 61.3 & 58.3 & 100.0 & 70.4 & 51.1 & 100.0 & 47.8 & 55.4 & 67.7 & 53.3 & 38.7 & 87.1 & 66.7 & 45.2 \\
 & 6 & 100.0 & 75.7 & 63.3 & 100.0 & 62.7 & 58.3 & 100.0 & 74.7 & 54.3 & 100.0 & 48.9 & 59.7 & 67.7 & 53.3 & 38.7 & 87.1 & 66.7 & 45.2 \\
 & 7 & 100.0 & 74.7 & 63.3 & 100.0 & 61.7 & 58.3 & 100.0 & 76.9 & 52.2 & 100.0 & 47.3 & 59.1 & 67.7 & 50.0 & 41.9 & 87.1 & 60.0 & 45.2 \\
\midrule
Full $5\times$ & 1 & 100.0 & 11.0 & 11.0 & 99.0 & 50.3 & 53.0 & 100.0 & 18.8 & 11.3 & 100.0 & 34.4 & 63.4 & 41.9 & 13.3 & 3.2 & 67.7 & 60.0 & 64.5 \\
 & 2 & 100.0 & 98.3 & 51.0 & 99.0 & 71.7 & 56.3 & 100.0 & 96.2 & 50.0 & 100.0 & 69.9 & 59.7 & 41.9 & 73.3 & 32.3 & 67.7 & 83.3 & 54.8 \\
 & 3 & 100.0 & 99.7 & 97.3 & 99.0 & 89.3 & 77.3 & 100.0 & 100.0 & 96.8 & 100.0 & 96.2 & 78.5 & 41.9 & 70.0 & 61.3 & 74.2 & 83.3 & 67.7 \\
 & 4 & 100.0 & 99.3 & 98.0 & 99.3 & 90.0 & 79.7 & 100.0 & 100.0 & 96.8 & 100.0 & 93.0 & 79.6 & 45.2 & 70.0 & 64.5 & 74.2 & 83.3 & 67.7 \\
 & \textbf{5} & 100.0 & 99.3 & 97.7 & 99.7 & 91.0 & 79.7 & 100.0 & 100.0 & 96.8 & 100.0 & 91.9 & 78.5 & 41.9 & 66.7 & 64.5 & 77.4 & 86.7 & 64.5 \\
 & 6 & 100.0 & 99.3 & 97.7 & 99.7 & 89.7 & 78.0 & 100.0 & 100.0 & 96.8 & 100.0 & 93.0 & 78.5 & 41.9 & 66.7 & 64.5 & 77.4 & 83.3 & 71.0 \\
 & 7 & 100.0 & 99.3 & 97.7 & 99.7 & 89.7 & 78.3 & 100.0 & 100.0 & 96.8 & 100.0 & 93.0 & 79.0 & 41.9 & 70.0 & 64.5 & 77.4 & 86.7 & 67.7 \\
\bottomrule
\end{tabular*}
\end{table}

\clearpage

\begin{table}[H]
\centering
\scriptsize
\setlength{\tabcolsep}{1pt}
\renewcommand{\arraystretch}{1.085}
\caption{Arithmetic by format. Entries give correct counts on variants / blind, with corresponding denominators in the first row. Variants repeat each base program six times. Blind uses a separate sample. See Table~\ref{tab:pt-formats} for the scoring protocol.}%
\label{tab:pt-var-a}
\begin{tabular*}{\linewidth}{@{\extracolsep{\fill}}lrrrrrrrrrrrr@{}}
\toprule
 &  & \multicolumn{3}{c}{Familiar lengths} & \multicolumn{2}{c}{Longer chains} & \multicolumn{2}{c}{Unseen} & \multicolumn{4}{c}{Strict transitions} \\
\cmidrule(lr){3-5}\cmidrule(lr){6-7}\cmidrule(lr){8-9}\cmidrule(lr){10-13}
Model & $N$ & A & AA & AAA & Long4 & Long5 & \texttt{\%-} & \texttt{+\%} & Rev. & $q{=}1$ & $q{=}2$ & $q{\ge}3$ \\
Items &  & 186/31 & 186/30 & 186/31 & 186/30 & 186/31 & 186/30 & 180/31 & 186/30 & 186/31 & 186/30 & 180/32 \\
\midrule
24L & \textbf{1} & 186/13 & 166/16 & 136/14 & 13/0 & 9/2 & 154/14 & 126/7 & 46/2 & 124/10 & 0/5 & 0/0 \\
48L & \textbf{1} & 186/14 & 74/10 & 34/9 & 0/3 & 2/1 & 41/4 & 8/4 & 21/3 & 8/2 & 0/1 & 6/0 \\
\midrule
6/12/6 & 1 & 184/19 & 5/1 & 12/1 & 10/0 & 27/1 & 6/2 & 6/2 & 0/0 & 2/1 & 0/1 & 6/0 \\
 & 2 & 184/19 & 13/2 & 14/0 & 5/2 & 26/1 & 1/1 & 10/3 & 0/0 & 10/1 & 0/0 & 0/0 \\
 & 3 & 183/19 & 13/4 & 12/0 & 7/2 & 30/1 & 2/1 & 15/2 & 2/0 & 16/1 & 0/0 & 0/0 \\
 & 4 & 183/19 & 15/4 & 8/0 & 6/2 & 31/3 & 1/1 & 14/3 & 4/0 & 22/0 & 0/0 & 0/0 \\
 & \textbf{5} & 184/19 & 20/3 & 7/0 & 6/2 & 32/3 & 1/1 & 17/3 & 3/0 & 19/0 & 0/0 & 2/0 \\
 & 6 & 186/19 & 20/3 & 2/0 & 7/1 & 31/3 & 0/1 & 15/3 & 4/0 & 18/0 & 0/0 & 3/0 \\
 & 7 & 186/19 & 18/4 & 3/1 & 7/2 & 30/2 & 0/1 & 13/3 & 4/0 & 15/0 & 0/0 & 4/0 \\
\midrule
6/12/2 & 1 & 180/20 & 12/0 & 8/1 & 23/1 & 28/2 & 25/4 & 9/1 & 0/0 & 0/2 & 1/0 & 0/0 \\
 & 2 & 186/21 & 27/2 & 24/2 & 0/1 & 1/1 & 10/2 & 5/0 & 15/1 & 1/2 & 4/1 & 6/0 \\
 & 3 & 186/21 & 33/3 & 35/4 & 7/2 & 1/1 & 5/1 & 5/0 & 9/2 & 6/2 & 0/0 & 6/0 \\
 & 4 & 186/20 & 32/4 & 27/4 & 9/1 & 2/1 & 3/1 & 6/0 & 4/2 & 6/1 & 0/0 & 6/1 \\
 & \textbf{5} & 186/19 & 43/5 & 26/4 & 12/1 & 2/1 & 7/1 & 7/1 & 5/1 & 6/1 & 0/0 & 3/1 \\
 & 6 & 186/19 & 39/5 & 29/4 & 12/1 & 4/1 & 8/2 & 10/1 & 2/1 & 8/1 & 0/0 & 5/1 \\
 & 7 & 186/19 & 36/5 & 25/3 & 12/2 & 4/1 & 10/1 & 9/1 & 0/1 & 9/1 & 0/0 & 5/1 \\
\midrule
Fixed-4 & 1 & 0/0 & 0/0 & 0/0 & 0/0 & 0/0 & 0/0 & 0/0 & 0/0 & 0/0 & 0/0 & 0/0 \\
 & 2 & 0/0 & 0/0 & 0/0 & 0/0 & 0/0 & 0/0 & 0/0 & 0/0 & 0/0 & 0/0 & 0/0 \\
 & 3 & 177/25 & 0/0 & 0/0 & 0/1 & 11/0 & 0/0 & 0/0 & 0/0 & 0/0 & 0/0 & 3/0 \\
 & \textbf{4} & 186/25 & 110/19 & 57/5 & 2/0 & 2/0 & 157/13 & 71/9 & 23/4 & 70/10 & 24/3 & 35/4 \\
 & 5 & 182/25 & 103/16 & 39/6 & 4/1 & 3/1 & 123/10 & 86/6 & 12/0 & 65/7 & 27/3 & 31/2 \\
 & 6 & 139/14 & 69/12 & 32/4 & 5/0 & 8/2 & 71/7 & 50/4 & 12/0 & 42/6 & 11/1 & 14/4 \\
 & 7 & 28/2 & 30/2 & 15/1 & 8/2 & 7/1 & 43/3 & 21/2 & 3/0 & 17/2 & 15/1 & 13/2 \\
\midrule
Full seed 1 & 1 & 184/20 & 6/0 & 12/1 & 8/1 & 6/0 & 0/0 & 2/1 & 2/0 & 0/0 & 1/1 & 5/2 \\
 & 2 & 186/20 & 186/19 & 9/2 & 3/3 & 8/1 & 171/18 & 178/15 & 117/13 & 178/17 & 107/11 & 53/4 \\
 & 3 & 186/17 & 186/17 & 183/16 & 22/4 & 2/1 & 175/17 & 180/17 & 153/16 & 186/18 & 142/11 & 73/6 \\
 & 4 & 186/17 & 184/16 & 186/16 & 180/18 & 22/2 & 179/17 & 180/17 & 154/13 & 186/18 & 135/11 & 72/6 \\
 & \textbf{5} & 186/17 & 184/16 & 186/16 & 180/16 & 158/17 & 176/17 & 180/15 & 150/14 & 182/18 & 132/11 & 69/6 \\
 & 6 & 186/16 & 184/15 & 186/15 & 179/16 & 179/17 & 180/18 & 180/15 & 150/13 & 180/17 & 131/11 & 63/7 \\
 & 7 & 186/16 & 184/15 & 186/15 & 178/16 & 181/17 & 180/18 & 180/15 & 149/14 & 180/17 & 129/11 & 65/7 \\
\midrule
Full seed 2 & 1 & 180/28 & 6/1 & 9/0 & 12/1 & 14/1 & 1/2 & 6/2 & 0/1 & 9/1 & 5/3 & 1/1 \\
 & 2 & 186/27 & 186/28 & 2/1 & 10/1 & 9/1 & 171/19 & 170/16 & 180/24 & 168/18 & 79/9 & 43/5 \\
 & 3 & 186/26 & 186/22 & 178/18 & 8/0 & 6/0 & 177/16 & 169/16 & 183/21 & 178/17 & 105/11 & 62/8 \\
 & 4 & 186/19 & 186/19 & 179/15 & 39/4 & 11/0 & 179/15 & 171/16 & 174/21 & 178/17 & 109/11 & 67/7 \\
 & \textbf{5} & 186/16 & 183/18 & 177/16 & 62/10 & 17/2 & 180/14 & 157/16 & 165/18 & 170/16 & 107/11 & 57/7 \\
 & 6 & 186/16 & 165/15 & 170/14 & 69/11 & 11/3 & 168/12 & 143/13 & 146/14 & 166/15 & 98/11 & 59/6 \\
 & 7 & 186/16 & 152/13 & 152/13 & 78/12 & 13/3 & 164/12 & 131/13 & 129/14 & 162/15 & 92/11 & 46/7 \\
\midrule
Thin $0.2\times$ & 1 & 186/20 & 14/0 & 0/1 & 14/2 & 16/0 & 14/3 & 1/0 & 0/0 & 8/0 & 0/0 & 8/2 \\
 & 2 & 186/19 & 23/4 & 23/4 & 4/2 & 7/1 & 13/1 & 3/0 & 6/4 & 1/1 & 0/0 & 2/0 \\
 & 3 & 186/19 & 36/5 & 28/4 & 6/1 & 8/1 & 8/1 & 3/0 & 8/2 & 1/1 & 0/0 & 0/1 \\
 & 4 & 186/19 & 48/5 & 26/6 & 8/1 & 8/1 & 8/3 & 3/0 & 9/0 & 4/1 & 0/0 & 0/1 \\
 & \textbf{5} & 186/19 & 50/6 & 23/4 & 9/1 & 8/1 & 11/3 & 4/1 & 6/0 & 4/1 & 0/0 & 0/0 \\
 & 6 & 186/19 & 48/5 & 24/4 & 6/2 & 8/1 & 11/3 & 4/1 & 5/0 & 4/1 & 0/0 & 0/0 \\
 & 7 & 186/19 & 41/5 & 23/3 & 6/2 & 8/1 & 13/3 & 4/1 & 5/0 & 5/1 & 0/0 & 0/0 \\
\midrule
Full $5\times$ & 1 & 186/13 & 8/1 & 3/0 & 6/2 & 6/2 & 2/1 & 4/1 & 3/0 & 6/2 & 6/0 & 6/1 \\
 & 2 & 186/13 & 126/17 & 32/3 & 9/2 & 6/2 & 144/14 & 103/12 & 4/0 & 95/13 & 9/0 & 0/0 \\
 & 3 & 186/13 & 179/16 & 144/14 & 68/6 & 53/4 & 163/19 & 130/15 & 0/0 & 154/16 & 3/3 & 0/0 \\
 & 4 & 186/13 & 173/16 & 144/15 & 138/7 & 77/9 & 171/19 & 123/14 & 0/0 & 156/17 & 2/3 & 0/0 \\
 & \textbf{5} & 186/13 & 171/15 & 140/13 & 140/7 & 95/12 & 181/19 & 118/14 & 0/0 & 155/17 & 1/3 & 1/0 \\
 & 6 & 186/13 & 173/14 & 140/14 & 138/8 & 98/13 & 177/18 & 122/14 & 0/0 & 156/16 & 1/3 & 0/0 \\
 & 7 & 186/13 & 173/15 & 141/14 & 137/8 & 97/13 & 179/18 & 121/13 & 0/0 & 151/16 & 1/3 & 0/0 \\
\bottomrule
\end{tabular*}
\end{table}

\clearpage

\begin{table}[H]
\centering
\scriptsize
\setlength{\tabcolsep}{1pt}
\renewcommand{\arraystretch}{1.085}
\caption{Lookup and mixed tasks by format. Entries give correct counts on variants / blind, with corresponding denominators in the first row. Variants repeat each base program six times. Blind uses a separate sample. See Table~\ref{tab:pt-formats} for the scoring protocol.}%
\label{tab:pt-var-l}
\begin{tabular*}{\linewidth}{@{\extracolsep{\fill}}lrrrrrrrrrrrrrr@{}}
\toprule
 &  & \multicolumn{6}{c}{Standard lookup} & \multicolumn{2}{c}{Mixed} & \multicolumn{5}{c}{Novel operands} \\
\cmidrule(lr){3-8}\cmidrule(lr){9-10}\cmidrule(lr){11-15}
Model & $N$ & L1 & L2 & L3 & L4 & L5 & L6 & LA & AL & A & AA & AAA & LA & AL \\
Items &  & 180/31 & 180/32 & 186/31 & 186/31 & 186/30 & 186/30 & 180/32 & 186/30 & 180/32 & 186/31 & 186/30 & 180/31 & 186/31 \\
\midrule
24L & \textbf{1} & 180/25 & 35/3 & 12/4 & 0/2 & 18/0 & 6/1 & 174/14 & 0/5 & 180/17 & 175/17 & 115/10 & 174/20 & 9/3 \\
48L & \textbf{1} & 180/31 & 26/2 & 4/4 & 0/3 & 17/1 & 9/5 & 167/22 & 6/2 & 180/18 & 66/9 & 53/6 & 168/21 & 0/4 \\
\midrule
6/12/6 & 1 & 180/19 & 38/4 & 9/1 & 6/4 & 11/2 & 7/0 & 0/0 & 22/6 & 175/25 & 18/2 & 7/2 & 0/0 & 43/1 \\
 & 2 & 180/18 & 180/20 & 99/13 & 14/3 & 9/2 & 21/0 & 154/24 & 2/4 & 179/25 & 35/5 & 23/1 & 155/26 & 28/1 \\
 & 3 & 180/18 & 180/19 & 186/22 & 127/11 & 9/1 & 25/1 & 161/25 & 0/5 & 179/25 & 30/4 & 20/1 & 157/26 & 26/0 \\
 & 4 & 180/18 & 180/19 & 186/22 & 186/21 & 34/2 & 18/1 & 162/25 & 6/4 & 179/25 & 20/4 & 16/1 & 156/26 & 26/1 \\
 & \textbf{5} & 180/18 & 180/19 & 186/22 & 186/20 & 178/21 & 26/3 & 164/24 & 12/3 & 179/25 & 18/3 & 15/2 & 153/27 & 22/1 \\
 & 6 & 180/18 & 180/19 & 186/21 & 186/19 & 186/23 & 106/15 & 164/25 & 12/2 & 179/25 & 14/3 & 14/1 & 151/27 & 26/1 \\
 & 7 & 180/18 & 180/19 & 186/21 & 186/19 & 186/24 & 177/29 & 165/25 & 12/1 & 180/25 & 16/1 & 17/2 & 151/27 & 29/0 \\
\midrule
6/12/2 & 1 & 180/19 & 16/0 & 2/2 & 6/2 & 26/3 & 22/2 & 139/20 & 20/2 & 180/24 & 6/2 & 12/1 & 126/24 & 6/0 \\
 & 2 & 180/18 & 36/1 & 6/3 & 6/3 & 25/2 & 27/4 & 156/21 & 15/5 & 180/22 & 39/3 & 26/3 & 156/26 & 6/2 \\
 & 3 & 180/18 & 28/1 & 6/6 & 0/3 & 31/1 & 12/5 & 176/21 & 12/5 & 180/21 & 46/3 & 26/2 & 156/26 & 6/1 \\
 & 4 & 180/19 & 22/2 & 6/5 & 0/4 & 18/2 & 12/5 & 179/22 & 7/3 & 180/20 & 45/3 & 34/2 & 156/26 & 7/1 \\
 & \textbf{5} & 180/19 & 20/2 & 7/5 & 3/4 & 17/2 & 6/4 & 179/22 & 6/3 & 180/20 & 36/4 & 26/1 & 162/26 & 10/1 \\
 & 6 & 180/19 & 16/2 & 7/5 & 0/4 & 16/2 & 6/4 & 176/22 & 6/3 & 180/21 & 33/4 & 20/1 & 163/26 & 12/2 \\
 & 7 & 180/19 & 17/2 & 6/4 & 0/5 & 13/2 & 4/4 & 174/22 & 6/4 & 180/21 & 25/5 & 16/1 & 163/26 & 15/2 \\
\midrule
Fixed-4 & 1 & 0/0 & 0/0 & 0/0 & 0/0 & 0/1 & 0/0 & 0/2 & 0/0 & 0/0 & 0/0 & 0/0 & 0/0 & 0/1 \\
 & 2 & 0/0 & 0/0 & 0/0 & 0/0 & 0/1 & 0/0 & 0/1 & 0/0 & 0/0 & 0/0 & 0/0 & 0/0 & 0/0 \\
 & 3 & 33/3 & 16/3 & 9/0 & 0/0 & 0/1 & 0/0 & 0/0 & 6/1 & 162/25 & 0/0 & 0/0 & 0/0 & 0/1 \\
 & \textbf{4} & 180/31 & 180/32 & 186/31 & 186/30 & 183/13 & 26/3 & 172/13 & 20/4 & 180/27 & 137/16 & 35/7 & 145/20 & 21/2 \\
 & 5 & 154/15 & 137/19 & 148/24 & 134/17 & 151/4 & 21/1 & 169/16 & 17/1 & 173/27 & 132/14 & 35/5 & 150/20 & 25/2 \\
 & 6 & 29/0 & 14/1 & 8/0 & 1/1 & 0/0 & 0/1 & 109/8 & 7/0 & 130/13 & 110/6 & 32/4 & 86/13 & 11/1 \\
 & 7 & 22/2 & 27/5 & 29/4 & 44/4 & 52/2 & 27/2 & 19/0 & 17/1 & 40/0 & 33/2 & 16/1 & 23/0 & 14/3 \\
\midrule
Full seed 1 & 1 & 180/29 & 21/6 & 13/1 & 14/2 & 10/2 & 9/1 & 6/0 & 5/5 & 180/24 & 9/0 & 3/1 & 1/0 & 9/4 \\
 & 2 & 180/31 & 180/32 & 160/21 & 23/5 & 17/1 & 10/3 & 178/6 & 6/5 & 179/24 & 186/23 & 6/1 & 150/4 & 9/3 \\
 & 3 & 180/31 & 180/32 & 186/31 & 186/28 & 45/2 & 12/4 & 180/6 & 6/5 & 179/23 & 186/21 & 176/13 & 160/3 & 12/3 \\
 & 4 & 180/31 & 180/32 & 186/31 & 186/31 & 186/28 & 71/5 & 180/5 & 6/4 & 179/20 & 186/20 & 177/13 & 161/3 & 15/4 \\
 & \textbf{5} & 180/30 & 180/32 & 186/31 & 186/31 & 186/30 & 186/24 & 180/5 & 6/4 & 179/20 & 186/17 & 177/13 & 161/2 & 15/4 \\
 & 6 & 180/28 & 180/31 & 186/31 & 186/31 & 186/30 & 186/30 & 179/3 & 6/2 & 179/20 & 186/17 & 180/14 & 162/1 & 14/5 \\
 & 7 & 180/24 & 180/29 & 186/31 & 186/31 & 186/30 & 186/30 & 178/3 & 6/1 & 180/20 & 186/17 & 180/14 & 162/0 & 13/5 \\
\midrule
Full seed 2 & 1 & 180/31 & 0/0 & 20/2 & 9/2 & 9/2 & 2/2 & 3/0 & 11/3 & 180/29 & 13/1 & 10/0 & 5/0 & 7/0 \\
 & 2 & 180/31 & 180/32 & 108/13 & 11/2 & 32/4 & 25/1 & 170/28 & 5/1 & 180/31 & 186/23 & 2/1 & 168/27 & 27/0 \\
 & 3 & 180/31 & 180/32 & 186/31 & 186/25 & 49/5 & 31/1 & 174/26 & 0/1 & 180/29 & 184/19 & 176/16 & 171/29 & 29/2 \\
 & 4 & 180/31 & 180/32 & 186/31 & 186/31 & 186/30 & 79/2 & 174/27 & 0/1 & 180/26 & 182/19 & 185/13 & 169/27 & 28/2 \\
 & \textbf{5} & 180/31 & 180/32 & 186/31 & 186/31 & 186/30 & 186/27 & 174/26 & 0/0 & 180/25 & 180/18 & 185/14 & 169/23 & 26/1 \\
 & 6 & 180/30 & 180/31 & 186/30 & 186/31 & 186/30 & 186/30 & 174/23 & 0/0 & 180/23 & 176/15 & 177/15 & 169/20 & 25/1 \\
 & 7 & 180/29 & 180/32 & 186/30 & 186/31 & 186/30 & 186/30 & 174/20 & 0/0 & 180/22 & 172/15 & 168/12 & 169/21 & 25/1 \\
\midrule
Thin $0.2\times$ & 1 & 180/28 & 11/1 & 8/2 & 5/2 & 24/1 & 7/3 & 142/23 & 7/1 & 170/25 & 5/0 & 6/1 & 134/24 & 17/1 \\
 & 2 & 180/26 & 18/1 & 6/3 & 4/2 & 23/3 & 6/4 & 174/23 & 3/5 & 180/24 & 52/8 & 24/5 & 148/27 & 7/2 \\
 & 3 & 180/27 & 20/2 & 11/2 & 6/5 & 13/4 & 6/4 & 170/23 & 1/6 & 180/24 & 60/7 & 21/3 & 152/26 & 7/2 \\
 & 4 & 180/28 & 26/2 & 12/3 & 4/4 & 12/3 & 6/4 & 170/23 & 3/5 & 180/23 & 49/6 & 20/2 & 158/26 & 6/1 \\
 & \textbf{5} & 180/26 & 29/3 & 12/3 & 4/3 & 18/4 & 0/3 & 171/23 & 2/6 & 180/22 & 49/7 & 21/2 & 164/26 & 6/1 \\
 & 6 & 180/25 & 31/3 & 12/4 & 8/3 & 18/4 & 0/3 & 171/23 & 3/5 & 180/21 & 47/6 & 17/2 & 167/26 & 6/1 \\
 & 7 & 180/22 & 30/3 & 12/4 & 11/4 & 18/6 & 1/3 & 172/22 & 3/5 & 180/21 & 47/7 & 13/3 & 168/25 & 6/1 \\
\midrule
Full $5\times$ & 1 & 180/31 & 11/1 & 17/2 & 14/2 & 8/2 & 22/0 & 1/1 & 20/4 & 180/17 & 0/1 & 2/0 & 0/0 & 13/3 \\
 & 2 & 180/31 & 180/32 & 184/30 & 13/2 & 22/5 & 31/2 & 143/27 & 8/3 & 180/17 & 130/13 & 36/2 & 142/28 & 15/2 \\
 & 3 & 180/31 & 180/32 & 186/31 & 186/31 & 15/1 & 26/3 & 142/27 & 14/2 & 180/17 & 167/15 & 115/9 & 135/27 & 18/2 \\
 & 4 & 180/31 & 180/32 & 186/31 & 186/31 & 186/30 & 49/4 & 148/27 & 13/3 & 180/17 & 164/16 & 143/9 & 134/26 & 18/2 \\
 & \textbf{5} & 180/31 & 180/32 & 186/31 & 186/31 & 186/30 & 180/28 & 151/27 & 14/4 & 180/17 & 165/15 & 142/10 & 136/27 & 16/2 \\
 & 6 & 180/31 & 180/32 & 186/31 & 186/31 & 186/30 & 186/30 & 154/26 & 13/4 & 180/17 & 167/15 & 139/10 & 137/25 & 13/1 \\
 & 7 & 180/31 & 180/32 & 186/31 & 186/31 & 186/30 & 186/30 & 150/23 & 13/3 & 180/17 & 166/15 & 139/9 & 137/25 & 11/1 \\
\bottomrule
\end{tabular*}
\end{table}

\clearpage

\begin{table}[H]
\centering
\scriptsize
\setlength{\tabcolsep}{1pt}
\renewcommand{\arraystretch}{1.085}
\caption{Four-variable prompts and longer mixed chains by format. Entries give correct counts on variants / blind, with corresponding denominators in the first row. Variants repeat each base program six times. Blind uses a separate sample. See Table~\ref{tab:pt-formats} for the scoring protocol.}%
\label{tab:pt-var-m}
\begin{tabular*}{\linewidth}{@{\extracolsep{\fill}}lrrrrrrrrrrrrrrrr@{}}
\toprule
 &  & \multicolumn{6}{c}{Four variables} & \multicolumn{9}{c}{Unseen mixed chains} \\
\cmidrule(lr){3-8}\cmidrule(lr){9-17}
Model & $N$ & L1 & L2 & L3 & L4 & LA & AL & LAA & AAL & LAL & ALA & LLA & ALL & LLAA & AALL & LAAL \\
Items &  & 180/32 & 186/30 & 186/31 & 186/30 & 186/31 & 186/30 & 186/30 & 186/30 & 186/30 & 186/31 & 186/31 & 180/32 & 186/31 & 186/31 & 186/31 \\
\midrule
24L & \textbf{1} & 180/27 & 6/3 & 12/2 & 20/0 & 174/18 & 8/2 & 0/0 & 8/9 & 6/0 & 0/1 & 6/0 & 12/2 & 5/0 & 17/2 & 17/1 \\
48L & \textbf{1} & 180/31 & 19/3 & 30/2 & 8/3 & 174/21 & 11/4 & 6/0 & 27/3 & 18/5 & 14/0 & 0/0 & 24/2 & 0/0 & 0/1 & 24/3 \\
\midrule
6/12/6 & 1 & 180/22 & 25/3 & 22/3 & 0/0 & 0/0 & 14/6 & 0/0 & 13/5 & 26/3 & 0/0 & 0/0 & 10/0 & 0/0 & 18/0 & 9/1 \\
 & 2 & 180/20 & 186/10 & 36/6 & 7/2 & 159/27 & 7/5 & 0/0 & 17/7 & 19/3 & 2/1 & 0/0 & 19/1 & 0/0 & 31/0 & 9/3 \\
 & 3 & 180/20 & 186/10 & 186/26 & 30/5 & 163/29 & 6/4 & 0/0 & 12/5 & 9/1 & 0/1 & 0/0 & 12/1 & 0/0 & 25/0 & 12/3 \\
 & 4 & 180/19 & 186/10 & 186/25 & 186/24 & 165/29 & 7/3 & 0/0 & 18/5 & 9/0 & 0/1 & 0/0 & 26/1 & 0/0 & 17/0 & 10/3 \\
 & \textbf{5} & 180/19 & 186/10 & 186/24 & 186/24 & 165/28 & 3/2 & 0/0 & 13/5 & 10/0 & 0/1 & 0/0 & 27/1 & 0/0 & 17/0 & 5/3 \\
 & 6 & 180/19 & 186/10 & 186/24 & 186/24 & 166/28 & 0/2 & 0/0 & 12/5 & 12/1 & 0/1 & 0/0 & 20/1 & 0/0 & 18/0 & 2/3 \\
 & 7 & 180/19 & 186/10 & 186/24 & 186/24 & 166/28 & 0/3 & 0/0 & 12/3 & 15/1 & 0/1 & 0/0 & 20/1 & 0/0 & 18/0 & 0/2 \\
\midrule
6/12/2 & 1 & 180/20 & 18/4 & 19/2 & 24/2 & 144/22 & 10/1 & 0/0 & 18/1 & 7/3 & 2/0 & 0/0 & 9/2 & 6/0 & 23/1 & 6/2 \\
 & 2 & 180/19 & 12/3 & 28/3 & 9/1 & 157/23 & 20/1 & 0/0 & 27/2 & 12/3 & 4/0 & 0/0 & 0/1 & 0/0 & 12/0 & 19/1 \\
 & 3 & 180/21 & 12/5 & 21/3 & 18/1 & 172/23 & 25/2 & 0/0 & 31/4 & 12/2 & 3/0 & 3/0 & 6/2 & 0/0 & 1/1 & 30/2 \\
 & 4 & 180/20 & 19/3 & 21/2 & 8/1 & 171/22 & 28/3 & 0/0 & 31/4 & 12/3 & 4/0 & 3/0 & 13/2 & 0/0 & 2/1 & 30/2 \\
 & \textbf{5} & 180/20 & 23/2 & 25/2 & 6/1 & 167/23 & 30/4 & 0/0 & 37/3 & 8/3 & 5/0 & 6/0 & 18/3 & 0/0 & 6/1 & 29/2 \\
 & 6 & 180/20 & 26/2 & 23/2 & 6/1 & 159/24 & 27/4 & 0/0 & 38/3 & 9/3 & 3/1 & 3/0 & 18/2 & 0/0 & 6/2 & 24/2 \\
 & 7 & 180/20 & 30/2 & 19/2 & 11/0 & 158/24 & 23/5 & 0/0 & 36/3 & 12/3 & 2/1 & 0/0 & 18/1 & 0/0 & 6/2 & 25/1 \\
\midrule
Fixed-4 & 1 & 0/0 & 0/0 & 0/0 & 0/1 & 0/0 & 0/0 & 0/0 & 0/0 & 0/0 & 0/0 & 0/1 & 0/0 & 0/0 & 0/0 & 0/0 \\
 & 2 & 0/0 & 0/0 & 0/0 & 0/1 & 0/0 & 0/0 & 0/0 & 0/0 & 0/0 & 0/0 & 0/2 & 0/0 & 0/0 & 0/0 & 0/0 \\
 & 3 & 48/7 & 24/2 & 12/0 & 0/1 & 0/0 & 2/0 & 6/0 & 6/1 & 0/0 & 0/0 & 0/2 & 2/0 & 0/0 & 0/0 & 0/0 \\
 & \textbf{4} & 180/32 & 186/30 & 186/31 & 186/30 & 170/21 & 14/4 & 0/0 & 16/1 & 5/1 & 0/1 & 0/0 & 0/4 & 0/0 & 43/3 & 26/2 \\
 & 5 & 158/19 & 146/14 & 144/19 & 148/11 & 164/21 & 6/2 & 1/0 & 18/0 & 4/0 & 7/0 & 0/0 & 8/1 & 0/0 & 17/2 & 21/2 \\
 & 6 & 23/1 & 15/0 & 5/0 & 5/0 & 97/7 & 13/0 & 2/0 & 6/0 & 0/1 & 13/0 & 0/0 & 4/0 & 0/0 & 0/0 & 1/0 \\
 & 7 & 20/3 & 16/3 & 22/2 & 44/3 & 15/4 & 3/0 & 0/0 & 10/1 & 13/1 & 0/0 & 0/0 & 19/0 & 1/0 & 10/1 & 28/2 \\
\midrule
Full seed 1 & 1 & 180/28 & 15/4 & 8/0 & 2/0 & 0/0 & 8/0 & 0/0 & 12/2 & 7/0 & 3/1 & 0/1 & 9/1 & 0/0 & 11/2 & 10/2 \\
 & 2 & 180/32 & 186/30 & 158/17 & 18/7 & 173/4 & 6/1 & 6/0 & 12/4 & 2/0 & 2/1 & 0/0 & 36/3 & 0/0 & 4/5 & 1/0 \\
 & 3 & 180/32 & 186/30 & 186/31 & 177/30 & 174/3 & 15/0 & 6/0 & 0/4 & 4/0 & 0/1 & 0/0 & 40/3 & 0/0 & 9/3 & 0/0 \\
 & 4 & 180/30 & 186/29 & 186/31 & 186/30 & 174/3 & 13/1 & 6/0 & 1/4 & 7/0 & 0/1 & 0/0 & 37/2 & 0/0 & 3/3 & 0/0 \\
 & \textbf{5} & 180/27 & 186/28 & 186/30 & 186/29 & 174/2 & 15/1 & 6/0 & 6/6 & 7/1 & 0/1 & 0/0 & 33/1 & 0/0 & 3/4 & 6/1 \\
 & 6 & 180/26 & 186/25 & 186/29 & 186/29 & 174/1 & 18/1 & 3/0 & 6/5 & 7/2 & 0/2 & 0/0 & 32/1 & 0/0 & 3/4 & 10/2 \\
 & 7 & 180/24 & 186/22 & 186/29 & 186/28 & 174/0 & 18/0 & 3/0 & 8/3 & 7/1 & 0/2 & 0/0 & 28/0 & 0/0 & 3/3 & 14/4 \\
\midrule
Full seed 2 & 1 & 180/32 & 5/2 & 9/1 & 8/0 & 2/1 & 11/2 & 0/0 & 29/2 & 3/0 & 4/0 & 0/0 & 19/0 & 0/0 & 18/2 & 5/0 \\
 & 2 & 180/32 & 186/30 & 123/11 & 8/1 & 178/28 & 8/3 & 0/0 & 12/3 & 13/2 & 6/0 & 0/0 & 36/4 & 0/0 & 10/2 & 13/1 \\
 & 3 & 180/32 & 186/30 & 186/31 & 174/25 & 177/30 & 9/5 & 2/0 & 18/3 & 27/1 & 6/0 & 0/0 & 36/3 & 0/0 & 8/2 & 12/1 \\
 & 4 & 180/32 & 186/30 & 186/31 & 186/30 & 175/27 & 12/4 & 3/0 & 18/4 & 24/1 & 6/0 & 0/0 & 36/3 & 0/0 & 13/2 & 13/3 \\
 & \textbf{5} & 180/32 & 186/30 & 186/31 & 186/30 & 177/27 & 12/4 & 3/0 & 18/5 & 19/0 & 6/0 & 0/0 & 31/3 & 0/0 & 12/1 & 11/2 \\
 & 6 & 180/31 & 186/29 & 186/29 & 186/30 & 177/26 & 13/3 & 2/0 & 18/3 & 13/0 & 4/0 & 0/0 & 30/2 & 0/0 & 11/1 & 10/1 \\
 & 7 & 180/29 & 186/27 & 186/29 & 186/30 & 178/24 & 14/2 & 1/0 & 17/3 & 9/0 & 3/0 & 0/1 & 27/2 & 0/0 & 10/1 & 7/2 \\
\midrule
Thin $0.2\times$ & 1 & 180/32 & 10/1 & 18/2 & 16/5 & 150/24 & 4/3 & 0/0 & 11/3 & 16/0 & 3/0 & 0/0 & 2/3 & 0/0 & 22/1 & 4/3 \\
 & 2 & 180/30 & 12/3 & 32/3 & 22/3 & 176/26 & 11/2 & 0/0 & 13/1 & 0/2 & 7/0 & 0/0 & 7/0 & 0/0 & 24/0 & 0/2 \\
 & 3 & 180/29 & 12/3 & 48/3 & 23/2 & 180/25 & 12/1 & 0/0 & 25/2 & 1/1 & 6/0 & 0/0 & 10/1 & 0/0 & 18/0 & 14/2 \\
 & 4 & 180/27 & 12/2 & 51/2 & 18/2 & 182/25 & 17/0 & 0/0 & 22/2 & 8/1 & 1/0 & 0/0 & 6/1 & 0/0 & 2/0 & 19/2 \\
 & \textbf{5} & 180/24 & 16/1 & 51/2 & 18/2 & 184/25 & 18/0 & 0/0 & 18/2 & 10/2 & 0/0 & 0/0 & 6/2 & 0/0 & 1/0 & 22/2 \\
 & 6 & 180/23 & 18/1 & 48/2 & 18/2 & 181/25 & 18/0 & 0/0 & 18/2 & 12/2 & 0/0 & 0/0 & 6/1 & 0/0 & 1/0 & 27/2 \\
 & 7 & 180/22 & 18/1 & 48/1 & 18/2 & 174/25 & 19/0 & 0/0 & 18/4 & 12/2 & 0/0 & 0/0 & 6/1 & 0/0 & 6/0 & 22/2 \\
\midrule
Full $5\times$ & 1 & 180/32 & 6/1 & 22/3 & 25/0 & 0/0 & 21/3 & 0/0 & 13/2 & 12/0 & 0/2 & 0/0 & 7/2 & 0/0 & 9/2 & 6/1 \\
 & 2 & 180/32 & 186/30 & 183/28 & 13/1 & 157/29 & 6/4 & 0/0 & 7/2 & 22/2 & 6/1 & 0/0 & 2/2 & 3/0 & 9/0 & 24/1 \\
 & 3 & 180/32 & 186/30 & 186/31 & 186/29 & 157/28 & 5/4 & 0/0 & 13/4 & 28/3 & 0/0 & 0/0 & 5/2 & 0/0 & 3/1 & 31/2 \\
 & 4 & 180/32 & 186/30 & 186/31 & 186/30 & 153/29 & 6/4 & 0/0 & 18/5 & 28/2 & 0/0 & 0/0 & 13/2 & 0/0 & 6/1 & 19/1 \\
 & \textbf{5} & 180/32 & 186/30 & 186/31 & 186/30 & 153/26 & 6/3 & 0/0 & 20/5 & 28/1 & 0/1 & 0/0 & 21/3 & 0/0 & 11/1 & 19/1 \\
 & 6 & 180/32 & 186/30 & 186/31 & 186/30 & 150/25 & 6/4 & 0/0 & 21/5 & 27/1 & 0/1 & 0/0 & 22/2 & 0/0 & 11/1 & 21/3 \\
 & 7 & 180/32 & 186/30 & 186/31 & 186/30 & 150/24 & 6/4 & 0/0 & 22/5 & 28/1 & 0/1 & 0/0 & 22/2 & 0/0 & 13/1 & 22/3 \\
\bottomrule
\end{tabular*}
\end{table}

\clearpage
\section{Exploratory Field Notes: Failure Modes in Pretraining for Circuit Reuse}%
\label{app:failure-modes}

\noindent\textit{Note on scope.}
Before settling on the controlled pretraining suite in Section~\ref{sec:pretrain}, we ran several rounds of exploratory pretraining from scratch at roughly the $0.2$B scale.
Along the way, data mixtures, loss weights, program formats, and evaluation protocols evolved continuously; many runs used short horizons, single seeds, imperfectly matched architectures, or multi-variable changes.
None of what follows should therefore be read as a general law or a controlled ablation.
Rather, we document failure modes---and one notable positive control on heterogeneous composition---that can plausibly arise when training looped language models for circuit reuse, offered as cautionary field notes and testable hypotheses.
Detailed counts, model layouts (written \texttt{P/C/U} for Prelude, Core, and Coda depths), and per-run caveats are collected in Tables~\ref{tab:failure-entrance}--\ref{tab:failure-details}, while the text focuses on the observed mechanisms.
We explicitly note the few places where we revisit checkpoints from the final suite.

\subsection{Escaping the Loop in Space and Time}

\paragraph{Forward escape into the prelude.}
Guided by larger open-weight models, we initially assumed exact arithmetic would escape only backward into the unlooped coda.
Once we thinned or removed the coda in early $0.2$B runs, however, arithmetic could escape in the opposite direction---forward into the prelude.
When we change one operand of an arithmetic prompt and transplant only the local residual update from a late prelude layer into the original run, that single prelude update already steers the final answer across subtraction, modular addition, and bitwise XOR; transplanting the corresponding late update from the final pass of the recurrent core changes nothing, even though replacing the full residual stream leaving the core transfers the answer (Table~\ref{tab:failure-details}).
In effect, the prelude solves the problem up front, and the recurrent core merely carries the finished result along.

A plausible culprit is the short gradient path created when the prelude output is injected into every recurrent pass, letting the training loss supervise the prelude directly while bypassing earlier passes of the core.
Detaching that prelude injection branch after Pass~1 eliminated answer transfer from the prelude exit in a same-seed lookup check, yet left an early attention route inside the prelude intact.
Whether gradient imbalance drives arithmetic escape remains conjectural and may be specific to these small models and early recipes, but the risk was clear enough to motivate replacing prelude re-injection with lightweight raw-embedding injection.

\paragraph{Residual shortcuts can make escape easier.}
Adding Block AttnRes~\citep{chen2026attnres} made early escape easier still.
In our implementation, the output head and coda could attend directly to prelude blocks across the intervening core.
In an early no-coda model on subtraction followed by lookup, masking a single prelude block at the output mixture cut accuracy sharply, whereas masking the final core block left every prediction intact (Table~\ref{tab:failure-details}).
In a companion model with a thin coda, the output mixture likewise placed substantial weight on that prelude block, though masking it alone did not break accuracy.
Because we tested only output-stage masking under one early recipe, these observations do not show that attention residuals hinder circuit reuse in general; they illustrate how a high-efficiency cross-layer shortcut can let a model bypass a recurrent core altogether.

\paragraph{Temporal escape: finishing two steps in one pass.}
Even when arithmetic enters the core and activates immediately on Pass~1, cross-pass reuse still stalls if a single pass has enough depth to absorb every trained step at once.
In one exploratory run, two-step arithmetic solved the vast majority of items after a single pass and stayed flat as passes increased, while four-step extrapolation remained near chance.
When we transplanted the Pass-1 core output between two correctly solved two-step problems in a companion run, the model returned the donor's \emph{already-finished} final answer rather than applying the host's second operation to the donor's first intermediate value (Table~\ref{tab:failure-details}).
Because the single-pass score still includes a thin coda and the valid patching subset is small, this remains an exploratory signal; conceptually, however, once one pass can swallow two steps, extra passes have no incentive to learn cross-pass handoff.

\subsection{When the Next Pass Wipes the Slate Clean}

\paragraph{Strong fixed re-injection overwrites earlier results.}
Placing arithmetic inside the core and firing it early is still wasted if the entrance to the next pass wipes out what the previous pass wrote.
In an early model that summed the prelude output and previous core state at equal weight on every pass, the vocabulary head already decoded exact subtraction reliably after Pass~1, yet swapping another problem's answer state there never altered the final three-pass prediction---later passes simply recomputed the host answer from the re-injected input (Table~\ref{tab:failure-details}).

To separate genuine cross-pass handoff from silent recomputation, we ran a crossed-dictionary transplant on two-hop lookup $b[a[x]]$: replacing only the readout state leaving Pass~1 with that of a donor problem $b'[a'[x]]$, and testing whether Pass~2 queried the \emph{host's} second table with the donor's key ($b[a'[x]]$) instead of reverting to the host answer.
Table~\ref{tab:failure-entrance} compares four entrance designs in short diagnostic continuations.
Even dialing prelude re-injection down to a quarter strength still let a large fraction of pairs wash back to the host answer, whereas lightweight re-injection of the normalized initial token embedding preserved cross-pass handoff almost cleanly---directly motivating the entrance adopted in Section~\ref{sec:pretrain}.

\begin{table}[htbp]
\centering
\small
\caption{Two-pass crossed-dictionary lookup after transplanting the Pass-1 readout state in short \texttt{4/10/2} diagnostics ($128$ jointly solved pairs per row; percentages, with other outputs accounting for the remainder). Here $s$ is the previous core state, $p$ is the prelude output, and $e$ is the normalized initial token embedding.}%
\label{tab:failure-entrance}
\begin{tabular}{@{}lrrr@{}}
\toprule
Entrance to next pass & Crossed handoff & Host washout & Donor copy \\
\midrule
$\mathrm{RMSNorm}(s + 0.25p)$ & 58.6 & 39.8 & 0.0 \\
$\mathrm{RMSNorm}(s + 0.25e)$ & 98.4 & 0.8 & 0.0 \\
$s$ & 99.2 & 0.0 & 0.0 \\
Learned forget gates & 0.0 & 100.0 & 0.0 \\
\bottomrule
\end{tabular}
\end{table}

\paragraph{A learned forget gate learns to recompute.}
Giving the model learnable channel-wise gates to balance the previous state against the prelude output looked more flexible, yet backfired completely.
Once a temporary auxiliary loss supervising the intermediate key was withdrawn, the gate collapsed toward near-total forgetting.
Ordinary two-hop lookup stayed near ceiling, yet crossed handoff dropped to zero (Table~\ref{tab:failure-entrance}), and an analogous first-pass transplant on two-step arithmetic saw the vast majority of jointly solved pairs revert to the host answer (Table~\ref{tab:failure-details}).
Left free to discard intermediate state, the model chose recomputation over carrying state across passes.

\subsection{Optimization and Phase-Transition Fragility}

\paragraph{An ambiguous optimizer contrast.}
Even with architecture held fixed, whether circuit reuse emerges may be sensitive to optimizer dynamics, though our evidence is strongly confounded by initialization.
In an exploratory comparison, one AdamW~\citep{loshchilov2019adamw} run broke through on an unseen arithmetic transition as passes increased, whereas applying Muon~\citep{jordan2024muon} to Transformer projection matrices lagged far behind on that transition and on multi-hop lookup---even though Muon achieved lower held-out web loss and much stronger accuracy on trained three-step chains (Table~\ref{tab:failure-details}).
Crucially, however, an AdamW run sharing Muon's exact initialization stalled on the unseen transition just as badly.
With only one Muon seed and one learning-rate schedule, we cannot rank optimizers; the contrast simply warns that update geometry and initialization may steer otherwise similar runs toward qualitatively different internal solutions.

\paragraph{Seed variance and grokking-like transitions.}
Circuit reuse rarely emerged smoothly in our pretraining runs; instead, it tended to appear in abrupt, delayed jumps reminiscent of grokking~\citep{power2022grokking,nanda2023progress}.
Early exploratory runs behaved like a lottery: one seed mastered an unseen four-step arithmetic chain while replications varying initialization and data order stalled near chance, and crossing initialization with data order caused even five-hop lookup to diverge sharply (Table~\ref{tab:failure-details}).
Tightening the architecture and recipe in our final variable-pass full-loop suite narrowed this gap on trained three-step chains, where both seeds eventually converged despite moving at very different paces mid-training; on five-step extrapolation, however, the two seeds remained far apart (Table~\ref{tab:pretrain-main}).
Sparse checkpoints and two seeds cannot pin down transition odds, yet they show that phase-transition fragility persists even after the major architectural escape hatches are closed.

\subsection{Why Passing Arithmetic Into Random Lookup Deadlocks---and When It Breaks}%
\label{app:al-shared-cue}

\paragraph{A missing cue, a readability gap, and random table hash deadlock.}
Even in the final variable-pass suite, a model that solves two-step arithmetic and two-hop lookup nearly flawlessly collapses to chance when asked to feed an arithmetic result into a lookup (\texttt{AL}, Table~\ref{tab:pretrain-main}).
Two obstacles appear to stack, reinforced by a credit-assignment deadlock.
First, the arithmetic circuit behaves like a cue-sensitive reflex: in our standard Python format, an intermediate assignment lacks the answer cue that normally prompts evaluation, so the model does not compute the key in place.
Second, why does backpropagation not simply teach the model to compute that missing key?
In a fresh random dictionary, predicting $m+1$ instead of $m$ retrieves an unrelated value, erasing any local error gradient that could guide an approximate arithmetic computation toward the exact key---a hypothesized barrier we call \emph{random table hash deadlock} (we did not measure gradient alignment directly).
We observed a similar stall even when lookup supplied the first key: in a short curriculum on a non-looped model starting with two-row tables, accuracy stayed flat at chance, with almost no paired prompts solved in both directions (Table~\ref{tab:failure-details}).
Third, even when we manually insert an answer-free cue at inference that lets the vocabulary head decode the exact intermediate key after Pass~1 on nearly every program, downstream lookup still stays near chance; only writing the computed literal back into the prompt in an expected variable-assignment format restores lookup (Table~\ref{tab:failure-details}).
For \emph{Readable results}, the relevant reader is the downstream operation, not the vocabulary head.

\paragraph{Breaking \texttt{AL} with a shared execution cue.}
What happens if the trigger--deadlock loop is broken from the start of pretraining?
In an independent controlled pretraining suite from an earlier round, we gave single-step arithmetic and the intermediate arithmetic line of \texttt{AL} (as well as \texttt{AA} and \texttt{AAA}) the exact same byte- and token-identical line-ending cue (\texttt{\# Output:}), replacing only the intermediate numeric answer with a non-leaking type marker (\texttt{int}):
\begin{quote}
\small\ttfamily
\textnormal{Standalone \texttt{A}:}\quad real = old - back\ \ \# Output:2\\
\textnormal{First line of \texttt{AL}:}\quad block = height - head\ \ \# Output: int
\end{quote}
Because causal attention masks everything after the colon, the prefix activations through the colon token are identical between standalone \texttt{A} and \texttt{AL} (verified maximum absolute difference $0.0$).
The model cannot even tell at that token whether it is answering a standalone arithmetic question or computing a key for a downstream dictionary lookup; the shared cue acts as a built-in execution trigger that wakes the arithmetic circuit on Pass~1 before the random dictionary can starve backpropagation.

Under this shared-cue format, looping decisively breaks \texttt{AL} reversal blocking while non-looped depth does not (Table~\ref{tab:failure-al-shared-cue}).
A 20-layer non-looped model trained on the exact same data masters lookup-then-arithmetic (\texttt{LA}) and multi-step arithmetic (\texttt{AA}, \texttt{AAA}), yet still stalls at chance on \texttt{AL} and solves zero near-key adversarial pairs.
By contrast, both variable-pass looped seeds start at chance on Pass~1---confirming that a single pass is insufficient---and then surge above $90\%$ as soon as a second pass is added, reaching $95\%$--$97\%$ by five passes.
The gains hold on unseen arithmetic operand pairs (\texttt{novel/AL}) and on paired prompts whose keys differ by a small offset in the same dictionary (\texttt{near/AL}), ruling out coarse hashing, and even extend partially to unseen three-step mixed chains (\texttt{AAL} and \texttt{ALL}) as inference passes grow.

White-box cross-task patching confirms that the looped model genuinely hands off the result of its standalone arithmetic circuit into Pass-2 lookup.
We run a standalone single-step prompt \texttt{A} for a single pass ($N=1$) using fresh operands absent from the host \texttt{AL} prompt---including a \emph{different} arithmetic operator whose result lands on a different valid key in the host's dictionary---and transplant only that single colon token's hidden state at Pass-1 core layer~6 into the host \texttt{AL} prompt (self-transplant error $0.0$).
Across both seeds, Pass~2 uses the donor's freshly computed key to query the \emph{host's} random dictionary at rates matching unpatched \texttt{AL} accuracy, even across operators (Table~\ref{tab:failure-al-shared-cue}).
Because this earlier suite also differed from Section~\ref{sec:pretrain} in program grammar, loss weighting, and architecture (\texttt{4/8/2} rather than \texttt{0/24/0}), we cannot isolate the shared cue as the sole cause across suites.
Nor does \texttt{4/8/2} breaking two-step \texttt{AL} here contradict \texttt{6/12/2} stalling on four-step arithmetic extrapolation in Section~\ref{sec:pretrain}: here the shared cue triggers single-step arithmetic inside the core on Pass~1 (verified at layer~\texttt{C1.6}) so Pass~2 can complete a two-step handoff, whereas Section~\ref{sec:pretrain}'s \texttt{6/12/2} lacked that cue and still failed to extrapolate unprompted multi-step arithmetic beyond its two-layer coda.
Within that controlled suite, however, the contrast demonstrates that heterogeneous arithmetic-to-lookup circuit reuse is achievable when early triggering and cross-pass readability align from the beginning of training.

\begin{table}[htbp]
\centering
\scriptsize
\setlength{\tabcolsep}{4.2pt}
\renewcommand{\arraystretch}{1.18}
\caption{Controlled comparison from an earlier shared-cue pretraining suite ($3.5$B tokens, identical data and \texttt{\# Output:} cue across arms). Looped \texttt{4/8/2} seeds break \texttt{AL} reversal blocking as inference passes $N$ increase, whereas a 20-layer non-looped baseline trained on the same cue stays at chance. The rightmost columns report single-token Pass-1 patching from standalone \texttt{A} (layer \texttt{C1.6} colon, $N=1$, unseen operands) into host \texttt{AL} ($N=2$, $n=300$): the host queries its own dictionary with the donor's computed key (self-transplant and prefix diff both $0.0$).}%
\label{tab:failure-al-shared-cue}
\begin{tabular}{@{}lccccccccc@{}}
\toprule
Model \& pass $N$ & \texttt{clean/LA} & \texttt{clean/AL} & \texttt{novel/AL} & \texttt{near/AL} (pair) & \texttt{combo/AA} & \texttt{AAL} & \texttt{ALL} & \multicolumn{2}{c}{\texttt{A$\to$AL} patch (\texttt{C1.6})} \\
\cmidrule(lr){9-10}
 & (/300) & (/300) & (/200) & (/100 pairs) & (/300) & (/100) & (/100) & Same-op & Cross-op \\
\midrule
Non-loop \texttt{20L} ($N=1$) & 298 & 30 & 15 & 0 & 297 & 5 & 7 & --- & --- \\
\midrule
Loop \texttt{4/8/2} seed~1 ($N=1$) & 1 & 28 & 28 & 0 & 9 & 7 & 8 & --- & --- \\
Loop \texttt{4/8/2} seed~1 ($N=2$) & 292 & 280 & 199 & 92 & 298 & 9 & 8 & 280/300 & 292/300 \\
Loop \texttt{4/8/2} seed~1 ($N=5$) & 292 & 285 & 198 & 94 & 296 & 45 & 53 & --- & --- \\
\midrule
Loop \texttt{4/8/2} seed~2 ($N=1$) & 0 & 22 & 14 & 0 & 1 & 5 & 10 & --- & --- \\
Loop \texttt{4/8/2} seed~2 ($N=2$) & 284 & 271 & 194 & 84 & 296 & 8 & 9 & 276/300 & 288/300 \\
Loop \texttt{4/8/2} seed~2 ($N=5$) & 296 & 292 & 199 & 91 & 299 & 39 & 54 & --- & --- \\
\bottomrule
\end{tabular}
\end{table}

\begin{table}[htbp]
\centering
\scriptsize
\setlength{\tabcolsep}{4pt}
\renewcommand{\arraystretch}{1.20}
\caption{Summary of exploratory diagnostic measurements and primary caveats across the failure modes discussed in Appendix~\ref{app:failure-modes}. Model layouts are given as \texttt{P/C/U} (Prelude / Core / Coda depths) with pass count $N$.}%
\label{tab:failure-details}
\begin{tabularx}{\textwidth}{@{}>{\raggedright\arraybackslash}p{0.17\textwidth}>{\raggedright\arraybackslash}p{0.14\textwidth}>{\raggedright\arraybackslash}X>{\raggedright\arraybackslash}p{0.22\textwidth}@{}}
\toprule
Failure mode & Exploratory setup & Detailed diagnostic measurements & Main caveat \\
\midrule
Prelude escape (update vs.\ state) & \texttt{10/10/0} ($4$B) & Subtraction \texttt{P.8} local update transfers $54/128$ vs.\ Pass-5 last-2-layer update $0/128$ (full Pass-5 core exit $128/128$); \texttt{P.8} also peaks logit-margin shift on mod-add and XOR. & Local update vs.\ full-stream distinction; small model and early recipe. \\
Prelude re-injection detach & \texttt{8/10/2} pair ($3.5$B, same seed) & Single-hop lookup transfer at prelude exit ($N=5$): $100/100$ attached vs.\ $0/100$ detached from Pass~2; detached still transfers $99/100$ at Pass-5 layer~3 and $99/100$ via \texttt{P.5} keys/values. & Measured on lookup only; arithmetic gradient role conjectural. \\
Block AttnRes bypass & \texttt{10/10/0} \& \texttt{8/10/2} ($4$B) & Subtraction-then-lookup ($N=5$) output-mixture mask: \texttt{10/10/0} drops to $51/128$ masking \texttt{P.8} vs.\ $128/128$ masking final core block; \texttt{8/10/2} puts $35.8\%$ output weight on \texttt{P.8} ($127/128$ masked). & Output-mixture masking only; recipe- and scale-specific. \\
Temporal escape (1-pass \texttt{AA}) & \texttt{4/10/2} \& \texttt{4/8/2} ($3.5$B) & \texttt{4/10/2}: \texttt{AA} $334/400$ ($N=1$), $332/400$ ($N=2$), $337/400$ ($N=5$); 4-step $12/250 \to 13/250$. \texttt{4/8/2} Pass-1 transplant ($N=2$, $28$ jointly solved pairs): $24/28$ donor final answer, $0/28$ crossed. & $N=1$ includes thin coda; small selected patching subset. \\
\midrule
Equal-weight re-injection washout & \texttt{6/10/2} ($4$B) & Subtraction Pass-1 vocab readout $86.9\%$ ($n=756$), yet Pass-1 transplant changes Pass-3 output $0/256$ times (Pass-3 transplant: $256/256$). & Single-position patch leaves other tokens for recovery. \\
Forget-gate washout (\texttt{AA} replay) & \texttt{4/10/2} gated ($3.5$B) & Lookup probe mean forget weight $f=0.976$ (crossed lookup in Table~\ref{tab:failure-entrance}); CPU replay of Pass-1 \texttt{AA} transplant ($N=2$): $165/185$ jointly solved pairs revert to host ($0$ crossed, $0$ donor). & Conditioned on unpatched success; lookup probe initially used aux.\ loss. \\
\midrule
Optimizer contrast (AdamW vs.\ Muon) & \texttt{4/8/2} ($3.5$B, $N=5$) & Unseen \texttt{+\%}: AdamW seed~B $249/300$ ($0/300$ at $N=1$) vs.\ Muon $36/300$ vs.\ same-init AdamW $33/300$. Same-init AdamW vs.\ Muon: 5-hop lookup $92/250$ vs.\ $17/250$; \texttt{AAA} $9/400$ vs.\ $215/400$; web NLL $3.054$ vs.\ $3.035$. & Single Muon seed and one matrix LR schedule; confounded by init. \\
Seed variance \& delayed jumps & \texttt{8/10/2} ($2$B/$4$B) \& final \texttt{0/24/0} ($2$B/$3.5$B) & Early \texttt{8/10/2}: unseen 4-step chain $408/512$ vs.\ $18/512$, $23/512$; $2$B 5-hop lookup $1{,}023/1{,}024$ vs.\ $91/1{,}024$, $98/1{,}024$ (crossed init/order). Final \texttt{0/24/0} ($N=5$): \texttt{AAA} $35.0\%/8.3\% \to 99.0\%/97.7\%$; 5-step $31.6\%/6.8\% \to 88.4\%/6.0\%$. & Sparse checkpoints; only two seeds in final suite. \\
\midrule
\texttt{AL} cue \& readability probe & Final \texttt{0/24/0} ($3.5$B) & \texttt{AA} $299/300$, \texttt{L2} $200/200$, \texttt{AL} $32/300$; answer-free cue ($n=200$): Pass-1 key readout $98.0\%/94.0\%$, Pass-4 \texttt{AL} $8.0\%/6.0\%$; literal in print comment vs.\ direct variable assignment $4/50$ vs.\ $50/50$. & Prompt edits alter structure; readout measured at different passes. \\
Two-row random table stall & $20$L non-loop ($30$M cont.) & Two-row $b[a[x]]$ test: $100/200$ ($50\%$ chance), with $1/100$ swapped pairs solved in both directions. & Short curriculum ($10$M on 2-row tables) on \texttt{L2}, not \texttt{AL}. \\
\bottomrule
\end{tabularx}
\end{table}

\end{document}